\documentclass[11pt,a4paper,oneside,open=any,headinclude,footinclude,bibliography=totoc]{scrbook}
\PassOptionsToPackage{dvipsnames}{xcolor}
\usepackage[english]{babel}
\usepackage[T1]{fontenc}
\usepackage{amsmath,amssymb,mathtools}
\usepackage{graphicx}
\usepackage{adjustbox}
\usepackage{multicol}
\usepackage{tcolorbox}
\tcbuselibrary{breakable}
\usepackage{csquotes}
\usepackage{booktabs,longtable,tabularx}
\newcolumntype{L}[1]{>{\raggedright\arraybackslash}p{#1}}
\newcolumntype{Y}{>{\raggedright\arraybackslash}X}
\usepackage{tikz}
\usetikzlibrary{arrows.meta,positioning,calc}
\usepackage{caption}
\usepackage{xcolor,changepage,multirow,pifont,makecell}
\usepackage{amsthm,aliascnt}
\usepackage{tikz-cd,bbm,enumitem}

\usepackage[manychapters,floatperchapter]{classicthesis}
\usepackage[smaller,nohyperlinks]{acronym}
\areaset[current]{\dimexpr\paperwidth-7.6cm\relax}{750pt}
\titleformat{\section}
  {\raggedright}{\textsc{\MakeTextLowercase{\thesection}}}{1em}{\spacedlowsmallcaps}
\rohead{\mbox{\hfil\adjustbox{max width=\textwidth}{\headmark}%
  \rlap{\small\kern2em\pagemark}}}
\deffootnote{1.5em}{1.5em}{\thefootnotemark\hspace*{.5em}}

\newcommand{\contentslineending}{\cftparfillskip\advance\rightskip by 0pt plus 1fil\relax}

\hypersetup{
  pageanchor=false,
  linktoc=all,
  bookmarksnumbered=true,
  pdftitle={Fundamentals of Topological Deep Learning},
  pdfsubject={Domains, Operators, and Architectures},
  pdfauthor={Mustafa Hajij, Vincent P. Grande, Theodore Papamarkou, Tolga Birdal, Michael T. Schaub}
}
\usepackage[capitalise,noabbrev,nameinlink]{cleveref}

\makeatletter
\renewcommand{\fps@figure}{tp}
\renewcommand{\ttl@Hy@refstepcounter}[1]{
  \LinkTargetOff
  \refstepcounter{#1}
  \LinkTargetOn
  \def\ttl@Hy@saveanchor{\MakeLinkTarget{#1}}
}
\makeatother

\theoremstyle{plain}
\newtheorem{theorem}{Theorem}[chapter]
\newaliascnt{lemma}{theorem}
\newtheorem{lemma}[lemma]{Lemma}
\aliascntresetthe{lemma}
\newaliascnt{proposition}{theorem}
\newtheorem{proposition}[proposition]{Proposition}
\aliascntresetthe{proposition}
\newaliascnt{corollary}{theorem}
\newtheorem{corollary}[corollary]{Corollary}
\aliascntresetthe{corollary}
\theoremstyle{definition}
\newaliascnt{definition}{theorem}
\newtheorem{definition}[definition]{Definition}
\aliascntresetthe{definition}
\theoremstyle{remark}
\newaliascnt{example}{theorem}
\newtheorem{example}[example]{Example}
\aliascntresetthe{example}
\newaliascnt{remark}{theorem}
\newtheorem{remark}[remark]{Remark}
\aliascntresetthe{remark}

\crefname{theorem}{Theorem}{Theorems}
\Crefname{theorem}{Theorem}{Theorems}
\crefname{lemma}{Lemma}{Lemmas}
\Crefname{lemma}{Lemma}{Lemmas}
\crefname{proposition}{Proposition}{Propositions}
\Crefname{proposition}{Proposition}{Propositions}
\crefname{corollary}{Corollary}{Corollaries}
\Crefname{corollary}{Corollary}{Corollaries}
\crefname{definition}{Definition}{Definitions}
\Crefname{definition}{Definition}{Definitions}
\crefname{example}{Example}{Examples}
\Crefname{example}{Example}{Examples}
\crefname{remark}{Remark}{Remarks}
\Crefname{remark}{Remark}{Remarks}

\tcolorboxenvironment{definition}{
  sharp corners=all,
  colback=white!95!black,
  width=\linewidth
}

\tcolorboxenvironment{remark}{
  breakable,
  sharp corners=all,
  colback=white,
  width=\linewidth
}

\newcommand{\R}{\mathbb{R}}

\newcommand{\cmark}{\checkmark}
\newcommand{\xmark}{--}
\newcommand{\mc}[1]{\mathcal{#1}}
\DeclareMathOperator{\id}{id}

\renewcommand{\paragraph}[1]{{\vspace{0.3mm}\noindent\bfseries #1.}}

\newcommand{\contributor}[3]{
  \par\addvspace{0.8\baselineskip}
  {\raggedright
    \noindent\textbf{#1}\par\nopagebreak
    \noindent #2\par\nopagebreak
    \noindent #3\par
  }
}

\newcommand{\rootdir}{.}
\newcommand{\maxfigurewidth}{\dimexpr\linewidth-0.1pt\relax}

\newacro{cc}[CC]{combinatorial complex}
\newacroplural{cc}[CCs]{combinatorial complexes}
\newacro{ccnn}[CCNN]{combinatorial complex neural network}
\newacro{homp}[HOMP]{higher-order message passing}
\newacro{tdl}[TDL]{topological deep learning}

\DeclareMathOperator{\Id}{Id}

\newcommand{\CCX}{\mathcal{X}}

\newcommand{\att}{\text{att}}

\newcommand{\Znon}{\mathbb{Z}_{\ge 0}}

\DeclareMathOperator{\rk}{rk}

\DeclareMathOperator{\Int}{int}

\DeclareMathOperator{\CCN}{CCNN}

\tikzset{
  part ink/.style={draw=black,line width=.82pt,line cap=round,line join=round},
  part fine/.style={part ink,line width=.58pt},
  part flow/.style={part ink,line width=.75pt,-{Stealth[length=2.7pt,width=2.75pt]}},
  part halo/.style={preaction={draw=white,line width=2.35pt}},
  pics/part point/.style={code={\filldraw[fill=black,draw=white,line width=.58pt]
    (0,0) circle[radius=1.98pt];}},
  pics/part edge/.style={code={\draw[white,line width=4.0pt] (-.105,0)--(.105,0);
    \draw[part ink,line width=1.35pt] (-.11,0)--(.11,0);}},
  pics/part vector/.style args={#1/#2/#3/#4}{code={
    \draw[#1,line width=.49pt]
      (-.141,.089)--(-.190,.089)--(-.190,-.089)--(-.141,-.089)
      (.141,.089)--(.190,.089)--(.190,-.089)--(.141,-.089);
    \foreach \x/\height in {-.092/#2,0/#3,.092/#4}{
      \fill[#1] ({\x-.024},-.063) rectangle ({\x+.024},{-.063+\height});
    }
  }},
  pics/part badge/.style args={#1/#2/#3}{code={
    \fill[black,rounded corners=.9pt] (-.239,-.131) rectangle (.239,.131);
    \pic {part vector=white/#1/#2/#3};
  }},
  pics/part face/.style={code={\fill (0,.145)--(-.166,-.095)--(.166,-.095)--cycle;}},
  pics/part group/.style={code={\draw[part ink,fill=white] (0,0)
    ellipse[x radius=.188,y radius=.129];}}
}

\tikzset{pics/part domains/.style={code={
  \coordinate (a) at (-1.56,-.64);
  \coordinate (c) at (.04,-.64);
  \coordinate (b) at (-.76,.746);
  \coordinate (d) at ($(c)+(60:1.22)$);
  \coordinate (e) at ($(c)+(0:1.22)$);
  \draw[part ink]
    ($(c)+(150:.25)$)--($(d)+(150:.25)$)
    arc[start angle=150,end angle=30,radius=.25]
    --($(e)+(30:.25)$)
    arc[start angle=30,end angle=-90,radius=.25]
    --($(c)+(-90:.25)$)
    arc[start angle=270,end angle=150,radius=.25]--cycle;
  \coordinate (fc) at ($($(a)!.5!(b)$)!{1/3}!(c)$);
  \fill ($(fc)!.65!(a)$)--($(fc)!.65!(b)$)--($(fc)!.65!(c)$)--cycle;
  \draw[part ink,preaction={draw=white,line width=2.0pt}] (a)--(c)--(b);
  \draw[part ink] (a)--(b) (d)--(e);
  \foreach \pt in {a,b,c,d,e} \pic at (\pt) {part point};
}}}

\tikzset{pics/part computation/.style={code={
  \foreach \x/\lane in {-1.06/a,0/b,1.06/c}{
    \foreach \y/\layer in {-1.03/one,0/two,1.03/three}
      \node[inner sep=0pt,minimum width=.48cm,minimum height=.29cm]
        (\lane\layer) at (\x,\y) {};
    \draw[part flow] (\lane one)--(\lane two);
    \draw[part flow] (\lane two)--(\lane three);
  }
  \foreach \from/\to in {aone/btwo,bone/ctwo,ctwo/bthree,btwo/athree}
    \draw[part flow] (\from)--(\to);
  \draw[part flow] (-1.33,-1.03) .. controls (-2.03,-.83) and (-2.03,.82) .. (-1.33,1.03);

  \pic at (aone) {part vector=black/.111/.056/.089};
  \pic at (bone) {part vector=black/.056/.082/.125};
  \pic at (cone) {part badge=.114/.124/.048};
  \pic at (atwo) {part vector=black/.071/.108/.124};
  \pic at (btwo) {part vector=black/.125/.115/.062};
  \pic at (ctwo) {part badge=.096/.058/.125};
  \pic at (athree) {part vector=black/.127/.076/.119};
  \pic at (bthree) {part vector=black/.064/.128/.099};
  \pic at (cthree) {part badge=.047/.089/.128};
  \pic at (-1.06,-1.34) {part point};
  \pic at (0,-1.34) {part edge};
  \pic at (1.06,-1.34) {part face};
}}}

\tikzset{pics/part hasse/.style={code={
  \coordinate (face) at (-.63,1.13);
  \coordinate (group) at (.88,1.13);
  \coordinate (ab) at (-1.33,.12);
  \coordinate (ac) at (-.61,.12);
  \coordinate (bc) at (.16,.12);
  \coordinate (de) at (1.17,.12);
  \coordinate (a) at (-1.49,-1.07);
  \coordinate (b) at (-.77,-1.07);
  \coordinate (c) at (-.02,-1.07);
  \coordinate (d) at (.80,-1.07);
  \coordinate (e) at (1.56,-1.07);
  \draw[part ink] (ab)--(face)--(ac) (face)--(bc) (group)--(de)
    (a)--(ab)--(b) (c)--(ac) (c)--(bc) (d)--(de)--(e);
  \draw[part ink,part halo] (ac)--(a) (bc)--(b) (c)--(group);
  \fill[white] (face) circle[radius=4.8pt];
  \pic[scale=1.32] at (face) {part face};
  \pic[scale=1.32] at (group) {part group};
  \foreach \pt in {ab,ac,bc,de} \pic at (\pt) {part edge};
  \foreach \pt in {a,b,c,d,e} \pic at (\pt) {part point};
}}}

\tikzset{pics/part molecule/.style={code={
  \coordinate (rc) at (-.68,.26);
  \coordinate (r1) at ($(rc)+(0:.71)$);
  \coordinate (r2) at ($(rc)+(60:.71)$);
  \coordinate (r3) at ($(rc)+(120:.71)$);
  \coordinate (r4) at ($(rc)+(180:.71)$);
  \coordinate (r5) at ($(rc)+(240:.71)$);
  \coordinate (r6) at ($(rc)+(300:.71)$);
  \coordinate (c7) at ($(r1)+(0:.71)$);
  \coordinate (o8) at ($(c7)+(60:.71)$);
  \coordinate (o9) at ($(c7)+(-60:.71)$);
  \draw[part ink]
    ($(c7)+(150:.33)$)--($(o8)+(150:.33)$)
    arc[start angle=150,end angle=0,radius=.33]
    --($(o9)+(0:.33)$)
    arc[start angle=0,end angle=-150,radius=.33]
    --($(c7)+(-150:.33)$)
    arc[start angle=210,end angle=150,radius=.33]--cycle;
  \draw[part ink] (r1)--(r2)--(r3)--(r4)--(r5)--(r6)--cycle;
  \fill ($(rc)!.73!(r1)$)--($(rc)!.73!(r2)$)--($(rc)!.73!(r3)$)
    --($(rc)!.73!(r4)$)--($(rc)!.73!(r5)$)--($(rc)!.73!(r6)$)--cycle;
  \draw[part ink,preaction={draw=white,line width=2.0pt}] (r1)--(c7);
  \draw[part ink] (c7)--(o9);
  \draw[part ink] ($(c7)+(-30:.048)$)--($(o8)+(-30:.048)$)
                  ($(c7)+(150:.048)$)--($(o8)+(150:.048)$);
  \foreach \pt in {r1,r2,r3,r4,r5,r6,c7} \pic at (\pt) {part point};
  \foreach \pt in {o8,o9} \filldraw[fill=white,part ink] (\pt) circle[radius=2.30pt];
  \draw[part flow] (-.50,-.49)--(-.16,-.89);
  \draw[part flow] (.66,-.49)--(.32,-.89);
  \pic at (.08,-1.03) {part badge=.122/.072/.108};
}}}

\newcommand{\titleartscale}{.96}

\newcommand{\booktitleart}[1]{%
  \foreach \centerx/\artoffset/\artwork in {
    66.64/{(.051,0)}/domains,
    92.68/{(.291,.089)}/computation,
    118.82/{(-.037,-.138)}/hasse,
    144.11/{(.004,-.070)}/molecule%
  }{%
    \node at ([xshift=\centerx mm,yshift=-#1]current page.north west) {%
      \scalebox{.60}{%
        \begin{tikzpicture}
          \path[use as bounding box] (-2.1,-1.62) rectangle (2.1,1.62);
          \pic at \artoffset {part \artwork};
        \end{tikzpicture}%
      }%
    };
  }%
}

\newcommand{\parttitleart}[1]{%
  \ctparttext{%
    \centering
    \vspace*{1.25em}%
    \scalebox{\titleartscale}{%
      \begin{tikzpicture}
        \path[use as bounding box] (-1.87,-1.52) rectangle (1.87,1.52);
        \pic {#1};
      \end{tikzpicture}%
    }\par
  }%
}

\newcommand{\booksubtitle}{Domains, Operators, and Architectures}

\begin{document}
\frontmatter

\begin{titlepage}
  \pdfbookmark[0]{Title}{title}
  \null
  \begin{tikzpicture}[remember picture,overlay,every node/.style={inner sep=0pt,outer sep=0pt}]
    \node[anchor=north] at ([yshift=-66mm]current page.north) {
      \begin{minipage}{\textwidth}
        \centering
        {\huge
          \spacedlowsmallcaps{Fundamentals of}\par
          \spacedlowsmallcaps{Topological Deep Learning}\par
        }
        \medskip
        {\Large\booksubtitle\par}
      \end{minipage}
    };
    \node[anchor=north] at ([yshift=-101mm]current page.north) {
      \begin{minipage}{\textwidth}
        \centering\large First Edition\par
      \end{minipage}
    };
    \booktitleart{140mm}
    \node[anchor=north] at ([yshift=-178mm]current page.north) {
      \begin{minipage}{\textwidth}
        \centering\large
        Mustafa Hajij \emph{(Joint first author)}\\
        Vincent P.\ Grande \emph{(Joint first author)}\\
        Theodore Papamarkou\\
        Tolga Birdal\\
        Michael T.\ Schaub\par
      \end{minipage}
    };
  \end{tikzpicture}
\end{titlepage}

\hypersetup{pageanchor=true}
\pdfbookmark[0]{\contentsname}{contents}

\tableofcontents
\chapter*{Preface}
\phantomsection
\addcontentsline{toc}{chapter}{Preface}
\chaptermark{Preface}

{
When we first began the conversations that eventually grew into this book, we came to the table from noticeably different intellectual homes: applied topology and geometry, network science and signal processing, statistical machine learning, and three-dimensional computer vision.
Looking at current developments in deep learning from our various perspectives, we noticed that model architecture and training received far more explicit attention than the choice of the relational domain supporting the data, which is often treated as an afterthought or neutral container.
We do not subscribe to this commonly held perspective, and the present book can be viewed as our attempt to document and formalise the power, both conceptually and in practice, of the choice of appropriate relational structure.

Neural computation is shaped not only by the functions a network learns, but also by the mathematical domain on which those functions act. The choice of domain determines what constitutes an object, where information
resides, which relations are available for computation, and which
structural properties can be preserved. Convolutional neural networks exploit
the regularity of grids, sequence models operate on ordered data, and
graph neural networks use connectivity to define local interactions.
Each {neural network architecture} draws its strength from a correspondence between its computational primitives and the structure of the problem {to be solved}.

When modeling a complex system, whether a neuronal activation pattern, a folding protein, a reacting chemical mixture, a deforming mechanical assembly, or a microenvironment of interacting cells in diseased tissue, perhaps the hardest and most consequential decision is already made at the moment of choosing how to \emph{represent} the system's underlying structure. Before training a machine learning model, the mathematical domain on which its signals are defined determines what counts as an elementary object, where features are allowed to live, which entities are permitted to communicate directly, and what structural invariants the computation can respect.

For decades, the default language for representing relational structure in computation has been the graph: a collection of vertices connected in pairs by edges.
Graphs are very versatile, and there are good reasons why graph neural networks have become a staple of modern data science.
Yet a graph representation can oversimplify the organization of physical, biological, and information systems when it reduces relationships among several entities to pairwise links.
Across the natural sciences and engineering, systems exhibit several distinct forms of \emph{higher-order organization}.
Consider a simple chemical reaction in which three molecules must collide simultaneously to form a product, or an ensemble of cortical neurons whose synchronous firing carries a stimulus that no pair of neurons encodes on its own, or a scientific paper written jointly by four co-authors.
Moreover, when physical fields are discretized on a mesh, the resulting quantities may be assigned to vertices, edges, faces, or higher-dimensional cells. Discrete differential operators relate quantities on different cells using the mesh's topology, e.g., what faces bound each volume.
Molecular systems contain rings, functional groups, conformational motifs, and multi-center configurations whose roles extend beyond individual covalent or non-covalent bonds. Proteins are organized across residues, secondary-structure elements, and larger assemblies. In rigid-body dynamics, contacts, surfaces, and whole objects participate in interactions at different levels. In biology, a tissue is organized from individual cells to cell--cell contact interfaces, and from interfaces to multicellular niches and functional zones.  Neural populations, and collective systems may exhibit coordinated activity or simultaneous group interactions. In the abstract, a discretized physical manifold can consist of vertices, oriented edges, two-dimensional faces, and three-dimensional volumes.

In all these examples, a representation that flattens all data onto vertices and edges is blind to the distinction between a simultaneous group event and a coincidental triangle of separate two-body interactions: topologically speaking, we cannot distinguish between an open cycle surrounding a topological hole and the boundary of a filled two-dimensional patch.
A true, \emph{higher-order representation} may encode different notions: either a multiway interaction, a hierarchy of objects, the geometry of a discretization, or the natural support
of a physical quantity.
Regardless of the notion, there is a common requirement for mathematical modelling: to describe distinct kinds of objects, the relations among them, and the operations through which their collective behavior is expressed.

\section*{Four Distinct Forms of Higher-Order Structure}
A central thesis of this book is that ``higher-order structure'' is not a monolith.
We argue that we should distinguish four fundamentally different ways in which information can be organized beyond pairs:
\begin{enumerate}[nosep]
    \item \textbf{Multiway set-type interactions}, where a subset of three or more entities participates jointly in a single relation without requiring that every smaller sub-collection also form an independent entity in the domain. This is the natural province of \emph{hypergraphs}.
    \item \textbf{Hierarchical part--whole organization}, where elementary objects assemble into intermediate structures and those, in turn, into coarser aggregates, inducing a partial order (poset) equipped with a discrete \emph{rank function} that stratifies the domain into distinct levels of organization.
    \item \textbf{Boundary-coupled geometric and physical discretizations}, where cells of consecutive dimensions are glued together under strict closure rules so that signals living on points, edges, faces, and volumes can be differentiated, integrated, and decomposed via discrete exterior calculus and Hodge theory. This is the classical world of \emph{simplicial and regular cell complexes}.
    \item \textbf{Frame-dependent and consistency-constrained organization}, where each cell carries its own local vector space (a \emph{stalk}) and every incidence relation carries a linear transformation (a \emph{restriction} or \emph{transport map}) that translates signals between local coordinate frames or tests whether local observations assemble into a globally consistent state. This is the realm of \emph{quiver representations and cellular sheaves}.
\end{enumerate}
To reason about the first three forms without sacrificing the distinctive strengths of any of them, we organize the core of the book around a novel object, the \textbf{\acf{cc}}.
A combinatorial complex equips a finite set of abstract elements with a family of higher-order cells and an order-preserving rank function.
A combinatorial complex subsumes graphs, hypergraphs, simplicial complexes, and regular cell complexes whose cells have distinct vertex sets as transparent special cases.
In the later chapters, when we enrich combinatorial complexes with directional vector transport (via quivers) and consistency constraints (via cellular sheaves), the fourth form of organization falls naturally into the very same algebraic framework.

Working with higher-order information in the context of machine learning poses two challenges: The first {challenge} is to construct machine learning models  that respect higher-order organization when it is already known. A simulation mesh, for example, specifies which edges
bound a face, and an observed group event specifies participants who
acted together.
The second {challenge} is to infer relevant organization (relationships) when it is not known in advance.
Scientific measurements may reveal changes in state without identifying the groups, interfaces, or interactions
responsible for those changes.
In such settings, modelling involves going beyond predictions, identifying
which \emph{latent} structural relationships are needed to account for the observed
behavior and which operators provide a useful description of its evolution. We do not argue for assuming that all complex behavior is
irreducibly higher-order, but aim to develop mathematical tools with which
such hypotheses can be represented, tested, and refined.

}

\textbf{\Acf{tdl}} provides a foundation for data-driven neural computation on higher-order domains, where the basic computational objects are not restricted to vertices and edges.
Higher-order cells can carry their own signals, act as data, participate in interactions with cells of other ranks, and support operators reflecting the algebraic structure of the domain.
A triangle, for example, may represent three pairwise interactions, a collective
relation among three entities, or the boundary of a two-dimensional
cell.
These possibilities are mathematically different, even if they
involve the same three vertices, and the distinction affects which
signals are meaningful, and which operations of neural computation are optimal.
By treating cells and their
relations as computational primitives, neural network architectures developed within topological deep learning can
make interactions, constraints, and transformations explicit.

{
\ac{tdl} brings together several mathematical traditions.
Our central novel object, \emph{the combinatorial complex}, provides a general setting for studying ranked
collections of cells and their relations, encompassing useful constructions from graph theory, hypergraph theory, and algebraic topology.
}
Incidence and neighborhood relations determine possible channels
of interaction, while, when the necessary oriented structure is
available, boundary and coboundary operators connect computation to
discrete exterior calculus, Hodge theory, and topological signal
processing. Neural architectures arise by combining such structures
with learnable transformations, nonlinear operations, and mechanisms
for exchanging information across ranks and resolutions. Our aim of introducing a unifying mathematical structure in our treatment is not to impose one type of complex on every problem, but to make clear which mathematical assumptions each domain and operator carries.

\section*{A Unified Foundation: Domain, Data, and Computation}

In the early years of research into higher-order networks, each family of relational domains---simplicial complexes, regular cell complexes, hypergraphs, posets, quivers, and sheaves---tended to be studied in isolation, with its own specialized terminology and custom neural architectures.
We tried to frame these ideas in a single coherent language that respects the mathematical distinctions between the four forms of organization outlined above, while revealing that all of them share a common algebraic and computational spine.

We organize every model in this book around a strict three-part separation between:
\begin{enumerate}[nosep]
    \item \textbf{The Domain ($\mathcal{X}$)}, which specifies the finite set of cells across all ranks, their partial order of inclusion, and the family of incidence and adjacency matrices that define structural and computational locality;
    \item \textbf{The Data ($\mathbf{H} \in \mathcal{C}(\mathcal{X})$)}, which lives in \emph{cochain spaces}---vector spaces that assign a feature vector to each cell of a given rank $k$;
    \item \textbf{The Computation ($\mathcal{F}_{\mathcal{X}}$)}, which consists of equivariant cochain operators---built from elementary \emph{cochain push-forwards}, message-passing rules, attention mechanisms, and sheaf transports---wired together across ranks by explicit \textbf{tensor diagrams}.
\end{enumerate}
This decoupling of \emph{where information lives} (the domain and its cochain spaces) from \emph{how information is transformed} (the tensor diagram of cochain operators) turns architectural design from an ad-hoc art into  systematic engineering.

The aim of this book is to develop these ideas as a coherent mathematical
foundation for topological deep learning. It brings together
combinatorial complexes, cochains, topological and neighborhood
operators, higher-order message passing, and structured representations
of local information, relating their properties to the design and
analysis of neural architectures. Rather than presenting individual
models as isolated constructions, the emphasis is on the principles
from which they arise and the relationships among them. This provides
a basis for understanding existing architectures, constructing new
ones from the requirements of a problem, and examining how choices of
domain and operator affect what a model can represent and learn.

The broader scientific goal extends beyond architecture design.
It is to develop computational methods that can work with the
organization of complex systems as a mathematical object in its own
right: preserving structure when it is known, learning it when it is
uncertain, and ultimately helping to identify the principles governing
collective behavior. Higher-order interactions, discrete differential
operators, hierarchical structure, and local-to-global compatibility
then become explicit subjects of modeling and investigation, rather
than information to be reconstructed indirectly. The chapters that
follow develop the foundational language needed for this programme.

\section*{Origins and scope}

This book grew out of the article \emph{Topological Deep Learning:
Going Beyond Graph Data}~\cite{hajij2023tdl}, written by a larger
group of authors, who are listed as contributors on
page~\pageref{page:contributors}. That article surveyed the emerging
field of topological deep learning, bringing together mathematical
foundations, neural architectures, and applications that had previously
been studied in different communities.

As the field developed, it became increasingly clear that a book could
serve a different purpose. Rather than attempting to follow an
expanding literature through an exhaustive survey, we chose to
concentrate on the mathematical ideas shared by its many approaches.
The emphasis is therefore on concepts and constructions that remain
useful beyond particular architectures: higher-order domains,
cochain representations, neighborhood operators, information flow,
and the relationships among different neural models. These
foundations are also relevant to scientific questions in which the
structure or governing interactions of a system must be inferred.

Combinatorial complexes provide the principal unifying language of
the book. This choice allows us to develop a common treatment of
several higher-order structures and their associated computations,
while recognizing that particular applications may require additional
geometric, algebraic, or topological information. The framework is
intended to clarify relationships among existing methods and provide
a basis for further developments, rather than to suggest that one
representation is appropriate for every problem.

The original article~\cite{hajij2023tdl} remains available as a companion survey. We encourage readers who build on both works to cite them where appropriate.

We hope this book will serve as a useful reference for researchers,
educators, and practitioners working in topological deep learning and
related fields, and as a foundation for future work on higher-order
computation and the scientific understanding of complex systems.

\section*{Authorship}

Mustafa Hajij and Vincent P.\ Grande contributed equally to this book
and are listed as shared first authors.
All five authors contributed
to conception, writing, and revision of the book, and all have approved the
final text.

\section*{Acknowledgements}
M.\ Hajij acknowledges support from the National Science Foundation, award DMS-2134231.
V.\ P.\ Grande acknowledges funding by the Deutsche Forschungsgemeinschaft (\acsfont{DFG}, German Research Foundation) within Research Training Group 2236 ``UnRAVeL'' (project number~282652900).
V.\ P.\ Grande and M.\ T.\ Schaub acknowledge funding by the European Union (\acsfont{ERC}, HIGH-HOPeS, 101039827).
Views and opinions expressed are however those of the authors only and do not necessarily reflect those of the European Union or the European Research Council Executive Agency.
Neither the European Union nor the granting authority can be held responsible for them.
T.\ Birdal was supported by a \acsfont{UKRI} Future Leaders Fellowship [grant number MR/Y018818/1].

\section*{AI declaration}

AI-based tools were used to assist with the preparation and revision of this book.
The authors take full responsibility for the final text, including its mathematical content, claims, and references.

\section*{Typesetting}
This book was typeset using the \href{https://ctan.org/pkg/classicthesis}{\emph{classicthesis}} package.

\chapter*{Authors}
\phantomsection
\addcontentsline{toc}{chapter}{Authors}
\markboth{Authors}{Authors}

\begin{multicols}{2}

\contributor{Mustafa Hajij\textsuperscript{*}}
{University of San Francisco}
{San Francisco, CA, USA}

\contributor{Vincent P.\ Grande\textsuperscript{*}}
{\acsfont{RWTH} Aachen University}
{Aachen, Germany}

\contributor{Theodore Papamarkou}
{National Technical University of~Athens}
{Athens, Greece}

\contributor{Tolga Birdal}
{Imperial College London}
{London, UK}

\contributor{Michael T.\ Schaub}
{\acsfont{RWTH} Aachen University}
{Aachen, Germany}

\end{multicols}

\noindent{\small\textsuperscript{*}These authors contributed equally.}

\chapter*{Contributors}
\phantomsection
\addcontentsline{toc}{chapter}{Contributors}
\markboth{Contributors}{Contributors}
\label{page:contributors}

\begin{multicols}{2}

\contributor{Nina Miolane}
{University of California, Santa Barbara}
{Santa Barbara, CA, USA}

\contributor{Ghada Zamzmi}
{Heartflow}
{Mountain View, CA, USA}

\contributor{Karthikeyan Natesan Ramamurthy}
{\acsfont{IBM} Research}
{Yorktown Heights, NY, USA}

\contributor{Aldo Guzm\'an-S\'aenz}
{\acsfont{IBM} Research}
{Yorktown Heights, NY, USA}

\contributor{Tamal K. Dey}
{Purdue University}
{West Lafayette, IN, USA}

\contributor{Soham Mukherjee}
{Cadence Design Systems}
{San Jose, CA, USA}

\contributor{Shreyas N. Samaga}
{Amazon Web Services (\acsfont{AWS})}
{USA}

\contributor{Neal Livesay}
{\acsfont{PTC}}
{Boston, MA, USA}

\contributor{Robin Walters}
{Northeastern University}
{Boston, MA, USA}

\contributor{Paul Rosen}
{University of Utah}
{Salt Lake City, UT, USA}

\end{multicols}

\mainmatter

\chapter{Introduction}
\label{chap:introduction}

\begin{flushright}
\itshape
``Mathematicians do not study objects, but the relations between objects.\\
To them it is a matter of indifference if these objects are replaced by others,\\
provided that the relations do not change.''\\
\upshape
\medskip
Henri Poincar\'e, \textit{Science and Hypothesis} (1902)
\end{flushright}
\bigskip

A central task across science, engineering, and mathematics is to understand complex phenomena by modeling how elementary entities interact to form coherent wholes. In physics and continuum mechanics, the behavior of a fluid or an elastic solid is governed by conservation laws that couple pressures at points, velocity circulations along curves, fluxes across surfaces, and masses within volumes. In chemistry and structural biology, atoms bind into covalent bonds, bonds assemble into aromatic rings and functional groups, and functional groups fold into secondary structures and macromolecular complexes. In neuroscience, sociology, and economics, collective behavior emerges when ensembles of neurons fire in synchrony or when groups of individuals collaborate in joint events. Across all of these disciplines, the state of a system is determined \textbf{both by the properties of its individual parts} and by the \textbf{multi-way and hierarchical relations} that organize those parts across scales.

Over the past two decades, deep learning has transformed our ability to approximate complex functions from empirical measurements \cite{goodfellow2016deep}. The earliest and most widespread triumphs of deep neural networks occurred in settings where signals are sampled on regular Euclidean domains. A digital photograph is a function defined on a two-dimensional grid of pixels, where spatial translation is well defined and exploited by convolutional neural networks. A spoken utterance or a passage of text is a function defined on a one-dimensional sequence of time steps or tokens, where sequential order and long-range token interactions are modeled by recurrent networks and transformers \cite{vaswani2017attention}. In these settings, the underlying domain of the signal is fixed by the acquisition process, so the design of a learning algorithm focuses primarily on the \emph{parameterization of the function class} and the dynamics of optimization.

As machine learning has expanded into the natural sciences, engineering simulation, and relational data analysis, the nature of the learning problem has broadened in a fundamental way. The data encountered in molecular modeling, continuum physics, spatial biology, and complex networks are defined on non-Euclidean, discrete, and hierarchical spaces. A first step beyond regular grids and sequences was taken by graph representation learning and geometric deep learning, which extended neural computation to sets, manifolds, and pairwise graphs by enforcing permutation and geometric equivariances \cite{gilmer2017neural, kipf2016semi, bronstein2021geometric, zhou2020graph, wu2020comprehensive}. On a graph, entities are represented as vertices, binary relationships are represented as edges, and features defined on the vertices are updated by passing messages between adjacent nodes.

Many systems in nature and computation, however, exhibit relational organization that extends beyond binary links between vertices. Interactions can bind three, four, or $k$ entities simultaneously into a single polyadic event. Elementary components can assemble into nested hierarchies of intermediate motifs and coarse functional regions.
A three-dimensional physical domain can be discretized as a mesh of vertices, edges, faces, and volumes. Depending on the numerical method, different physical quantities may be assigned to different types of cells.
When we model such systems, the mathematical space on which our signals are defined becomes a primary object of study in its own right.

\textbf{\Acf{tdl}} is the mathematical and computational framework that studies representation learning on domains equipped with higher-order relational and topological structure \cite{hajij2023tdl,papamarkou2024position}.
In this book, we establish its foundations as a learning model specified by three coupled mathematical components: the \emph{computational domain} that encodes the entities and their multi-level relations, the \emph{signals} (or \emph{cochains}) defined as functions on the cells of that domain, and the \emph{operators} or \emph{computation} that transform and propagate those signals along the domain's structural incidences.

\paragraph{The hierarchy of mathematical spaces}
To appreciate why topology provides the natural foundation for this endeavor, it is insightful to place mathematical spaces along a hierarchy of progressively richer axioms.
At the base of this hierarchy lies an abstract \emph{set} $S$, which is a collection of distinct elements equipped with no intrinsic notion of proximity, boundary, or connection.
At the top of the hierarchy lie \emph{Riemannian manifolds}, which are continuous spaces equipped with differentiable coordinate charts, tangent vector spaces at every point, and a metric tensor that defines exact lengths, angles, areas, volumes, and curvatures.

When extending deep learning beyond Euclidean grids, one possible strategy is to start at the top of this structural hierarchy and work downward.
This top-down perspective, characteristic of differential-geometric approaches to deep learning \cite{bronstein2021geometric}, takes differential operators, connections, and gauge symmetries defined on smooth Riemannian manifolds and seeks discrete analogues on graphs or point clouds.
While powerful for problems embedded in continuous physical space, a top-down geometric approach requires imposing smooth or metric assumptions on discrete systems that often possess neither tangent bundles nor canonical metrics.
A chemical reaction network, a database of multi-entity transactions, a cellular tissue graph, or a combinatorial code is intrinsically discrete and relational.

Topology offers the complementary, bottom-up construction.
A topological structure is the most fundamental a structure with which one can endow a raw set above mere set membership.
It introduces a rigorous notion of \emph{neighborhood} and \emph{boundary} without presupposing distances, angles, coordinate charts, or differentiability.
Every smooth or Riemannian manifold is automatically a topological space, whereas a discrete relational system carries a well-defined topology even in the complete absence of geometry.

We will use the concept of \acfp{cc} as a simple discrete model for different levels of structure on a finite set $S$.
Subsets of elements $x \subseteq S$ that participate in a common relation or structural unit are designated as \textbf{cells}. The relationships among these cells, specifying which cells are contained in, bound, or overlap with which other cells, are called \textbf{incidence relations}.
These containment relations form a partially ordered set, which carries a natural Alexandrov topology on the set of cells.
By starting from cells and incidences, we can introduce additional mathematical structure step by step, matching the exact properties of the scientific problem under study:
\begin{enumerate}[itemsep=0.1em,topsep=0.1em]
    \item When a system involves multi-entity groupings of arbitrary size without requiring sub-groups to exist independently, the cells form a set-type relational system (a \emph{hypergraph}).
    \item When the cells organize into part--whole levels across scales, the containment relation defines a partially ordered set (a \emph{poset}) stratified by an integer-valued \emph{rank function}.
    \item When the cells discretize a geometric space with oriented boundaries, the incidence relations carry positive and negative signs that satisfy exact boundary identities (a \emph{simplicial} or \emph{regular cell complex}).
    \item When individual cells carry feature vectors expressed in distinct local coordinate frames, each cell is assigned its own vector space (a \emph{stalk}) and each incidence relation is equipped with a linear transformation that transports vectors between frames (a \emph{quiver representation} or \emph{cellular sheaf}).
\end{enumerate}

Supported by the structure of combinatorial cell complexes, we assume that the signals of interest are functions defined on the cells of the complex.
The admissible transformations of those signals are governed by the different neighborhood relations among the cells such as containment, boundary, and overlap.

\paragraph{Domain, Signal, and Operator}
\begin{figure}
\centering
\adjustbox{max width=\maxfigurewidth}{\begingroup
\definecolor{pipelineVertex}{HTML}{FFA339}
\definecolor{pipelineEdge}{HTML}{FF5AFF}
\definecolor{pipelineFace}{HTML}{BBCCFF}
\definecolor{pipelineFaceFeature}{HTML}{7C9AFF}
\definecolor{pipelineVertexMessage}{HTML}{A95A00}
\definecolor{pipelineEdgeMessage}{HTML}{3D59E3}
\definecolor{pipelineFaceMessage}{HTML}{990099}

\def\pipelineLeftFace{(-8,28)
  .. controls (2,28) and (16,23) .. (13,15)
  .. controls (7,1) and (17,-12) .. (10,-21)
  .. controls (4,-31) and (-14,-31) .. (-24,-24)
  .. controls (-32,-18) and (-36,-2) .. (-33,8)
  .. controls (-31,21) and (-22,28) .. (-8,28) -- cycle}
\def\pipelineRightFace{(7,24)
  .. controls (18,26) and (35,13) .. (35,2)
  .. controls (35,-9) and (23,-20) .. (10,-22)
  .. controls (-1,-24) and (-4,-17) .. (-4,-3)
  .. controls (-4,8) and (0,22) .. (7,24) -- cycle}

\begin{tikzpicture}[
  x=1pt, y=1pt,
  every node/.style={text=black, inner sep=0pt, align=center},
  heading/.style={font=\fontsize{8.8}{11}\selectfont\bfseries, anchor=north},
  detail/.style={font=\fontsize{8.5}{10}\selectfont},
  legend/.style={font=\footnotesize, anchor=west},
  vertex/.style={draw=black, fill=pipelineVertex, line width=0.45pt},
  edge/.style={draw=pipelineEdge, line width=1.05pt, line cap=round},
  face fill/.style={fill=pipelineFace, fill opacity=0.504},
  face outline/.style={draw=black!60, line width=0.5pt},
  arrow/.style={draw=black, line width=0.55pt,
    -{Stealth[length=4.2pt,width=3.4pt]}},
  message/.style={arrow, line width=0.85pt, line cap=round},
  cell feature/.style={line width=0.32pt},
  leader/.style={line width=0.4pt},
  pics/complex/.style={code={
    \path[face fill] \pipelineLeftFace;
    \path[face fill] \pipelineRightFace;
    \draw[face outline] \pipelineLeftFace;
    \draw[face outline] \pipelineRightFace;
    \draw[edge] (-15,13) -- (6,13) (-15,-15) -- (6,-15) -- (23,-1);
    \foreach \point in {(-15,13),(6,13),(-15,-15),(6,-15),(23,-1)}
      \path[vertex] \point circle[radius=3pt];
  }},
  pics/left face/.style={code={
    \begin{scope}[scale=0.17, shift={(11,1)}]
      \path[face fill, face outline] \pipelineLeftFace;
    \end{scope}
  }},
  pics/right face/.style={code={
    \begin{scope}[scale=0.17, shift={(-15,0)}]
      \path[face fill, face outline] \pipelineRightFace;
    \end{scope}
  }},
  pics/feature row/.style args={#1/#2}{code={
    \edef\pipelineshades{#2}
    \foreach \shade [count=\component from 0] in \pipelineshades
      \path[cell feature, draw=#1!70!black, fill=#1!\shade]
        (6*\component,-2.3) rectangle +(6,4.6);
  }},
  pics/embedding/.style args={#1/#2}{code={
    \edef\pipelineshades{#2}
    \foreach \shade [count=\component from 0] in \pipelineshades
      \path[cell feature, draw=#1!70!black, fill=#1!\shade]
        (-1.65,4*\component) rectangle +(3.3,4);
  }}
]
\path[use as bounding box] (0,0) rectangle (432,162);

\node[heading] at (54,160) {(a) Structured domain};
\node[heading] at (160,160) {(b) Cochain signals};
\node[heading] at (274,160) {(c) Neighborhoods and\\message passing};
\node[heading] at (381,160) {(d) Latent features};

\node[detail] at (52,128) {Combinatorial complex};
\node[detail] at (160,128) {One feature vector per cell};
\node[detail] at (274,128) {Neighborhood-based updates};
\node[detail] at (381,128) {Cell embeddings};

\pic at (51,85) {complex};
\path[vertex] (24,40) circle[radius=2.5pt];
\draw[edge] (20,25) -- (28,25);
\pic at (24,10) {left face};
\node[legend] at (35,40) {Rank-0 cells};
\node[legend] at (35,25) {Rank-1 cells};
\node[legend] at (35,10) {Rank-2 cells};

\begin{scope}[xshift=6pt]
  \foreach \row/\shades in {113/{100,76,55},103/{61,76,55},93/{100,61,55},
      83/{91,76,91},73/{39,76,50}} {
    \path[vertex] (128,\row) circle[radius=2.5pt];
    \pic at (164,\row) {feature row={pipelineVertex/\shades}};
  }
  \draw[edge] (123,60) -- (133,60) (124,47) -- (132,53) (123,40) -- (133,40);
  \pic at (164,60) {feature row={pipelineEdge/{83,58}}};
  \pic at (164,50) {feature row={pipelineEdge/{50,58}}};
  \pic at (164,40) {feature row={pipelineEdge/{83,95}}};
  \pic at (128,24) {left face};
  \pic at (128,9) {right face};
  \pic at (164,24) {feature row={pipelineFaceFeature/{73,84,53,84}}};
  \pic at (164,9) {feature row={pipelineFaceFeature/{33,19,53,56}}};
  \foreach \row in {113,103,93,83,73,60,50,40,24,9}
    \draw[arrow] (143,\row) -- (154,\row);
\end{scope}

\begin{scope}[shift={(274,85)}]
  \pic {complex};
  \draw[message, draw=pipelineVertexMessage] (25,-3.3)
    .. controls (32,-15) and (18,-16) .. (15,-7.6);
  \draw[message, draw=pipelineEdgeMessage] (-5,-14.8)
    .. controls (-7,-5) and (-14,-1) .. (-23,-4);
  \draw[message, draw=pipelineFaceMessage] (-5,23)
    .. controls (7,39) and (27,32) .. (27,13);
\end{scope}
\foreach \source/\target/\row/\messagecolor/\labeltext in {
    0/1/40/pipelineVertexMessage/vertex to edge,
    1/2/25/pipelineEdgeMessage/edge to face,
    2/2/10/pipelineFaceMessage/face to face} {
  \node[legend, text=\messagecolor] at (234,\row)
    {$\mathcal{F}_{\mathcal{N}}^{\source,\target}$};
  \node[legend] at (261,\row) {\labeltext};
}

\begin{scope}[shift={(381,85)}]
  \pic {complex};
  \draw[leader, pipelineFaceFeature!72!black] (-36,26) -- (-28,19) (31,29) -- (26,16);
  \pic at (-38,25) {embedding={pipelineFaceFeature/{56,52}}};
  \pic at (32,28) {embedding={pipelineFaceFeature/{82,52}}};
  \pic at (-22,17) {embedding={pipelineVertex/{44}}};
  \pic at (10,16) {embedding={pipelineVertex/{85}}};
  \pic at (-23,-20) {embedding={pipelineVertex/{100}}};
  \pic at (2,-10) {embedding={pipelineVertex/{65}}};
  \pic at (29,-2) {embedding={pipelineVertex/{100}}};
  \pic at (-5,16) {embedding={pipelineEdge/{58,50}}};
  \pic at (-5,-25) {embedding={pipelineEdge/{95,83}}};
  \pic at (22,-15.5) {embedding={pipelineEdge/{58,83}}};
\end{scope}
\end{tikzpicture}\endgroup}
\caption{
\emph{A modeling pipeline for topological deep learning.}
(a) A structured domain is represented as a combinatorial complex,
with cells of different ranks and relations among them.
(b) Data are assigned to individual cells and organized as cochains,
with one feature vector per cell.
(c) For each target cell of rank $l$, a neighborhood function
$\mathcal{N}$ specifies which cells of rank $k$ contribute to its
update. The associated push-forward operator $\mathcal{F}_{\mathcal{N}}^{k,l}$
aggregates messages from those source cells at the target cell.
The figure illustrates vertex-to-edge, edge-to-face, and face-to-face
message passing.
(d) Higher-order message passing produces latent features supported on
the cells, from which predictions are obtained.
The pipeline illustrates the separation of domain, data, and
computation that underlies the mathematical construction of
neural architectures developed throughout this book.
}
\label{fig:main}
\end{figure}
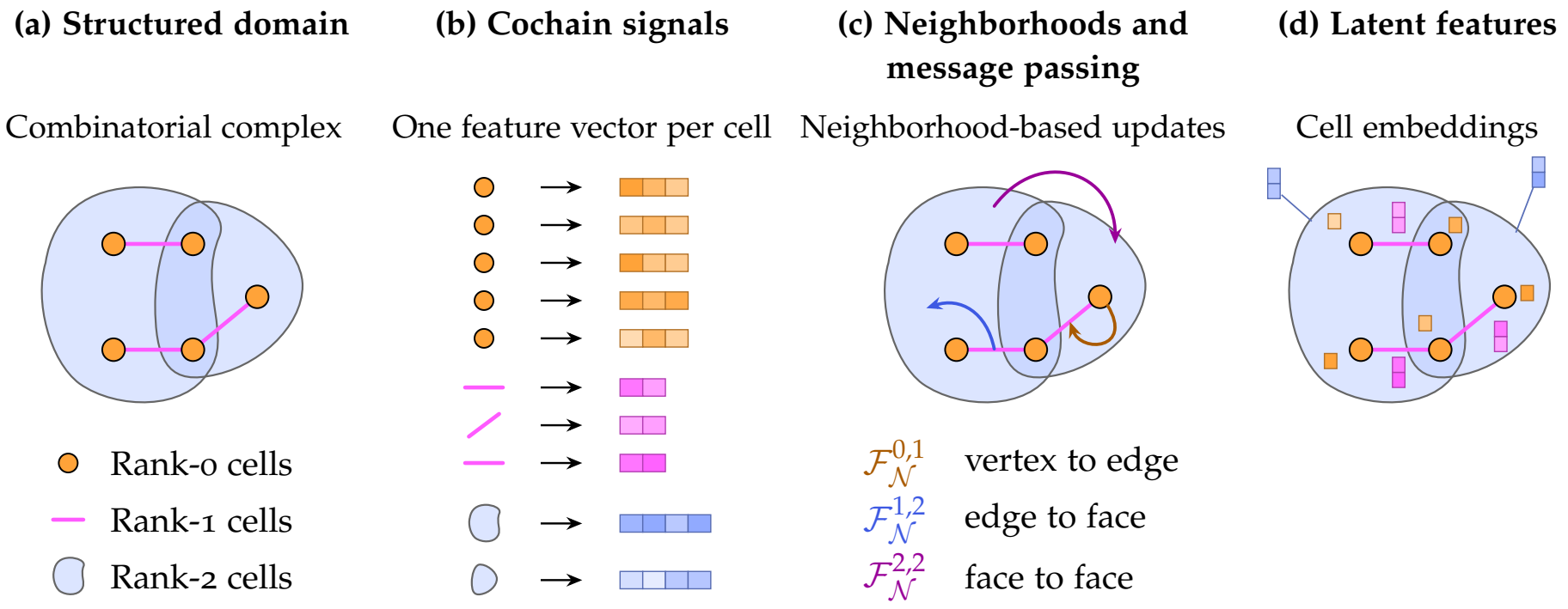
To turn these concepts into a constructive theory of neural networks, this book maintains a strict distinction among the \textbf{domain}, the \textbf{signal} (or \textbf{data}), and the \textbf{computation} (or \textbf{operator}), as illustrated in Figure~\ref{fig:main}:
\begin{enumerate}[itemsep=0.1em]
    \item \textbf{The Computational Domain ($\mathcal{X}$):}
    To combine the hierarchical stratification of cell complexes with the unconstrained set-type flexibility of hypergraphs, this book adopts the finite combinatorial complex as its central domain abstraction (developed in detail in Chapter~\ref{sec:CC}).

    \item \textbf{The Signal or Cochain Data ($\mathbf{H} \in \mathcal{C}(\mathcal{X})$):} Empirical measurements or latent representations are modeled mathematically as functions defined on the cells of $\mathcal{X}$ (Figure~\ref{fig:main}(b)).
    A function that assigns a $d_k$-dimensional real feature vector to every cell of rank $k$, $h_k\colon \mathcal{X}^k \longrightarrow \mathbb{R}^{d_k}$, is called a \textbf{$k$-cochain} on $\mathcal{X}$.
    The vector space of all such functions is denoted by $\mathcal{C}^k(\mathcal{X}, \mathbb{R}^{d_k})$.
    Once an ordering of the $|\mathcal{X}^k|$ cells is chosen, a $k$-cochain $h_k$ is represented concretely as a real matrix $\mathbf{H}_k$.
    A multi-rank signal across the entire complex is a tuple of cochains $\mathbf{H} = (\mathbf{H}_0, \mathbf{H}_1, \dots, \mathbf{H}_K)$ belonging to the product cochain space $\mathcal{C}(\mathcal{X})$.

    \item \textbf{The Computation ($\mathcal{F}_{\mathcal{X}}$):} Neural computation consists of parameterized cochain maps that transform and aggregate cochain signals within and across ranks along the neighborhood functions of $\mathcal{X}$ (Figure~\ref{fig:main}(c)--(d)).
    Given a neighborhood function $\mathcal{N}\colon \mathcal{X}^\ell \to \mathcal{P}(\mathcal{X}^k)$, the fundamental elementary operation is the \textbf{cochain push-forward operator},
    \begin{equation}
        \mathcal{F}_{\mathcal{N}}^{k , \ell}\colon \mathcal{C}^k(\mathcal{X}, \mathbb{R}^{d_k}) \longrightarrow \mathcal{C}^\ell(\mathcal{X}, \mathbb{R}^{d_\ell}),
        \label{eq:intro-pushforward}
    \end{equation}
    which maps a source $k$-cochain $\mathbf{H}_k$ to a target $\ell$-cochain $\mathbf{H}_\ell$ by transforming and aggregating the features of all rank-$k$ cells $y \in \mathcal{N}(x)$ incident to each target cell $x \in \mathcal{X}^\ell$.
    In its simplest linear form, if $\mathbf{G}_{\mathcal{N}} \in \mathbb{R}^{|\mathcal{X}^\ell| \times |\mathcal{X}^k|}$ is the neighborhood matrix associated with $\mathcal{N}$ and $\mathbf{W} \in \mathbb{R}^{d_k \times d_\ell}$ is a learnable weight matrix, a convolutional push-forward with point-wise nonlinearity $\sigma$ takes the concrete matrix form
    \begin{equation}
        \mathbf{H}_\ell' = \sigma\bigl(\mathbf{G}_{\mathcal{N}} \, \mathbf{H}_k \, \mathbf{W}\bigr).
        \label{eq:intro-conv-pushforward}
    \end{equation}
    By composing multiple push-forward operators across ranks (such as the vertex-to-edge map $\mathcal{F}_{\mathcal{N}}^{0 , 1}$, the edge-to-face map $\mathcal{F}_{\mathcal{N}}^{1 , 2}$, and the face-to-face map $\mathcal{F}_{\mathcal{N}}^{2 , 2}$ depicted in Figure~\ref{fig:main}(c)) and wiring them together via \textbf{tensor diagrams}, we obtain \textbf{\acfp{ccnn}} that produce updated latent cell embeddings and task predictions $y$ (Figure~\ref{fig:main}(d)).
\end{enumerate}

Separating the domain $\mathcal{X}$, the cochain signal $\mathbf{H}$, and the operator $\mathcal{F}_{\mathcal{X}}$ brings mathematical clarity directly into deep learning.
This allows us to reason precisely about how a change in the underlying complex alters the space of functions a network can compute, even when the parametric form of the update rule is held constant.

\section{Origins and Roles of Topological Domains}
\label{sec:provenance-and-roles}

We distinguish two aspects of a topological domain: \emph{how the model uses it} and \emph{how its cells and relations were obtained}.

\paragraph{Topology as relational structure, signal support, and invariant}
In data analysis and machine learning, topological structure serves three primary roles \cite{bick2021higher}, which frequently operate together inside a single architecture:
\begin{enumerate}[itemsep=0.01em,topsep=0.1em]
    \item \textbf{Encoding polyadic relational data:} The empirical dataset may directly record multi-entity relationships, such as coauthorship teams, multi-reactant chemical transformations, or group social interactions. Here, the cells of the complex represent the observed relationships themselves, and their incidences determine how entities and groups exchange information.
    \item \textbf{Supporting multi-rank signals and operators:} A system may consist of a fixed or sample-specific cellular complex whose cells carry numerical signals of different ranks, such as scalar potentials on vertices, vector flows on oriented edges, and fluxes or labels on two-dimensional faces. Here, the complex serves as the domain of definition for the cochain spaces $\mathcal{C}^k(\mathcal{X}, \mathbb{R}^{d_k})$ and determines the differential, boundary, or adjacency operators that couple them.
    \item \textbf{Capturing multiscale shape and structural invariants:} When the raw observations consist of unstructured points or lower-order graphs, topological constructions (such as proximity filtrations, clique complexes, or overlapping covers \cite{carlsson2009topology, singh2007topological, DW22}) extract higher-order cells and homological features that summarize the multiscale organization of the sample and provide a structured domain for subsequent neural layers.
\end{enumerate}

\begin{figure}
    \centering
    \includegraphics[width=0.78\linewidth]{\rootdir/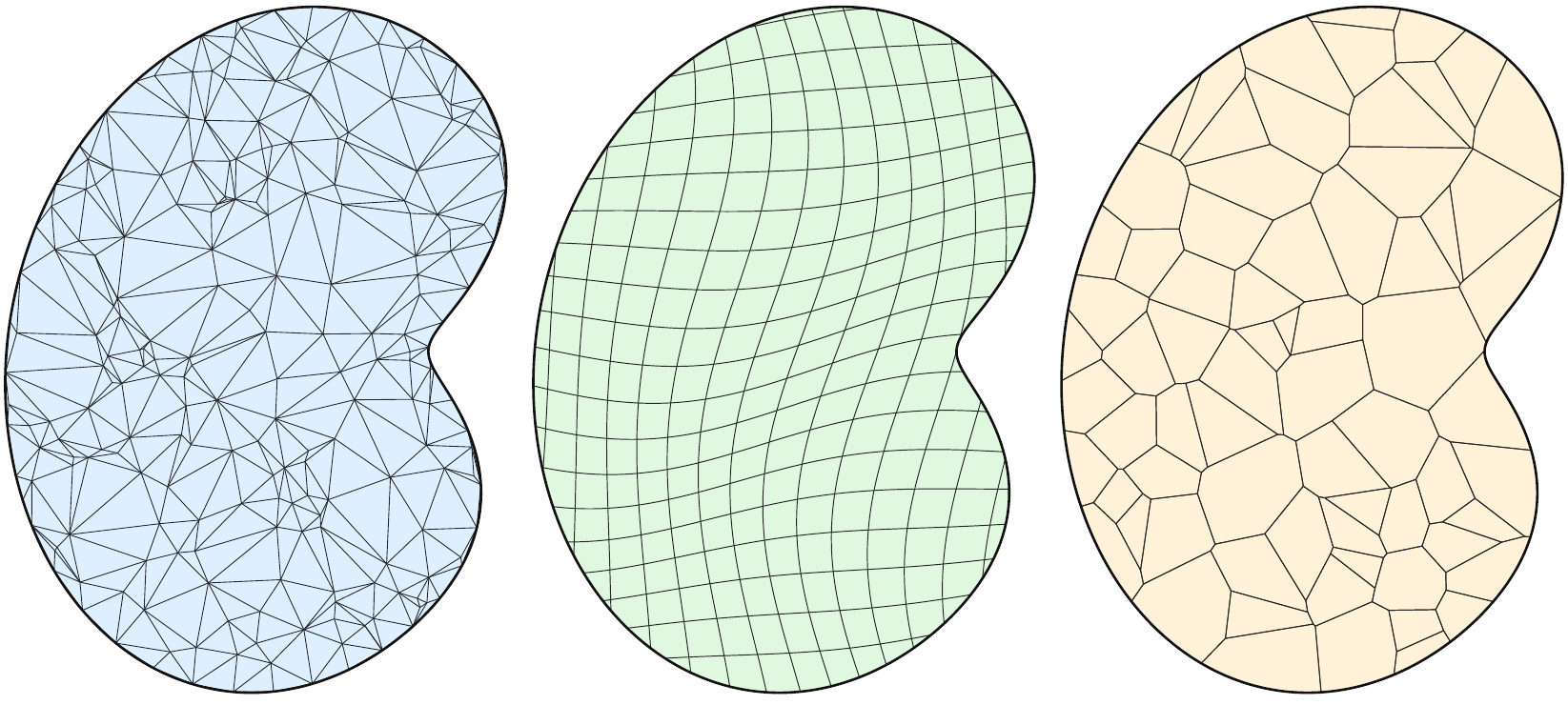}
    \caption{\emph{Native higher-order structure.} Triangular, quadrilateral, and polygonal meshes natively distinguish vertices, boundary edges, and faces before any learning model is applied.}
    \label{fig:intro-native-domains}
\end{figure}
In practical applications, the scientific meaning of the higher-order cells depends on how the complex was obtained.
A polygonal face in a finite-element mesh, an aromatic ring extracted by a cheminformatics parser, and a soft cluster assignment learned by an attention layer are all represented algebraically as higher-rank cells, yet they carry very different physical and statistical interpretations.
We classify domains into three broad categories according to the \textbf{origin} of their cells and relations, as summarized in Table~\ref{tab:structure-provenance}.

\noindent\textbf{Native domains.}
In a native domain, the cells of various ranks and their incidence relations are given directly by the physical system, the experimental assay, or the mathematical problem statement prior to any machine learning.
Surface and volumetric meshes in computational physics and computer graphics come equipped with vertices, edges, polygonal faces, and volumetric elements, as shown in \cref{fig:intro-native-domains}.

\begin{figure}
    \centering
    \includegraphics[width=\linewidth]{\rootdir/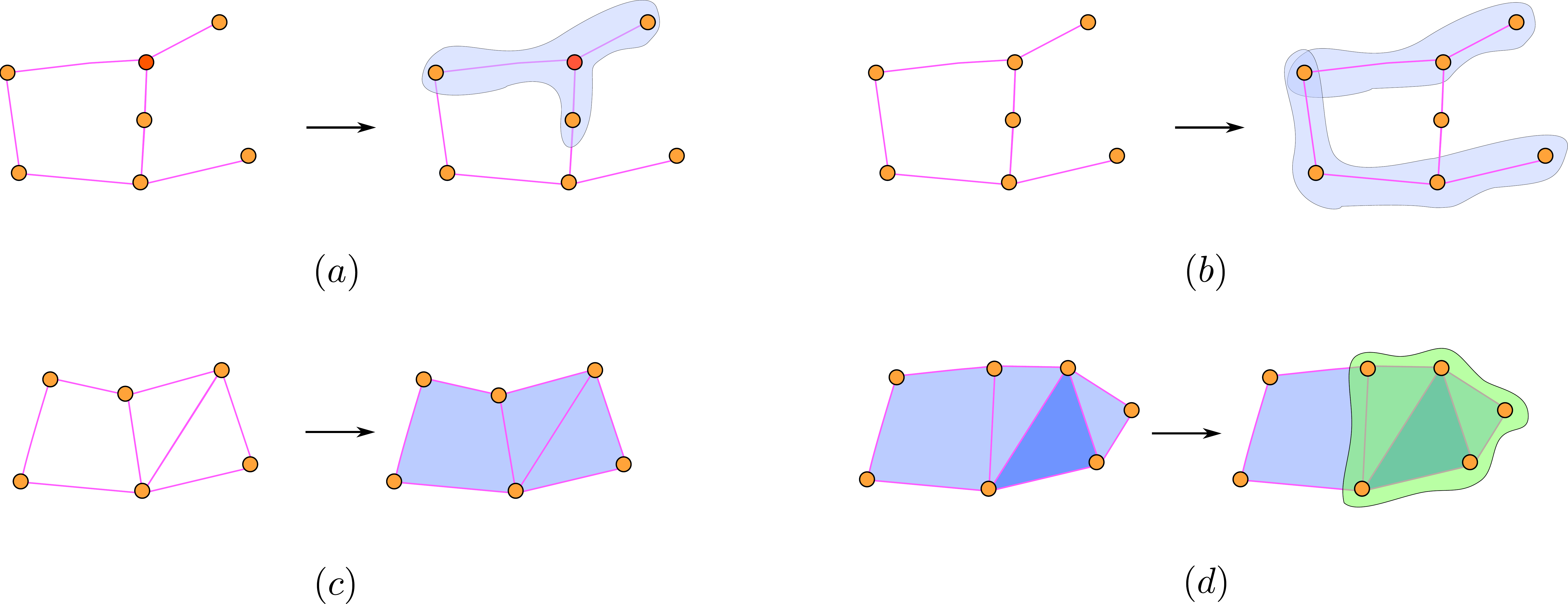}
    \caption{\emph{Constructed higher-order structure via lifting.} The same lower-order domain can support distinct higher-order constructions: \emph{(a)} a local vertex neighborhood, \emph{(b)} a path, or \emph{(c)} a closed cycle in a graph can be promoted to a higher-order cell, while \emph{(d)} a cell together with its containing cells can determine the support of a new higher-rank cell. Because each lifting exposes different collective units as computational objects, it creates distinct cochain spaces and communication routes.}
    \label{fig:intro-lifting-choices}
\end{figure}

\paragraph{Constructed domains (Lifting)}
In many scientific problems, the raw measurements provide only a point cloud or a pairwise graph, while domain knowledge or geometric principles indicate that higher-order collective units play a decisive role. The formal process of constructing a higher-order combinatorial complex $\mathcal{X}$ and its cochain features from a simpler domain is called \textbf{lifting} (developed rigorously in Chapter~\ref{ch:lifting}). Promoting a subset of vertices and edges to a higher-rank cell via a lifting map endows that subset with its own cochain feature vector and creates new incidence and adjacency pathways for message passing. As Figure~\ref{fig:intro-lifting-choices} illustrates, a single base graph can be lifted into distinct complexes depending on which structural patterns we promote to higher-rank cells: (a) local one-hop vertex neighborhoods, (b) directed or undirected paths, (c) closed cycles, or (d) hierarchical containment groups. These constructions are distinct modeling hypotheses: cycle cells highlight rotational flow and ring stability, whereas neighborhood and cover cells highlight local community aggregation.

\paragraph{Inferred or learned domains}
In a third class of problems, the relevant higher-order groupings are initially unknown, vary across samples, or evolve dynamically over time.
In a moving crowd or animal flock, coordinated subgroups form and split continuously \cite{xu2022groupnet}.
In multi-body mechanical scenes, contact interfaces between rigid or deformable objects appear and vanish as bodies collide \cite{wei2025hopnet}.
In spatial tissue biology, functional microenvironments may depend on latent molecular states rather than fixed geometric radii.
In these regimes, the architecture infers the cells, incidence weights, or restriction maps of the domain $\mathcal{X}$ jointly with the cochain representations $\mathbf{H}$ and operators $\mathcal{F}_{\mathcal{N},\mathcal{X}}$ during training \cite{kazi2022dgm, battiloro2024dcm, neuhauser2024effective,franco2026difflift}.

\begin{table}[t]
    \centering
    \small
    \setlength{\tabcolsep}{4pt}
    \begin{tabularx}{\linewidth}{@{}L{0.17\linewidth}YL{0.28\linewidth}Y@{}}
        \toprule
        \textbf{Domain\newline Origin} & \textbf{Mathematical \&\newline Scientific Origin} & \textbf{Canonical Examples} & \textbf{Core Modeling \& Theoretical Question} \\
        \midrule
        \textbf{Native} & Cells and incidences are observed directly or prescribed by the physical discretization. & Polygonal and volumetric meshes (Fig.~\ref{fig:intro-native-domains}), multi-participant events, quantum stabilizer codes \cite{calderbank1996good, steane1996multiple}. & How should operators be designed to preserve the boundary, conservation, and incidence laws already present in the domain? \\
        \addlinespace
        \textbf{Constructed (Lifted)} & Cells are generated from a simpler domain via a deterministic geometric, combinatorial, or scientific rule. & Cycle and clique complexes (Fig.~\ref{fig:intro-lifting-choices}), Vietoris--Rips complexes, chemical rings and functional groups, Mapper covers \cite{hajij2018mog}. & Which lifting map exposes task-relevant collective units while remaining equivariant and avoiding redundant cell blowup? \\
        \addlinespace
        \textbf{Inferred (Learned)} & Cells or incidence weights are estimated from features, latent embeddings, or dynamical trajectories. & Time-varying crowd groups \cite{xu2022groupnet}, learned mechanical contacts \cite{wei2025hopnet}, differentiable cell complex modules \cite{battiloro2024dcm}, inferred hyperedges \cite{neuhauser2024effective}. & Under what conditions are the latent higher-order relations and governing operators identifiable from observations? \\
        \bottomrule
    \end{tabularx}
    \caption{\emph{Origins of higher-order computational domains.}
While native, constructed, and inferred domains are all encoded mathematically as complexes, their origin determines both their scientific interpretation and how they must be validated.}
    \label{tab:structure-provenance}
\end{table}

\section{Higher-Order Domains and Multi-Rank Signals}
\label{sec:higher-order-domains}

Because graphs are ubiquitous in computer science, it is useful to understand the ways in which higher-order domains extend them, and how \textbf{Combinatorial Complexes} unify major families of higher-order spaces.

\begin{figure}
    \centering
    \includegraphics[width=\linewidth]{\rootdir/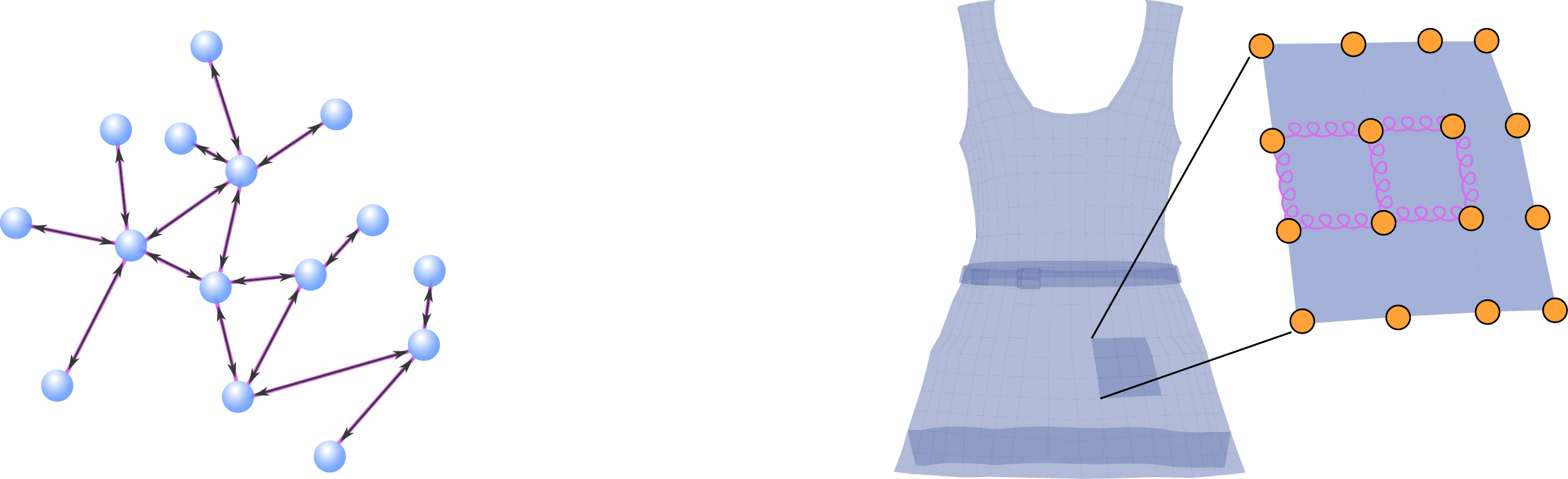}\par
    \smallskip
    \makebox[\linewidth][l]{%
        \hspace{0.14\linewidth}\makebox[0pt]{(a)}%
        \hspace{0.62\linewidth}\makebox[0pt]{(b)}%
    }
    \caption{\emph{Graphs and higher-order domains support different physical descriptions.} \emph{(a)} In particle-based fluid dynamics, vertices represent particles and pairwise forces are modeled by passing messages along edges \cite{sanchez2020learning, shlomi2020graph}. \emph{(b)} In cloth mechanics and self-collision, tension and compression act along the edges (threads), while bending stiffness, surface normals, and multi-edge interactions are supported on polygonal faces.}
    \label{fig:cloth}
\end{figure}

\paragraph{Binary versus polyadic and cellular relations}
An ordinary graph $G = (V, E)$ consists of a set of vertices $V$ (rank~0) and a set of two-element subsets $E \subseteq \binom{V}{2}$ (rank~1).
While any finite relational structure can be encoded into a bipartite incidence graph by introducing auxiliary vertices to represent higher-order cells (a construction we analyze with full mathematical precision in Chapter~\ref{sec:hasse_ccnn}), restricting one's modeling language to binary graphs on the elementary entities causes three fundamental issues:

\begin{enumerate}[itemsep=0.1em,topsep=0.1em]
    \item \textbf{Irreducible multi-body interactions:} Suppose three entities $u, v, w$ participate in a simultaneous three-body interaction (such as a trimolecular chemical reaction or a three-author paper), which we represent as a rank-$2$ cell $\{u, v, w\}$. Compare this with a situation in which $\{u, v\}$, $\{v, w\}$, and $\{u, w\}$ interact only in separate pairwise encounters. In a simple graph, both situations produce the exact same triangle of three edges, erasing the distinction between a single polyadic event and three binary events.

    \item \textbf{Filled surfaces versus hollow cycles:} On a discretized surface or road network, a closed loop of edges that bounds a solid two-dimensional face has a completely different topological and physical meaning from a closed loop of edges that encircles an empty hole or obstacle. Only by explicitly including rank-$2$ faces in the domain can an operator distinguish a local boundary from a topological cavity.

    \item \textbf{Physical mechanics distributed across dimensions:}
    In a Lagrangian particle fluid simulation (Figure~\ref{fig:cloth}(a)), mass and momentum are carried by point particles (vertices), and short-range pairwise forces are naturally computed by passing messages along edges between neighboring particles \cite{sanchez2020learning, shlomi2020graph}.
    In contrast, when simulating the mechanics of a woven cloth or elastic shell undergoing tension, bending, and self-collision (Figure~\ref{fig:cloth}(b)), the physical forces are inherently multi-rank: tensile and compressive spring forces act along the \emph{edges} (threads), whereas bending resistance, surface normals, areal strain, and multi-edge collision responses are governed by the \emph{polygonal faces}.
\end{enumerate}

\begin{figure}
    \centering
     \includegraphics[width=\linewidth]{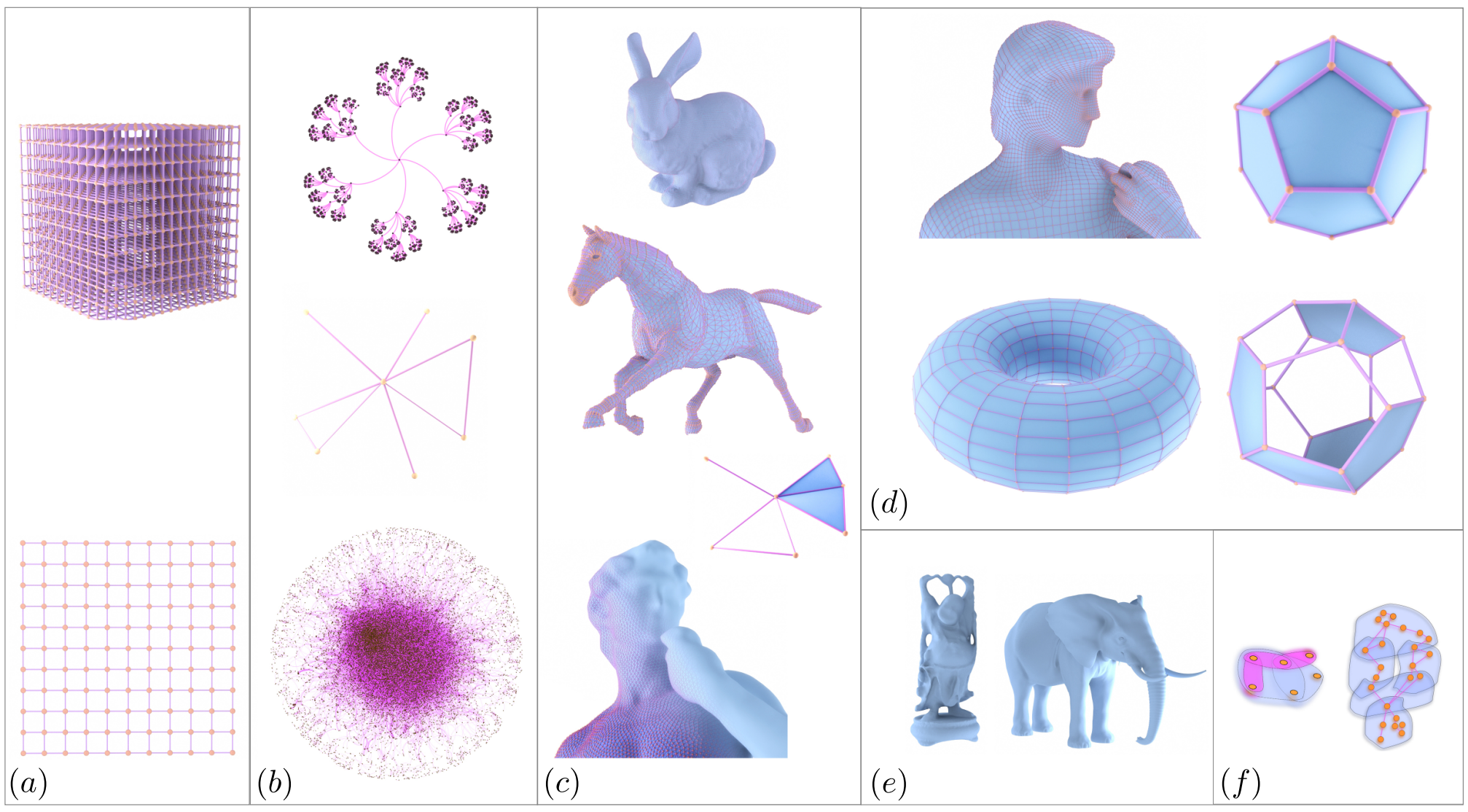}
    \caption{\emph{Domains unified within the combinatorial-complex framework:} \emph{(a)} regular grids, \emph{(b)} pairwise graphs, \emph{(c)} simplicial complexes and triangular meshes, \emph{(d)} regular cell complexes and polygonal meshes, \emph{(e)} discretized surfaces, and \emph{(f)} hypergraphs. All six are captured by the set-and-rank axioms of a combinatorial complex, which can be enriched with orientation, boundary, or sheaf structure whenever required by an application.}
    \label{fig:unifying}
\end{figure}
\paragraph{Unification via Combinatorial Complexes (CCs)}
Historically, researchers extending machine learning beyond graphs had to choose between two incompatible families of higher-order domains:
\begin{itemize}[itemsep=0.1em,topsep=0.1em]
    \item \textbf{Simplicial and regular cell complexes} organize cells into a strict dimensional hierarchy (vertices of rank~0, edges of rank~1, faces of rank~2, volumes of rank~3) governed by boundary closure: every boundary element of a cell in the complex must also belong to the complex. This hierarchical structure is essential for discrete exterior calculus and multi-scale geometric modeling, but the downward-closure requirement is too restrictive for general relational datasets where a four-way interaction may occur without all of its two-way or three-way subsets being present.
    \item \textbf{Hypergraphs} allow arbitrary non-empty subsets of vertices (hyperedges) to exist without a downward-closure constraint, making them ideal for set-type polyadic data. Yet, an ordinary hypergraph treats all hyperedges as a single flat collection, lacking an intrinsic organization of relations into a multi-level hierarchy of part--whole scales.
\end{itemize}

Equipped with a \emph{rank function} which respects set inclusion without requiring every subset of a cell to belong to $\mathcal{X}$, our \acp{cc} provide a single, light-weight umbrella for higher-order domains encountered across data science. As illustrated in Figure~\ref{fig:unifying}, (a) regular Euclidean grids, (b) pairwise graphs, (c) simplicial complexes and triangular meshes, (d) regular cell complexes and polygonal meshes, (e) discretized smooth surfaces, and (f) general hypergraphs can all be formulated in terms of \acp{cc}. Whenever a specific domain carries richer geometric or algebraic structure (such as cell orientations, signed boundary maps, metric weights, or sheaf restriction maps), we attach that structure directly to the cells, neighborhood functions, and shift operators of the \ac{cc}.

\begin{figure}
    \begin{center}
\adjustimage{scale=0.22,max width=\maxfigurewidth}{\rootdir/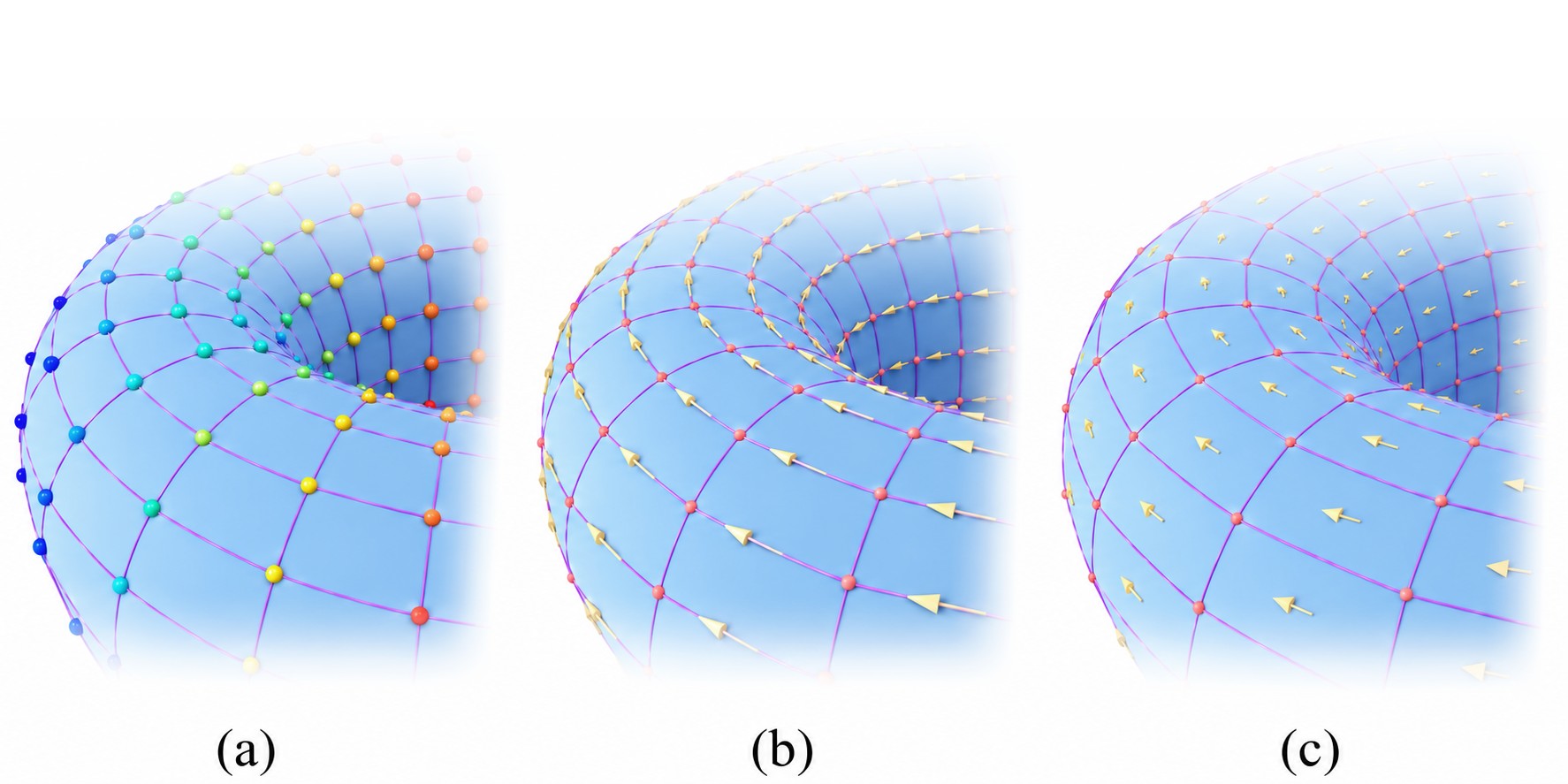}
\end{center}
    \caption{\emph{Signals supported on cells of different ranks.} \emph{(a)} A scalar signal defined on vertices ($0$-cochain $\mathbf{H}_0$). \emph{(b)} An edge-supported flow field ($1$-cochain $\mathbf{H}_1$) and \emph{(c)} a face-supported vector or flux field ($2$-cochain $\mathbf{H}_2$) defined on cell-complex tori.}
    \label{fig:support}
\end{figure}

\paragraph{Cochain spaces and differential operators}
In a \ac{cc}, cells of every rank $k \ge 0$ serve as first-class domains for signals.
Rather than forcing all measurements onto vertices, we represent a quantity associated with $k$-cells as a $k$-cochain $\mathbf{H}_k \in \mathcal{C}^k(\mathcal{X}, \mathbb{R}^{d_k})$, as illustrated on a discretized torus in Figure~\ref{fig:support}.

To move and transform signals across these cochain spaces, the combinatorial structure of $\mathcal{X}$ induces canonical matrices (derived in Chapter~\ref{sec:CC}).
For any two ranks $r < k$, the \textbf{incidence matrix} $\mathbf{B}_{r,k} \in \{0, 1\}^{|\mathcal{X}^r| \times |\mathcal{X}^k|}$ records which rank-$r$ cells are contained in which rank-$k$ cells.
For any integer $\ell > 0$, two cells of the same rank $k$ can then communicate through a common higher-rank cell of rank $k + \ell$ via the \textbf{$(k,\ell)$-adjacency matrix} $A_{k,\ell}$, through a common lower-rank cell of rank $k - \ell$ via the \textbf{$(k,\ell)$-coadjacency matrix} $coA_{k,\ell}$, or via domain- and application-specific neighborhood matrices.
When $\mathcal{X}$ is an oriented simplicial or regular cell complex, endowing $\mathbf{B}_{k,k+1}$ with relative orientation signs $\{\pm 1\}$ turns the incidence matrices into exact boundary and coboundary operators, recovering the discrete exterior derivative, its adjoint, and the Hodge Laplacians \cite{schaub2018denoising, schaub2020random,schaub2021signal,huang2024higher,vigano2026root}.

\paragraph{Communication, expressivity, and symmetry}
\label{sec:inductive-biases}

The cells and neighborhood relations of a \ac{cc} determine which groups of entities a model treats as computational units and along which routes their features interact.
This choice is central to \ac{tdl}'s design and it shapes how information flows, which functions the architecture can represent, and which symmetries the computation respects by construction.
Each incidence, adjacency, and coadjacency relation introduced above can serve as a separate communication route with its own learnable transformation.
In a mesh, for instance, two edges sharing a vertex and two edges bounding a common face interact through different physical mechanisms, and a \ac{ccnn} can process the two kinds of interaction with separate weights.

\begin{figure}
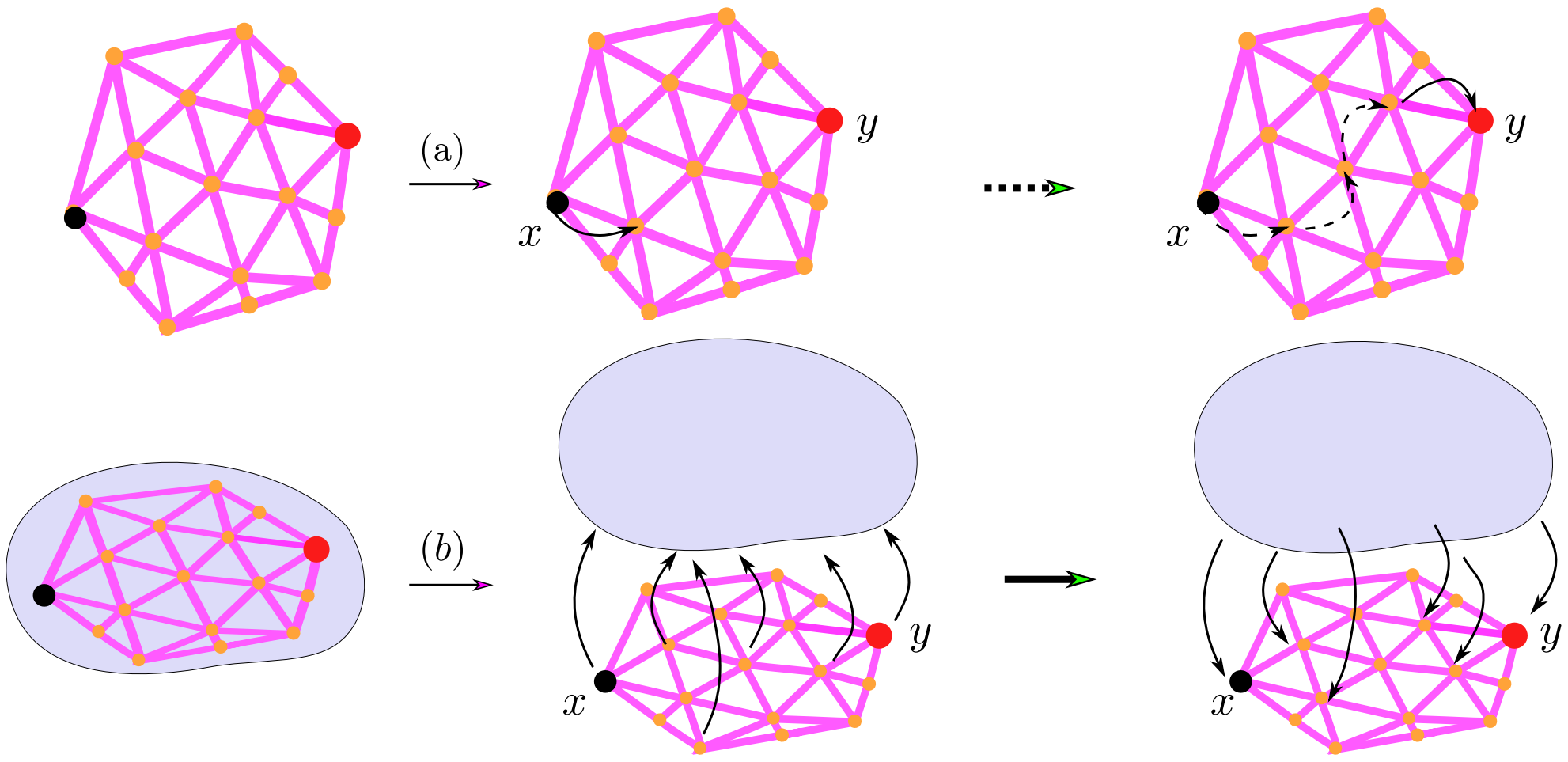

    \begin{center}
\adjustimage{scale=0.04,max width=\maxfigurewidth}{\rootdir/chapters/motivation/figures/factors_thru.pdf}
\end{center}
    \caption{\emph{Higher-order cells provide multiscale communication shortcuts.}
\emph{(a)} On a graph, information from vertex $x$ reaches vertex $y$ only along a multi-hop edge path.
\emph{(b)} Once a relevant functional group is represented by a higher-order cell, information is pooled to the cell and returned to all of its members in two steps \cite{hajij2022high}.}
    \label{fig:ft}
\end{figure}

Higher-rank cells also shorten the paths that information has to travel.
In a graph neural network that passes messages only between adjacent vertices, information needs at least $L$ message-passing steps to travel between vertices at shortest-path distance $L$ (Figure~\ref{fig:ft}(a)).
If the vertices belong to a common higher-rank cell, their features can be aggregated at that cell and sent back to all of its members in just two steps (Figure~\ref{fig:ft}(b))~\cite{hajij2022high}.
In Chapter~\ref{pooling-hoans}, we show that the same mechanism underlies pooling.
Graph coarsening, cover-based pooling such as Mapper on graphs, image pooling, and U-Net-style encoder--decoder architectures can all be written as cochain push-forwards to and from higher-rank cells.

Without additional information contained in their features, standard message-passing graph neural networks can distinguish at most those graphs that the $1$-dimensional Weisfeiler--Leman ($1$-\acsfont{WL}) test distinguishes~\cite{morris2019weisfeiler,xu2018powerful}.
This test cannot tell apart the molecular graphs of decalin, which consists of two fused six-membered rings, and bicyclopentyl, which consists of two five-membered rings joined by a single bond.
Once the rings are lifted to rank-$2$ cells, decalin carries two $2$-cells bounded by six edges each and bicyclopentyl two $2$-cells bounded by five edges each, so a \ac{ccnn} that passes messages between edges and these cells can separate the two molecules.
More generally, suitable liftings combined with higher-order message passing are provably strictly more expressive than $1$-\acsfont{WL}, and recent work characterizes the expressive power of topological neural networks in precise terms~\cite{bodnar2021cwn,chen2026weisfeiler,akbari2026logical}.

\acp{ccnn} also respect the symmetries of their domain by construction, so they never have to learn them from data.
Because they are assembled from neighborhood functions that depend only on the structure of the complex, relabeling the cells relabels cell-level outputs accordingly and leaves complex-level predictions unchanged (\emph{isomorphism equivariance}).

\section{Principled Architecture Design and System Identification}
\label{sec:mathematical-framework}

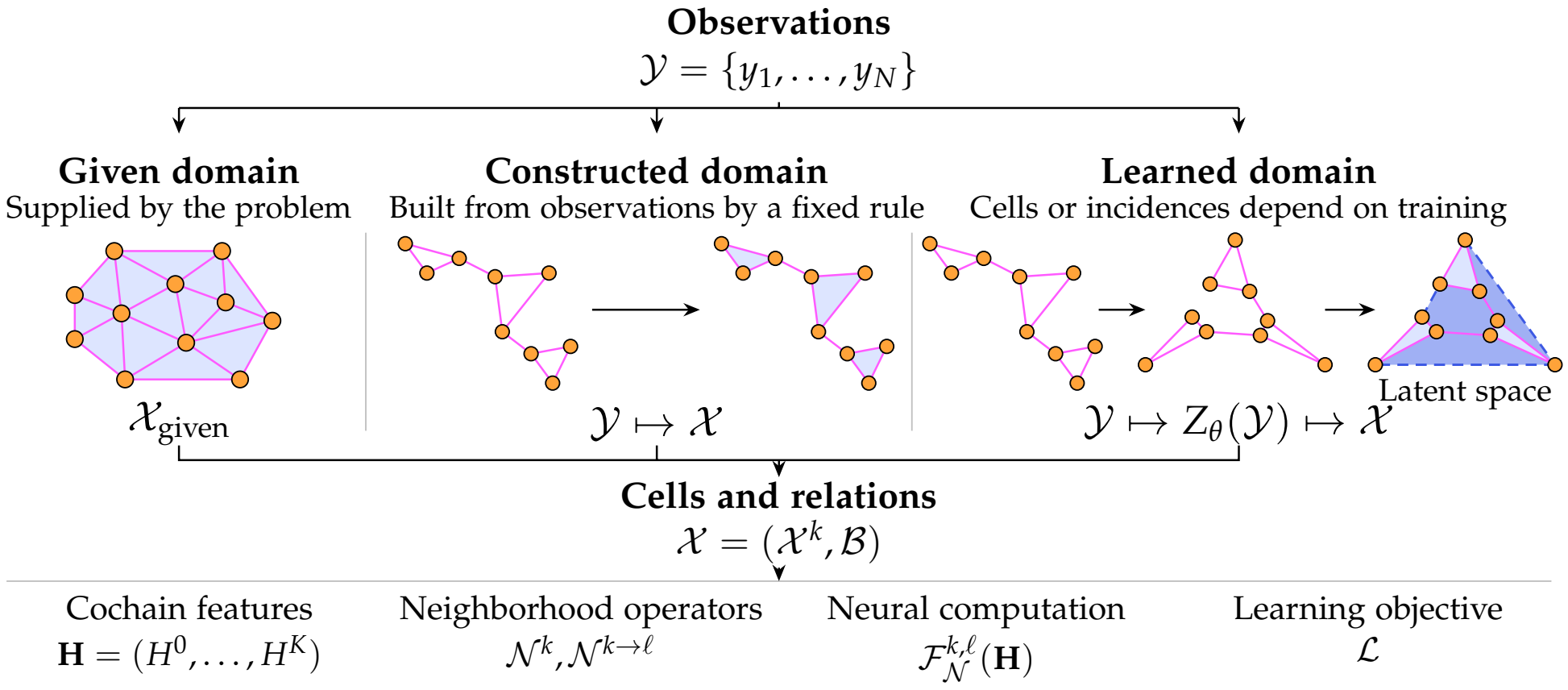
\begin{figure}
    \centering
    \adjustbox{max width=\maxfigurewidth}{\begingroup
\definecolor{programmeVertex}{HTML}{FFA339}
\definecolor{programmeEdge}{HTML}{FF5AFF}
\definecolor{programmeFaceBase}{HTML}{BBCCFF}
\colorlet{programmeFace}{programmeFaceBase!50.4}
\definecolor{programmeGroup}{HTML}{3D59E3}
\begin{tikzpicture}[
  x=0.98pt, y=1pt,
  every node/.style={text=black, inner sep=0pt, align=center},
  heading/.style={font=\small\bfseries},
  detail/.style={font=\fontsize{8.5}{10}\selectfont},
  summary/.style={font=\small, inner ysep=3pt},
  stage/.style={font=\footnotesize, anchor=north},
  vertex/.style={circle, draw=black, fill=programmeVertex,
    minimum size=3.8pt, line width=0.4pt},
  domain edge/.style={draw=programmeEdge, line width=0.55pt},
  learned edge/.style={draw=programmeGroup, densely dashed, line width=0.65pt},
  divider/.style={draw=black!25, line width=0.4pt},
  connector/.style={draw=black, line width=0.55pt},
  arrow/.style={connector, -{Stealth[length=4.5pt, width=3.6pt]}},
  pics/three cycles/.style={code={
    \path[fill=#1] (a) -- (b) -- (p) -- cycle
      (c) -- (d) -- (q) -- cycle (e) -- (f) -- (r) -- cycle;
    \draw[domain edge] (a) -- (b) -- (p) -- cycle
      (c) -- (d) -- (q) -- cycle (e) -- (f) -- (r) -- cycle
      (b) -- (c) (d) -- (e);
    \foreach \point in {a,b,c,d,e,f,p,q,r}
      \node[vertex] at (\point) {};
  }}
]
\path[use as bounding box] (0,0) rectangle (438,184);

\node[summary] (observations) at (219,172)
  {\textbf{Observations}\\$\mathcal Y=\{y_1,\ldots,y_N\}$};
\draw[connector] (observations.south) -- (219,156) (52,156) -- (347,156);
\foreach \column in {52,185,347}
  \draw[arrow] (\column,156) -- (\column,149);
\draw[divider] (104,68) -- (104,122) (256,68) -- (256,122);

\node[heading] at (52,139) {Given domain};
\node[detail] at (52,128) {Supplied by the problem};
\node[heading] at (185,139) {Constructed domain};
\node[detail] at (185,128) {Built from observations by a fixed rule};
\node[heading] at (347,139) {Learned domain};
\node[detail] at (347,128) {Cells or incidences depend on training};

\begin{scope}[shift={(52,100)}]
  \path[fill=programmeFace, domain edge]
    (-18,17) -- (12,17) -- (26,-2) -- (17,-18) -- (-15,-18) -- (-29,-7) -- (-29,5) -- cycle;
  \draw[domain edge]
    (-18,17) -- (-16,0) -- (-15,-18) -- (2,-8) -- (17,-18)
    (-18,17) -- (-1,8) -- (12,17) -- (13,3) -- (26,-2) -- (2,-8)
    (-29,5) -- (-16,0) -- (-29,-7) (-16,0) -- (-1,8) -- (13,3) -- (2,-8)
    (-16,0) -- (2,-8) -- (-1,8);
  \foreach \point in {(-18,17),(12,17),(26,-2),(17,-18),(-15,-18),(-29,-7),(-29,5),(-16,0),(-1,8),(13,3),(2,-8)}
    \node[vertex, minimum size=4.5pt] at \point {};
\end{scope}
\node at (52,70) {$\mathcal X_{\mathrm{given}}$};

\def\inputlayout{a/-17/10,b/-8/14,c/2/9,d/4/-6,e/12/-12,f/18/-20,p/-23/18,q/17/10,r/23/-10}
\foreach \origin/\facecolor in {138/white,226/programmeFace,284/white} {
  \begin{scope}[shift={(\origin,101)}]
    \foreach \point/\horizontal/\vertical in \inputlayout
      \coordinate (\point) at (\horizontal,\vertical);
    \pic {three cycles=\facecolor};
  \end{scope}
}
\draw[arrow] (167,101) -- (197,101);
\node at (185,70) {$\mathcal Y\mapsto\mathcal X$};

\def\embeddinglayout{a/-7/7,b/4/5,c/9/-3,d/7/-7,e/-8/-6,f/-12/-2,p/0/19,q/25/-15,r/-25/-15}
\begin{scope}[shift={(346,101)}]
  \foreach \point/\horizontal/\vertical in \embeddinglayout
    \coordinate (\point) at (\horizontal,\vertical);
  \pic {three cycles=white};
\end{scope}
\begin{scope}[shift={(410,101)}]
  \foreach \point/\horizontal/\vertical in \embeddinglayout
    \coordinate (\point) at (\horizontal,\vertical);
  \path[fill=programmeFace!62!programmeGroup]
    (a) -- (b) -- (c) -- (d) -- (e) -- (f) -- cycle
    (p) -- (b) -- (c) -- (q) -- cycle (q) -- (d) -- (e) -- (r) -- cycle;
  \draw[learned edge] (f) -- (a) (p) -- (q) (q) -- (r);
  \pic {three cycles=programmeFace};
\end{scope}
\draw[arrow] (308,101) -- (321,101);
\draw[arrow] (371,101) -- (385,101);
\node[detail] at (410,78) {Latent space};
\node at (347,70) {$\mathcal Y\mapsto Z_\theta(\mathcal Y)\mapsto\mathcal X$};

\draw[connector] (52,64) -- (52,60) -- (347,60) -- (347,64) (185,64) -- (185,60);
\node[summary, inner ysep=1pt] (domain) at (219,43)
  {\textbf{Cells and relations}\\$\mathcal X=(\mathcal X^k,\mathcal B)$};
\draw[arrow] (219,60) -- (domain.north);

\draw[divider] (4,27) -- (434,27);
\draw[arrow] (domain.south) -- (219,27);
\node[stage] at (55,25) {\strut Cochain features\\$\mathbf H=(H^0,\ldots,H^K)$};
\node[stage] at (164,25) {\strut Neighborhood operators\\$\mathcal N^k,\mathcal N^{k\to\ell}$};
\node[stage] at (274,25) {\strut Neural computation\\$\mathcal F_{\mathcal N}^{k,\ell}(\mathbf H)$};
\node[stage] at (383,25) {\strut Learning objective\\$\mathcal L$};
\end{tikzpicture}\endgroup}
    \caption{
    \emph{Unified architecture and discovery pipeline in Topological Deep Learning.}
    A common set of observations may be modeled on a native domain given by the problem, a constructed domain lifted from the data, or a latent domain inferred jointly with computation.
    Each domain defines cells and neighborhood relations that support multi-rank cochain signals $\mathbf{H}$ and neighborhood push-forward operators $\mathcal{F}_{\mathcal{N}}^{k , l}$, feeding into a common learning objective $\mathcal{L}$.
    }
    \label{fig:tdl_programme}
\end{figure}

We outline in Figure~\ref{fig:tdl_programme} how the concepts introduced so far form a framework for deriving neural architectures for topological deep learning.
As illustrated across the three columns of Figure~\ref{fig:tdl_programme}, regardless of whether the computational domain $\mathcal{X}$ is given natively by the problem, constructed from observations via a lifting map, or inferred jointly in a latent space, the construction of a neural network on $\mathcal{X}$ proceeds through a unified algebraic pipeline:
\begin{enumerate}[itemsep=0.1em,topsep=0.1em]
    \item \textbf{Domain and Cochains:} The cells $\mathcal{X}^k$ of each rank $k$ serve as the domain for cochain spaces $\mathcal{C}^k(\mathcal{X}, \mathbb{R}^{d_k})$ storing the multi-rank signal $\mathbf{H} = (\mathbf{H}_0, \dots, \mathbf{H}_K)$.
    \item \textbf{Neighborhood Push-Forwards:} Structural relations between source rank $k$ and target rank $\ell$ are encoded by equivariant neighborhood functions $\mathcal{N}\colon \mathcal{X}^\ell \to \mathcal{P}(\mathcal{X}^k)$ and their corresponding cochain push-forward operators $\mathcal{F}_{\mathcal{N}}^{k , \ell}\colon \mathcal{C}^k(\mathcal{X}, \mathbb{R}^{d_k}) \to \mathcal{C}^\ell(\mathcal{X}, \mathbb{R}^{d_\ell})$.
    \item \textbf{Tensor Diagrams:} To express complete multi-layer architectures that route, split, transform, and merge signals across multiple ranks simultaneously, we compose elementary push-forward operators inside a directed \textbf{tensor diagram} (Chapter~\ref{CCNNs}).
    In Chapter~\ref{homp-merge}, we establish the exact mathematical equivalence between this global, operator-centric tensor-diagram formalism and local, cell-centric \textbf{\acf{homp}} (\Cref{thm:homp-structured-gtd,thm:homp-pushforward}).
    In Chapter~\ref{sec:hasse_ccnn}, we prove that while naive cell-level graphs lose operator and rank semantics, the fiber-product \textbf{expanded computation graph} (\Cref{thm:expanded_computation_graph_realization}) provides an exact execution graph for running any tensor diagram with standard message-passing protocols.
\end{enumerate}

{
\section*{A Guided Tour of the Book}

The remaining ten chapters of this book are structured into four parts as follows.

\textbf{\hyperref[part:mathematical-domains]{Part~I: Mathematical Domains} (Chapters~\ref{prelim} and~\ref{sec:CC})} constructs the domain layer from first principles.
\begin{itemize}
    \item \textbf{\hyperref[prelim]{Chapter~\ref*{prelim}}} begins with the essential basic question: given a finite set of objects, how do we formalize ``locality'' or ``closeness'' without assuming a geometric distance? Starting from elementary \emph{neighborhood functions} on finite sets, we show how open sets, closure, and boundary arise combinatorially, and how the requirement that intersections of open sets remain open leads inevitably to \emph{Alexandrov topologies} and \emph{partially ordered sets (posets)}. This development gives the reader a solid intuition for why higher-order cells (subsets of elements) form a poset under inclusion, and how equipping that poset with an order-preserving \emph{rank function} creates a discrete hierarchy of scales. With those foundations in place, we introduce simplicial complexes, regular cell complexes, and hypergraphs.
    We distinguish these three types of abstractions by whether they encode a \emph{hierarchy of relations} (simplicial complexes and regular cell complexes) or whether they permit unconstrained \emph{set-type relations} (hypergraphs).
    \item \textbf{\hyperref[sec:CC]{Chapter~\ref*{sec:CC}}} introduces the \textbf{Combinatorial Complex (CC)}.
    We define structure-preserving maps between \acp{cc}, namely, homomorphisms, embeddings, and relabeling isomorphisms.
    Using these maps we can state what it means for a neighborhood function or a neural operator to be \emph{isomorphism-equivariant} (invariant to how cells are indexed).
    From the rank structure, we construct the canonical \emph{down- and up-incidence matrices}. We then introduce \textbf{cochain spaces} that hold the data on rank-$k$ cells, together with cochain maps, pullbacks, product cochain spaces, and shift operators.
\end{itemize}
\textbf{\hyperref[part:neural-computation]{Part~II: Neural Computation} (Chapters~\ref{CCNNs}, \ref{homp-merge}, and~\ref{pooling-hoans})} develops the operator and architectural layer.
\begin{itemize}
    \item \textbf{\hyperref[CCNNs]{Chapter~\ref*{CCNNs}}} develops \textbf{combinatorial complex neural networks} and introduces \textbf{tensor diagrams} to describe their operations.
    Since these networks process signals on multiple ranks and connect them through many incidence and adjacency operators, the algebra can become difficult to follow.
    Tensor diagrams make the structure easy to follow: cochain spaces are nodes, operators are directed edges, merge nodes combine signals from different paths, and split nodes send a signal to multiple operations.
    Starting from the \emph{cochain push-forward operator}, which aggregates values over discrete fibers, we build higher-order convolutional networks (CCCNNs) and additive and multiplicative self- and cross-attention networks (CCANNs).
    \item \textbf{\hyperref[homp-merge]{Chapter~\ref*{homp-merge}}} develops \textbf{higher-order message passing} from a local, cell-centric perspective: each cell collects messages from its neighbors across multiple neighborhood functions, aggregates them \emph{within} each neighborhood type, combines the resulting summaries \emph{across} neighborhood types, and updates its feature vector.
    We establish how the cell-centric view relates to the operator-centric tensor diagrams theoretically (\Cref{thm:homp-structured-gtd,thm:homp-pushforward}).
    \item \textbf{\hyperref[pooling-hoans]{Chapter~\ref*{pooling-hoans}}} shows how \textbf{pooling, coarsening, and multiscale readouts} fit naturally into the exact same formalism. Instead of treating pooling as a heuristic that deletes or merges nodes, we represent clusters, partitions, overlapping covers, and image windows as \emph{higher-rank cells} in an augmented complex.
    As a result, coarsening, overlapping cover pooling, Mapper on graphs, and U-Net-style multiscale encoder--decoder architectures are all expressed as standard cochain push-forwards between lower and higher ranks.
\end{itemize}
\textbf{\hyperref[part:representations-and-constructions]{Part~III: Representations and Constructions} (Chapters~\ref{sec:hasse_ccnn} and~\ref{chap:sheaf-learning})} deepens the theory by examining how combinatorial complexes relate to bipartite/poset graphs and how they generalize to local coordinate frames.
\begin{itemize}
    \item \textbf{\hyperref[sec:hasse_ccnn]{Chapter~\ref*{sec:hasse_ccnn}}} addresses the question: \emph{how much of a combinatorial complex and its neural computation can be captured by a bipartite or poset graph?}
    We construct four distinct graph views: the \emph{incidence graph}, the \emph{Hasse graph} (which in the graded case records consecutive-rank incidences and determines the complex up to isomorphism), the \emph{augmented Hasse graph}, and the \textbf{expanded computation graph}, defined rigorously as a fiber product of the tensor diagram and the underlying combinatorial complex.
    We demonstrate what information cell-level graph representations disregard (such as rank semantics, multi-hop operator composition, and target-conditioned attention), while proving (\Cref{thm:expanded_computation_graph_realization}) that the expanded computation graph provides an exact, loss-free execution graph for running any \ac{ccnn} via message-passing operations.
    \item \textbf{\hyperref[chap:sheaf-learning]{Chapter~\ref*{chap:sheaf-learning}}} relaxes the assumption that neighboring cells share a single, globally aligned feature space. When cells carry features in distinct local coordinate frames or vector spaces of varying dimensions, raw summation across incidences is no longer meaningful. We solve this problem in two progressive steps. First, we introduce \emph{interaction quivers and quiver representations}, which assign a local vector space to each cell and an unconstrained linear transport map to each directed interaction edge, yielding quiver message passing, quiver attention, and quiver Laplacians. Second, we impose multi-way compatibility across shared interfaces by introducing \emph{cellular sheaves} on graphs and \acp{cc}, developing restriction maps into common comparison stalks, the coboundary operator, the sheaf Laplacian, harmonic diffusion, and global sections.
\end{itemize}

\textbf{\hyperref[part:practice-and-applications]{Part~IV: Practice and Applications} (Chapters~\ref{ch:lifting}, \ref{chap:practice}, and~\ref{chap:applications})} bridges theory and real-world scientific discovery.
\begin{itemize}
    \item \textbf{\hyperref[ch:lifting]{Chapter~\ref*{ch:lifting}}} develops \emph{lifting maps} for constructing computational domains from graphs, point clouds, and existing complexes. A \emph{structural lifting} determines which cells the new domain contains, for example by adjoining higher-rank cells or identifying cells to form a coarser complex. A \emph{feature lifting} uses carrier maps to specify which source cells contribute to the features of each target cell. We illustrate these constructions by lifting the same graph in two ways, filling either its two triangles or its outer cycle. The chapter also treats learnable liftings that form cells from proximity in a learned representation, gives conditions for equivariance under relabeling, and connects liftings to the neighborhood operators and pooling mechanisms of the preceding chapters.
    \item \textbf{\hyperref[chap:practice]{Chapter~\ref*{chap:practice}}} applies the book's methods to a problem in spatial tissue biology. Using single-cell spatial transcriptomics data from human non-small-cell lung cancer (CosMx spatial molecular imaging), we work through the design and evaluation of a \ac{ccnn}: defining abundance-adjusted biological targets, building a three-rank combinatorial complex (cells at rank~0, spatial contact pairs at rank~1, and multicellular neighborhoods and radial sectors at rank~2), specifying a task-aligned tensor diagram, and comparing the model with appropriate baselines.
    \item \textbf{\hyperref[chap:applications]{Chapter~\ref*{chap:applications}}} examines how the four forms of higher-order organization arise in science and engineering, with examples from physical fields, discrete exterior calculus, trajectory analysis, contact mechanics, molecular and reaction networks, social behavior, neural decoding, and geometric meshes. It concludes with four questions to help guide the design of new applications.
\end{itemize}

Topological Deep Learning is still young, and its most exciting chapters are still being written. Our hope is that by making its foundations transparent, rigorous, and accessible, this book will invite both mathematicians and computer scientists into the conversation, and equip you to help shape where the field goes next.

The concepts and constructs in this book can be used in practice via  the \textbf{TopoX libraries} (\url{https://github.com/pyt-team}), which provide implementations of several of these domains and operations.

\Cref{app:notation} provides a structured overview of the notations and concepts used throughout the book and links them to the definitions introducing them.

}

\parttitleart{part domains}
\part{Mathematical Domains}
\label{part:mathematical-domains}

\chapter[Preliminaries: from graphs to higher-order networks]{Preliminaries: from graphs to higher-order networks}
\label{prelim}

In the previous chapter, we motivated the need to incorporate \enquote{higher-order topological} structure into deep learning models.
In this chapter, we will introduce, step by step, the mathematical concepts needed to give this a sound theoretical foundation.
Conceptually, we will begin with graphs, which are likely familiar to the reader, and then gradually move to the higher-order networks used throughout the book.
We will first revisit proximity in \acf{tdl}, then introduce topological spaces as a source of intuition for higher-order networks, identify which aspects of this intuition carry over to discrete \ac{tdl} domains, and finally introduce three canonical higher-order domains: simplicial complexes, cell complexes, and hypergraphs.

\section{Neighborhood functions and topological spaces}
\label{sec:topology}

The notion of proximity among entities in a set $S$ is important in many machine learning applications because it helps describe relationships among the entities.
For example, clustering algorithms aim to group points that are proximal to each other.
In recommendation systems, the objective is to suggest items similar to those in which a user has already expressed interest.
In regression tasks on abstract domains, we may wish to penalize predictions that assign dissimilar values to entities that are in close proximity to each other.
However, how do we precisely quantify the notion of proximity?

\begin{figure}
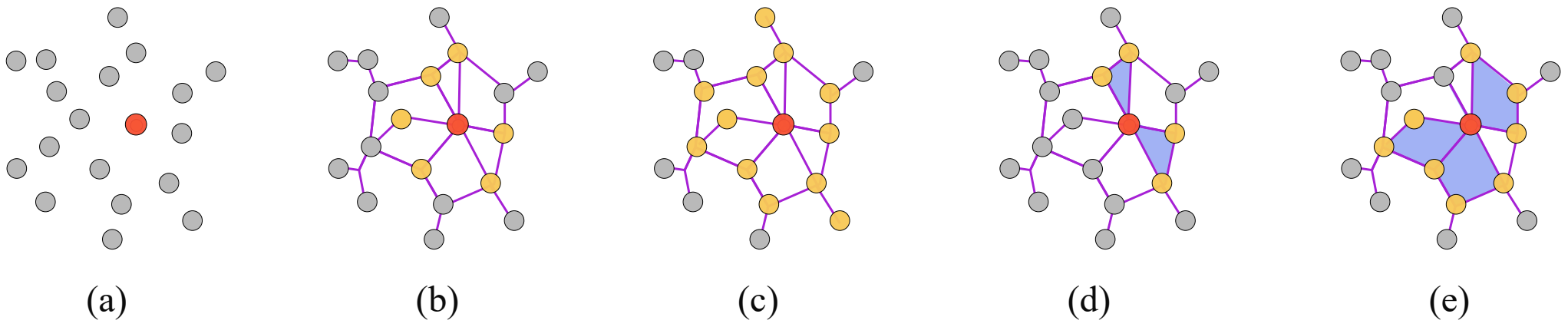

\begin{center}
\adjustimage{scale=0.073,max width=\maxfigurewidth}{\rootdir/chapters/preliminaries/figures/proximity.pdf}
\end{center}
\caption{\emph{Demonstration of the notion of proximity among the entities of a set $S$.}
(a): A finite set $S$ of abstract entities.
(b): A neighborhood (in yellow) of an entity $x$ (in red) in $S$.
The neighborhood is defined to be
the set of entities in $S$ that are adjacent to $x$ via an edge.
(c): A neighborhood of $x$ consisting of all yellow entities in $S$
at distance at most two from $x$.
(d): A neighborhood of $x$ consisting of all yellow entities belonging to a triangle (in blue) incident to $x$.
(e): A neighborhood of $x$ consisting of all yellow entities belonging to a trapezoid (in blue) incident to $x$.\vspace{-3mm}}
\label{proximity}
\end{figure}

Consider a finite set $S$ of abstract entities and a distinguished entity $x\in S$, shown in red in Figure~\ref{proximity}(a).
The set structure alone does not specify which other entities are close to or related to $x$.

One way to encode proximity is to define binary relations, or edges, among the entities of $S$, yielding a graph with vertex set $S$, as shown in Figure~\ref{proximity}(b).
Using this auxiliary edge structure, one may define the local neighborhood $\mathcal N(x)$ as the set of entities adjacent to $x$.

Figure~\ref{proximity}(b)--(e) shows that the same domain can support several notions of neighborhood.
The question is thus not one of choosing a uniquely correct neighborhood, but of choosing the most useful one; the answer depends on the application.

Point-set topology provides the classical mathematical framework for reasoning about locality.

There are several equivalent ways to define a topological space.
For example, topological spaces are commonly defined in terms of \enquote{open} or \enquote{closed} sets (e.g.,~\cite{munkres1974}).
In this work, we opt to define topological spaces in terms of \enquote{neighborhoods}.
This neighborhood-based definition aligns with the message-passing paradigm commonly used on graphs~\cite{gilmer2017neural} and extends readily to higher-order networks.
We refer the reader to \cite[Section 2.2]{brown2006} for an explanation of why the definition in terms of neighborhoods is equivalent to the definition in terms of open sets.
This formulation provides the inspiration for the neighborhood functions used in \ac{tdl} architectures, where we allow a more flexible construction that need not satisfy the topological neighborhood axioms below.

\begin{definition}[Neighborhood function]
\label{NS}
Let $S$ be a nonempty set.
A \textbf{neighborhood function} on $S$ is a function $\mathcal{N}\colon S\to\mathcal{P}(\mathcal{P}(S))$ that assigns to each point $x$ in $S$ a nonempty collection $\mathcal{N}(x)$ of subsets of $S$.
The elements of $\mathcal{N}(x)$ are called \textbf{neighborhoods} of $x$ with respect to $\mathcal{N}$.
\end{definition}

\begin{definition}[Neighborhood topology]
\label{NT}
Let $\mathcal{N}$ be a neighborhood function on a set $S$. $\mathcal{N}$ is called a \textbf{neighborhood topology} on $S$ if it satisfies the following axioms:
\begin{enumerate}
\item (Containment) If $N\in \mathcal{N}(x)$, then $x\in N$.
\item (Upward closure) If $N\in \mathcal{N}(x)$ and $N\subseteq M\subseteq S$, then $M\in \mathcal{N}(x)$.
\item (Closure under finite intersections) If $N_1,N_2\in \mathcal{N}(x)$, then $N_1\cap N_2\in \mathcal{N}(x)$.
\item (Local character) If $N\in \mathcal{N}(x)$, then there exists $M\in \mathcal{N}(x)$ with $M\subseteq N$ such that for every $y\in M$ we have $N\in \mathcal{N}(y)$.
\end{enumerate}
\end{definition}

\begin{definition}[Topological space]
\label{def:topospace}
A pair $(S,\mathcal{N})$ consisting of a nonempty set $S$ and a neighborhood topology $\mathcal{N}$ on $S$ is called a \textbf{topological space}.
\end{definition}

Hence, a topological space is a set $S$ equipped with a neighborhood function $\mathcal{N}$ that satisfies the properties specified in Definition~\ref{NT}.

A topological space can be specified either by declaring which sets are \emph{open}, or (as we do here) by declaring which sets are \emph{neighborhoods of each point}.
Given a neighborhood topology $\mathcal N$ on $S$, we recover the usual collection of open sets by declaring a subset $U\subseteq S$ to be \textbf{open} if it is a neighborhood of each of its points, i.e.,
\[
U \text{ is open }
\quad \Longleftrightarrow \quad
\forall x\in U,\; U\in \mathcal N(x).
\]
The family of all such sets forms a topology on $S$ in the standard ``open set'' sense.

Conversely, suppose we are given a topology $\tau\subseteq \mathcal P(S)$ (a collection of open sets).
We define the neighborhood family of a point $x\in S$ by declaring $N\subseteq S$ to be a \textbf{neighborhood of $x$} if it contains an open set around $x$, namely,
\[
N\in \mathcal N(x)
\quad \Longleftrightarrow \quad
\exists\, U\in \tau \text{ such that } x\in U \subseteq N.
\]

However, this mathematical notion of \enquote{neighborhoods} does not fully capture our intuition: If $N\in\mathcal{N}(x)$, all supersets of $N$ will be in $\mathcal{N}(x)$ as well by part 2 of \cref{NT}, and hence even the entire set $S$ is a neighborhood in this sense.
The notion of a \emph{neighborhood basis} aligns more closely with our intuition as well as with the intended use in topological deep learning:

\begin{definition}[Neighborhood basis]
\label{def:neighborhoodbasis}
Let $S$ be a nonempty set and $\mathcal{N}$ a neighborhood topology on $S$.
We call a neighborhood function $\mathcal{N}_b$ on $S$ a \emph{neighborhood basis for $\mathcal{N}$} if it satisfies the following axioms:
\begin{enumerate}
\item For all $x\in S$, we have that $\mathcal{N}_b(x)\subseteq\mathcal{N}(x)$.
\item For all $x\in S$ and $N\in \mathcal{N}(x)$, there is an $N_b\in\mathcal{N}_b(x)$ such that $N_b\subseteq N$.
\end{enumerate}
\end{definition}

In Section~\ref{sec:neighborhood_structure}, we introduce a similar notion of proximity in the context of higher-order networks.
Further, the choice of neighborhood basis $\mathcal{N}_b$ is one of the most fundamental steps in the construction of a deep learning model supported on a higher-order domain (see Chapter~\ref{CCNNs}).

\subsection{From neighborhoods to ordered structures}
\label{alexander_finite}

The neighborhood viewpoint introduced above describes locality by specifying which subsets surround a given point.
In the finite discrete domains considered throughout this book, objects are also often organized by set inclusion or by a face relation.
These relations describe not only which objects are related but also their structural organization, leading naturally to a partial order.

\begin{definition}[Poset]
A \emph{partially ordered set (poset)} is a pair $(\mathcal{Y},\leq)$, where $\mathcal{Y}$ is a set and
$\leq$ is a relation satisfying:
\begin{itemize}
    \item \textbf{Reflexivity:} $y\leq y$ for every $y\in \mathcal{Y}$.
    \item \textbf{Antisymmetry:} if $y_1\leq y_2$ and $y_2\leq y_1$, then
    $y_1=y_2$.
    \item \textbf{Transitivity:} if $y_1\leq y_2$ and $y_2\leq y_3$, then
    $y_1\leq y_3$.
\end{itemize}
\end{definition}

A partial order should be understood as describing a notion of structural
precedence rather than numerical magnitude. For example, if the elements of $\mathcal{Y}$
are sets, then $x\leq y$ may mean that $x\subseteq y$. If the elements are cells
in a geometric decomposition, $x\leq y$ may instead mean that $x$ is a face of
$y$. Thus, the order relation records how simpler or lower-level objects participate
in larger ones.

\begin{figure}
\centering
\includegraphics[width=\linewidth]{\rootdir/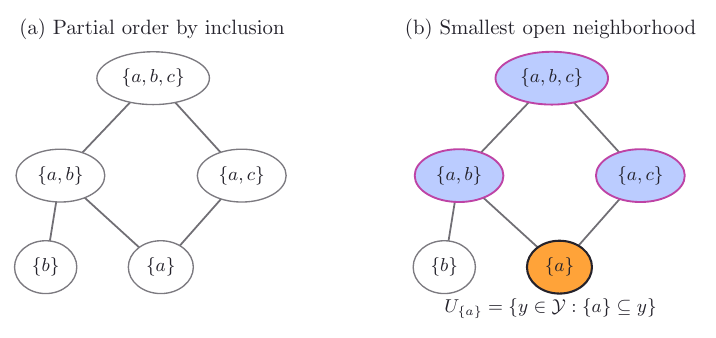}
\caption{\emph{A finite partial order and its induced Alexandrov neighborhood.}
Let $S=\{a,b,c\}$ and $\mathcal{Y}=\{\{a\},\{b\},\{a,b\},\{a,c\},\{a,b,c\}\}$, ordered by inclusion: $x\leq y$ means $x\subseteq y$.
(a) The partial order on $\mathcal{Y}$.
Each line connects two sets related by inclusion with no member of $\mathcal{Y}$ strictly between them; the lower set is contained in the upper one.
(b) The smallest open neighborhood of $x=\{a\}$ in the Alexandrov topology induced by the order is $U_x=\{y\in\mathcal{Y}:x\subseteq y\}=\{\{a\},\{a,b\},\{a,c\},\{a,b,c\}\}$.
The chosen element is orange and the other members of $U_x$ are blue.
The unshaded set $\{b\}$ is excluded because it does not contain $\{a\}$.
Every open set containing $x$ must also contain $U_x$.}
\label{fig:alexandrov-order-topology}
\end{figure}

\begin{example}[A collection ordered by inclusion]
\label{ex:elementary-inclusion-poset}
Let $S=\{a,b,c\}$, and let $\mathcal{P}(S)$ denote its power set, the collection of all subsets of $S$.
We consider the collection
\[
\mathcal{Y}=\bigl\{\{a\},\{b\},\{a,b\},\{a,c\},\{a,b,c\}\bigr\}
\subseteq \mathcal{P}(S)\setminus\{\emptyset\}.
\]
We order $\mathcal{Y}$ by inclusion: $x\leq y$ means $x\subseteq y$.
For instance,
\[
\{a\}\leq\{a,c\}\leq\{a,b,c\},
\]
but $\{a,b\}$ and $\{a,c\}$ are incomparable, since neither contains the other.
Notice that $S$ has three elements, whereas $\mathcal{Y}$ has five: each element of $\mathcal{Y}$ is itself a subset of $S$.
See Figure~\ref{fig:alexandrov-order-topology}(a) for an illustration.
\end{example}

\paragraph{Finite topological spaces and posets}

There is a close connection between partial orders and the notion of locality
introduced earlier. Let $(\mathcal{Y},\leq)$ be a finite poset. For each $x\in \mathcal{Y}$, define
the \emph{principal up-set} of $x$ by
\[
U_x := \{y\in \mathcal{Y} \mid x\leq y\}.
\]
The set $U_x$ contains $x$ together with all elements lying above it in the partial
order. Declaring $U_x$ to be the smallest open neighborhood of $x$ defines an
Alexandrov topology on $\mathcal{Y}$. Equivalently, a subset $U\subseteq \mathcal{Y}$ is open precisely
when it is upward closed:
\[
x\in U,\qquad x\leq y
\quad\Longrightarrow\quad
y\in U.
\]

For example, consider the collection $\mathcal{Y}$ from Example~\ref{ex:elementary-inclusion-poset}, ordered by inclusion.
For $x=\{a\}$, its principal up-set is
\[
U_{\{a\}}=\bigl\{\{a\},\{a,b\},\{a,c\},\{a,b,c\}\bigr\}.
\]
Figure~\ref{fig:alexandrov-order-topology} shows this neighborhood: it contains exactly those subsets in $\mathcal{Y}$ that contain $\{a\}$.

Thus, the order relation itself induces a canonical notion of locality. To know the
smallest open neighborhood of $x$, it is enough to know which elements lie above
$x$ in the order.

The connection also works in the opposite direction. Every finite topological space
is an Alexandrov space, meaning that arbitrary intersections of open sets remain
open. Consequently, every point $x$ has a smallest open neighborhood,
\[
U_x=\bigcap_{\substack{U\text{ open}\\x\in U}} U.
\]
These smallest neighborhoods induce the \emph{specialization preorder}
\[
x\leq y
\quad\Longleftrightarrow\quad
y\in U_x.
\]
When the finite topological space satisfies the $T_0$ separation axiom, distinct
points are distinguishable by their open neighborhoods, and this preorder is
antisymmetric. Hence finite $T_0$ topological spaces and finite posets provide two
equivalent ways of describing the same underlying structure: one through
neighborhoods and open sets, and the other through order relations.

This correspondence is particularly natural for the higher-order domains considered
in this book. Their constituent objects are often ordered by containment or by a face
relation. If $x\leq y$ means that $x$ is contained in, or is a face of, $y$, then the
principal up-set
\[
U_x=\{y\in \mathcal{Y}\mid x\leq y\}
\]
collects $x$ together with all of its superrelations. In the language used later in
the book, these are objects lying ``above'' $x$ in the structural hierarchy. The
partial order therefore provides both a combinatorial description of how relations
fit together and, through its Alexandrov topology, a canonical notion of locality
among those relations.

It is important, however, to distinguish this \emph{structural locality} from the
\emph{computational locality} used by a learning architecture. The Alexandrov
topology supplies a canonical smallest open neighborhood for each relation, but a \ac{tdl} model
may require other notions of interaction. For example, information may propagate
from a relation to its subrelations, from a relation to its superrelations, or between
relations of the same level that share a common lower- or higher-order relation.
Such computational neighborhoods need not be open neighborhoods of the Alexandrov
topology and, more generally, need not satisfy the neighborhood axioms of
\cref{NT}.

This distinction will be important throughout the book. The partial order describes
the \emph{structural organization} of a higher-order domain, whereas neighborhood
functions specify the \emph{computational dependencies} that a particular model
chooses to use. The former is a property of the domain; the latter is an architectural
choice. In the next section, we use the ordered viewpoint to compare several
higher-order domains and to introduce an additional ingredient---rank---that makes
their hierarchical organization explicit.

\section{Comparing higher-order domains}
\label{sec:examples.hod}
\label{gap}

Modeling richer multiway interactions requires richer neighborhood structures.
With an eye toward defining a general higher-order network in Chapter~\ref{sec:CC} (as motivated in Chapter~\ref{chap:introduction}), this section reviews the definitions, advantages, and disadvantages of some commonly studied higher-order networks, including (abstract) simplicial complexes, regular cell complexes, and hypergraphs.
In Chapter~\ref{sec:CC}, we introduce combinatorial complexes, which provide a unifying framework to analyze and make use of all of these commonly studied topological domains.

A convenient way to compare these domains is to view them as collections of relations organized by containment, which leads naturally to posets with rank functions and graded posets.

\subsection{Rank and hierarchy in higher-order domains}
\label{sec:posets}
Throughout, we fix a finite nonempty set $S$ of vertices.
A higher-order domain consists of a set $\mathcal{X}$ of relations together with a map
\[
\operatorname{v}\colon\mathcal{X}\to\mathcal{P}(S)\setminus\{\emptyset\},
\]
where $\operatorname{v}(x)$ is the set of vertices incident to the relation $x$.
When each relation is uniquely determined by its incident vertices, we identify $x$ with $\operatorname{v}(x)$ and regard $\mathcal{X}$ as a subset of $\mathcal{P}(S)\setminus\{\emptyset\}$.
This identification applies to simplicial complexes and hypergraphs.
For regular cell complexes, however, distinct cells may have the same incident vertices, so the cells must remain separate elements of $\mathcal{X}$.
For such a cell $x$, the set $\operatorname{v}(x)$ consists of the $0$-cells contained in its closure.
Its dimension and face relations provide additional information that is not determined by the map $\operatorname{v}$.

Relations in a higher-order domain can be compared according to whether one is a subrelation or a face of another.
As discussed in Section~\ref{alexander_finite}, these relations naturally define a partial order.
For simplicial complexes and hypergraphs, we take $\mathcal{Y}=\mathcal{X}$ and use inclusion: for $x,y\in\mathcal{X}$, we set $x\leq y$ if and only if $x\subseteq y$.
For regular cell complexes, we use the face relation, setting $x_\alpha\leq x_\beta$ whenever $x_\alpha\subseteq\overline{x_\beta}$.
Thus, each domain gives rise to a poset on its relations.
Many applications further equip this poset with a rank function that encodes a hierarchy among relations.

\begin{definition}[Rank function on a poset]
    \label{def:rank-function}
Let $(\mathcal{Y},\leq)$ be a poset.
A \emph{rank function} on $(\mathcal{Y},\leq)$ is a map
\[
\rk\colon \mathcal{Y}\to \mathbb{Z}_{\ge 0}
\]
that is order-preserving, i.e., $x\le y$ implies $\rk(x)\le \rk(y)$.
The triple $(\mathcal{Y},\leq,\rk)$ is called a \emph{poset with a rank function}.
\end{definition}

To state a stronger compatibility condition between rank and the partial order, we use the cover relation.

\begin{definition}[Cover relation and graded poset]
    \label{def:graded-poset}
Let $(\mathcal{Y},\leq)$ be a poset.
For two elements $x,y$ of $\mathcal{Y}$, we say that $y$ \emph{covers} $x$ (denoted $x\prec y$) if $x\leq y$, $x\neq y$, and there is no $z\in\mathcal{Y}$ with $x\leq z\leq y$ and $z\neq x,y$.
A poset with a rank function $(\mathcal{Y},\leq,\rk)$ is called \emph{graded} if for every cover relation $x\prec y$ one has
\[
\rk(y)=\rk(x)+1.
\]
\end{definition}

\begin{figure}
\centering
\includegraphics[width=\linewidth]{\rootdir/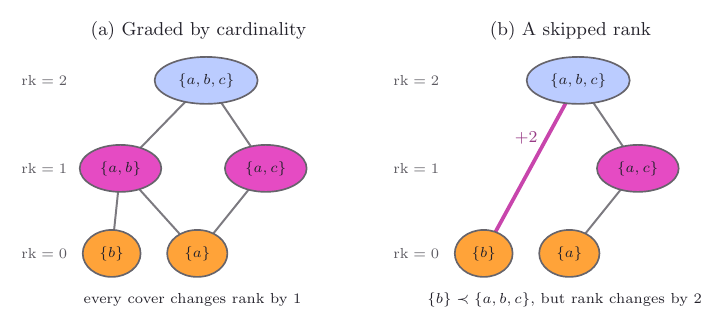}
\caption{\emph{The distinction between a rank function and a grading.}
Start with the five nonempty subsets $\mathcal{Y}=\{\{a\},\{b\},\{a,b\},\{a,c\},\{a,b,c\}\}$ of $S=\{a,b,c\}$, ordered by inclusion, and assign $\rk(x)=|x|-1$.
Orange, magenta, and blue indicate ranks $0$, $1$, and $2$.
A line connects $x$ to $y$ when $y$ \emph{covers} $x$: that is, $x\subsetneq y$ with no element of the displayed poset strictly between them.
(a) Every cover in $\mathcal{Y}$ raises rank by one, so this rank makes the poset graded.
(b) Removing $\{a,b\}$ gives $\mathcal{Y}'=\mathcal{Y}\setminus\{\{a,b\}\}$.
Now $\{a,b,c\}$ covers $\{b\}$, but the highlighted inclusion jumps from rank $0$ to rank $2$.
Hence the unchanged rank function is order-preserving but does not grade $\mathcal{Y}'$.}
\label{fig:rank-graded-cover}
\end{figure}

\begin{example}
\label{ex:skipped-rank}
Return to the collection $\mathcal{Y}$ of Example~\ref{ex:elementary-inclusion-poset}, ordered by inclusion, with $\rk(x)=|x|-1$.
The set $\{a,b\}$ covers both $\{a\}$ and $\{b\}$, and $\{a,b,c\}$ covers both $\{a,b\}$ and $\{a,c\}$.
Each of these steps increases rank by exactly one, so $(\mathcal{Y},\leq,\rk)$ is graded.

Now remove $\{a,b\}$ while retaining the other sets.
This gives
\[
\mathcal{Y}'=\bigl\{\{a\},\{b\},\{a,c\},\{a,b,c\}\bigr\}.
\]
Within $\mathcal{Y}'$, the set $\{a,b,c\}$ now covers $\{b\}$, because there is no element of $\mathcal{Y}'$ strictly between them.
However, their ranks are two and zero.
The same cardinality-based rank function remains order-preserving but does not grade $\mathcal{Y}'$.
This does not mean that $\mathcal{Y}'$ admits no grading: it means only that this chosen rank assignment fails the cover condition.
See Figure \ref{fig:rank-graded-cover}.
\end{example}

Intuitively, graded posets exhibit a uniform, stepwise hierarchy: relations are organized into consecutive levels, and every cover relation increases rank by exactly one.
Simplicial complexes naturally give rise to graded posets (with rank corresponding to simplex dimension).
Regular cell complexes also give rise to graded face posets when ranked by cell dimension.

\subsection{Three canonical higher-order domains}

With the poset viewpoint in place, we review three commonly used higher-order domains as canonical design points in the modeling space: simplicial complexes, (regular) cell complexes, and hypergraphs.
They can be contrasted by the constraints they impose on the space of higher-order relations $\mathcal{X}$ (e.g., closure requirements and boundary regularity) and by how naturally they support hierarchical computations.

\paragraph{Simplicial complexes}

A graph can record three edges forming a triangular cycle, but it does not specify whether that cycle bounds a filled region.
A simplicial complex can distinguish these cases by including a $2$-simplex for the filled triangle.
The triangle, its three boundary edges, and its vertices then form a consistent hierarchy of relations.
This is useful for triangular meshes and other settings in which data may be attached to vertices, edges, and filled regions, and in which every higher-order relation should come with all of its faces.

\begin{definition}[
{Simplicial complex}]
\label{SCs:main}

An \textbf{abstract simplicial complex} on a nonempty set $S$ is a pair $(S,\mathcal{X})$, where $\mathcal{X}$ is a subset of $\mathcal{P}(S) \setminus \{\emptyset\}$ such that $ x \in \CCX$ and $ \emptyset \neq y \subseteq x $ imply $y \in \CCX$.
Elements of $\mathcal{X}$ are called \textbf{simplices}.
\end{definition}

The downward-closure condition ensures that the faces of every simplex are available in the domain.
This allows data on simplices of consecutive dimensions to be related through incidence and boundary operators, which underlie Hodge-theoretic constructions on simplicial complexes~\cite{schaub2020random,barbarossa2020topological,schaub2021signal}.

Figure~\ref{fig:unifying}(c) displays examples of triangular meshes, which are important special cases of simplicial complexes with many applications in computer graphics.
We refer the reader to~\cite{schaub2021signal,crane2013digital} for a relevant introduction to simplicial complexes.
The same downward-closure condition can also be restrictive.
Adding a simplex requires all of its nonempty faces to be present, which can increase the size of the domain~\cite{roddenberry2021signal}.
A polygonal region must usually be subdivided into triangles before it can be represented simplicially.

\paragraph{Regular cell complexes}

Regular cell complexes are useful when a domain has meaningful vertices, edges, faces, and higher-dimensional regions, but its cells are not naturally simplices.
A square face in a grid, for example, can be represented as one $2$-cell with four boundary edges, without choosing a diagonal and dividing it into two triangles.
More generally, the cells may be polygons or other ball-shaped regions, provided that their boundaries are assembled from lower-dimensional cells.
Regular cell complexes therefore combine the dimensional and boundary hierarchy of simplicial complexes with a wider range of cell shapes.
Unlike simplicial complexes, regular cell complexes cannot in general be represented solely as set systems on their vertices.
For most applications, the geometric intuition of a decomposition into cells is sufficient; for completeness, we give a technical definition below.
\begin{definition}[
{Regular cell complex\footnote{For a complete technical account, we also require the weak topology: a subset $A\subseteq Z$ is closed if and only if $A\cap\overline{x_\alpha}$ is closed in $\overline{x_\alpha}$ for every cell $x_\alpha$.}}]
\label{def:regularcellcomplex}
\label{RCC:main}
A \textbf{regular cell complex} is a Hausdorff topological space $Z$ with a partition into cells $\{x_\alpha\}_{\alpha\in P_Z}$, where $P_Z$ is an index set, satisfying the following conditions:
\begin{enumerate}
\item For each cell $x_{\alpha}$, there exist an $n_\alpha \in \Znon$, called the \emph{dimension of $x_\alpha$}, and a homeomorphism from the $n_\alpha$-dimensional closed unit ball to the closure $\overline{x}_\alpha$ of the cell $x_\alpha$ in $Z$,
\[
\Phi_\alpha\colon D^{n_\alpha} \to \overline{x}_{\alpha}
\]
that maps $\Int(D^{n_\alpha})$ homeomorphically onto the open cell $x_\alpha$.
\item For each cell $x_{\alpha}$, the boundary $\partial x_{\alpha}=\overline{x}_\alpha\setminus x_\alpha$ is a union of finitely many cells, each having dimension smaller than $n_{\alpha}$.
\end{enumerate}
\end{definition}

For the sake of brevity, we henceforth refer to a `regular cell complex' as a `cell complex'.
The first condition means that each cell is homeomorphic to an open ball and that its closure is homeomorphic to the corresponding closed ball.
The second condition ensures that the boundary of each cell is assembled from lower-dimensional cells.
These boundary relations define the \emph{face poset}: we set $x_\alpha\leq x_\beta$ whenever $x_\alpha\subseteq\overline{x_\beta}$~\cite{hansen2019toward}.
For a finite regular cell complex, the face poset is graded by cell dimension.
It records which vertices, edges, faces, and higher-dimensional cells lie on the boundaries of one another and supplies the incidence structure used later in the book.
Figure~\ref{fig:unifying}(d) shows examples of such cell complexes.

The boundary hierarchy of a cell complex is useful when cells represent geometric regions or components with meaningful boundaries.
It is also a modeling constraint: the boundary of every positive-dimensional $k$-cell must be homeomorphic to a $(k-1)$-sphere assembled from lower-dimensional cells.
Some multiway relations have no corresponding boundary or dimensional hierarchy.
For such data, a hypergraph may provide a more natural domain.

\paragraph{Hypergraphs}

Some data consist of multiway relations that are observed as wholes, without an associated boundary structure.
A chemical reaction, for example, may involve several species simultaneously, but recording that reaction does not require every smaller group of those species to be recorded as a separate reaction.
Hypergraphs model such data by allowing arbitrary groups of entities to be included independently as relations.

\begin{definition}[Hypergraph]
\label{def:hypergraph}
\label{hyperG:main}
A \textbf{hypergraph} on a nonempty set $S$ is a pair $ (S,\mathcal{X})$, where $\mathcal{X}$ is a subset of $\mathcal{P}(S)\setminus\{\emptyset\}$.
Elements of $\mathcal{X}$ are called \textbf{hyperedges}.
\end{definition}

A hyperedge of cardinality two is called an \textit{edge}.
Hypergraphs generalize simplicial complexes by removing the requirement of downward closure and provide a less structured alternative to simplicial and cell complexes.
A bare hypergraph has no rank function specified as part of its defining data, although one may be added as extra structure.
As we demonstrate in Chapter~\ref{chap:introduction}, the dimensions of simplices and cells organize simplicial and cell complexes into hierarchical levels that can support pooling and unpooling operations.

\subsection{Two design axes for higher-order domains}
\label{sec:hierarchy-settype}

The domains reviewed above differ along two structural axes.
The first concerns the organization of relations into ranked levels (\emph{hierarchies of relations}), while the second concerns whether including a relation requires its subrelations to be present (\emph{set-type relations}).

A hierarchy of relations in a higher-order domain is encoded by a specified rank function (Definition~\ref{def:rank-function}) compatible with the relevant partial order.
A rank function assigns a non-negative integer to each relation in the domain, which can be interpreted as the \emph{level} or \emph{dimension} of the relation.
In downstream applications, rank functions enable hierarchical computations, such as pooling and unpooling operations, which are essential in many deep learning architectures.
More generally, rank functions allow us to treat \emph{relations of different levels differently}, enabling more nuanced modeling of complex interactions, a broader range of computational approaches, and greater flexibility.
Going one step further along the \emph{axis of hierarchy}, graded posets (Definition~\ref{def:graded-poset}) provide an even more structured notion of hierarchy among relations.
Simplicial and regular cell complexes naturally give rise to graded posets.
These stricter hierarchical structures, while excluding certain models of higher-order domains, provide closer ties to topological and geometric notions, which can be advantageous in various applications.

Hierarchy alone, however, does not determine whether relations in a set-system domain may be specified independently of their subrelations.
We capture this second axis for set-system domains through the following definition.

\begin{definition}[Set-type relations]
\label{def:set-type}
Let $S$ be a nonempty set and let $\mathcal{X}\subseteq \mathcal{P}(S)\setminus\{\emptyset\}$ be a higher-order domain.
We say that $\mathcal{X}$ has \emph{set-type relations} if it is not downward-closed under nonempty inclusion; that is, if there exist $x\in\mathcal{X}$ and a nonempty $y\subset x$ such that $y\notin\mathcal{X}$.
\end{definition}

This is a property of an individual higher-order domain rather than of an entire class of domains.
The definition of a hypergraph permits set-type relations, but a particular hypergraph may happen to be downward-closed and therefore not have this property.
At the level of model classes, hypergraphs nevertheless provide maximum freedom because their hyperedges may be selected independently.
This permits sparse domains containing only the relations supported by the data, which can reduce memory usage and computational cost.

Simplicial complexes impose downward closure, regular cell complexes impose boundary-closure and regularity conditions, and hypergraphs permit arbitrary relations but come with no intrinsic rank hierarchy.
In the next chapter, we introduce \emph{combinatorial complexes}, which are designed to combine ranked hierarchical structure with set-type relations, providing a unified and flexible combinatorial foundation for higher-order networks.

\chapter[Combinatorial complexes]{Combinatorial complexes}
\label{sec:CC}

\begin{figure}
\begin{center}
\includegraphics[width=\linewidth]{\rootdir/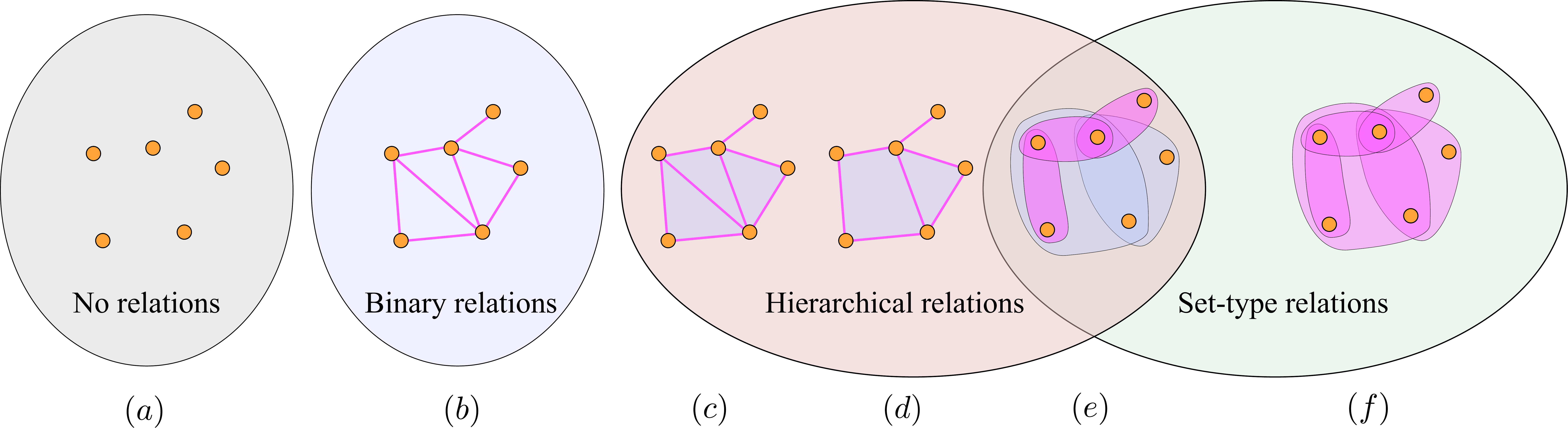}
\end{center}
\caption{\emph{Illustration of how combinatorial complexes provide a common framework for various domains.}
  (a) A set consists of vertices without relations.
  (b) A graph models binary relations between its vertices.
  (c) A simplicial complex organizes higher-order relations through a hierarchy and contains every nonempty subrelation.
  (d) A cell complex organizes cells through a boundary hierarchy and allows cells that need not be simplices.
  (e) A \acs*{cc} combines ranked hierarchy with set-type relations.
  (f) A hypergraph permits arbitrary set-type relations without an intrinsic rank hierarchy.
\vspace{-3mm}}
\label{fig:HON}
\end{figure}

The previous chapter identified ranked hierarchy and set-type relations as two important features of higher-order domains.
In this chapter, we will introduce \acfp{cc} to provide a common language for developing, formalizing, and comparing topological deep learning methods on graphs, simplicial complexes, cell complexes, and hypergraphs.
Figure~\ref{fig:HON} gives a first illustration of how these domains can be represented in the \ac{cc} framework.
Table~\ref{complex_summary} summarizes the relation-related features used to compare these domains.

\begin{table}[tp]
  \centering
  \small
  \setlength{\tabcolsep}{4pt}
  \renewcommand{\arraystretch}{1.15}

  \begin{tabular}{@{} l c c c c c @{}}
    \toprule
    \multirow{2}{*}{\makecell[l]{Relation-related features}}
      & \multicolumn{4}{c}{Topological domains}
      & \multirow{2}{*}{Graph} \\
    \cmidrule(lr){2-5}
      & \acs*{cc} & Hypergraph & \makecell{Cell\\complex} & \makecell{Simplicial\\complex} & \\
    \midrule
    Hierarchy of relations        & \cmark & \xmark & \cmark & \cmark & \xmark \\
    Set-type relations            & \cmark & \cmark & \xmark & \xmark & \xmark \\
    Rank $\nRightarrow$ cardinality
                                 & \cmark & N/A & \cmark & \xmark & \xmark \\
    \bottomrule
  \end{tabular}

  \caption{Tabular summary of relation-related features of topological domains and graphs.
  A check mark indicates that the corresponding class permits or supports the feature; it does not imply that every instance exhibits it.
  A hierarchy of relations means that relations may be assigned different ranks.
  A class permits set-type relations when it allows a relation to be included without requiring all of its nonempty subrelations.
  \enquote{Rank $\nRightarrow$ cardinality} means that relations of the same rank do not need to have the same cardinality; this entry is not applicable to bare hypergraphs, which have no intrinsic rank function.}
  \label{complex_summary}
\end{table}

In Section~\ref{sec:CC.def}, we introduce the definition of a \ac{cc} and provide examples of \acp{cc}.
In Section~\ref{sec:cc_homomorphisms}, we define the notion of a \acs*{cc}-homomorphism and present relevant examples.
In Section~\ref{sec:neighborhood_structure}, we introduce neighborhood functions on \acp{cc} and their matrix representations.
Finally, in Section~\ref{sec:data}, we introduce cochains, cochain maps, cochain operators, and shift operators.

\section{CC definition}
\label{sec:CC.def}

We seek to define a structure that provides a unifying language for studying \ac{tdl} on simplicial complexes, cell complexes, and hypergraphs, as discussed in Section~\ref{gap}.
A combinatorial complex may be viewed either as a simplicial complex in which some subrelations may be absent or as a hypergraph equipped with a rank function. Its ranked cells and neighborhood functions then provide the ingredients needed to model \ac{tdl} on cell complexes.

\begin{definition}[Combinatorial complex]
\label{def:cc}
A \textbf{\acl{cc}} is a triple $(S,\CCX,\rk)$ consisting of a finite nonempty set $S$, a collection $\CCX\subseteq\mathcal{P}(S)\setminus\{\emptyset\}$, and an order-preserving function $\rk\colon\CCX\to\Znon$ such that $\rk^{-1}(0)=\bigl\{\{s\}\mid s\in S\bigr\}$.
Elements of $S$ are called \textbf{vertices}, elements of $\CCX$ are called \textbf{cells}, and $\rk$ is called the \textbf{rank function} of the \ac{cc}.
\end{definition}

When the meaning is clear from context, $\mathcal{X}$ will denote the full \ac{cc} $(S,\mathcal{X},\rk)$.
Definition~\ref{def:cc} establishes a framework for constructing higher-order networks on which we can define general-purpose higher-order deep learning architectures.
The rank function organizes the cells of a \ac{cc} into a hierarchy.
  The collection $\CCX$ need not be downward-closed and may therefore contain set-type relations.
  In this sense, \acp{cc} combine the hierarchical structure of simplicial and cell complexes with the freedom of hypergraphs.
Thus, \acp{cc} achieve the goal of providing a common language for modeling \ac{tdl} on cell complexes and hypergraphs by combining relation-related features of both.
For a cell complex whose cells are uniquely determined by their vertex supports, the corresponding \ac{cc} represents those supports and ranks, while the chosen neighborhood functions encode the relevant incidence relations. For a more general cell complex, in which cells may share the same vertex support, such a \ac{cc} is a model-dependent encoding rather than a representation of every cell.
Table~\ref{complex_summary} compares these relation-related features across \acp{cc}, common higher-order domains, and graphs.

\begin{remark}[Equal-rank containments]
The rank function of a \ac{cc} is only required to be order-preserving. Thus strict
containment $x\subsetneq y$ does not necessarily imply $\rk(x)<\rk(y)$.
Equal-rank containments are allowed and may be useful when rank represents a
modeling level, type, or feature scale rather than geometric dimension. When
strict rank increase along containments is needed, we will state this separately,
for example by assuming that the containment poset is graded by $\rk$.
\end{remark}

We will now fix some notation:
The rank of a cell $x\in\mathcal{X}$ is the value $\rk(x)$ of the rank function $\rk$ at $x$.
The \emph{dimension} $\dim(\CCX)$ of a \ac{cc} $\CCX$ is the maximal rank among its cells.
A cell of rank $k$ is called a \emph{$k$-cell} and is denoted by $x^k$.
The \textit{$k$-skeleton} of a \ac{cc} $\CCX$, denoted $\CCX^{(k)}$, is the set of cells of rank at most $k$ in $\CCX$.
The set of cells of rank $k$ is denoted by $\mathcal{X}^k$; thus, $\mathcal{X}^k=\rk^{-1}(\{k\})$.
A rank-one cell containing exactly two vertices is called an \emph{edge}.
A \ac{cc} is called \emph{graph-based} if all of its rank-one cells are edges.
Throughout this book, we primarily work with graph-based \acp{cc}.

\begin{figure}
\begin{center}
\includegraphics[width=\linewidth]{\rootdir/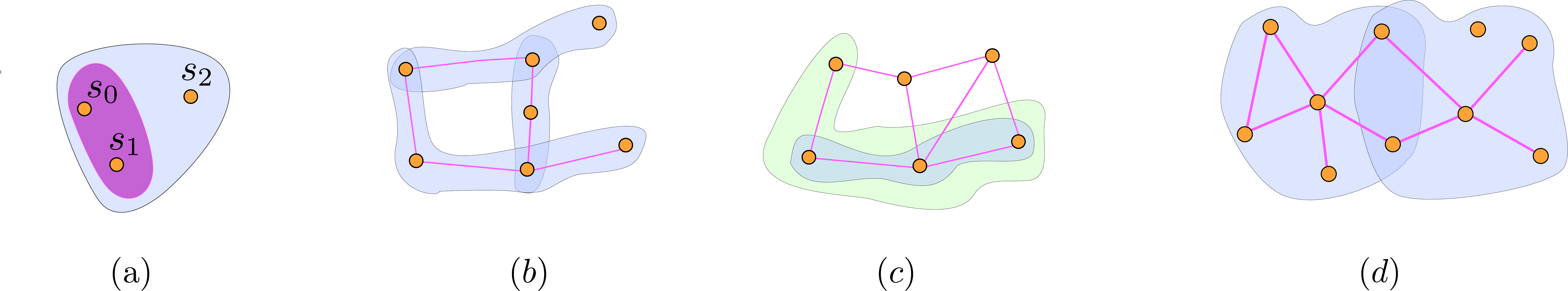}
\end{center}
\caption{\emph{Examples of \acsp*{cc}.} Orange circles represent vertices. Pink, blue, and green colors represent cells of ranks one, two, and three, respectively.
Each of the \acsp*{cc} in (a), (b), and (d) has dimension equal to two, whereas the \acs*{cc} in (c) has dimension equal to three.}
\label{other_examples}
\end{figure}

\begin{example}[\acsp*{cc} of dimension two and three]
\label{ex1}
Figure~\ref{other_examples} shows four examples of \acp{cc}.
For instance, Figure~\ref{other_examples}(a) shows a 2-dimensional \ac{cc} on a vertex set $S=\{s_0,s_1,s_2\}$, consisting of $0$-cells $\{s_0\}$, $\{s_1\}$, and $\{s_2\}$ (shown in orange), a $1$-cell $\{s_0, s_1\}$ (purple), and a $2$-cell $\{s_0, s_1, s_2\} = S$ (blue).
\end{example}

\section{CC-homomorphisms and sub-CCs}
\label{sec:cc_homomorphisms}

In the previous section, we introduced combinatorial complexes.
To relate different \acp{cc}, for example in lifting constructions, or to discuss the category of combinatorial complexes, we need a notion of maps between \acp{cc}, which we call \emph{\acs*{cc}-homomorphisms}.
\acs*{cc}-homomorphisms are the principled way to relate \acp{cc} to one another.
Examples include lifting maps, embeddings, pooling operations, and virtually all formal attempts to relate different \acp{cc} with each other.
We study liftings in detail and provide examples of them in Chapter~\ref{ch:lifting}.
Readers primarily interested in applications may regard \acs*{cc}-homomorphisms as structure-preserving maps between \acp{cc} and \acs*{cc}-isomorphisms as relabelings of the same \ac{cc}, and then continue with Section~\ref{sec:neighborhood_structure}.

\begin{definition}[\acs*{cc}-homomorphism]
\label{maps}
A homomorphism from a \ac{cc} $ (S_1, \mathcal{X}_1, \rk_1)$ to a \ac{cc} $(S_2, \mathcal{X}_2, \rk_2)$, also called a \textbf{\acs*{cc}-homomorphism}, is a function $f \colon \mathcal{X}_1 \to \mathcal{X}_2 $ that satisfies the following conditions:
\begin{enumerate}
\item If $x,y\in\mathcal{X}_1$ satisfy $x\subseteq y$, then $f(x) \subseteq f(y)$.

\item If $x\in\mathcal{X}_1$, then $\rk_1(x)\geq \rk_2(f(x))$.

\end{enumerate}
\end{definition}

\acs*{cc}-homomorphisms are defined directly on the cells of the \ac{cc} and are not necessarily induced by maps between the vertex sets.
Consequently, a \acs*{cc}-homomorphism does not need to map a cell to the set of images of its vertices: it is required only to preserve containment and not increase rank.
This flexibility allows \acs*{cc}-homomorphisms to describe cell-level identifications and collapses.
The following lemma shows that \acp{cc} together with \acs*{cc}-homomorphisms form a category, thus justifying the name \enquote{\acs*{cc}-homomorphism}.
\begin{lemma}
Combinatorial complexes together with \acs*{cc}-homomorphisms form a category of combinatorial complexes $\mathbf{CC}$.
\end{lemma}
\begin{proof}
In order to show that $\mathbf{CC}$ is a category, we need to verify (a) the existence of identity morphisms and (b) the well-definedness of composition.
Given a \ac{cc} $(S,\mc{X},\rk)$, it is immediate that $\id_\mc{X}\colon \mc{X}\to\mc{X}$ is a \acs*{cc}-homomorphism and is the identity morphism.
(a) is thus satisfied.
For (b), let $f\colon (S_1,\mc{X}_1,\rk_1)\to (S_2,\mc{X}_2,\rk_2)$ and $g\colon (S_2,\mc{X}_2,\rk_2)\to (S_3,\mc{X}_3,\rk_3)$ be \acs*{cc}-homomorphisms.
We need to show that $g\circ f\colon (S_1,\mc{X}_1,\rk_1)\to (S_3,\mc{X}_3,\rk_3)$ is a \acs*{cc}-homomorphism.
For $x,y\in\mc{X}_1$ with $x\subseteq y$, we have $g(f(x)) \subseteq g(f(y))$, since $f$ and $g$ are \acs*{cc}-homomorphisms.
Further, for $x\in\mc{X}_1$, we have
\[
\rk_1(x) \geq \rk_2(f(x)) \geq \rk_3(g(f(x))).
\]
Thus, $g\circ f$ is a \acs*{cc}-homomorphism, and (b) is satisfied.
\end{proof}

For readers interested in category theory, we provide a remark below on the functoriality of \acs*{cc}-ifications.
It is perfectly safe to skip this remark without losing the thread of the book and continue with the examples of \acs*{cc}-homomorphisms in Example~\ref{ex:augmentation} and Example~\ref{ex:homomorphism}.

\begin{remark}[Functors from simplicial complexes and hypergraphs to \acsp*{cc}]
We observe that every simplicial map $f \colon S_1 \to S_2$ between two simplicial complexes induces a \acs*{cc}-homomorphism between the corresponding \acp{cc}.
This observation follows directly from the fact that simplicial maps are induced by maps on the vertices and therefore preserve inclusion and do not increase rank.
Equivalently, the construction defines a functor from the category of simplicial complexes with simplicial maps to the category of \acp{cc} with \acs*{cc}-homomorphisms.
An analogous statement for hypergraphs requires specifying both a \ac{cc} encoding and a notion of hypergraph morphism.
For example, after adjoining all singleton cells and assigning rank one to every non-singleton hyperedge, any vertex map that sends each hyperedge to a cell of the target encoding induces a \acs*{cc}-homomorphism.
These constructions demonstrate how \acp{cc} encompass simplicial complexes and hypergraphs.
\end{remark}

When $\rk_1(x) = \rk_2(f(x))$ for all $x \in \mathcal{X}_1$ and $f$ is injective, we call the homomorphism $f$ a \emph{\acs*{cc}-embedding}.
We note that one might also require $f$ to be induced by its action on the vertices, and all later instances of \acs*{cc}-embeddings we consider will satisfy this property.
\acs*{cc}-embeddings are useful in practice as they can be used to `lift' a domain, such as a graph, to a \ac{cc} by augmenting that domain with higher-order cells.
Example~\ref{ex:augmentation} displays two \acs*{cc}-embeddings, while Example~\ref{ex:homomorphism} presents a \acs*{cc}-homomorphism that is not a \acs*{cc}-embedding.

\begin{figure}
\begin{center}
\includegraphics[width = \linewidth]{\rootdir/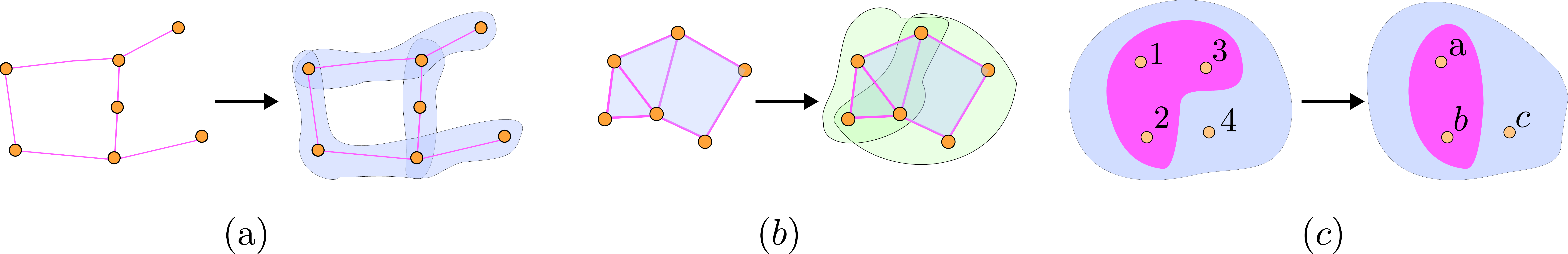}
\end{center}
\caption{\emph{Examples of \acs*{cc}-homomorphisms.}
Pink, blue, and green colors represent cells of rank one, two, and three, respectively.
(a): An embedding of a $1$-dimensional \acs*{cc} into a $2$-dimensional \acs*{cc}.
(b): An embedding of a $2$-dimensional \acs*{cc} into a $3$-dimensional \acs*{cc}. (c) An example of a \acs*{cc}-homomorphism, as defined in Example~\ref{ex:homomorphism}. The \acs*{cc} $\CCX_1$ is on the left, $\CCX_2$ is on the right, and the homomorphism $f$ is represented by the black arrow.
 Intuitively, the \acs*{cc}-homomorphism $f$ is a combinatorial analogue of a many-to-one map: it collapses the cell $\{1,2,3\}$ to the cell $\{a,b\}$ and the cell $\{1,2,3,4\}$ to the cell $\{a,b,c\}$. Observe that \acs*{cc}-homomorphisms generalize simplicial maps~\cite{munkres2018elements} from this perspective.}

\label{A non-embedding CC-homomorphism}
\end{figure}

\begin{example}[\acs*{cc}-embeddings]
\label{ex:augmentation}
Figures~\ref{A non-embedding CC-homomorphism}(a) and~(b) show two \acs*{cc}-embeddings.
In Figure~\ref{A non-embedding CC-homomorphism}(a), each cell in the graph on the left-hand side is sent to its corresponding cell in the \ac{cc} on the right-hand side.
Similarly, in Figure~\ref{A non-embedding CC-homomorphism}(b), each cell in the cell complex on the left is sent to its corresponding cell in the \ac{cc} on the right.
It is easy to verify that each of these two maps is a \acs*{cc}-embedding.
\end{example}

\begin{example}[A \acs*{cc}-homomorphism]
\label{ex:homomorphism}
We present an example of a CC-homomorphism that is not a CC-embedding.
Consider the sets $S_1 = \{1, 2, 3,4\}$ and $S_2 = \{a, b, c\}$.
Let $\CCX_1$ denote the \ac{cc} on $S_1$ consisting of one 3-cell $\{1,2,3,4\}$, one 2-cell $\{1,2,3\}$, and four 0-cells corresponding to the elements of $S_1$.
Likewise, let $\CCX_2$ denote the \ac{cc} on $S_2$ consisting of one 3-cell $\{a,b,c\}$, one 2-cell $\{a,b\}$, and three 0-cells corresponding to the elements of $S_2$.
The \acp{cc} $\CCX_1$ and $\CCX_2$ are visualized in Figure~\ref{A non-embedding CC-homomorphism}(c).
Consider the function $f \colon S_1 \to S_2$ defined by $f(1) = f(2) = a$, $f(3) = b$, and $f(4) = c$.
It is easy to verify that $f$ induces a \acs*{cc}-homomorphism from $\CCX_1$ to $\CCX_2$.
\end{example}
Another important class of \acs*{cc}-homomorphisms is the class of \acs*{cc}-isomor\-phisms, which formalize the notion of when two \acp{cc} are \enquote{the same}.
We can view \acs*{cc}-isomorphisms as \enquote{relabelings} of \acp{cc} that preserve their structure.

\begin{definition}[\acs*{cc}-isomorphism]
A \acs*{cc}-homomorphism
\[
  f \colon (S_1, \mathcal{X}_1, \rk_1) \to (S_2, \mathcal{X}_2, \rk_2)
\]
is called a \emph{\acs*{cc}-isomorphism} if it is bijective and its inverse
\[
  f^{-1} \colon (S_2, \mathcal{X}_2, \rk_2) \to (S_1, \mathcal{X}_1, \rk_1)
\]
is also a \acs*{cc}-homomorphism.
\end{definition}
While we defined \acs*{cc}-isomorphisms almost directly via their categorical properties, the next lemma verifies that we can think of them as \enquote{relabelings}.
\begin{lemma}[Facts about \acs*{cc}-isomorphisms]
Given a \acs*{cc}-isomorphism $f \colon\allowbreak (S_1, \mathcal{X}_1, \rk_1) \to (S_2, \mathcal{X}_2, \rk_2)$, the following statements hold:
\begin{enumerate}
\item \textbf{\emph{$f$ preserves ranks}}: For all $x\in \mathcal{X}_1$, $\rk_1(x) = \rk_2(f(x))$.
\item \textbf{\emph{$f$ preserves cardinality}}: For all $x\in \mathcal{X}_1$, $|x| = |f(x)|$.
\item \textbf{\emph{$f$ is determined by its action on vertices}}: The map $f$ induces a bijection $\bar f\colon S_1\to S_2$, defined by $f(\{s\})=\{\bar f(s)\}$, and every cell $x\in\mathcal X_1$ satisfies
\[
f(x)=\{\bar f(s)\mid s\in x\}.
\]
\end{enumerate}
\end{lemma}
\begin{proof}
For part (1), let $x\in \mathcal{X}_1$.
Then we have $\rk_1(x) \geqq \rk_2(f(x))\geqq \rk_1(x)$, which yields the desired equality.
For part (3), the singleton cells are the minimal elements of the containment posets. Since $f$ and $f^{-1}$ preserve inclusion, $f$ maps singleton cells bijectively to singleton cells, thereby defining $\bar f$. Applying inclusion preservation to $\{s\}\subseteq x$, and then applying the same argument to $f^{-1}$, yields
\[
f(x)=\{\bar f(s)\mid s\in x\}.
\]
Part (2) follows directly from part (3).
\end{proof}
While parts (1) and (2) show that \acs*{cc}-isomorphisms preserve ranks and cardinalities, part (3) shows that they are completely determined by their action on vertices.
This fact is particularly useful in practice, as it allows us to define \acs*{cc}-isomorphisms by only specifying how vertices are mapped to each other.
This view of \acs*{cc}-isomorphisms as relabelings motivates the equivariance requirements for classes of \acs*{cc}-neighborhood functions and cochain operators in Definitions~\ref{neighborhood_structure} and~\ref{def:cochain_operator}.

\begin{definition}[Sub-\acs*{cc}]
\label{sub-cc}
Let $(S,\CCX, \rk)$ be a \ac{cc}.
A \textbf{combinatorial subcomplex (sub-\acs*{cc})} of a \ac{cc} $(S,\CCX, \rk)$ is a \ac{cc} $(A,\mathcal{Y},\rk^{\prime})$ such that $A\subseteq S$, $\mathcal{Y}\subseteq\mathcal{X}$ and $\rk^{\prime} = \rk|_{\mathcal{Y}}$ is the restriction of $\rk$ to $\mathcal{Y}$.
\end{definition}

For brevity, we refer to the sub-\acs*{cc} $(A,\mathcal{Y},\rk^{\prime})$ as $\mathcal{Y}$.
Any subset $A \subseteq S$ can be used to induce a sub-\acs*{cc} as follows.
Consider the set $\CCX_A = \{x \in \CCX  \mid x \subseteq A\}$ together with the restriction $\rk|_{\CCX_A}$.
It is easy to see that the triple $(A,\CCX_A,\rk|_{\CCX_A})$ constitutes a \ac{cc}, which we call the \emph{sub-\acs*{cc} of $\CCX$ induced by $A$}.
Note that any cell of $\CCX$ induces a sub-\acs*{cc} obtained by considering all the cells that are contained in it.
Finally, for every $k\in\Znon$, the $k$-skeleton $\mathcal X^{(k)}$ is a sub-\acs*{cc} of $\mathcal X$.

Given a \ac{cc} $\CCX = (S,\CCX,\rk)$ with a sub-\acs*{cc} $\mathcal{Y}$, we have a natural \acs*{cc}-embedding $\iota \colon \mathcal{Y} \to \CCX$ defined via $\iota(y) = y$ for all $y\in \mathcal{Y}$.
The \acs*{cc}-embedding $\iota$ is called the \emph{inclusion map} of the sub-\acs*{cc} $\mathcal{Y}$ into $\CCX$.
\begin{example}[Sub-\acs*{cc}]
Recall the CC $\CCX= \{\{s_0\}, \{s_1\}, \{s_2\}, \{s_0, s_1\}, \{s_0, s_1, s_2\}\}$ displayed in Figure~\ref{other_examples}(a).
The set $A = \{s_0, s_1\}$ induces the sub-\acs*{cc} $\CCX_A = \{\{s_0\}, \{s_1\}, \{s_0, s_1\}\}$ of $\CCX$.
\end{example}

\section{Neighborhood functions on CCs}
\label{sec:neighborhood_structure}

So far, we have defined \acp{cc}, their containment structure, and maps between \acp{cc}.
To define learning models on \acp{cc}, we also need a notion of local structure that specifies how information may flow between cells.
We therefore introduce \acs*{cc}-neighborhood functions.

On topological spaces, neighborhood bases (Definition~\ref{def:neighborhoodbasis}) are used to describe the local vicinity of points in the space.
Similarly, \acs*{cc}-neighborhood functions describe the local structure of cells in a \ac{cc}.
There is no single correct notion of locality on a \ac{cc}; the useful choice depends on the learning task and architecture.
We therefore keep \acs*{cc}-neighborhood functions general and do not require them to satisfy the axioms of a topological neighborhood basis.
In message-passing models, these functions specify which cells may exchange information, extending the familiar graph setting~\cite{fey2019fast,loukas2019graph,battaglia2018relational,morris2019weisfeiler,battaglia2016interaction,kipf2016semi}.
We first give the general definition and then discuss two types of generalized neighborhood functions, namely those specifying adjacency and incidence.

\begin{definition}[\acs*{cc}-neighborhood function]
\label{neighborhood_structure}
A \textbf{\acs*{cc}-neighborhood} (basis) \textbf{function} on a \ac{cc} $(S,\CCX, \rk)$ is a function $\mathcal{N}$ that assigns to every cell $x\in\CCX$ of the \ac{cc} a collection $\mathcal{N}(x)$ of cells of $\CCX$.
A \emph{class of \acs*{cc}-neighborhood functions} is a family
\[
\mathcal N=\{\mathcal N_{\mathcal X}\}_{\mathcal X},
\]
where $\mathcal N_{\mathcal X}$ is a \acs*{cc}-neighborhood function on $\mathcal X$ for each \ac{cc} $\mathcal X$.
Such a class is \emph{isomorphism-equivariant} if, for every \acs*{cc}-isomorphism $f\colon\mathcal X_1\to\mathcal X_2$ and every $x\in\mathcal X_1$,
\[
\mathcal N_{\mathcal X_2}(f(x))
=
\{f(y)\mid y\in\mathcal N_{\mathcal X_1}(x)\}.
\]

\end{definition}
Unless stated otherwise, we assume that classes of \acs*{cc}-neighborhood functions are isomorphism-equivariant; that is, their component functions depend only on the structure of the \ac{cc}.
Intuitively, the neighborhood $\mathcal{N}(x)$ of a cell $x$ is a set of cells of $\CCX$ that are in the `local vicinity' of $x$.
The phrase \enquote{local vicinity} is used broadly because the relevant notion is context-dependent.
For message-passing purposes, we will often exclude the cell $x$ itself from its neighborhood $\mathcal{N}(x)$.

\begin{remark}[On the relation to topological neighborhood bases]
Definition~\ref{neighborhood_structure} is inspired by topological neighborhood bases, but a general \acs*{cc}-neighborhood function assigns only one subset $\mathcal N(x)$ to each cell $x$.
Because the cell set $\mathcal X$ is finite, every topology on $\mathcal X$ is Alexandrov and may be encoded by the smallest open neighborhood of each cell.
Conversely, an assignment $\mathcal N\colon\mathcal X\to\mathcal P(\mathcal X)$ determines such a topology only when $x\in\mathcal N(x)$ and $y\in\mathcal N(x)$ implies $\mathcal N(y)\subseteq\mathcal N(x)$.
We do not impose these conditions on \acs*{cc}-neighborhood functions, so a general \acs*{cc}-neighborhood function need not determine a topology.
In particular, message-passing applications often exclude $x$ itself from $\mathcal N(x)$.
\end{remark}
In the following example, we show that a \acs*{cc}-neighborhood function can indeed induce a topology on the cells of a \ac{cc}.
\begin{example}[A topology on the cells of a \acs*{cc}]
Let
\[
S=\{a,b\},
\qquad
\CCX=\bigl\{\{a\},\{b\},\{a,b\}\bigr\},
\]
and assign rank zero to the singleton cells and rank one to $\{a,b\}$.
Define a neighborhood function on the cells by
\[
\mathcal N(x)=\{y\in\CCX\mid x\subseteq y\}.
\]
Writing $v_a=\{a\}$, $v_b=\{b\}$, and $e=\{a,b\}$, we obtain
\[
\mathcal N(v_a)=\{v_a,e\},
\qquad
\mathcal N(v_b)=\{v_b,e\},
\qquad
\mathcal N(e)=\{e\}.
\]
These sets form a basis for the topology
\[
\tau
=
\bigl\{
\emptyset,
\{e\},
\{v_a,e\},
\{v_b,e\},
\{v_a,v_b,e\}
\bigr\}
\]
on the set of cells $\CCX$.
For each cell $x$, the set $\mathcal N(x)$ is its smallest open neighborhood, so the one-element family $\{\mathcal N(x)\}$ is a neighborhood basis at $x$.
Thus, the cells of the \ac{cc} become the points of a topological space.
This topology is the Alexandrov topology induced by the containment order on $\CCX$; see also \cite[Example~4.2.6 and Figure~16]{curry2014sheaves}.
\end{example}

For the purposes of computation, it is convenient to represent neighborhood functions as matrices.
Incidence, adjacency, and coadjacency matrices are familiar examples that encode the corresponding neighborhood functions.
Definition~\ref{neighborhood_matrix} introduces their common generalization, the \enquote{neighborhood matrix}.

\begin{definition}[Neighborhood matrix]
\label{neighborhood_matrix}
Let $\mathcal{N}$ be a neighborhood function defined on a \ac{cc} $\CCX$.
Moreover, let $\mathcal{T}=\{t_1,\ldots,t_n\}$ and $\mathcal{S}=\{s_1,\ldots,s_m\}$
be two collections of cells in $\CCX$ such that $\mathcal{N}(t_i)\subseteq \mathcal{S}$
for all $1\leq i\leq n$.
We regard the cells in $\mathcal{T}$ as target cells and the cells in $\mathcal{S}$ as source cells.
The \textbf{neighborhood matrix of $\mathcal{N}$ with respect to the targets $\mathcal{T}$ and sources $\mathcal{S}$} is the $|\mathcal{T}| \times |\mathcal{S}|$ binary matrix $N$ whose $(i,j)$-th entry $[N]_{ij}$ has value $1$ if $s_j \in \mathcal{N}(t_i)$ and $0$ otherwise.
\end{definition}
When the context is clear, we also speak of the neighborhood matrices associated with a class of neighborhood functions, meaning the corresponding family of matrices indexed by \acp{cc}.
\begin{remark}
\label{neighborhood_matrix_remark}
In Definition~\ref{neighborhood_matrix}, the $i$-th row of $N$ records the source cells in the neighborhood $\mathcal{N}(t_i)$ of the target cell $t_i$.
For this reason, we denote by $\mathcal{N}_{N}(i)$, or by $\mathcal{N}_{N}(t_i)$ when the target cell should be explicit, the neighborhood $\{s_j\in\mathcal{S}\mid [N]_{ij}=1\}$ recovered from the matrix $N$.
Given a neighborhood function $\mathcal{N}$ whose source cells have rank $k$ and whose target cells have rank $l$, we denote the corresponding neighborhood matrix by $N^{k,l}_{\mathcal{N}}$.
Thus $N^{k,l}_{\mathcal{N}}$ has rows indexed by $\CCX^l$ and columns indexed by $\CCX^k$.
\end{remark}

There are many ways to define useful neighborhood functions on a \ac{cc}.
In what follows, we highlight the most immediate and commonly used neighborhood functions, namely the incidence and adjacency neighborhood functions.

\subsection{Incidence in a CC}
\label{inc-nbhd}

Incidence structures are fundamental in relational data and describe relations between objects of different classes; in our case, cells of different ranks.
We define three notions of incidence to capture different facets of incidence structures of cells in a \ac{cc}.
First, in Definition~\ref{def:nstruct}, we introduce the down-incidence and up-incidence neighborhood functions to describe the incidence structure of a cell via cells of arbitrary rank.
Second, in Definition~\ref{filtered_incidence}, we introduce the $k$-down and $k$-up incidence neighborhood functions to describe the incidence structure of a cell via cells of a particular rank $k$.
Third, in Definition~\ref{def:inc_mat}, we introduce $(r, k)$-incidence matrices to describe the incidence structures of cells of particular ranks $r$ and $k$.
Whenever we represent a neighborhood function by a matrix, we fix an arbitrary ordering of its source and target cells.

\begin{definition}[Down/up-incidence neighborhood functions]
\label{def:nstruct}
\hfill Let $(S,\CCX, \rk)$ be a \ac{cc}.
Two cells $x, y\in\mathcal{X}$ of the \ac{cc} are called \textbf{incident} if
\[
(x\subsetneq y \text{ or } y\subsetneq x)
\quad\text{and}\quad
\rk(x)\neq\rk(y).
\]
\end{definition}

Thus, in this book, incidence means rank-changing containment.
Equal-rank containments may occur in a general \ac{cc}, but they are not counted as incidences.
In particular, the \textbf{down-incidence neighborhood function} $\mathcal{N}_{\searrow}(x)$ of a cell $x\in\mathcal{X}$ is defined to be the set $\{ y\in \CCX \mid y \subsetneq x, \rk(y) < \rk(x)\}$,
while the \textbf{up-incidence neighborhood function} $\mathcal{N}_{\nearrow}(x)$ of $x$ is defined to be the set $\{ y\in \CCX \mid x \subsetneq y, \rk(y) > \rk(x)\}$.
\begin{remark}
In applications where equal-rank containments should also support communication, they can be introduced as separate containment-neighborhood functions rather than as incidences in the sense above.
\end{remark}

Definition~\ref{filtered_incidence} provides a restriction of incidence to a fixed rank difference.

\begin{definition}[$k$-down/up incidence neighborhood functions]
\label{filtered_incidence}
Let $(S,\CCX, \rk)$ be a \ac{cc}.
For any $k\in\mathbb{Z}_{>0}$, the \textbf{$k$-down incidence neighborhood function} $\mathcal{N}_{\searrow,k}(x)$ of a cell $x\in\mathcal{X}$ is defined to be the set $\{ y\in \CCX \mid y \subsetneq x, \rk(y)=\rk(x)-k \}$.
The \textbf{$k$-up incidence neighborhood function} $\mathcal{N}_{\nearrow,k}(x)$ of $x$ is defined to be the set $\{ y\in \CCX \mid x \subsetneq y, \rk(y)=\rk(x)+k \}$.
\end{definition}

\begin{figure}
\begin{center}
\includegraphics[width=\linewidth]{\rootdir/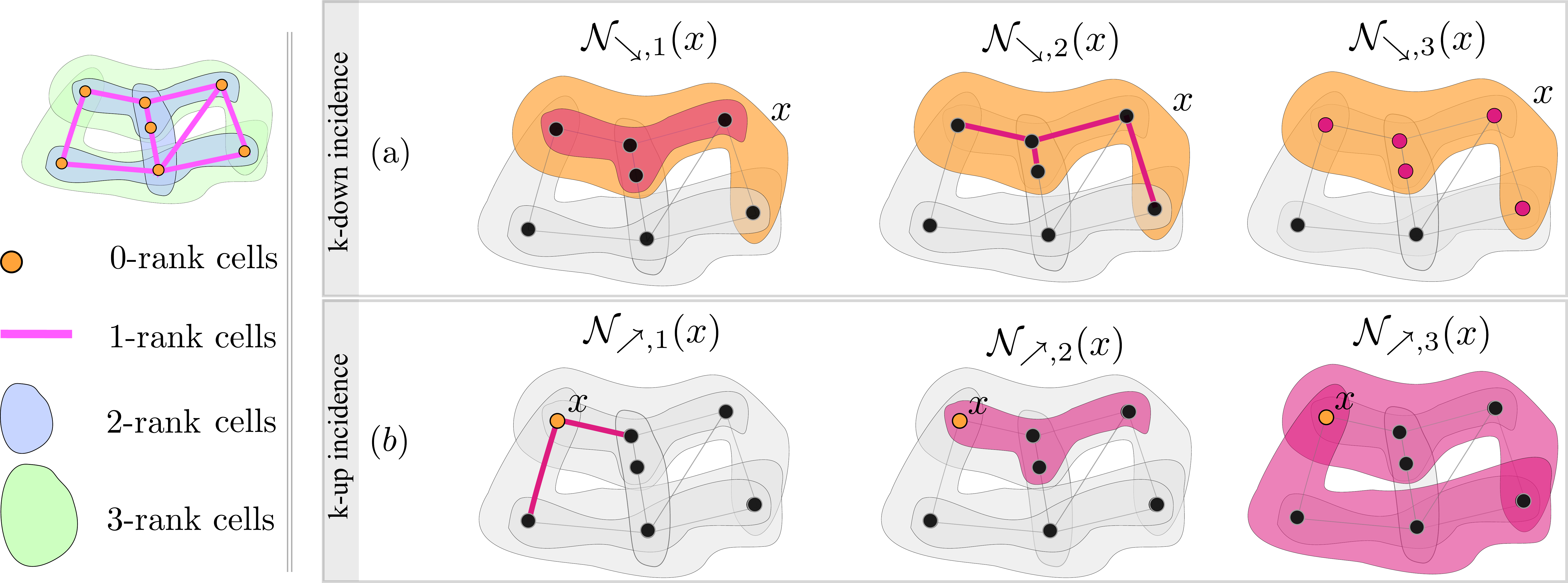}
\end{center}
\caption{\emph{Illustration of
$k$-down and $k$-up incidence neighborhood functions on a \acs*{cc} of dimension three.}
(a): Illustration of $k$-down incidence neighborhood functions.
The target orange cell $x$ has rank three.
From left to right, the red cells represent
$\mathcal{N}_{\searrow,1}(x)$, $\mathcal{N}_{\searrow,2}(x)$
and $\mathcal{N}_{\searrow,3}(x)$.
(b): Illustration of $k$-up incidence neighborhood functions.
The target orange cell $x$ has rank zero.
From left to right, the red cells represent
$\mathcal{N}_{\nearrow,1}(x)$, $\mathcal{N}_{\nearrow,2}(x)$
and $\mathcal{N}_{\nearrow,3}(x)$.}
\label{structure_inc}
\end{figure}

We can recover the down/up-incidence neighborhood functions of Definition~\ref{def:nstruct} by taking the union over all $k\in\mathbb{Z}_{>0}$: $\mathcal{N}_{\searrow}(x)= \bigcup_{k\in \mathbb{Z}_{>0}} \mathcal{N}_{\searrow,k}(x)$ and $\mathcal{N}_{\nearrow}(x)= \bigcup_{k\in\mathbb{Z}_{>0}} \mathcal{N}_{\nearrow,k}(x)$.
Immediate incidence, i.e. of rank difference one, is particularly important.
To this end, the set of \emph{faces} of a cell $x \in \CCX $ is defined to be $\mathcal{N}_{\searrow,1} (x)$, and the set of \emph{cofaces} of a cell $x$ is defined to be $\mathcal{N}_{\nearrow,1} (x)$.
An illustration of $k$-down and $k$-up incidence neighborhood functions is given in Figure~\ref{structure_inc}.

For computational purposes, we are often interested in the incidence relations between cells of particular ranks.
Incidence matrices are a well-known tool for encoding such relations. In the context of \acp{cc}, we generalize them to $(r,k)$-incidence matrices in the following definition.
\begin{definition}[Incidence matrix]
\label{def:inc_mat}
Let $(S,\CCX, \rk)$ be a \ac{cc}.
For any $r,k \in \Znon$ with $0\leq r<k \leq \dim(\CCX) $, the \textbf{$(r,k)$-incidence matrix} $B_{r,k}$ between $\CCX^{r}$ and $\CCX^{k}$ is defined to be the $ |\CCX^r| \times |\CCX^k|$ binary matrix whose $(i, j)$-th entry $[B_{r,k}]_{ij}$ equals one if $x^r_i$ is incident to $x^k_j$ and zero otherwise.
\end{definition}

With the target-row/source-column convention of Definition~\ref{neighborhood_matrix}, $B_{r,k}$ represents the $(k-r)$-up incidence neighborhood function on $r$-cells, while $B_{r,k}^{T}$ represents the $(k-r)$-down incidence neighborhood function on $k$-cells.
Thus, when used as shift operators, $B_{r,k}$ has rank $(k,r)$ and $B_{r,k}^{T}$ has rank $(r,k)$.

The incidence matrices $B_{r,k}$ of Definition~\ref{def:inc_mat} determine a neighborhood function on the underlying \ac{cc}.
Neighborhood functions induced by incidence matrices can be utilized to construct a higher-order message passing scheme on \acp{cc}, as described in Chapter~\ref{CCNNs}.

\subsection{Adjacency in a CC}
\label{adj-nbhd}

Incidence relates cells of different ranks, whereas adjacency relates cells of the same rank through a bridge cell of another rank.
For a graph, for example, two vertices are adjacent when they share an edge.
Definitions~\ref{def:coa_nf}, \ref{def:k_coa_nf}, \ref{def:adj}, and \ref{def:coadj} introduce the adjacency and coadjacency counterparts of the incidence constructions above.

\begin{definition}[(Co)adjacency neighborhood functions]
\label{def:coa_nf}
Let $(S,\CCX, \rk)$ be a \ac{cc}.
The \textbf{adjacency neighborhood function} $\mathcal{N}_{a}(x)$ of a cell $x\in \CCX$ is defined to be the set
\begin{equation*}
\begin{aligned}
&\{ y \in \CCX \mid y\neq x, \rk(y)=\rk(x), \\
&\quad \exists z \in \CCX \text{ with } \rk(z)>\rk(x)
  \text{ such that } x,y\subsetneq z \}.
\end{aligned}
\end{equation*}
The \textbf{coadjacency neighborhood function} $\mathcal{N}_{co}(x)$ of $x$ is defined to be the set
\begin{equation*}
\begin{aligned}
&\{ y \in \CCX \mid y\neq x, \rk(y)=\rk(x), \\
&\quad \exists z \in \CCX \text{ with } \rk(z)<\rk(x)
  \text{ such that } z\subsetneq y\text{ and }z\subsetneq x \}.
\end{aligned}
\end{equation*}
A cell $z$ satisfying the conditions of either $\mathcal{N}_{a}(x)$ or $\mathcal{N}_{co}(x)$ is called a \textbf{bridge cell}.
\end{definition}

\begin{figure}
	\begin{center}
		\includegraphics[width = \linewidth]{\rootdir/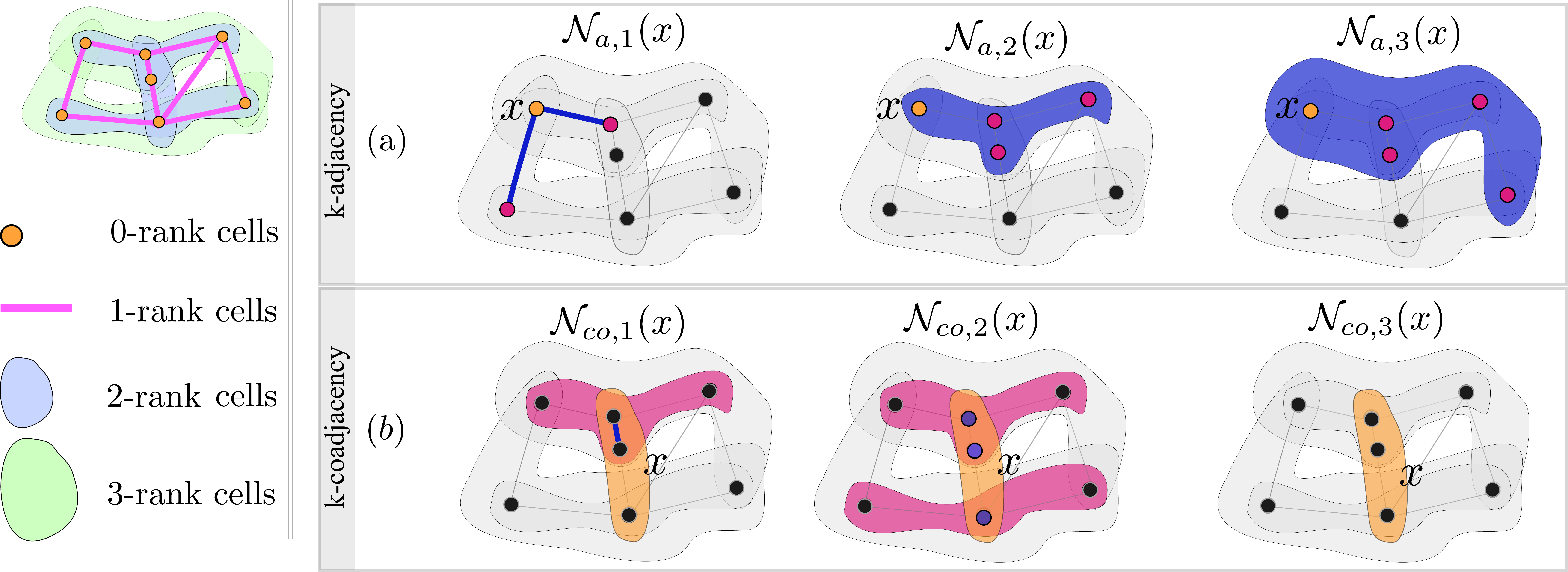}
	\end{center}
	\caption{\emph{Illustration of $k$-(co)adjacency neighborhood functions on a \acs*{cc} of dimension three.}
 (a): Illustration of $k$-adjacency neighborhood functions.
		The target orange cell $x$ has rank zero. From left to right, the red cells represent $\mathcal{N}_{a,1}(x)$,
		$\mathcal{N}_{a,2}(x)$ and $\mathcal{N}_{a,3}(x)$.
		(b): Illustration of $k$-coadjacency neighborhood functions.
		The target orange cell $x$ has rank two.
		From left to right, the red cells represent $\mathcal{N}_{co,1}(x)$, $\mathcal{N}_{co,2}(x)$, and $\mathcal{N}_{co,3}(x)=\emptyset$, with shared bridge cells shown in blue.}
	\label{structure_adj}
\end{figure}

\begin{definition}[$k$-(co)adjacency neighborhood functions]
\label{def:k_coa_nf}
Let $(S, \CCX, \rk)$ be a \ac{cc}.
For any $k\in\mathbb{Z}_{>0}$, the \textbf{$k$-adjacency neighborhood function} $\mathcal{N}_{a,k}(x)$ of a cell $x \in \CCX$ is defined to be the set
\begin{equation*}
\begin{aligned}
&\{ y \in \CCX \mid y\neq x, \rk(y)=\rk(x), \\
&\quad \exists z \in \CCX \text{ with } \rk(z)=\rk(x)+k
  \text{ such that } x,y\subsetneq z \}.
\end{aligned}
\end{equation*}
The \textbf{$k$-coadjacency neighborhood function} $\mathcal{N}_{co,k}(x)$ of $x$ is defined to be the set
\begin{equation*}
\begin{aligned}
&\{ y \in \CCX \mid y\neq x, \rk(y)=\rk(x), \\
&\quad \exists z \in \CCX \text{ with } \rk(z)=\rk(x)-k
  \text{ such that } z\subsetneq y\text{ and }z\subsetneq x \}.
\end{aligned}
\end{equation*}
\end{definition}
By definition, a cell is never (co)adjacent to itself, and hence the (co)adjacency matrices introduced below have zero diagonal.
Should an application require self-interactions, the diagonal entries can be restored.
\begin{definition}[Adjacency matrix]
\label{def:adj}
Let $(S,\CCX,\rk)$ be a \ac{cc}.
For any $r\in\Znon$ and $k\in \mathbb{Z}_{>0} $ with $0\leq r<r+k \leq \dim(\CCX) $, the \textbf{$(r,k)$-adjacency matrix} $A_{r,k}$ among the cells of $\CCX^{r}$ with respect to the bridge cells of $\CCX^{r+k}$ is defined to be the $ |\CCX^r| \times |\CCX^r|$ binary matrix whose $(i, j)$-th entry $[A_{r,k}]_{ij}$ equals one if $x^r_i$ is $k$-adjacent to $x^r_j$ and zero otherwise.
\end{definition}
We note that in comparison to boundary matrices, incidence matrices are \emph{unsigned} and thus do not encode orientation information.
\begin{definition}[Coadjacency matrix]
\label{def:coadj}
Let $(S,\CCX,\rk)$ be a \ac{cc}.
For any $r\in \Znon$ and $k\in\mathbb{Z}_{>0}$ with $0\leq r-k<r \leq \dim(\CCX) $, the \textbf{$(r,k)$-coadjacency matrix} $coA_{r,k}$ among the cells of $\CCX^{r}$ with respect to the bridge cells of $\CCX^{r-k}$ is defined to be the $ |\CCX^r| \times |\CCX^r|$ binary matrix whose $(i, j)$-th entry $[coA_{r,k}]_{ij}$ has value $1$ if $x^r_i$ is $k$-coadjacent to $x^r_j$ and $0$ otherwise.
\end{definition}
Again, the adjacency and coadjacency neighborhood functions of Definition~\ref{def:coa_nf} can be recovered by taking unions over all positive $k$: $\mathcal N_a(x)=\bigcup_{k\in\mathbb Z_{>0}}\mathcal N_{a,k}(x)$ and $\mathcal N_{co}(x)=\bigcup_{k\in\mathbb Z_{>0}}\mathcal N_{co,k}(x)$.
An illustration of $k$-adjacency and $k$-coadjacency neighborhood functions is given in Figure~\ref{structure_adj}.

\section{Data on CCs}
\label{sec:data}
\subsection{Cochain spaces and maps}
In the previous sections, we introduced \acp{cc} as combinatorial structures that generalize graphs and simplicial complexes.
Topological deep learning processes data defined on such combinatorial structures while exploiting their topological and combinatorial properties.
We will now introduce the \enquote{data spaces} attached to \acp{cc}, called $k$-cochain spaces, the signals that live there, called $k$-cochains, and a way to relate these data spaces via cochain maps.

\begin{definition}[$k$-cochain spaces]
\label{def:cochain-space}
Let $k\in\mathbb{Z}_{\geq 0}$ and $d\in\mathbb{Z}_{>0}$.
The vector space
\[
\mathcal{C}^k(\CCX,\mathbb{R}^d)
=
\{\mathbf{H}_k\colon\CCX^k\to\mathbb{R}^d\}
\]
is called the \textbf{$k$-cochain space}, and $d$ is called its \textbf{data dimension}.
Its elements are called \textbf{$k$-cochains} or \textbf{$k$-signals}.
\end{definition}

We use the notation $\mathcal{C}^k(\CCX)$ or $\mathcal{C}^k$ when the underlying \ac{cc} and the data dimension are clear from context.
Moreover, we say that a $k$-cochain space $\mathcal{C}^k(\CCX)$ is defined on $\mathcal{X}$.
Intuitively, a $k$-cochain can be interpreted as a signal defined on the $k$-cells of $\CCX$~\cite{grady2010discrete}: A cochain $\mathbf{H}\colon \CCX^k \to \mathbb{R}^d$ assigns to every $k$-cell $x^k \in \CCX^k$ a feature/data vector $\mathbf{H}(x^k) \in \mathbb{R}^d$ of dimension $d$.
The left panel of Figure~\ref{CC-cochain} shows examples of cochains supported on cells of ranks $0$, $1$, and $2$ of a simplicial complex.

When $\CCX$ is a graph, $0$-cochains correspond to graph signals~\cite{ortega2018graph}.
After ordering $\CCX^k=\{x_1^k,\ldots,x_{n_k}^k\}$, where $n_k=|\CCX^k|$, we identify $\mathcal{C}^k(\CCX,\mathbb{R}^d)$ with $\mathbb{R}^{n_k\times d}$.
Under this identification, $\mathbf{H}_k$ is the matrix whose $j$-th row is $\mathbf{h}_{x_j^k}^{\top}$, where $\mathbf{h}_{x_j^k}\in\mathbb{R}^d$ is the feature vector associated with the cell $x_j^k$.
We write $\mathbf{H}_{k,j}$ for this row vector when the cell $x_j^k$ is understood.

In \cref{sec:cc_homomorphisms}, we introduced \acs*{cc}-homomorphisms as structure-preserving maps between \acp{cc}.
\acs*{cc}-homomorphisms allow us to relate the data defined on different \acp{cc} via \emph{induced cochain maps} as follows:
\begin{definition}[Induced cochain map]
\label{def:induced_cochain_map}
Let
\[
  f \colon (S_1, \CCX_1, \rk_1) \to (S_2, \CCX_2, \rk_2)
\]
be a rank-preserving \acs*{cc}-homomorphism.
For any rank $k \in \Znon$ and any $k$-data dimension $d_k \in \mathbb{Z}_{>0}$, the \textbf{induced cochain map} (or \textbf{pullback}) is the linear map
\begin{align*}
    f^*_{k,d_k} \colon \mathcal{C}^k(\CCX_2, \mathbb{R}^{d_k}) &\to \mathcal{C}^k(\CCX_1, \mathbb{R}^{d_k}), \\
	    \mathbf{H} &\mapsto \mathbf{H} \circ f,
\end{align*}
defined explicitly for any cell $x \in \CCX_1$ with $\rk_1(x)=k$ by
\begin{equation}
	    (f^*_{k,d_k}(\mathbf{H}))(x) = \mathbf{H}(f(x)).
\end{equation}
When $d_k$ is clear from context, we may write $f^*_k$ instead of $f^*_{k,d_k}$.
\end{definition}
The assignment $\mathcal X\mapsto\mathcal C^k(\mathcal X,\mathbb R^{d_k})$, together with these pullbacks, is contravariant: a map $f\colon\mathcal X_1\to\mathcal X_2$ induces a map in the reverse direction on cochains.
These pullbacks transfer signals between \acp{cc} in a structure-preserving way and will be used in equivariance statements.
When all ranks share the same feature dimension $d$, define the total cochain space by
\[
\mathcal C(\mathcal X,\mathbb R^d)
=
\prod_{k=0}^{\dim(\mathcal X)}\mathcal C^k(\mathcal X,\mathbb R^d).
\]
Any \acs*{cc}-homomorphism then induces a pullback on this total space by composition, even when the homomorphism is not rank-preserving.

We also work with maps between cochain spaces on the same \ac{cc}, which we will just call cochain maps for simplicity:

\begin{figure}
\begin{center}
\includegraphics[width=\linewidth]{\rootdir/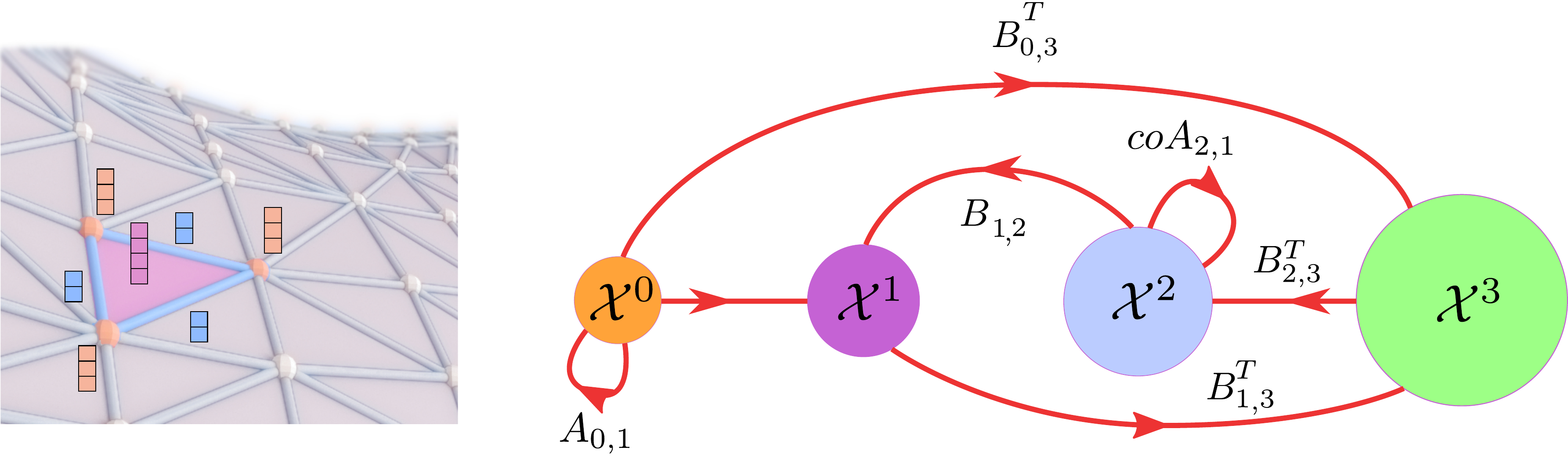}
\end{center}
\caption{\emph{Examples of $k$-cochains (left) and cochain maps on a \acs*{cc} of dimension three (right).}
Left: a $k$-cochain can be interpreted as a signal or a feature vector defined on the $k$-cells.
In the figure, feature vectors of dimension three are attached to the vertices, feature vectors of dimension two are attached to the 1-cells, and feature vectors of dimension four are attached to the 2-cells.
Right: each of $coA_{r,k}$ and $A_{r,k}$ defines a cochain map between cochain spaces supported on the same cell rank, whereas $B_{r,k}$ and $B_{r,k}^T$ define cochain maps between cochain spaces supported on different cell ranks.\vspace{-2mm}}
\label{CC-cochain}
\end{figure}

\begin{definition}[Cochain map]
\label{def:cochain-map}
Let $\CCX$ be a \ac{cc}, let $k,r\in\Znon$, and let $d_k,d_r\in\mathbb{Z}_{>0}$.
A \textbf{cochain map} is a map
\[
F\colon
\mathcal{C}^k(\CCX,\mathbb{R}^{d_k})
\to
\mathcal{C}^r(\CCX,\mathbb{R}^{d_r}).
\]
Thus, a $k$-cochain $\mathbf{H}_k$ is mapped to the $r$-cochain $F(\mathbf{H}_k)$.
\end{definition}
To allow flexibility when designing \ac{tdl} architectures, we do not require the cochain map to be linear or to commute with cochain operators.
\begin{definition}[Incidence and adjacency cochain maps]
Let $d\in\mathbb{Z}_{>0}$.
For $r<k$, an incidence matrix $B_{r,k}$ induces a map
\begin{align*}
    B_{r,k}\colon \mathcal{C}^k(\CCX,\mathbb{R}^{d}) &\to \mathcal{C}^r(\CCX,\mathbb{R}^{d}),\\
    \mathbf{H}_k &\mapsto B_{r,k}\mathbf{H}_k,
\end{align*}
where $B_{r,k}\mathbf{H}_k$ denotes the usual matrix product.
Similarly, an $(r,k)$-adjacency matrix $A_{r,k}$ induces a map
\begin{align*}
    A_{r,k}\colon \mathcal{C}^r(\CCX,\mathbb{R}^{d}) &\to \mathcal{C}^r(\CCX,\mathbb{R}^{d}),\\
    \mathbf{H}_r &\mapsto A_{r,k}\mathbf{H}_r.
\end{align*}
The same construction applies to the coadjacency matrix $coA_{r,k}$.
\end{definition}
The incidence, adjacency, and coadjacency matrices induce cochain maps for any choice of data dimension.
When no confusion can arise, we use the same notation for the matrices and the corresponding cochain maps.
These two types of maps between cochain spaces are the most prominent examples of \textbf{cochain maps}.

\subsection{Cochain operators}
However, treating incidence and adjacency matrices as \emph{separate} linear maps between cochain spaces of particular \acp{cc} does not capture their full potential.
Instead, incidence and adjacency cochain maps can be viewed as \emph{classes} of cochain maps that are defined on all \acp{cc} and are compatible with \acs*{cc}-isomorphisms.
This essentially means that these cochain maps \enquote{respect} the combinatorial structure of \acp{cc}: When we permute the underlying vertices of a \ac{cc} (via a \acs*{cc}-isomorphism), the cochain maps commute with the induced permutation on the cells.

\begin{definition}[Cochain operator]
  \label{def:cochain_operator}
Fix ranks \(k,r\) and data dimensions \(d_k,d_r\).
A \textbf{cochain operator} \(\Phi\) is a family $ \Phi^{d_k,d_r}=\{\Phi_{\mathcal X}^{d_k,d_r}\}_{\mathcal X}, $ indexed by combinatorial complexes \(\mathcal X\), where each component is a cochain map
\[
\Phi_{\mathcal X}^{d_k,d_r}:
\mathcal C^k(\mathcal X,\mathbb R^{d_k})
\to
\mathcal C^r(\mathcal X,\mathbb R^{d_r}).
\]
A cochain operator is called \emph{linear} if each of its component cochain maps is linear.

\(\Phi\) is \textbf{isomorphism-equivariant} if for every \ac{cc} isomorphism \(f\colon\mathcal X_1\to\mathcal X_2\),
\[
\Phi_{\mathcal X_1}^{d_k,d_r}\circ f_{k,d_k}^*
=
f_{r,d_r}^*\circ \Phi_{\mathcal X_2}^{d_k,d_r}.
\]
That is, applying \(\Phi\) then relabeling equals relabeling then applying \(\Phi\).

When \(d_k,d_r\) are clear, we write \(\Phi_{\mathcal X}\colon \mathcal C^k(\mathcal X)\to\mathcal C^r(\mathcal X)\).
Unless stated otherwise, cochain operators are assumed to be isomorphism-equivariant.
\end{definition}

It is easy to see that adjacency cochain maps and incidence cochain maps (for matching data dimensions $d_k=d_r$) are cochain operators in the sense of Definition~\ref{def:cochain_operator}.

\begin{lemma}[Equivariance of Adjacency/Incidence Operators]
\label{lemma:equivariance}
The incidence and adjacency operator families are \textbf{isomorphism-equivariant}.
\end{lemma}
This follows because \acs*{cc}-isomorphisms preserve ranks and containment, and therefore preserve incidence and adjacency relations.

Cochain maps serve as operators that `shuffle' and `redistribute' the data on the underlying \ac{cc}.
In the context of \ac{tdl}, cochain maps are the main tools for defining higher-order message passing (Section~\ref{sec:homp}) as well as (un)pooling operations (Section~\ref{subsec:cc_pool}).
Each adjacency matrix $A_{r,k}$ or coadjacency matrix $coA_{r,k}$ defines a cochain map between cochain spaces supported on the same cell rank, while each incidence matrix $B_{r,k}$ defines a cochain map between cochain spaces supported on different cell ranks.
The right panel of Figure~\ref{CC-cochain} shows examples of cochain maps on a \ac{cc} of dimension three.

To describe computations involving several cochains, possibly supported on different cell ranks, we use products of cochain spaces and the corresponding maps and operators.

\begin{definition}[Product cochain spaces and operators]
\label{def:product_cochain}
Let $\CCX$ be a \ac{cc}.
Let $\mathbf{k} = (k_1, \dots, k_m) \in \Znon^m$ be a tuple of ranks and $\mathbf{d} = (d_1, \dots, d_m) \in \mathbb{Z}_{>0}^m$ be a tuple of feature dimensions.
The \textbf{product cochain space} $\mathcal{C}^{\mathbf{k}}(\CCX, \mathbb{R}^{\mathbf{d}})$ is defined as the Cartesian product:
\begin{equation}
    \mathcal{C}^{\mathbf{k}}(\CCX, \mathbb{R}^{\mathbf{d}}) \coloneq \mathcal{C}^{k_1}(\CCX, \mathbb{R}^{d_1}) \times \dots \times \mathcal{C}^{k_m}(\CCX, \mathbb{R}^{d_m}).
\end{equation}
Elements of this space are ordered tuples of cochains.
For a \acs*{cc}-isomorphism $\sigma\colon\CCX\to\mathcal{Y}$, induced pullbacks act componentwise on product cochain spaces.

A \textbf{product cochain map} is a map between product cochain spaces $\mathcal{C}^{\mathbf{k}_\text{in}}(\CCX, \mathbb{R}^{\mathbf{d}_\text{in}})\to\mathcal{C}^{\mathbf{k}_\text{out}}(\CCX, \mathbb{R}^{\mathbf{d}_\text{out}})$.
A \textbf{product cochain operator} $\Psi$ assigns every \ac{cc} $\CCX$ a product cochain map between the corresponding product cochain spaces of fixed ranks and dimensions.
\end{definition}
We call a product cochain operator $\Psi$ \textbf{isomorphism-equivariant} if for any rank-preserving \acs*{cc}-isomorphism $\sigma \colon \CCX \to \mathcal{Y}$, the product cochain maps $\Psi_\CCX$ and $\Psi_\mathcal{Y}$ commute with the cochain maps induced by $\sigma$.
Let $\sigma_{\mathrm{in}}^*$ and $\sigma_{\mathrm{out}}^*$ denote the componentwise pullbacks on the input and output product cochain spaces, respectively.
Then
\begin{equation}
    \Psi_\CCX \circ \sigma_{\mathrm{in}}^* = \sigma_{\mathrm{out}}^* \circ \Psi_\mathcal{Y}.
\end{equation}
If not stated otherwise, we will assume that product cochain operators are isomorphism-equivariant.

\subsection{Local cochain maps and shift operators}
We distinguish cochain maps according to whether they process features independently at each cell or transmit information between cells.
Cell-wise maps act separately on each cell and may mix feature channels; structural maps move information across cells and possibly across ranks.
These notions provide the vocabulary used later to describe \ac{ccnn} components.

In the following paragraphs, we will adopt a coordinate view on cochains guided by actual computations.
Fix a \ac{cc} $\mathcal X$ and rank $k$:
After ordering $\mathcal X^k$, identify $\mathcal C^k(\mathcal X,\mathbb R^{d}) \cong \mathbb R^{n_k\times d}$, where $n_k:=|\mathcal X^k|$.
For $\mathbf H\in\mathbb R^{n_k\times d}$, write $\mathbf H_{x,:}$ for the row (cell $x$) and $\mathbf H_{:,j}$ for the $j$-th feature channel.
\begin{definition}[Cell-wise cochain map]
A cochain map
\[
F\colon \mathcal C^k(\mathcal X,\mathbb R^{d_k})\to \mathcal C^k(\mathcal X,\mathbb R^{d_r})
\]
is \textbf{cell-wise} if there exist maps $\phi_x\colon \mathbb R^{d_k}\to\mathbb R^{d_r}$ (one per $k$-cell $x$) such that
\[
(F(\mathbf H))_{x,:}=\phi_x(\mathbf H_{x,:})\quad\forall x\in\mathcal X^k.
\]
Hence no output cell depends on any other input cell.
\end{definition}

\begin{definition}[Cell-wise cochain operator]
We call a cochain operator \textbf{cell-wise} if each of its components is a cell-wise cochain map.
\end{definition}
\begin{example}[Canonical examples of cell-wise cochain maps]
Let $\mathbf H\in\mathbb R^{n_k\times d}$.
\begin{enumerate}

\item \textbf{Cell-wise maps (non-structural, channel mixing at each cell):}
  \[
  F(\mathbf H)=\mathbf H W+\mathbf 1 b^\top,
  \]
or more generally
  \[
  (F(\mathbf H))_{i,:}=\psi\!\left((\mathbf H)_{i,:}\right)
  \]
for a shared multilayer perceptron (\acsfont{MLP}) $\psi$.

\item \textbf{Not cell-wise:}
  \[
  F(\mathbf H)=A_{k,\ell}\mathbf H W,\qquad \ell>0.
  \]
\end{enumerate}
\end{example}

Another important class of cochain operators is the class of (higher-order) \textbf{shift operators}, which are based on the neighborhood matrices like $B_{r,k}$, $A_{r,k}$ and $coA_{r,k}$.
Shift operators are the main building blocks for defining convolutional operators on \acp{cc}, as described in \cref{sec:CCCNN}.
\begin{definition}[(Higher-order) shift operator]
  \label{def:shift_operator}
A $(k,l)$-\textbf{shift operator} $S$ associated to a class of neighborhood functions $\mathcal{N}$ is a cochain operator that is defined on a \ac{cc} $\CCX$ with data dimension $d$ as \[S_\CCX\colon \mathcal{C}^k(\CCX,\mathbb{R}^{d}) \to \mathcal{C}^l(\CCX,\mathbb{R}^{d})\]
\[
\mathbf{H}\mapsto S_\CCX \mathbf{H},
\]
where $S_\CCX$ is an $|\CCX^l|\times |\CCX^k|$ matrix with the same sparsity pattern as the neighborhood matrix $N^{k,l}_{\mathcal{N}}$ associated with $\mathcal{N}$.
\end{definition}
Examples of shift operators include the incidence, adjacency and coadjacency operators defined above, as well as their normalized versions.

In this chapter, we introduced \acp{cc} as the domains on which we will build our learning models, cochains as the data supported on their cells, and neighborhood functions as specifications of which cells can communicate.
Cochain operators describe how this data is processed and transmitted, and their compatibility with \acs*{cc}-isomorphisms ensures that the resulting computations respect relabelings.
A given \ac{cc} can support different choices of neighborhood functions and cochain operators, and a learning model can combine them to process cochains on several cell ranks at the same time.
The shift operators introduced above specify the communication patterns used by the cochain push-forwards introduced in Section~\ref{sec:push_forward}.
In the next chapter, we introduce neural networks on combinatorial complexes as parameterized families of such computations and use tensor diagrams to describe how they are assembled.

\parttitleart{part computation}
\part{Neural Computation}
\label{part:neural-computation}

\chapter{Combinatorial Complex Neural Networks}
\label{CCNNs}

We have now gathered the ingredients needed to introduce a central component of the TDL framework: \acfp{ccnn}, which allow us to model, process, and learn from data supported on topological domains.
Here, the modeling flexibility of combinatorial complexes enables a wide spectrum of \acs*{cc}-based neural network architectures.
A \acs*{cc}-based neural network can select the neighborhood matrices relevant to a learning task and combine information within and across cell ranks using the topological structure of the domain.

In this chapter, we turn this flexibility into a \ac{tdl} blueprint: we introduce the general principles of \acs*{cc}-based models, show how existing architectures fit the framework, and provide building blocks for designing new ones.
The framework exposes a common principle underlying a diverse range of \ac{tdl} architectures.

\begin{figure}
\centering
\adjustbox{max width=\maxfigurewidth}{\begingroup
\definecolor{taskVertex}{HTML}{F5AC57}
\definecolor{taskEdge}{HTML}{B84EA8}
\definecolor{taskFace}{HTML}{A3B9ED}
\definecolor{taskPrediction}{HTML}{5356C2}

\begin{tikzpicture}[
  x=1pt, y=1pt,
  every node/.style={font=\footnotesize, inner sep=0pt},
  arrow/.style={-{Stealth[length=4pt,width=3pt]}, line width=0.7pt},
  face/.style={fill=taskFace, fill opacity=0.34, draw=black!55, line width=0.4pt},
  feature/.style={draw=black!70, line width=0.35pt},
  pics/domain/.style={code={
    \path[face] (-24,9)
      .. controls (-15,20) and (1,17) .. (6,4)
      .. controls (11,-8) and (7,-21) .. (-3,-21)
      .. controls (-15,-22) and (-31,-2) .. (-24,9) -- cycle;
    \path[face] (-4,5)
      .. controls (0,13) and (13,24) .. (20,22)
      .. controls (27,20) and (31,-2) .. (25,-8)
      .. controls (18,-18) and (-10,-5) .. (-4,5) -- cycle;
    \ifnum#1=1
      \path[draw=taskPrediction, fill=taskPrediction, fill opacity=0.54,
        dashed, line width=0.65pt]
        (-5,10) .. controls (1,16) and (13,13) .. (20,7)
        .. controls (31,-1) and (20,-13) .. (8,-20)
        .. controls (1,-25) and (-8,-24) .. (-9,-17)
        .. controls (-10,-9) and (-11,5) .. (-5,10) -- cycle;
    \fi
    \path[draw=taskEdge!85!black, fill=taskEdge!42, fill opacity=0.75, line width=0.4pt]
      (-24,5) .. controls (-22,13) and (-7,15) .. (-2,10)
      .. controls (4,6) and (1,-1) .. (-6,-2)
      .. controls (-14,-3) and (-26,-2) .. (-24,5) -- cycle;
    \foreach \px/\py in {-19/5,-3/7,14/17,21/0,-4/-17} {
      \filldraw[draw=black!70, fill=taskVertex, line width=0.45pt]
        (\px,\py) circle[radius=2.4pt];
    }
  }},
  pics/features/.style args={#1/#2}{code={
    \foreach \row in {1,...,#2} {
      \pgfmathtruncatemacro{\shade}{35+15*\row}
      \path[feature, fill=#1!\shade]
        (0,4*\row-4) rectangle +(4,4);
    }
  }}
]
\node[font=\small\bfseries] at (141,69) {Learning on topological spaces};

\pic at (31,33) {domain=0};
\pic at (0,43) {features={taskEdge/3}};
\pic at (57,51) {features={taskFace/2}};
\pic at (33,10) {features={taskVertex/2}};
\node at (31,1) {Input};

\draw[arrow] (67,33) -- node[above=3pt] {TNN} (96,33);

\pic at (128,33) {domain=1};
\pic at (97,43) {features={taskEdge/2}};
\pic at (156,48.5) {features={taskFace/1}};
\pic at (115,8) {features={taskVertex/3}};
\node at (128,1) {Latent};

\draw[arrow, draw=taskEdge] (113,45)
  .. controls (121,63) and (156,55) .. (183,55);
\draw[arrow, draw=taskFace!74!blue] (155,45)
  .. controls (163,45) and (171,39) .. (183,35);
\draw[arrow, draw=taskFace!74!blue] (156,33) -- (183,32);
\draw[arrow, draw=taskFace!74!blue] (147,21)
  .. controls (160,19) and (171,25) .. (183,29);
\draw[arrow, draw=taskPrediction] (133,12)
  .. controls (148,4) and (167,9) .. (183,9);
\node[anchor=west] at (190,55) {Cell Classification};
\node[anchor=west] at (190,32) {Complex Classification};
\node[anchor=west] at (190,9) {Cell Prediction};
\end{tikzpicture}\endgroup}
\caption{\emph{Three learning tasks on topological domains:}
(1) \emph{Cell classification} predicts targets for existing cells, as in mesh segmentation;
(2) \emph{Complex classification} predicts targets for entire complexes, as in mesh classification;
and (3) \emph{Cell prediction} scores candidate relations or cells, as in hyperedge prediction.}
\label{fig:TDL-tasks}
\end{figure}
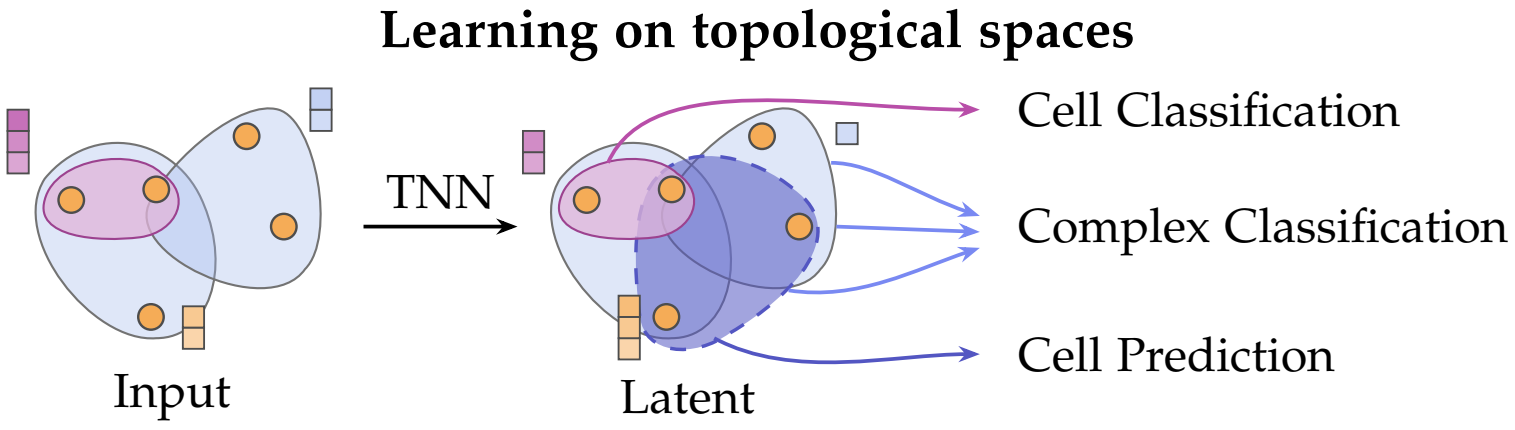

The learning tasks in \ac{tdl} can be broadly classified into three categories, as shown in Figure~\ref{fig:TDL-tasks}: \emph{cell classification}, \emph{complex classification}, and \emph{cell prediction}.
The three categories are as follows:
\begin{enumerate}
\item \textit{Cell classification}: the goal is to predict targets for each cell in a complex.
A \ac{tdl} classifier can perform this task by using the features of the target cell and its topological neighbors.
An example of cell classification is triangular mesh segmentation, in which the task is to predict the class of each face or edge in a given mesh.
\item \textit{Complex classification}: the aim is to predict targets for an entire complex.
To perform this task, we can aggregate information over the complex into a fixed-dimensional representation, for example through pooling, and then apply a classifier to the resulting vector.
An example of complex classification is class prediction for each input mesh.
\item \textit{Cell prediction}: the objective is to predict relations among cells or whether a candidate cell belongs to the complex.
Because a \ac{ccnn} outputs cochains on the cells of its underlying \ac{cc}, candidate cells must either be included in an ambient \ac{cc} or scored by a separate decoder.
Hyperedge prediction is a standard example.
\end{enumerate}

\begin{figure}
\begin{center}
\includegraphics[width = \linewidth]{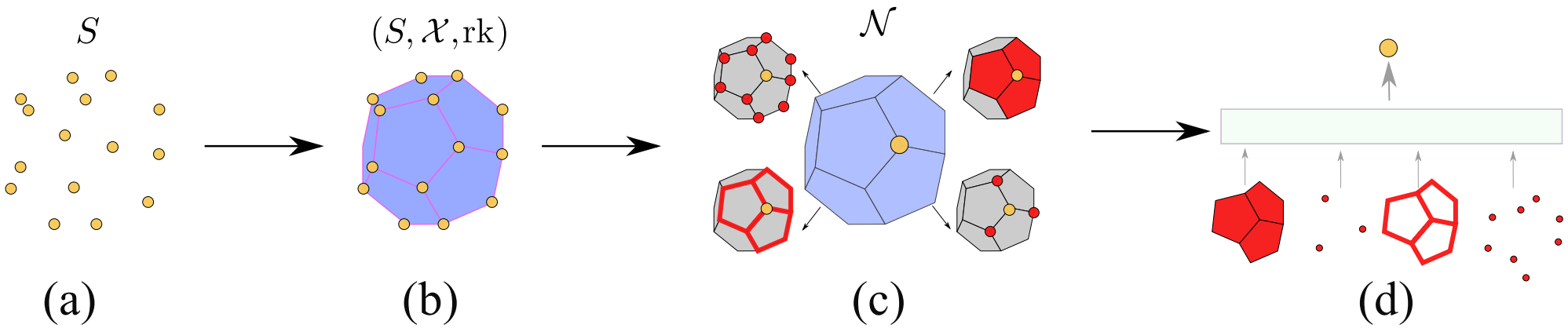}
\end{center}
\caption{\emph{A topological deep learning blueprint.}
(a): A set of abstract entities.
(b): A combinatorial complex $(S, \mathcal{X}, \rk)$ is defined on $S$.
(c): We select a collection of neighborhood functions defined on the \acs*{cc}, encoding the neighborhood structure of every cell $x \in \mathcal{X}$.
(d): We build a neural network on the \acs*{cc} using the neighborhood functions selected in (c).
The neural network exploits the neighborhood functions selected in (c) to update the data supported on each of the cells $x\in \CCX$.}
\label{fig:TDL}
\end{figure}

In Chapter~\ref{chap:applications}, we discuss successful examples of \acp{ccnn} from the literature spanning the three task categories above.
Figure~\ref{fig:TDL} outlines our general setup for \ac{tdl}.
\acp{ccnn} provide a template that encompasses many convolutional and attention-based architectures.
A result established for the abstract \ac{ccnn} class applies to each architecture satisfying the assumptions of that result.
Section~\ref{subsec:building_ccnns} describes how parameterized \ac{tdl} models are assembled.

Using the product cochain spaces and operators introduced in Definition~\ref{def:product_cochain}, we can now define the abstract \ac{ccnn} model class.

\begin{definition}[Combinatorial complex neural network]
\label{def:ccnn}
\label{hoans_definition}
Let $\mathbf{d}_{in}$ and $\mathbf{d}_{out}$ be tuples of feature dimensions corresponding to rank tuples $\mathbf{k}_{in}$ and $\mathbf{k}_{out}$.

A \textbf{\acl{ccnn}} architecture is a parameterized family of product cochain operators $\CCN_{W} = \{ (\CCN_{W})_{\CCX} \}_{\CCX}$ depending on parameters $W$, where $\CCX$ ranges over all \acp{cc}.
For every combinatorial complex $\CCX$, the \ac{ccnn}
\begin{equation}
    (\CCN_{W})_{\CCX} \colon \mathcal{C}^{\mathbf{k}_{in}}(\CCX, \mathbb{R}^{\mathbf{d}_{in}}) \to \mathcal{C}^{\mathbf{k}_{out}}(\CCX, \mathbb{R}^{\mathbf{d}_{out}})
\end{equation}
maps between product cochain spaces, transforming feature dimensions and ranks.
If not stated otherwise, we will assume that \acp{ccnn} are isomorphism-equivariant.
\end{definition}

Intuitively, a \ac{ccnn} takes a tuple of cochains $(\mathbf{H}_{i_1},\ldots, \mathbf{H}_{i_m})$ as input and returns a tuple of cochains $(\mathbf{K}_{j_1},\ldots, \mathbf{K}_{j_n})$ as output.
Definition~\ref{hoans_definition} specifies the input-output behavior of a \ac{ccnn} but not its computational realization.
In Section~\ref{subsec:building_ccnns}, we show how neighborhood functions play a central role in the construction of a general \ac{ccnn}.
Chapters~\ref{homp-merge} and~\ref{pooling-hoans} formalize the computational workflow in \acp{ccnn}.

\section{Building CCNNs: tensor diagrams}
\label{subsec:building_ccnns}

Unlike graph neural networks, which typically process vertex or edge signals, higher-order networks may process cochains supported on cells of several ranks.
Constructing a \ac{ccnn} can therefore require coordinating a non-trivial number of interacting neural-network components.
To describe these interactions and the flow of signals through the network, we introduce tensor diagrams, a diagrammatic notation for computational models supported on topological domains.

\begin{definition}[Tensor diagrams]
    \label{def:tensor_diagram}
A \textbf{tensor diagram} is a finite labeled directed acyclic graph in which:
    \begin{enumerate}
\item (Cochain spaces) Each node $v$ is labeled by a feature dimension $d_v$ and a cell rank $k_v$, representing cochain spaces $\mathcal{C}^{k_v}(-, \mathbb{R}^{d_v})$.
\item (Merge nodes) Each node $v$ with $m>1$ incoming edges is further labeled by a permutation-invariant aggregation function $\Gamma_v\colon \mathbb{R}^{m}\rightarrow \mathbb{R}$, such as \texttt{max} or \texttt{sum}, that combines the incoming signals for each feature.
\item (Cochain operators) Each directed edge $e$ is labeled by a cochain operator $\Phi_e(W)$, possibly parameterized by weights, matching the feature dimensions and ranks of the source and target nodes.
    \end{enumerate}
\end{definition}

\begin{remark}[Simplified tensor diagrams]
\label{rem:simplified_tensor_diagram}
When only the structural information flow is relevant, we use a simplified tensor diagram in which nodes are labeled only by cell rank and edges by the non-cell-wise (structural) cochain operators.
Given a tensor diagram, we obtain this simplified representation by merging cell-wise cochain-operator edges into adjacent non-cell-wise edges whenever this does not remove a source node.
Feature dimensions and aggregation functions are omitted.
Thus, a simplified tensor diagram records the structural flow of cochains but does not determine the full \ac{ccnn} computation.
\end{remark}

\begin{remark}
A \textbf{tensor diagram} represents a \ac{ccnn} via a directed graph.
Signals on a tensor diagram flow from the \textbf{source nodes}, namely the nodes with no incoming edges, to the \textbf{target nodes}, namely the nodes with no outgoing edges.
The source and target nodes correspond to the domain and codomain of the \ac{ccnn}.
\end{remark}

\begin{figure}
\begin{center}
\includegraphics[width=\linewidth]{\rootdir/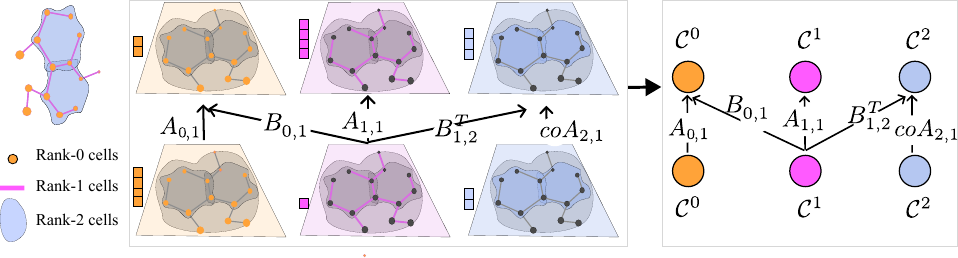}
\end{center}
\caption{A simplified tensor diagram is a diagrammatic representation of a \acs*{ccnn}
that captures the flow of signals through the \acs*{ccnn}.}
\label{fig:TD}
\end{figure}

Figure~\ref{fig:TD} shows a \ac{cc} of dimension two on the left, a \ac{ccnn} acting on $\mathcal C^0\times\mathcal C^1\times\mathcal C^2$ in the middle, and its simplified tensor diagram on the right.
The diagram's edges are labeled by the cochain operators $A_{0,1}$, $B_{0,1}$, $A_{1,1}$, $B_{1,2}^{T}$, and $coA_{2,1}$, and therefore specify how cochains flow through the \ac{ccnn}.

When a tensor diagram $\mathbf{G}$ is used to represent a \ac{ccnn}, we use the notation $\CCN_{\mathbf{G}}$ for its corresponding \ac{ccnn}.
As a simple example, any of the cochain operators induced by the neighborhood matrices introduced in Section~\ref{sec:neighborhood_structure} can label an edge.
The choice of cochain operators depends on the learning task and the desired architecture.

\begin{figure}
\begin{center}
\includegraphics[width=\linewidth]{\rootdir/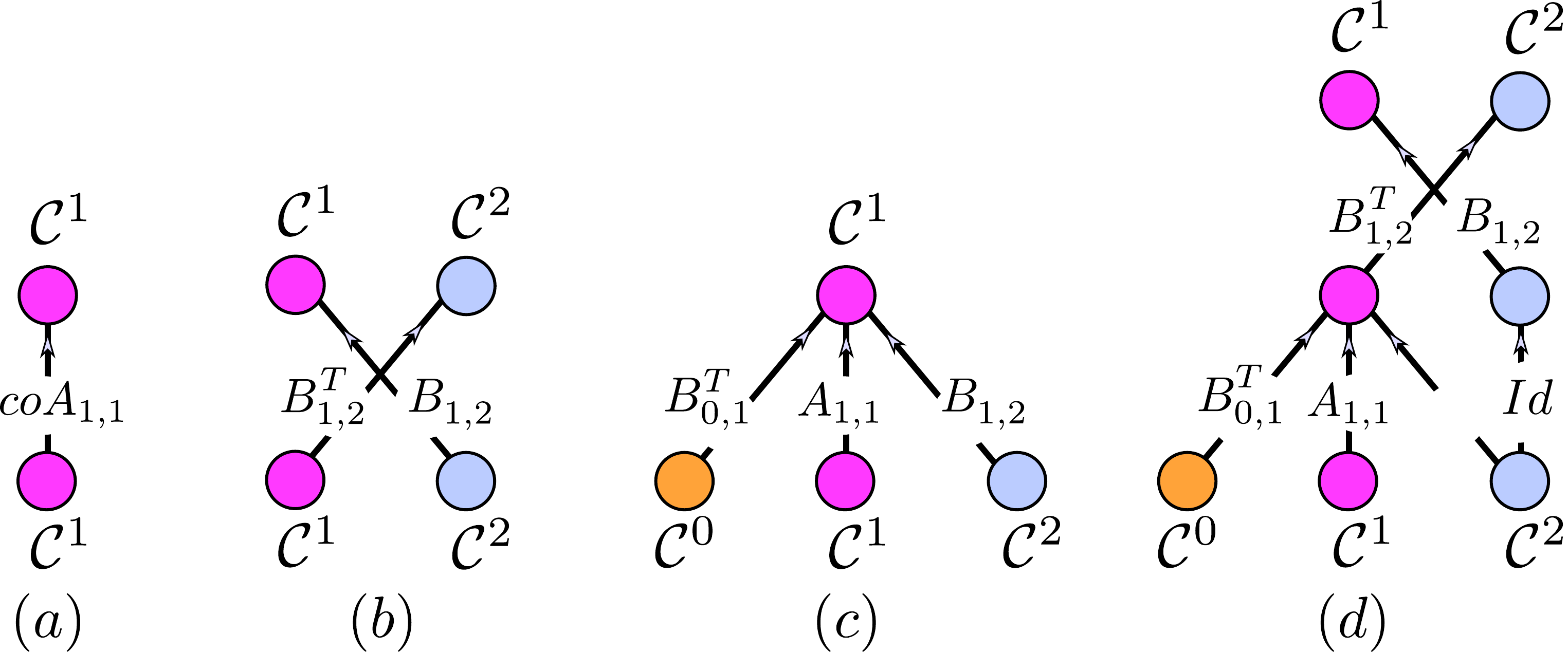}
\end{center}
\captionsetup{justification=raggedright}
\caption{\emph{Examples of simplified tensor diagrams.}
(a): Tensor diagram of a $\CCN_{coA_{1,1}}\colon \mathcal{C}^1 \to \mathcal{C}^1$.
(b): A tensor diagram with two cochain-operator edges, labeled $B_{1,2}^{T}\colon\mathcal{C}^{1}\to\mathcal{C}^{2}$ and $B_{1,2}\colon\mathcal{C}^{2}\to\mathcal{C}^{1}$.
(c): A merge node that merges three cochains.
(d): A tensor diagram obtained by extending (c) with an identity edge $Id\colon\mathcal{C}^2\to\mathcal{C}^2$ and vertically concatenating the result with (b).
The edge label $Id$ denotes the identity operator and is kept for better legibility.}
\label{fig:tensor}
\end{figure}

Figure~\ref{fig:tensor} visualizes additional examples of tensor diagrams.
The \textit{height} of a tensor diagram is the number of edges on a longest path from a source node to a target node.
For instance, the heights of the tensor diagrams in Figures~\ref{fig:tensor}(a) and~\ref{fig:tensor}(d) are one and two, respectively.
The vertical concatenation of two tensor diagrams represents the composition of their corresponding \acp{ccnn}.
This composition is defined when each target node of the first diagram is identified with a source node of the second having the same cell rank and feature dimension.
For example, after extending Figure~\ref{fig:tensor}(c) with an identity edge $Id\colon \mathcal{C}^2 \to \mathcal{C}^2$ so that its target nodes match the source nodes of Figure~\ref{fig:tensor}(b), vertical concatenation yields the tensor diagram in Figure~\ref{fig:tensor}(d).
We will now introduce some additional motifs that are useful for constructing and describing tensor diagrams and \acp{ccnn}.

\begin{definition}[Merge node]
\label{exact_definition_merge_node}
Let $\mathbb{T}$ be a tensor diagram.
A merge node in $\mathbb{T}$ is a node with more than one incoming edge.
Given a merge node $v$ with incoming edges labeled by cochain operators $G_1,\ldots,G_m$ and an aggregation function $\Gamma$, we define the function $\mathcal{M}_v$ computed by $v$ on a specific \ac{cc} $\CCX$ as
\begin{equation}
\label{sum}
\mathcal{M}_v(\mathbf{H}_{i_1},\ldots, \mathbf{H}_{i_m}) = \Gamma\left(G_1(\mathbf{H}_{i_1}),\ldots,G_m(\mathbf{H}_{i_m})\right),
\end{equation}
where $\mathbf{H}_{i_1},\ldots, \mathbf{H}_{i_m}$ are the cochains corresponding to the predecessor nodes of $v$, and $\Gamma$ is applied cell-wise and feature-wise.
\end{definition}
Figure~\ref{fig:tensor}(c) shows a merge node example.

\section{Cochain push-forward operators}
\label{closer_look}
\label{sec:push_forward}
We introduce cochain push-forwards, which provide a basic operator for constructing \acp{ccnn} in practice.
A cochain push-forward sends features from source $k$-cells to target $l$-cells.
At each target cell $x$, it collects the features of the neighboring source cells $y$, transforms each feature using $\alpha_W$, scales it by $S_{\CCX;x,y}$, and combines the resulting contributions feature-wise using the permutation-invariant aggregation $\bigoplus$.
Thus, $\mathcal{N}$ determines which cells can communicate, $S$ weights their contributions, $\alpha_W$ determines how source features are transformed, and $\bigoplus$ determines how the incoming contributions are combined.
\begin{definition}[Cochain push-forward]
\label{pushing_exact_definition}
\label{def:push_forward}
Given feature dimensions $d_\text{in}$ and $d_\text{out}$, input and output cell ranks $k$ and $l$, a $(k,l)$-shift operator $S$ associated with a class of neighborhood functions $\mathcal{N}$, a family of differentiable functions $\alpha_W\colon \mathbb{R}^{d_\text{in}} \to \mathbb{R}^{d_\text{out}}$ indexed by $W\in\mathcal{W}$, and permutation-invariant aggregation functions $\bigoplus_i\colon \mathbb{R}^i\to \mathbb{R}$ for all $i\in\mathbb{Z}_{\geq 0}$, we define a \textbf{cochain push-forward} with weights $W$ as the cochain operator $\mathcal{F}_{S,\oplus,\alpha_W}$, defined on any \ac{cc} $\CCX$ as the function:
\begin{align}
&\mathcal{F}^{k,l}_{S,\oplus,\alpha_W} \colon \mathcal{C}^k(\CCX, \mathbb{R}^{d_\text{in}}) \to \mathcal{C}^l(\CCX, \mathbb{R}^{d_\text{out}})\\
&\mathcal{F}^{k,l}_{S,\oplus,\alpha_W} \colon \mathbf{H} \mapsto \mathbf{K}, \text{ where for each } x\in \CCX^l, \mathbf{K}_{x,:} = \bigoplus_{y\in \mathcal{N}_\CCX(x)} S_{\CCX;x,y}\alpha_W(\mathbf{H}_{y,:}) \label{functional}
\end{align}
where aggregation is applied entry-wise.
If $\alpha$ does not depend on weights, we set $\mathcal{W}=\{\emptyset\}$ and $\alpha_W = \alpha$ and call $\mathcal{F}_{S,\oplus,\alpha}$ a \textbf{non-trainable cochain push-forward}.

\end{definition}

When $S$ is the shift operator given by the neighborhood matrices of $\mathcal{N}$, we abbreviate $\mathcal{F}^{k,l}_{S,\oplus,\alpha_W}$ as $\mathcal{F}^{k,l}_{\mathcal{N},\oplus,\alpha_W}$.

\begin{figure}
\begin{center}
\includegraphics[width=\linewidth]{\rootdir/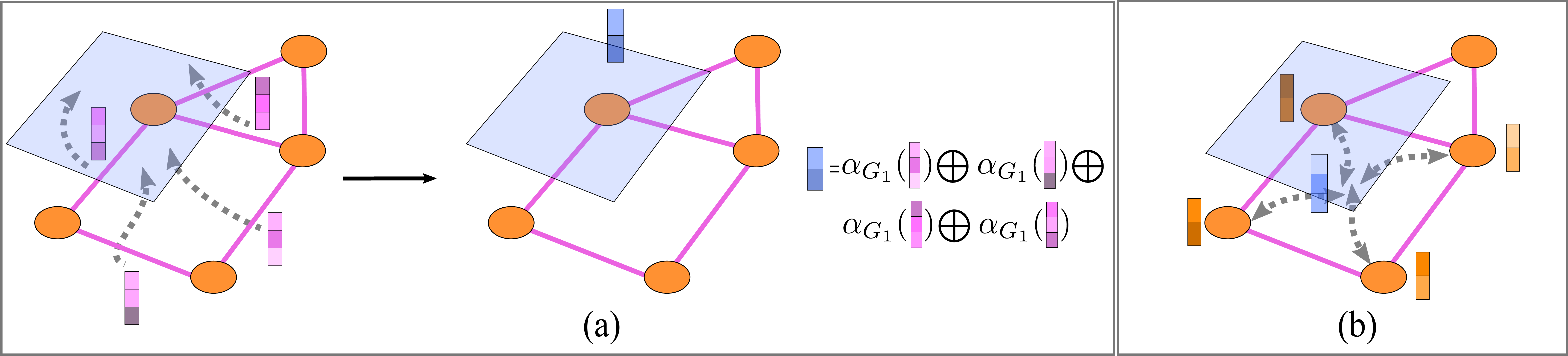}
\end{center}
\caption{\emph{Examples of push-forward operators.}
 (a): Let $\mathcal{N}_1$ be a class of neighborhood functions assigning $1$-cells as the neighborhood of $2$-cells. A push-forward $\mathcal{F}^{1,2}_{\mathcal{N}_1,\oplus_1,\alpha_1}$ induced by $\mathcal{N}_1$ takes as input a 1-cochain $\mathbf{H}_{1}$ defined on the edges of the underlying \acs*{cc} $\mathcal{X}$ and pushes forward this cochain to a 2-cochain $\mathbf{K}_2$ defined on $\mathcal{X}^2$. The cochain $\mathbf{K}_2$ is formed by aggregating the information in $\mathbf{H}_1$ using the neighborhood function $\mathcal{N}_1$.
 In this case, the neighbors of the rank-$2$ (blue) cell with respect to $\mathcal{N}_1$ are the four (pink) edges on its boundary.
 (b): Similarly, a class of neighborhood functions $\mathcal{N}_2$ assigning $0$-cells to $2$-cells induces a push-forward map $\mathcal{F}_{\mathcal{N}_2,\oplus_2,\alpha_2}\colon \mathcal{C}^0\to \mathcal{C}^2$ that sends a 0-cochain $\mathbf{H}_0$ to a 2-cochain $\mathbf{K}_2$.
 The cochain $\mathbf{K}_2$ is defined
 by aggregating the information in $\mathbf{H}_0$
 using the neighborhood function $\mathcal{N}_2$.
 }
\label{fig:push_forward}
\end{figure}

Common choices for the feature-wise aggregation $\bigoplus$ are \texttt{sum}, \texttt{mean}, and \texttt{max}, possibly followed by a scalar activation function.
Summation has the natural empty-neighborhood value $0$. Mean and max aggregation require either nonempty neighborhoods or an explicitly specified value for an empty neighborhood.
For summation, applying $\alpha_W$ row-wise to $\mathbf{H}$ gives
\[
\mathcal{F}^{k,l}_{S,\oplus,\alpha_W}(\mathbf{H})
=
S_\CCX\alpha_W(\mathbf{H}).
\]
If summation is followed by a scalar activation function $\beta\colon\R\to\R$, applied entry-wise, this becomes $\beta\bigl(S_\CCX\alpha_W(\mathbf{H})\bigr)$. In the basic cochain push-forward, we keep $\bigoplus$ independent of the weights $W$.
Figure~\ref{fig:push_forward} visualizes two examples of push-forward operators.
Example~\ref{non-trainable-pushforward} provides a push-forward function induced by an incidence matrix.
The push-forward in Example~\ref{non-trainable-pushforward} has no trainable parameters.
In Section~\ref{sec:CCCNN}, we give examples of parameterized push-forward operations whose parameters can be learned.

\begin{figure}
\begin{center}
\includegraphics[width=\linewidth]{\rootdir/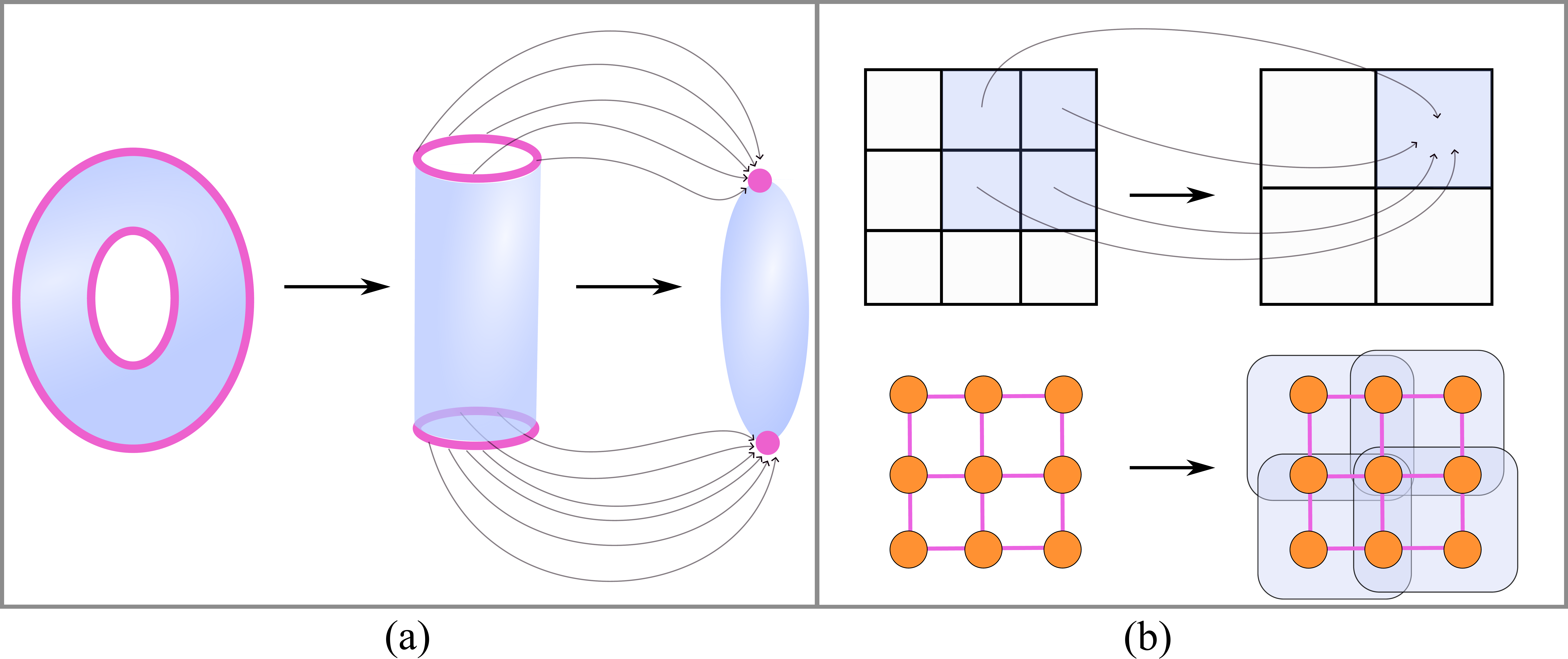}
\end{center}
\caption{\emph{Left:} an annulus with boundary given by two circles (in magenta) is topologically equivalent to a hollow cylinder (in blue) with two boundary circles (in magenta). The map $F$ collapses the two boundary circles (possibly representing two $1$-cells) to the two $0$-cells (in magenta) at the north and south poles of a sphere (in magenta) in the third picture.
The push-forward operation induced by $F$ now separately aggregates the information of the two $1$-cells to obtain two signals on the $0$-cells. The right panel illustrates the corresponding discrete fiber-aggregation construction.}
\label{fig:cts-pushforward}
\end{figure}

\begin{example}
\label{non-trainable-pushforward}
Consider a \ac{cc} $\mathcal{X}$ of dimension 2.
Let $\mathcal{N}_{\nearrow,2}$ be the $2$-up incidence neighborhood function.
The function
\[
\mathcal{F}^{2,0}_{B_{0,2},+,\Id}
\colon \mathcal{C}^2(\mathcal{X})\to \mathcal{C}^0(\mathcal{X}),
\qquad
\mathcal{F}^{2,0}_{B_{0,2},+,\Id}(\mathbf{H}_2)
=
B_{0,2}\mathbf{H}_2,
\]
is a push-forward induced by $\mathcal{N}_{\nearrow,2}$.
\end{example}
\begin{remark}[Motivation for push-forwards via fiber aggregation]
In this remark, we provide an analogy from fiber aggregation to motivate the definition of cochain push-forwards.
Let $X$ and $Y$ be topological spaces and let $F\colon X \to Y $ be a continuous function.
In the following, we can keep three special cases for this in mind to improve our intuition:
\begin{enumerate}
\item $X$ and $Y$ are the same topological space and $F$ is the identity function.
\item $X$ is a subspace of $Y$ and $F$ is the inclusion map.
\item $F$ is a quotient map, for example the quotient map from an annulus to a sphere depicted in Figure~\ref{fig:cts-pushforward}, which
  collapses its two boundary circles to two distinct points.
\end{enumerate}
Let $f\colon X\to\R^d$ model some data or signal defined on $X$.
Consider the problem of utilizing the function $F$ to \enquote{push forward} the signal $f$ defined on $X$ to a signal $F_{*}(f)$ defined on $Y$.
This is a harder problem than the pull-back operation, which is well-known in topology and is defined by $F^*(g) = g \circ F$ for a function $g\colon Y\to\R^d$.
To this end let $y \in Y$ be a point of $Y$.
If $y$ had a single pre-image $x$ under $F$, we could simply define $F_{*}(f)(y) = f(x)$.
However, in general, $y$ might have multiple pre-images under $F$, or even no pre-image at all.
Hence, for some permutation-invariant aggregation function $\bigoplus$ which works on any number of inputs, including $0$ inputs, we can define the push-forward of $f$ at $y$ as follows:
\begin{equation}
    F_{*}(f)(y) = \bigoplus_{x \in F^{-1}(y)}f(x).
\end{equation}
Depending on the topological spaces $X$ and $Y$, the function $F$ and the signal $f$, the preimage $F^{-1}(y)$ might be uncountable, so we might require $X$ and $Y$ to be equipped with a measure and $\bigoplus$ to be an integral, for example.
\Cref{def:push_forward} can be viewed as a discrete, fiber-aggregation analog of this construction: the spaces are replaced by rank sets of cells, the signal is replaced by a cochain, and the preimage relation is replaced by the chosen neighborhood function.
The left part of Figure~\ref{fig:cts-pushforward} depicts the collapse of two $1$-cells to two $0$-cells via a map $F$, which induces a push-forward operation that aggregates the information of the two $1$-cells to obtain a signal on the $0$-cells in both the continuous and discrete cases.
\end{remark}

\section{Basic tensor operations for the construction of CCNNs}
\label{sec:three}

We use three elementary tensor-diagram operations: applying a cochain operator along an edge, merging several incoming cochains using an aggregation function, and routing a cochain along several outgoing edges at a split node.
\begin{definition} [Split node]
 \label{exact_definition_split_node}
Let $\mathbb{T}$ be a tensor diagram.
A split node in $\mathbb{T}$ is a node with more than one outgoing edge.
\end{definition}

\begin{figure}
\begin{center}
\includegraphics[width=\linewidth]{\rootdir/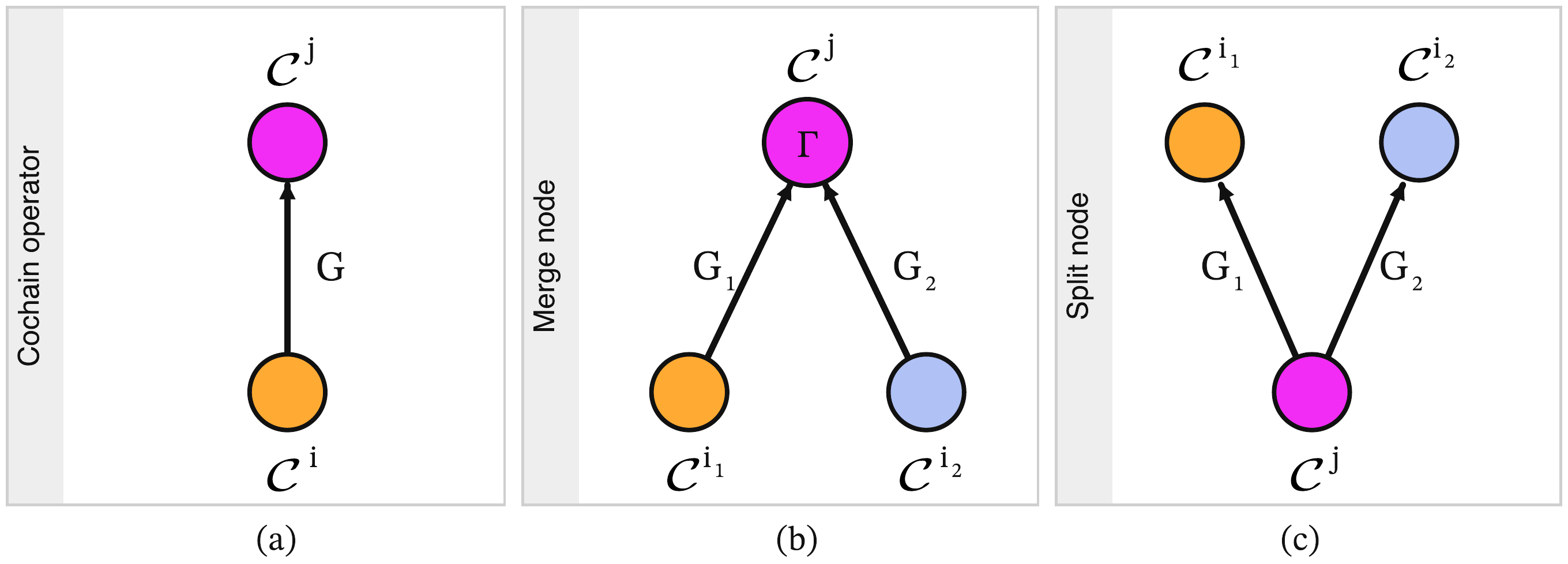}
\end{center}
\caption{\emph{Examples of tensor-diagram motifs.}
(a): An edge labeled by a cochain operator $G\colon\mathcal{C}^i\to\mathcal{C}^j$.
A cochain push-forward is one possible choice of $G$.
(b): A merge node labeled by $\Gamma$, with incoming edges labeled by cochain operators $G_1\colon\mathcal{C}^{i_1}\to\mathcal{C}^j$ and $G_2\colon\mathcal{C}^{i_2}\to\mathcal{C}^j$.
(c): A split node with outgoing edges labeled by cochain operators $G_1\colon\mathcal{C}^{j}\to\mathcal{C}^{i_1}$ and $G_2\colon\mathcal{C}^{j}\to\mathcal{C}^{i_2}$.}
\label{split_merge_pushforward}
\end{figure}

\begin{figure}
\begin{center}
\includegraphics[width=\linewidth]{\rootdir/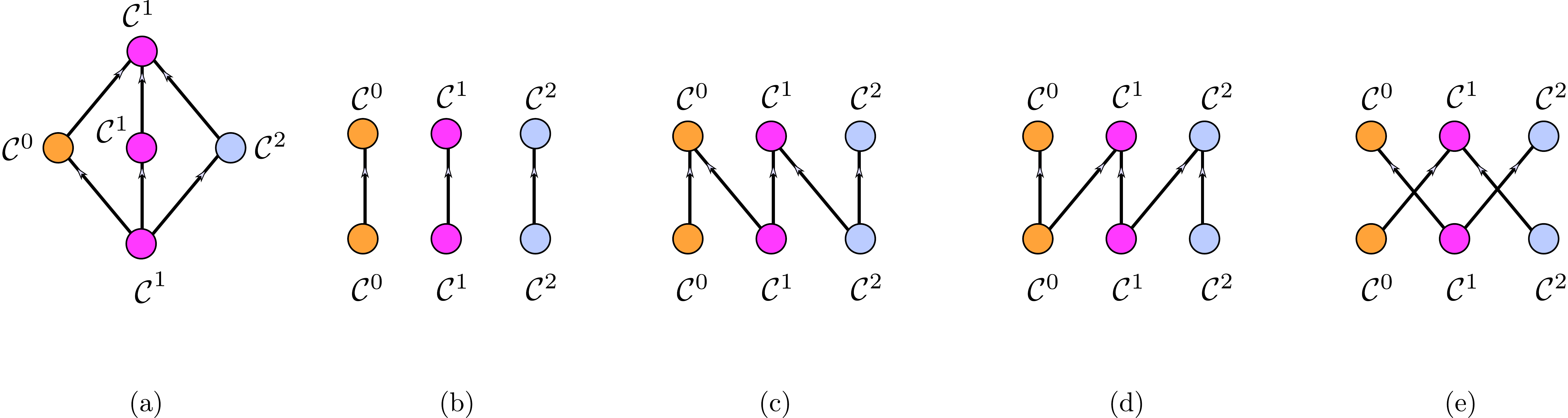}
\end{center}
\caption{\emph{Examples of existing neural networks
that can be represented using the tensor-diagram motifs shown in Figure~\ref{split_merge_pushforward}.} Edge labels are dropped to simplify exposition.
(a): The simplicial complex net (SCoNe), proposed by~\cite{roddenberry2021principled},
can be realized as a composition of a split node that routes an input 1-cochain along three branches producing a $0$-cochain, a $1$-cochain, and a $2$-cochain,
followed by a merge node that merges these cochains into a 1-cochain.
(b): The simplicial neural network, proposed by~\cite{ebli2020simplicial}, can be realized in terms of push-forward operations.
(c)--(e): Examples of cell complex neural networks (CXNs); see~\cite{hajijcell}.
Note that (e) can be realized in terms of a single merge node that merges the $0$- and $2$-cochains into a $1$-cochain, together with a split node that routes the $1$-cochain to $0$- and $2$-cochains.}
\label{prior_work}
\end{figure}

Figure~\ref{split_merge_pushforward} displays three common tensor-diagram motifs: a cochain-operator edge, a merge node, and a split node.
Figure~\ref{prior_work} shows how existing topological neural networks can be represented by simplified tensor diagrams.
For example, the simplicial complex net (SCoNe), a Hodge-decomposition-based neural network introduced in~\cite{roddenberry2021principled}, can be realized in terms of split and merge nodes, as shown in Figure~\ref{prior_work}(a).

\begin{remark}
Tensor diagrams provide a framework for defining a broad class of parameterized topological neural networks on \acp{cc}.
Indeed, it suffices to define the cochain operators, which will usually be given in terms of push-forward operators, and the aggregation functions of the merge nodes in order to fully specify a parameterized class of \acp{ccnn} (recall that split nodes do not require any additional parameters).
In Sections~\ref{sec:CCCNN} and~\ref{sec:hoans}, we build two parameterized classes of \acp{ccnn}: the convolutional and attention classes.
The convolutional class fits directly into the framework of tensor diagrams, while the attention class motivates the generalized tensor diagrams introduced in Section~\ref{sec:hoans} for more general multi-input computations.
In both cases, we define the corresponding parameterized computational components and assemble them using the appropriate tensor-diagram framework.
These frameworks support the construction and comparison of new \ac{ccnn} architectures while retaining the isomorphism-equivariance requirements developed in this chapter.
\end{remark}

\section{Combinatorial complex convolutional networks (CCCNNs)}
\label{sec:CCCNN}

Convolutional layers combine local aggregation with trainable feature transformations and are common components of convolutional neural networks and graph neural networks.
In this section, we introduce a convolutional subclass of CCNNs, called \textit{combinatorial complex convolutional neural networks (CCCNNs)}.

In particular, we specify convolutional subclasses of the previously defined cochain push-forward operators (\cref{def:push_forward}) and merge nodes (\cref{exact_definition_merge_node}): \acs*{cc}-convolutional push-forward operators and \acs*{cc}-convolutional merge nodes.
These two constructions provide reusable components for building convolutional \acp{ccnn}.
In its simplest form, a \acs*{cc}-convolutional push-forward, as conceived in Definition~\ref{def:cc_conv_pushforward}, is a generalization of the convolutional graph neural network introduced in~\cite{kipf2016semi}.

\begin{definition}[\acs*{cc}-convolutional push-forward]
\label{def:cc_conv_pushforward}
Let $S$ be a $(k,l)$-shift operator.
A \acs*{cc}-convolutional push-forward $\mathcal{F}^{\text{conv}}_{S,\beta;W}$ is the cochain push-forward whose aggregation is summation followed by an entrywise scalar activation $\beta\colon\R\to\R$, and whose feature transformation is $\alpha_W(h)=hW$.
On a \ac{cc} $\CCX$, it is the map
\begin{equation}
\label{CC-conv-push-forward}
\mathcal{F}^{\text{conv}}_{S,\beta;W}\colon
\mathcal C^k(\CCX,\mathbb R^{d_{\text{in}}})
\to
\mathcal C^l(\CCX,\mathbb R^{d_{\text{out}}}),
\qquad
\mathbf H_k\mapsto
\beta\!\left(S_{\CCX}\mathbf H_kW\right),
\end{equation}
where $W\in\mathbb{R}^{d_{\text{in}}\times d_{\text{out}}}$ is trainable.
\end{definition}

The \acs*{cc}-convolutional merge node (Definition~\ref{CC-convolutional}) is an easy special case of the merge node defined in Definition~\ref{exact_definition_merge_node}, where the incoming edges are labeled by \acs*{cc}-convolutional push-forwards and the aggregation function is the sum followed by a scalar activation function $\beta\colon \R\to\R$.
Variants of Definition~\ref{CC-convolutional} have appeared in recent works on higher-order networks~\cite{bunch2020simplicial, schaub2020random, schaub2021signal, roddenberry2021principled,hajijcell,roddenberry2021signal,ebli2020simplicial,hajij2021simplicial,calmon2022higher,yang2023convolutional}.

\begin{definition}[\acs*{cc}-convolutional merge node]
\label{CC-convolutional}
Let $\mathbb{T}$ be a tensor diagram.
A \acs*{cc}-convolutional merge node in $\mathbb{T}$ is a merge node where all incoming edges are labeled by \acs*{cc}-convolutional push-forwards and the aggregation function is the sum followed by a scalar activation function $\beta\colon \R\to\R$; that is,
\begin{equation}
    \mathcal{M}_v(\mathbf{H}_{i_1},\ldots,\mathbf{H}_{i_m}) = \beta\left(\sum_{r=1}^m G_r(\mathbf{H}_{i_r})\right),
\end{equation}
where $\mathbf{H}_{i_1},\ldots, \mathbf{H}_{i_m}$ are the cochain vectors corresponding to the source nodes of the incoming edges of $v$ and $G_r$ are \acs*{cc}-convolutional push-forwards of the incoming edges.
\end{definition}
In the common single-activation case, we set the activation functions of the incoming \acs*{cc}-convolutional push-forwards to the identity, so that only the activation $\beta$ after aggregation remains.

In practice, one chooses a neighborhood structure and may normalize its associated shift operator in a task-dependent manner.
The neighborhood choice and normalization are hyperparameters that can be selected by cross-validation.
For various types of normalization in the context of higher-order convolutional operators, we refer the reader to~\cite{kipf2016semi,bunch2020simplicial,schaub2020random}.

Given a tensor diagram $\mathbb{T}$, we denote by $\CCN_{\mathbb{T}}$ the \ac{ccnn} that is defined by $\mathbb{T}$.
When the tensor diagram $\mathbb{T}$ is generated by a sequence $\mathbf{G}= (G_i)_{i=1}^l$ of cochain operators with the connections clear from context, we write $\CCN_{\mathbf{G}}$ for the corresponding \ac{ccnn}.
When the cochain operators that make up the \ac{ccnn} are parameterized by a sequence $\mathbf{W}= (W_i)_{i=1}^k$ of trainable parameters, we denote the \ac{ccnn} (and its tensor diagram representation) by $\CCN_{\mathbf{G};\mathbf{W}}$.

In the following, we will illustrate a simple yet complete example of a convolutional \ac{ccnn} on a toy task.

\begin{example}[Detecting fully marked triangles]
Consider a simplicial complex $\CCX$ made of triangles, and suppose that every edge is either marked or unmarked.
We encode these markings by a scalar $1$-cochain $\mathbf{h}_1$, where an entry is $1$ for a marked edge and $0$ otherwise.
The task is to identify the triangles whose three boundary edges are all marked.

Let $\mathbf{1}_2$ denote the constant $2$-cochain with value $1$ on every triangle.
A one-layer convolutional \ac{ccnn} can assign each triangle a probability by computing
\[
\mathbf{p}_2
=
\operatorname{sigmoid}\left(B_{1,2}^{T}\mathbf{h}_1a+\mathbf{1}_2b\right),
\]
where $a,b\in\R$ are trainable parameters.
For each triangle, $B_{1,2}^{T}\mathbf{h}_1$ simply counts how many of its three boundary edges are marked.
The network therefore learns to place a threshold between two and three marked edges.

This computation is a \acs*{cc}-convolutional merge node: one incoming push-forward sends the edge markings to the triangles using $B_{1,2}^{T}$, while the other sends the constant $2$-cochain along the identity shift and supplies the bias term.
The example illustrates how a convolutional \ac{ccnn} transports data between cell ranks, aggregates it locally, and turns the result into a prediction.
\end{example}

\section{Combinatorial complex attention neural networks (CCANNs)}
\label{sec:hoans}

Many higher-order models use \textit{isotropic aggregation}, meaning that the weights assigned to neighboring cells are determined by the domain structure and do not depend on the current features of the target-source pair.
These weights need not be numerically equal.
Repeated isotropic aggregation can produce diffusive behavior and contribute to oversmoothing~\cite{beaini2021directional}.
In contrast, \textit{attention-based learning}~\cite{choi2017gram} allows deep learning models to assign a probability distribution to neighbors in the local vicinity of elements in the underlying domain, thus highlighting components with the most task-relevant information~\cite{velickovic2017graph}.
Attention-based models can assign smaller weights to irrelevant or noisy inputs, which may improve the signal-to-noise ratio~\cite{boaz2019,mnih2014recurrent}.
Accordingly, attention-based models have achieved remarkable success on traditional machine learning tasks on graphs, including node classification and link prediction~\cite{li2021learning}, node ranking~\cite{sun2009rankclus}, and attention-based embeddings~\cite{choi2017gram,lee2018graph}.
Balancing the added expressiveness of attention-based models with the computational cost of computing attention scores is a key challenge in the design of attention-based models.

In this section, we introduce \textbf{attention-based \acp{ccnn}}.
We first define generalized tensor diagrams, which extend ordinary tensor diagrams to multi-input computations, and then use them to represent attention-based \acp{ccnn}.

\begin{definition}[Generalized tensor diagrams]
\label{def:generalised_tensor_diagram}
A \textbf{generalized tensor diagram} is a finite labeled directed acyclic graph in which:
\begin{enumerate}
\item (Cochain spaces) Each node $v$ is labeled by a feature dimension $d_v$ and a cell rank $k_v$, representing cochain spaces $\mathcal{C}^{k_v}(-, \mathbb{R}^{d_v})$.
\item (Computational nodes) Each node $v$ with $m\ge 1$ incoming edges from nodes of cell ranks $k_1,\dots,k_m$ and feature dimensions $d_1,\dots,d_m$ is a computational node labeled with a product cochain operator $\Psi_v(W)$, possibly parameterized by weights $W$, that computes, for every \ac{cc} $\CCX$, a function
    \[
    \Psi_v(W) \colon \mathcal{C}^{k_1}(\CCX, \mathbb{R}^{d_1}) \times \dots \times \mathcal{C}^{k_m}(\CCX, \mathbb{R}^{d_m}) \to \mathcal{C}^{k_v}(\CCX, \mathbb{R}^{d_v}).
    \]
The incoming edges of each computational node are assigned input positions $1,\ldots,m$, which determine the ordering of the arguments of $\Psi_v(W)$.
\end{enumerate}
\end{definition}
\begin{remark}[Tensor diagrams are a special case of generalized tensor diagrams]
In a generalized tensor diagram, the computations attached to incoming edges are combined at their target node.
This permits a node to process signals of different feature dimensions and cell ranks directly.

When for all \acp{cc} $\CCX$ and weights $W$, the function $\Psi_v$ can be written as an aggregation function $\Gamma$ applied to the outputs of cochain operators $G_1,\ldots,G_m$ with $G_i(W)\colon \mathcal{C}^{k_i}(\CCX, \mathbb{R}^{d_i}) \to \mathcal{C}^{k_v}(\CCX, \mathbb{R}^{d_v})$ as in Equation~\ref{sum}, i.e.
\[
\Psi_v(W)(\mathbf{H}_{i_1},\ldots,\mathbf{H}_{i_m}) = \Gamma \left(G_1(W)(\mathbf{H}_{i_1}),\ldots,G_m(W)(\mathbf{H}_{i_m})\right),
\]
then the computational node $v$ can be equivalently represented as a merge node with incoming edges labeled by cochain operators $G_1(W),\ldots,G_m(W)$ and aggregation function $\Gamma$ for $m>1$, or a simple node with incoming edge $G_1(W)$ for $m=1$.
If this is the case for all computational nodes in a generalized tensor diagram, then the generalized tensor diagram can be equivalently represented as a tensor diagram.

On the other hand, every tensor diagram can be equivalently represented as a generalized tensor diagram by labeling each node with the product cochain operator that is defined by the aggregation function and the cochain operators of the incoming edges, as in Equation~\ref{sum}.
\end{remark}

\begin{definition}[Higher-order attention mechanism]
\label{def:attention_mechanism}
Given cell ranks $k_\text{t}$ and $k_\text{s}$ ($\text{t}$ and $\text{s}$ for target and source, respectively), and feature dimensions $d_\text{t}$ and $d_\text{s}$, a \textbf{higher-order cross-attention mechanism} is a function $\att$ that, for every \ac{cc} $\mathcal{X}$ and weights $W$, takes as input a pair of cochains $\mathbf{H}_\text{t}\in \mathcal{C}^{k_\text{t}}(\mathcal{X}, \mathbb{R}^{d_\text{t}})$ and $\mathbf{H}_\text{s}\in \mathcal{C}^{k_\text{s}}(\mathcal{X}, \mathbb{R}^{d_\text{s}})$ and outputs a matrix $\att_{\mathcal{X},W}(\mathbf{H}_\text{t},\mathbf{H}_\text{s})\in \mathbb{R}_{\geq 0}^{|\mathcal{X}^{k_\text{t}}|\times |\mathcal{X}^{k_\text{s}}|}$ of attention scores whose nonzero rows sum to $1$.

For $k_\text{t}=k_\text{s}$ and $d_\text{t}=d_\text{s}$, we call $\att_{\mathcal{X},W}(\mathbf{H})\coloneqq \att_{\mathcal{X},W}(\mathbf{H},\mathbf{H})$ a \textbf{higher-order self-attention mechanism}.
We call the entry $(x,y)$ of the attention matrix the attention score of source cell $y$ with respect to target cell $x$.
\end{definition}
Unless stated otherwise, higher-order attention mechanisms are assumed to be isomorphism-equivariant.
Explicitly, for every \acs*{cc}-isomorphism $f\colon\mathcal X_1\to\mathcal X_2$, cochains $\mathbf H_\text{t}$ and $\mathbf H_\text{s}$ on $\mathcal X_2$, target cell $x\in\mathcal X_1^{k_\text{t}}$, and source cell $y\in\mathcal X_1^{k_\text{s}}$, we require
\[
\att_{\mathcal X_1,W}
\bigl(f^*\mathbf H_\text{t},f^*\mathbf H_\text{s}\bigr)_{x,y}
=
\att_{\mathcal X_2,W}
\bigl(\mathbf H_\text{t},\mathbf H_\text{s}\bigr)_{f(x),f(y)}.
\]
We say that a higher-order attention mechanism is \textbf{induced} by a class of neighborhood functions $\mathcal{N}$, its associated neighborhood matrices $N$, or an associated shift operator $S$, if for every \ac{cc} $\CCX$ and weights $W$, the attention score of cell $y$ with respect to cell $x$ is zero whenever $y$ is not a neighbor of $x$ with respect to $\mathcal{N}$.
Each nonzero row of an attention mechanism induced by $\mathcal{N}$ defines a probability distribution on the neighbors of the corresponding target cell.
Attention-based learning typically aims to learn the function $\att$, that is, to determine its weights $W$.

In most cases, the attention mechanism will be induced by a neighborhood function $\mathcal{N}$ like an incidence or a (co)adjacency function, as introduced in Section~\ref{sec:neighborhood_structure}.

A cross-attention block requires a target cochain and a source cochain, whereas a self-attention block uses one cochain in both roles.
We first define these two blocks and then give additive and multiplicative attention mechanisms that can be used within them.

\begin{definition}[\acs*{cc}-self-attention block]
    \label{def:hoan_sym}
Given a cell rank $k$, data dimensions $d_\text{in}$ and $d_\text{out}$, an activation function $\beta\colon \mathbb{R}\to \mathbb{R}$, a shift operator $S$ of rank $(k,k)$, and a higher-order self-attention mechanism $\att$ induced by the neighborhood class associated with $S$, a \textbf{\acs*{cc}-self-attention block} induced by $S$ is a cochain operator parameterized by a set of weights $W$, which includes a value transformation matrix $W_V \in \mathbb{R}^{d_\text{in}\times d_\text{out}}$.
For every \ac{cc} $\mathcal{X}$, it computes
\[
    \begin{aligned}
    \mathcal{F}^{\text{att}}_{S,\beta,W}\colon \mathcal{C}^{k}(\mathcal{X}, \mathbb{R}^{d_\text{in}}) &\to \mathcal{C}^{k}(\mathcal{X},\mathbb{R}^{d_\text{out}}), \\
    \mathbf{H} &\mapsto \beta\left(\left[S_{\mathcal X} \odot \att_{\mathcal{X},W}(\mathbf{H})\right] \mathbf{H} W_V\right).
    \end{aligned}
\]
Here, $\odot$ is the Hadamard product.
\end{definition}

\begin{definition}[\acs*{cc}-cross-attention block]
    \label{def:hoan_cross}
Given cell ranks $k_1$ (target) and $k_2$ (source), data dimensions $d_{\text{in},1}, d_{\text{in},2}$ and $d_{\text{out}}$, an activation function $\beta\colon \mathbb{R}\to \mathbb{R}$, a shift operator $S$ of rank $(k_2,k_1)$, and a higher-order cross-attention mechanism $\att$ induced by the neighborhood class associated with $S$, a \textbf{\acs*{cc}-cross-attention block} induced by $S$ is a product cochain operator parameterized by a set of weights $W$, which includes a value transformation matrix $W_V \in \mathbb{R}^{d_{\text{in},2}\times d_{\text{out}}}$.
For every \ac{cc} $\mathcal{X}$, it computes
\[
    \begin{aligned}
    \mathcal{F}^{\text{att}}_{S,\beta,W}\colon {}& \mathcal{C}^{k_1}(\mathcal{X}, \mathbb{R}^{d_{\text{in},1}}) \times \mathcal{C}^{k_2}(\mathcal{X}, \mathbb{R}^{d_{\text{in},2}}) \\
    &\to \mathcal{C}^{k_1}(\mathcal{X}, \mathbb{R}^{d_{\text{out}}}), \\
    (\mathbf{H}_1,\mathbf{H}_2) &\mapsto \beta\left(\left[S_{\mathcal X} \odot \att_{\mathcal{X},W}(\mathbf{H}_1,\mathbf{H}_2)\right] \mathbf{H}_2 W_V\right).
    \end{aligned}
\]
Here, $\odot$ is the Hadamard product.
\end{definition}

\begin{figure}
\begin{center}
\includegraphics[width=\linewidth]{\rootdir/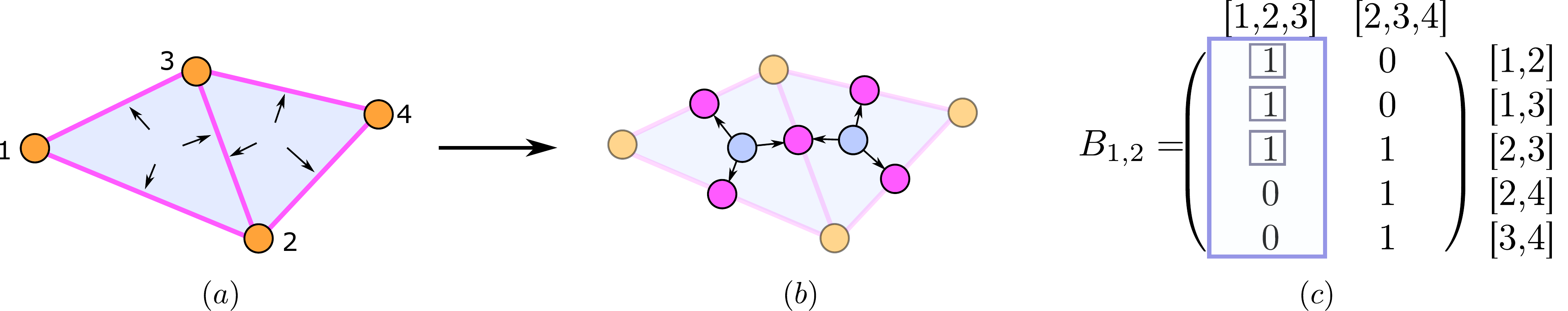}
\end{center}
\caption{\emph{Illustration of the notion of \acs*{cc}-cross-attention for cells of unequal ranks.}
(a): A \acs*{cc}. Each $2$-cell (blue face) of the \acs*{cc} attends to its incident $1$-cells (pink edges).
(b): The attention weights reside on a graph constructed from the cells and their incidence relations.
(c): Incidence matrix $B_{1,2}$ of the \acs*{cc} given in (a). The nonzero entries in the column indexed by the $2$-cell $[1,2,3]$, equivalently in the row indexed by $[1,2,3]$ of $B_{1,2}^T$, identify the incident $1$-cells that form the source neighborhood of $[1,2,3]$.}
\label{fig:B12}
\end{figure}

The incidence matrices of Definition~\ref{def:inc_mat} can be employed as the shift operators in Definition~\ref{def:hoan_cross}.
In Figure~\ref{fig:B12}, we illustrate the notion of \acs*{cc}-attention for incidence neighborhood matrices.
Figure~\ref{fig:B12}(c) shows the non-square incidence matrix $B_{1,2}$ associated with the \ac{cc} displayed in Figure~\ref{fig:B12}(a).
The attention can now learn two incidence matrix masks: $\att_{s\to t}$ for messages from source $1$-cells to target $2$-cells, with the same shape as $B_{1,2}^T$, and $\att_{t\to s}$ for the reverse direction, with the same shape as $B_{1,2}$.
Each row in $\att_{s\to t}$ represents a probability distribution that defines the attention of a target $2$-cell to its incident source $1$-cells.
Similarly, each row in $\att_{t\to s}$ represents the attention of a target $1$-cell to its incident source $2$-cells.

After the definition of general attention mechanisms, we will now introduce two specific attention mechanisms that are widely used in practice starting with the additive attention mechanism~\cite{velickovic2017graph}.
The reader more interested in practical applications is invited to first consult the two examples of attention-based \acp{ccnn} in \cref{ex:additive_attention_soft_selection,ex:multiplicative_attention_boundary_lookup} before skimming the more general and technical details of the attention mechanisms.
\begin{definition}[Additive higher-order attention mechanism]
\label{def:additive_attention}
Given cell ranks $k_1$ (target) and $k_2$ (source), data dimensions $d_{\text{in},1}$, $d_{\text{in},2}$, and $d_\text{out}$, an activation function $\beta\colon\mathbb{R}\to\mathbb{R}$, and a class of neighborhood functions $\mathcal{N}$ mapping cells of rank $k_1$ to subsets of cells of rank $k_2$, we define an \textbf{additive higher-order cross-attention mechanism} $\att$ as follows:

For every \ac{cc} $\mathcal{X}$ and weights $W = (W_V, W_1, a_1, W_2, a_2)$ where $W_V \in \mathbb{R}^{d_{\text{in},2}\times d_\text{out}}$, $W_1 \in \mathbb{R}^{d_{\text{in},1}\times d_\text{out}}$, $W_2 \in \mathbb{R}^{d_{\text{in},2}\times d_\text{out}}$, and $a_1, a_2 \in \mathbb{R}^{d_\text{out}}$, consider a target cell $i\in \mathcal{X}^{k_1}$.
If $\mathcal N_{\mathcal X}(i)=\emptyset$, we set the entire $i$-th row of the attention matrix to zero.
Otherwise, for $j\in\mathcal N_{\mathcal X}(i)\subseteq \CCX^{k_2}$, we define
\begin{equation}
\att_{\mathcal{X},W}(\mathbf{H}_1,\mathbf{H}_2)_{i,j} =
\frac{\exp(e_{i,j})}{ \sum_{l\in \mathcal{N}_{\mathcal{X}}(i)} \exp(e_{i,l}) }.
\end{equation}
\begin{equation}
e_{i,j} \coloneqq \beta\left(\mathbf{H}_{1,i} W_1 a_1 + \mathbf{H}_{2,j} W_2 a_2 \right)
\end{equation}
where $\mathbf{H}_{1,i}$ and $\mathbf{H}_{2,j}$ denote the $i$-th and $j$-th row vectors of $\mathbf{H}_1$ and $\mathbf{H}_2$, respectively.
For $j\notin \mathcal{N}_\CCX(i)$, we set $\att_{\mathcal{X},W}(\mathbf{H}_1,\mathbf{H}_2)_{i,j}=0$.

For $k_1=k_2=k$ and $d_{\text{in},1}=d_{\text{in},2}=d_\text{in}$, an \textbf{additive higher-order self-attention mechanism} is defined by setting $\mathbf{H}_1=\mathbf{H}_2=\mathbf{H}$ and sharing the feature transformation $W_1=W_2$, yielding $\att_{\mathcal{X},W}(\mathbf{H}) \coloneqq \att_{\mathcal{X},W}(\mathbf{H},\mathbf{H})$.
If not explicitly specified otherwise, we set $W_V=W_2$.
\end{definition}
The above definition of additive higher-order attention is a straightforward generalization of the additive graph attention mechanism used in graph attention networks~\cite{velickovic2017graph}.
These networks apply the attention mechanism of \cite{bahdanau2014neural} to graphs.
The authors use self-attention and adjacency as the neighborhood function, set $\beta$ to be the LeakyReLU activation function, and use a single shared value transformation matrix $W_V=W_1=W_2$.

At its simplest, additive attention favors source cells with large learned importance scores.
\begin{example}[Additive attention as a soft selection]
\label{ex:additive_attention_soft_selection}
Consider a simplicial complex $\CCX$ in which every edge $e$ carries two scalar features: an importance $s_e\in[0,1]$ and a value $v_e\in\R$.
For each triangle $t$, let $\mathcal{E}(t)$ denote its three boundary edges.
The task is to return the value carried by the boundary edge with the largest importance.
Using the incidence neighborhood given by $B_{1,2}^{T}$, set $W_V=W_2=I_{2\times2}$ and let $a_2=(\lambda,0)^T$ for a positive trainable parameter $\lambda$.
Use identity activations and set the target-dependent part of the attention score to zero.
The resulting additive attention scores are $e_{t,e}=\lambda s_e$, and the attention block produces a $2$-cochain $\mathbf{u}_2$ with
\[
\alpha_{t,e}
=
\frac{\exp(\lambda s_e)}{\sum_{f\in\mathcal{E}(t)}\exp(\lambda s_f)},
\qquad
u_t
=
\sum_{e\in\mathcal{E}(t)}\alpha_{t,e}(s_e,v_e).
\]
Let $I_2$ be the identity shift on $2$-cochains and let $\pi_2(s,v)=v$ select the second feature.
The non-trainable cochain push-forward $\mathcal{F}^{2,2}_{I_2,+,\pi_2}$ then gives
\[
z_t
=
\left[\mathcal{F}^{2,2}_{I_2,+,\pi_2}(\mathbf{u}_2)\right]_t
=
\sum_{e\in\mathcal{E}(t)}\alpha_{t,e}v_e.
\]
Thus, the first edge feature determines where to attend, while the following push-forward retains the aggregated second feature.
If a triangle has a unique most important boundary edge, then as $\lambda$ increases, this edge receives nearly all the attention and $z_t$ approaches its value.
\end{example}

While this additive higher-order attention mechanism is widely used in practice and efficient both computationally and in terms of the number of parameters, it computes something called static attention whenever $\beta$ is monotone~\cite{brody2022how}.
Because the target- and source-dependent terms are computed independently and added before applying the monotone function $\beta$, the resulting attention scores induce a global ranking of source cells that is independent of the target cell.

\begin{definition}[Multiplicative higher-order attention mechanism]
\label{def:multiplicative_attention}
Given cell ranks $k_1$ (target) and $k_2$ (source), data dimensions $d_{\text{in},1}$ and $d_{\text{in},2}$, output dimension $d_\text{out}$, attention dimension $d_K\in\mathbb Z_{>0}$, and a class of neighborhood functions $\mathcal{N}$ mapping cells of rank $k_1$ to subsets of cells of rank $k_2$, a \textbf{multiplicative (dot-product) higher-order cross-attention mechanism} $\att$ is defined as follows:

For every \ac{cc} $\mathcal{X}$ and weights $W = (W_V, W_Q, W_K)$ where $W_V \in \mathbb{R}^{d_{\text{in},2}\times d_\text{out}}$, $W_Q \in \mathbb{R}^{d_{\text{in},1}\times d_K}$, and $W_K \in \mathbb{R}^{d_{\text{in},2}\times d_K}$, consider a target cell $i\in \mathcal{X}^{k_1}$.
If $\mathcal N_{\mathcal X}(i)=\emptyset$, we set the entire $i$-th row of the attention matrix to zero.
Otherwise, for $j\in\mathcal N_{\mathcal X}(i)\subseteq \mathcal{X}^{k_2}$, we define
\begin{equation}
\att_{\mathcal{X},W}(\mathbf{H}_1,\mathbf{H}_2)_{i,j} =
\frac{\exp(e_{i,j})}{ \sum_{l\in \mathcal{N}_{\mathcal{X}}(i)} \exp(e_{i,l}) }.
\end{equation}
\begin{equation}
e_{i,j} \coloneqq \frac{(\mathbf{H}_{1,i} W_Q) (\mathbf{H}_{2,j} W_K)^T}{\sqrt{d_K}}
\end{equation}
where $\mathbf{H}_{1,i}$ and $\mathbf{H}_{2,j}$ denote the $i$-th and $j$-th row vectors of $\mathbf{H}_1$ and $\mathbf{H}_2$, respectively.
For $j\notin \mathcal{N}_\CCX(i)$, we set $\att_{\mathcal{X},W}(\mathbf{H}_1,\mathbf{H}_2)_{i,j}=0$.

For $k_1=k_2=k$ and $d_{\text{in},1}=d_{\text{in},2}=d_\text{in}$, a \textbf{multiplicative higher-order self-attention mechanism} is defined by setting $\mathbf{H}_1=\mathbf{H}_2=\mathbf{H}$, yielding $\att_{\mathcal{X},W}(\mathbf{H}) \coloneqq \att_{\mathcal{X},W}(\mathbf{H},\mathbf{H})$.
\end{definition}

At its simplest, multiplicative attention favors source cells whose features best match those of the target cell.
\begin{example}[Multiplicative attention as a boundary lookup]
\label{ex:multiplicative_attention_boundary_lookup}
Consider a simplicial complex $\CCX$ in which every edge has a color and stores a scalar value $v_e$.
Each triangle is given a query color, and the task is to retrieve the value stored on the boundary edge with that color.
Assume that every triangle has exactly one such boundary edge.
For each triangle $t$, let $\mathcal{E}(t)$ denote its three boundary edges.
Represent the query color of $t$ and the color of each edge $e$ by one-hot vectors $q_t$ and $k_e$, respectively.
Their dot product is $1$ for matching colors and $0$ otherwise.
Using the incidence neighborhood given by $B_{1,2}^{T}$, multiplicative attention computes
\[
\alpha_{t,e}
=
\frac{\exp(\lambda q_t k_e^{T})}{\sum_{f\in\mathcal{E}(t)}\exp(\lambda q_t k_f^{T})},
\qquad
z_t
=
\sum_{e\in\mathcal{E}(t)}\alpha_{t,e}v_e,
\]
where $\lambda>0$ represents the learned scaling of the query and key vectors and controls how strongly the attention favors the best match.
As $\lambda$ increases, the matching edge receives nearly all the attention, so $z_t$ approaches its stored value.
Thus, different triangles can retrieve values from different boundary edges according to their query colors.
\end{example}

The above definition of multiplicative higher-order attention is a direct generalization of the scaled dot-product attention mechanism introduced in the Transformer architecture~\cite{vaswani2017attention}.
In standard sequence-based Transformers, the neighborhood function $\mathcal{N}$ connects all elements (forming a complete graph), allowing for global context aggregation.
When we set $\mathcal{N}(i) = \mathcal{X}^{k_2}$ for all $i\in \mathcal{X}^{k_1}$, we recover the standard global attention mechanism of the Transformer architecture.
When $\mathcal{N}$ is given by an adjacency or incidence function, we recover a local attention mechanism that is similar to the one used in graph attention networks~\cite{velickovic2017graph}, but with multiplicative attention instead of additive attention.
The transformation matrices $W_Q$, $W_K$, and $W_V$ compute the query, key, and value representations, respectively, while division by $\sqrt{d_K}$ controls the magnitude of the dot-product attention logits and helps prevent softmax saturation.

The target-source dot product makes the multiplicative attention scores jointly dependent on the target and source features.
This yields target-dependent rankings, unlike the additive mechanism above when its score activation is monotone.
The relative computational cost of the two mechanisms depends on their dimensions and implementation.

\begin{remark}[Multi-head attention]
A multi-head \acs*{cc}-attention block with $h$ heads applies $h$ attention blocks with independent weights in parallel to the same input.
If head $r$ has output dimension $d_r$, concatenating the outputs along the feature dimension produces a cochain with feature dimension $\sum_{r=1}^h d_r$.
When all heads have the same output dimension, their outputs can alternatively be averaged.
\end{remark}

\chapter{Higher-order message passing}
\label{homp-merge}

In this chapter, we relate \acf{homp} to the CCNN framework developed in \cref{CCNNs}.
In particular, we show how higher-order message passing on \acp{cc} can be represented using generalized tensor diagrams.
In general, such a representation requires neighborhood interaction nodes in addition to the elementary tensor operations introduced in \cref{sec:three}.
The common \enquote{source-only} form of message passing can be represented using ordinary tensor diagrams alone.
We also demonstrate the connection between attention-based \acp{ccnn} (\cref{sec:hoans}) and higher-order message passing, and introduce an attention-based version of \ac{homp}.
We first define higher-order message passing on \acp{cc}, generalizing notions introduced in~\cite{hajijcell}.

Many constructions in this chapter are presented in a basic form for pedagogical purposes and admit further extensions.
One such extension is to construct message-passing protocols that are invariant or equivariant under the action of a specified group.

\section{Definition of higher-order message passing}
\label{sec:homp}

Higher-order message passing exchanges messages among cells of a higher-order domain through selected neighborhood functions.
This is an alternative to the viewpoint adopted so far in this book, in which data on cells live in cochain spaces and are processed by cochain operators across multiple layers.

\begin{figure}
\centering
\includegraphics[width=\linewidth]{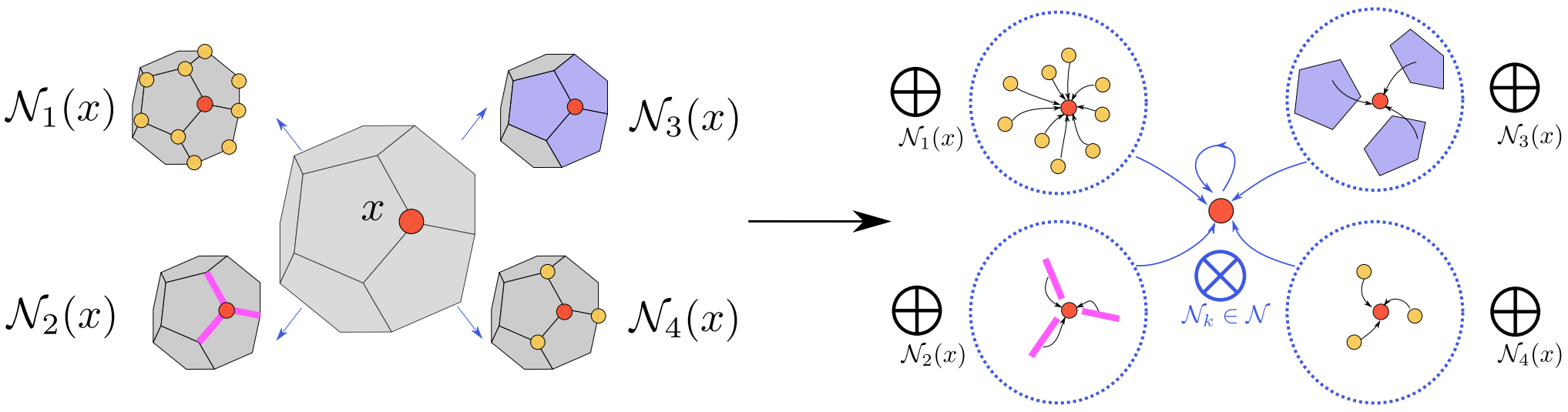}
\caption{\emph{An illustration of higher-order message passing (\cref{homp-definition}).}
Left: a tuple of neighborhood classes $\mathfrak{N}=(\mathcal{N}_i)_{i=1}^q$ is selected, typically based on the learning task.
Right: messages are aggregated within each neighborhood class using $\bigoplus$, and the resulting classwise messages are combined using $\bigotimes$.}
\label{fig:HOMP}
\end{figure}

One can think of every cell as having a separate inbox for each kind of neighbor, or neighborhood class.
For example, an edge may have one inbox for its endpoints, one for adjacent edges, and one for incident faces.
Each neighbor sends a message computed from its own features and, depending on the architecture, possibly also from those of the receiving cell.
Each cell then summarizes the messages in each of its inboxes, combines those summaries, and uses the result, possibly together with its current feature, to compute its updated feature.
Higher-order message passing is this receive, summarize, and update procedure applied to cells of any rank.
\Cref{homp-definition} formalizes this construction, \cref{fig:HOMP} illustrates it, and \cref{ex:homp-graph,ex:homp-triangle-edge} work through it first on a graph and then on a higher-order domain.
Readers primarily interested in the high-level idea may skip \cref{homp-definition} and continue directly with the examples and the discussion that follows.

\begin{definition}[Higher-order message passing as a product cochain operator]
\label{homp-definition}
Fix $q\in\mathbb Z_{>0}$, a target rank $k\in\mathbb Z_{\geq0}$, and source ranks $\mathbf l=(l_1,\ldots,l_q)\in\mathbb Z_{\geq0}^q$.
Let $d_k$, $d_{l_i}$, $d_{\mathrm{msg}}$, $d_{\mathrm{agg}}$, and $d_{\mathrm{out}}$ be positive integers with the meanings described below.
Let $\mathfrak{N}=(\mathcal{N}_i)_{i=1}^q$ be a tuple of classes of \acs*{cc}-neighborhood functions such that $ \mathcal{N}_{i,\CCX}(x)\subseteq \CCX^{l_i} $ for every \ac{cc} $\CCX$, every $x\in \CCX^k$, and every $i$.
Let $\mathcal{W}$ be a parameter space.
For each $W\in\mathcal{W}$, let
\[
\begin{aligned}
\alpha_{i,W}&\colon \mathbb{R}^{d_k}\times\mathbb{R}^{d_{l_i}}\to\mathbb{R}^{d_{\mathrm{msg}}}
\quad (i=1,\ldots,q),\\
\beta_W&\colon \mathbb{R}^{d_k}\times\mathbb{R}^{d_{\mathrm{agg}}}\to\mathbb{R}^{d_{\mathrm{out}}}
\end{aligned}
\]
be differentiable functions.
Let $\bigoplus$ be a permutation-invariant function that maps every finite multiset in $\mathbb{R}^{d_{\mathrm{msg}}}$, including the empty multiset, to an element of $\mathbb{R}^{d_{\mathrm{msg}}}$.
For each $W\in\mathcal{W}$, let $\bigotimes_W\colon \left(\mathbb{R}^{d_{\mathrm{msg}}}\right)^q \to \mathbb{R}^{d_{\mathrm{agg}}}$ be a differentiable aggregation across neighborhood classes.

For each $W\in\mathcal{W}$, the corresponding \textbf{higher-order message-passing operator in degree $k$} is the product cochain operator inducing, for every \ac{cc} $\CCX$, the product cochain map
\[
\operatorname{MP}^{k,\mathbf{l}}_{\mathfrak{N},W}\colon
\mathcal{C}^{(k,\mathbf{l})}(\CCX,\mathbb{R}^{(d_k,d_{l_1},\ldots,d_{l_q})})
\to
\mathcal{C}^{k}(\CCX,\mathbb{R}^{d_{\mathrm{out}}}),
\]

sending $(\mathbf{H}_{k},\mathbf{H}_{l_1},\ldots,\mathbf{H}_{l_q})$ to the $k$-cochain $\mathbf{H}'_k$ defined, for each $x\in \CCX^k$, by
\begin{align}
\label{eqn:homp0}
    m_i(x) &=
\bigoplus_{y\in \mathcal{N}_{i,\CCX}(x)}
\alpha_{i,W}\bigl(\mathbf{H}_{k}(x),\mathbf{H}_{l_i}(y)\bigr),
\qquad 1\leq i\leq q, \\
\label{eqn:homp1}
m(x) &= \bigotimes_W\bigl(m_1(x),\ldots,m_q(x)\bigr), \\
\label{eqn:homp2}
\mathbf{H}'_k(x) &= \beta_W\bigl(\mathbf{H}_{k}(x),m(x)\bigr).
\end{align}
Unless stated otherwise, we assume that the inter-neighborhood aggregation $\bigotimes_W$ is non-trainable and independent of $W$, and we write $\bigotimes$.
\end{definition}
Consequently, the use of mean or max aggregation requires either nonempty neighborhoods or an explicitly specified value on the empty multiset.
Because the neighborhood classes are isomorphism-equivariant, $\bigoplus$ is permutation-invariant, and the feature maps are applied uniformly across cells and \acp{cc}, the resulting family is an isomorphism-equivariant product cochain operator.

\begin{remark}[Shift-weighted higher-order message passing]
More generally, each neighborhood class $\mathcal{N}_i$ may be equipped with an associated $(l_i,k)$-shift operator $S_i$, in which case the classwise message is defined by
\[
m_i(x)=
\bigoplus_{y\in\mathcal{N}_{i,\CCX}(x)}
S_{i,\CCX;x,y}\,
\alpha_{i,W}\bigl(\mathbf{H}_k(x),\mathbf{H}_{l_i}(y)\bigr).
\]
The unweighted rule in \cref{eqn:homp0} is recovered when $S_i$ is the binary neighborhood matrix associated with $\mathcal{N}_i$.
\end{remark}

We can write $\operatorname{MP}_{\mathfrak{N},W}$ when the degrees are clear from the context, and when we want to explicitly specify the $\alpha_i$ and $\beta$, we write $\operatorname{MP}_{\mathfrak{N},W,(\alpha_1,\ldots,\alpha_q),\beta}$.
Although $m_i(x)$ is indexed by $x$, it depends on the target feature $\mathbf H_k(x)$ and on the source features $\mathbf H_{l_i}(y)$ for all $y\in\mathcal N_{i,\CCX}(x)$.
The product-space formulation permits different input slots of the same rank to carry independent cochains.
When a message-passing layer uses the same current cochain in repeated target or source slots, the degree-wise operator is evaluated on the corresponding diagonal input.
The next two examples unpack \cref{homp-definition} first in the familiar graph setting and then on a genuinely higher-order domain.
\begin{example}[A path graph as a special case]
\label{ex:homp-graph}
Let $\CCX$ be the graph-based \ac{cc} given by the path $v_1-v_2-v_3$.
We take target rank $k=0$, source ranks $\mathbf{l}=(0)$, and the single neighborhood class $\mathfrak{N}=(\mathcal{N}_{a,1})$, where $\mathcal{N}_{a,1}(v_i)$ consists of the vertices adjacent to $v_i$.
We use scalar features and no trainable parameters, so we take $\mathcal{W}=\{1\}$.
We evaluate the operator on the diagonal input $(\mathbf H_0,\mathbf H_0)$, using the same $0$-cochain as both target and source.
The neighbor-message function simply copies the feature of the sending vertex:
\[
\alpha_{1,1}(h_x,h_y)=h_y.
\]
We take summation as the within-neighborhood aggregation $\bigoplus$, so each vertex sums the messages sent by its adjacent vertices.
Because there is only one neighborhood class, the inter-neighborhood aggregation does nothing, that is, $\bigotimes(a)=a$.
Finally, the update function $\beta_1(h,m)=h+m$ adds the aggregated neighbor message to the receiving vertex's current feature.
If
\[
\bigl(\mathbf{H}_0(v_1),\mathbf{H}_0(v_2),\mathbf{H}_0(v_3)\bigr)=(1,2,0),
\]
then the aggregated neighbor messages are
\[
\bigl(m_1(v_1),m_1(v_2),m_1(v_3)\bigr)=(2,1,2),
\]
and the corresponding updated features are
\[
\bigl(\mathbf{H}_0'(v_1),\mathbf{H}_0'(v_2),\mathbf{H}_0'(v_3)\bigr)=(3,3,2).
\]
Thus, this is ordinary graph message passing: each vertex sums the features of its neighbors and combines the result with its own feature.
\end{example}

\begin{example}[Two neighborhood classes on the edges of a triangle]
\label{ex:homp-triangle-edge}
Let $\CCX$ be the $2$-dimensional \ac{cc} consisting of vertices $v_1,v_2,v_3$, edges $e_{12},e_{23},e_{13}$, and one $2$-cell $f=\{v_1,v_2,v_3\}$.
We take target rank $k=1$, source ranks $\mathbf{l}=(0,1)$, and neighborhood classes
\[
\mathfrak{N}=(\mathcal{N}_{\searrow,1},\mathcal{N}_{a,1}).
\]
Thus each edge receives one type of message from its incident vertices and another type of message from the adjacent edges in the face $f$.
We again use scalar features and no trainable parameters, so we take $\mathcal{W}=\{1\}$.
Here the operator is evaluated on $(\mathbf H_1,\mathbf H_0,\mathbf H_1)$, so the current edge cochain serves as both the target cochain and the rank-one source cochain.
The vertex-to-edge message function copies the feature of the sending vertex,
\[
\alpha_{1,1}(h_e,h_v)=h_v,
\]
and the edge-to-edge message function copies the feature of the sending edge,
\[
\alpha_{2,1}(h_e,h_{e'})=h_{e'}.
\]
Within each neighborhood class, we take summation as the aggregation $\bigoplus$.
We also sum across the two neighborhood classes, so $\bigotimes(a,b)=a+b$.
Finally, the update function $\beta_1(h,m)=h+m$ adds the combined message to the receiving edge's current feature.
Consider the features
\[
\begin{aligned}
\bigl(\mathbf{H}_0(v_1),\mathbf{H}_0(v_2),\mathbf{H}_0(v_3)\bigr)&=(1,2,0),\\
\bigl(\mathbf{H}_1(e_{12}),\mathbf{H}_1(e_{23}),\mathbf{H}_1(e_{13})\bigr)&=(5,6,7).
\end{aligned}
\]
For the edge $e_{12}$, summing the messages from its incident vertices and adjacent edges gives, respectively,
\[
m_1(e_{12})=1+2=3,\qquad
m_2(e_{12})=6+7=13,
\]
and therefore $\mathbf{H}_1'(e_{12})=5+3+13=21$.
The complete updated edge cochain is
\[
\bigl(\mathbf{H}_1'(e_{12}),\mathbf{H}_1'(e_{23}),\mathbf{H}_1'(e_{13})\bigr)
=(21,20,19).
\]
This makes the two levels of aggregation visible: first within each neighborhood class and then across the two classes.
\end{example}

Definition~\ref{homp-definition} describes how cells of a fixed target rank $k$ receive messages from source ranks $l_i$ through neighborhood classes $\mathcal N_i$, aggregate those messages within and across classes, and update their features.
For graph neural networks, this corresponds to a full message-passing layer, where the neighborhood functions are all the same (the 1-hop neighborhood), and the inter-neighborhood aggregation is trivial (there is only one neighborhood class).
Higher-order domains permit separate neighborhood classes and message functions for different source ranks.
Thus, to form a full higher-order message-passing layer, we can apply the previous definition to each rank of cells, and allow the parameters to be shared across ranks.
In each higher-order message-passing layer, the features of each rank are updated by receiving messages from cells in different ranks across different neighborhood classes.
This is formalized in the following definition:
\begin{definition}[Higher-order message-passing layer]
\label{def:homp-layer}
Fix a rank tuple $\mathbf k=(k_1,\ldots,k_r)$, feature dimensions $\mathbf d=(d_1,\ldots,d_r)$, and a parameter space $\mathcal W$.
A \textbf{higher-order message-passing layer} is a parameterized family $\{\operatorname{MPL}^{\mathbf k}_W\}_{W\in\mathcal W}$ of product cochain operators such that, for every \ac{cc} $\CCX$,
\[
(\operatorname{MPL}^{\mathbf k}_W)_{\CCX}\colon
\mathcal C^{\mathbf k}(\CCX,\mathbb R^{\mathbf d})
\longrightarrow
\mathcal C^{\mathbf k}(\CCX,\mathbb R^{\mathbf d}).
\]
For each coordinate $a=1,\ldots,r$, the $a$-th output component is induced by a higher-order message-passing operator in the sense of \cref{homp-definition}, with target rank $k_a$, output dimension $d_a$, source ranks selected from $\mathbf k$, and parameter $W$.
The parameter $W$ may be a tuple containing coordinate-specific parameters; parameter sharing across ranks is permitted but not required.
\end{definition}
The next example shows how \cref{def:homp-layer} packages several degree-wise updates into one simultaneous layer.

\begin{example}[A full higher-order message-passing layer on a triangle]
\label{ex:homp-layer}
Consider the same triangle \ac{cc} as in \cref{ex:homp-triangle-edge}.
Let $\mathbf{k}=(0,1)$, $\mathbf{d}=(1,1)$, and $\mathcal{W}=\{1\}$.
The vertex component uses the neighbor-copying message function, summation aggregation, and additive update from \cref{ex:homp-graph}.
The edge component uses the vertex-to-edge and edge-to-edge message functions, the two summation aggregations, and the additive update from \cref{ex:homp-triangle-edge}.

For the vertex cochain $\mathbf{H}_0$ and edge cochain $\mathbf{H}_1$ of \cref{ex:homp-triangle-edge}, the vertex update is
\[
\begin{aligned}
\mathbf{H}_0'(v_1)&=1+(2+0)=3,\\
\mathbf{H}_0'(v_2)&=2+(1+0)=3,\\
\mathbf{H}_0'(v_3)&=0+(1+2)=3,
\end{aligned}
\]
while \cref{ex:homp-triangle-edge} gives
\[
\mathbf{H}_1'(e_{12})=21,\qquad
\mathbf{H}_1'(e_{23})=20,\qquad
\mathbf{H}_1'(e_{13})=19.
\]
Hence the higher-order message-passing layer sends
\[
(\mathbf{H}_0,\mathbf{H}_1)\mapsto(\mathbf{H}_0',\mathbf{H}_1')
=\bigl((3,3,3),(21,20,19)\bigr).
\]
The layer therefore updates vertices and edges simultaneously, with both coordinate operators indexed by the common parameter $W=1$.
\end{example}

Three points are useful.
First, \ac{homp} may use an ordered tuple of neighborhood classes.
This extends the standard single-neighborhood graph setting, although graphs can also be equipped with multiple neighborhood classes.
Second, the inter-neighborhood aggregation $\bigotimes$ need not be permutation-invariant because $\mathfrak N$ is ordered; for example, it may concatenate the classwise messages in the order specified by $\mathfrak N$.
Finally, \ac{homp} separates aggregation within each neighborhood class from aggregation across classes.
When there is only one neighborhood class, the inter-neighborhood aggregation is trivial.

\begin{remark}[Views of higher-order message passing and tensor diagrams]
In the previous chapter, \acp{ccnn} were described as compositions of cochain operators between possibly different cochain spaces.
The message-passing viewpoint instead fixes a collection of cochain spaces and updates the features carried by their cells.
These viewpoints are compatible: tensor diagrams describe computational dependencies, while message-passing rules describe local updates.
\end{remark}

The higher-order message-passing framework of \cref{homp-definition} can be used to construct neural network architectures on a \ac{cc}, as also illustrated in \cref{fig:TDL}.
First, a \ac{cc} $\CCX$ and cochains $\mathbf H_{k_1},\ldots,\mathbf H_{k_r}$ supported on $\CCX$ are given.
Second, a collection of neighborhood functions is chosen based on the learning task.
Third, the update rules of \cref{homp-definition} are applied to the cochains $\mathbf H_{k_1},\ldots,\mathbf H_{k_r}$ using the chosen neighborhood functions.
The second and third steps may be repeated to build a multilayer architecture.

\begin{definition}[Higher-order message-passing neural network]
\label{def:homp-network}
A higher-order message-passing neural network, or \textbf{\ac{homp} network}, is obtained by composing higher-order message-passing layers with compatible input and output spaces.
Training a \ac{homp} network involves optimizing the collection of layer parameters with respect to a loss function defined on the output cochains.
\end{definition}

\section{Tensor-diagram realizations of message passing}
\label{relation}
This section explains how higher-order message passing fits into the \ac{ccnn} framework.
Since each higher-order message-passing layer is a product cochain operator, every \ac{homp} network is a \ac{ccnn} in the sense of \cref{def:ccnn}.
We now describe how these computations can be represented using the tensor-diagram components introduced earlier.
We therefore begin with two theorem statements and postpone the auxiliary definitions and proofs until later.
\Cref{thm:homp-structured-gtd} is the general realization result: it shows that one does not need arbitrary computational nodes in a generalized tensor diagram, but only classical merge nodes and one additional kind of neighborhood-dependent interaction node.
\Cref{thm:homp-pushforward} then shows that source-only message passing admits an ordinary tensor-diagram realization and that, when its intra-neighborhood aggregation acts feature-wise, the cochain operators may all be chosen to be cochain push-forwards.
We note that many common graph message-passing layers are source-only, and hence admit ordinary tensor-diagram realizations.

\begin{theorem}[\acs*{homp} networks admit structured generalized tensor-diagram realizations]
\label{thm:homp-structured-gtd}
Every higher-order message-passing operator $ \operatorname{MP}^{k,\mathbf{l}}_{\mathfrak{N},W} $ in the sense of \cref{homp-definition} can be realized by a generalized tensor diagram with the following properties:
\begin{enumerate}
\item every node with more than one incoming edge is either a classical merge node in the sense of \cref{exact_definition_merge_node} or a neighborhood interaction node in the sense of \cref{def:interaction-node} below;
\item every other computational node has a single input and computes an ordinary cochain push-forward in the sense of \cref{def:push_forward}.
\end{enumerate}
Consequently, every higher-order message-passing layer, and hence every \ac{homp} network, admits such a realization.
\end{theorem}

\begin{theorem}[Source-only messages yield ordinary tensor diagrams]
\label{thm:homp-pushforward}
Every source-only higher-order message-passing operator in the sense of \cref{def:source-only-homp} below can be represented by an ordinary tensor diagram.
If, in addition, the intra-neighborhood aggregation $\bigoplus$ acts feature-wise in the sense of \cref{def:push_forward}, then all cochain operators in the tensor diagram may be chosen to be cochain push-forwards.
Consequently, every source-only higher-order message-passing layer, and every source-only \ac{homp} network, admits an ordinary tensor-diagram realization.
\end{theorem}

Before proving the theorems, we isolate the only additional type of computational node, compared to tensor diagrams, needed in the general case, and then record the important source-only special case.

A neighborhood interaction node processes one neighborhood class.
For each target cell, it computes a message for every source cell in that neighborhood and aggregates the messages into one vector.
Ordinary tensor diagrams can combine separately processed cochains at merge nodes, but they cannot in general form messages that depend jointly on source and target features before aggregating over a neighborhood.

\begin{definition}[Neighborhood interaction node]
\label{def:interaction-node}
Fix a target rank $k$, a source rank $l$, feature dimensions $d_k$, $d_l$, and $d_{\mathrm{msg}}$, a parameter space $\mathcal W$, a class of \acs*{cc}-neighborhood functions $\mathcal N$ with $\mathcal N_{\CCX}(x)\subseteq \CCX^l$ for $x\in\CCX^k$, a permutation-invariant aggregation function $\bigoplus$ defined on every finite multiset in $\mathbb R^{d_{\mathrm{msg}}}$, including the empty multiset, and, for each $W\in\mathcal W$, a differentiable map
\[
\alpha_W\colon\mathbb R^{d_k}\times\mathbb R^{d_l}
\longrightarrow\mathbb R^{d_{\mathrm{msg}}}.
\]
A \textbf{neighborhood interaction node} is a computational node in a generalized tensor diagram that, for every \ac{cc} $\CCX$, computes
\[
\mathcal{I}^{k,l}_{\mathcal{N},\oplus,\alpha_W}\colon
\mathcal{C}^{k}(\CCX,\mathbb{R}^{d_k})\times
\mathcal{C}^{l}(\CCX,\mathbb{R}^{d_l})
\to
\mathcal{C}^{k}(\CCX,\mathbb{R}^{d_{\mathrm{msg}}})
\]
by the rule
\[
\mathcal{I}^{k,l}_{\mathcal{N},\oplus,\alpha_W}(\mathbf{H}_k,\mathbf{H}_l)(x)
=
\bigoplus_{y\in \mathcal{N}_{\CCX}(x)}
\alpha_W\bigl(\mathbf{H}_k(x),\mathbf{H}_l(y)\bigr).
\]
The resulting family is isomorphism-equivariant because $\mathcal N$ is isomor\-phism-equivariant and $\bigoplus$ is permutation-invariant.
\end{definition}

The extra interaction node defined above is not necessary when each message depends only on the sending cell's features, a case we call source-only message passing:

\begin{definition}[Source-only higher-order message passing]
\label{def:source-only-homp}
A higher-order message-passing operator
\[
\operatorname{MP}^{k,\mathbf{l}}_{\mathfrak{N},W}\colon
\mathcal{C}^{(k,\mathbf{l})}(\CCX,\mathbb{R}^{(d_k,d_{l_1},\ldots,d_{l_q})})
\to
\mathcal{C}^{k}(\CCX,\mathbb{R}^{d_{\mathrm{out}}})
\]
as in \cref{homp-definition} is called \textbf{source-only} if, for each $i=1,\ldots,q$, there is a differentiable map $ \widetilde{\alpha}_{i,W}\colon \mathbb{R}^{d_{l_i}}\to \mathbb{R}^{d_{\mathrm{msg}}} $ such that
\[
\alpha_{i,W}(u,v)=\widetilde{\alpha}_{i,W}(v)
\qquad
\text{for all }u\in \mathbb{R}^{d_k},\ v\in \mathbb{R}^{d_{l_i}}.
\]
Equivalently, the classwise messages depend only on the source cochains:
\[
m_i(x)=
\bigoplus_{y\in \mathcal{N}_{i,\CCX}(x)}
\widetilde{\alpha}_{i,W}\bigl(\mathbf{H}_{l_i}(y)\bigr).
\]
A higher-order message-passing layer is called \textbf{source-only} if each of its coordinate operators is source-only.
A \ac{homp} network is called \textbf{source-only} if each of its layers is source-only.
\end{definition}

Source-only message passing covers many common graph-neural-network layers.
In these models, neighbor features are aggregated before being combined with the receiving cell's feature.
Models whose messages or attention scores depend jointly on target and source features are not source-only.

\begin{example}[Common graph message-passing layers are source-only]
\label{ex:source-only-gnn}
Consider the graph case with target rank $k=0$, source ranks $\mathbf{l}=(0)$, and one neighborhood class $\mathfrak{N}=(\mathcal{N})$ given by the graph neighborhood.
Then the inter-neighborhood aggregation is trivial, so we may write $\bigotimes(a)=a$.

Many standard graph layers are source-only in this sense.
For a GCN-type layer~\cite{kipf2016semi},
\[
\mathbf{h}_x'
=
\sigma\Bigl(W_{\mathrm{self}}\,\mathbf{h}_x
+
\sum_{y\in \mathcal{N}(x)} W_{\mathrm{nbr}}\,\mathbf{h}_y\Bigr),
\]
we may take
\[
\widetilde{\alpha}_{W}(\mathbf{h}_y)=W_{\mathrm{nbr}}\,\mathbf{h}_y,
\qquad
\bigoplus=\sum,
\qquad
\beta_W(\mathbf{h},m)=\sigma(W_{\mathrm{self}}\,\mathbf{h}+m).
\]
The usual degree-normalized \acsfont{GCN} variant also fits this pattern, with the normalization coefficients encoded by the shift operator rather than by $\widetilde{\alpha}_{W}$.
Likewise, a mean-aggregation GraphSAGE layer~\cite{hamilton2017inductive}
\[
\mathbf{h}_x'
=
\sigma\Bigl(W\bigl[\mathbf{h}_x \,\|\, \mathrm{mean}_{y\in \mathcal{N}(x)} \mathbf{h}_y\bigr]\Bigr)
\]
is source-only, with
\[
\widetilde{\alpha}_{W}(\mathbf{h}_y)=\mathbf{h}_y,
\qquad
\bigoplus=\mathrm{mean},
\qquad
\beta_W(\mathbf{h},m)=\sigma\bigl(W[\mathbf{h}\,\|\,m]\bigr).
\]
For isolated vertices, mean aggregation requires a self-neighborhood or an explicit empty-neighborhood convention.
A GIN layer is also source-only~\cite{xu2018powerful}:
\[
\mathbf{h}_x'
=
\mathrm{MLP}\Bigl((1+\varepsilon)\mathbf{h}_x + \sum_{y\in \mathcal{N}(x)} \mathbf{h}_y\Bigr),
\]
which corresponds to
\[
\widetilde{\alpha}_{W}(\mathbf{h}_y)=\mathbf{h}_y,
\qquad
\bigoplus=\sum,
\qquad
\beta_W(\mathbf{h},m)=\mathrm{MLP}_W\bigl((1+\varepsilon)\mathbf{h}+m\bigr).
\]
Thus, many widely used message-passing layers on graphs are source-only: the neighbors send transformed copies of their own features, and the receiving node combines the aggregated message with its own feature only in the update step.
\end{example}

We now prove \cref{thm:homp-structured-gtd,thm:homp-pushforward}.

\begin{proof}[Proof of \cref{thm:homp-structured-gtd}]
Fix a \ac{cc} $\CCX$ and a higher-order message-passing operator $\operatorname{MP}^{k,\mathbf{l}}_{\mathfrak{N},W}$. Let $(\mathbf{H}_k,\mathbf{H}_{l_1},\ldots,\mathbf{H}_{l_q})$ be input cochains.
For each neighborhood class $\mathcal{N}_i$, \cref{homp-definition} gives a classwise message
\[
m_i(x)
=
\bigoplus_{y\in \mathcal{N}_{i,\CCX}(x)}
\alpha_{i,W}\bigl(\mathbf{H}_k(x),\mathbf{H}_{l_i}(y)\bigr).
\]
By \cref{def:interaction-node}, this is exactly the output of a neighborhood interaction node $\mathcal{I}^{k,l_i}_{\mathcal{N}_i,\oplus,\alpha_{i,W}}$ with two incoming edges, one carrying $\mathbf{H}_k$ and one carrying $\mathbf{H}_{l_i}$.

Next, let $\Delta$ denote the diagonal neighborhood class given by $\Delta_{\CCX}(x)=\{x\}$ for $x\in \CCX^k$, and set $D=d_k+q\,d_{\mathrm{msg}}$. Choose linear maps
\[
\iota_0\colon \mathbb{R}^{d_k}\to \mathbb{R}^{D},
\qquad
\iota_i\colon \mathbb{R}^{d_{\mathrm{msg}}}\to \mathbb{R}^{D}
\quad (i=1,\ldots,q),
\]
that place their inputs into pairwise disjoint blocks of $\mathbb{R}^{D}$.
Applying the diagonal push-forwards
\[
\mathcal{F}^{k,k}_{\Delta,\sum,\iota_0}
\quad\text{and}\quad
\mathcal{F}^{k,k}_{\Delta,\sum,\iota_i}
\]
to $\mathbf{H}_k$ and $m_i$, respectively, turns all signals into $k$-cochains with feature dimension $D$.
If we now merge these cochains with the classical sum-merge node from \cref{exact_definition_merge_node}, we obtain a cochain $\mathbf{C}$ with
\[
\mathbf{C}(x)=\bigl(\mathbf{H}_k(x),m_1(x),\ldots,m_q(x)\bigr)
\qquad \text{for every } x\in \CCX^k,
\]
because the block embeddings have disjoint supports.

Finally, define
\[
\gamma_W\colon \mathbb{R}^{D}\to \mathbb{R}^{d_{\mathrm{out}}},
\qquad
\gamma_W(h,u_1,\ldots,u_q)
=
\beta_W\bigl(h,\bigotimes_W(u_1,\ldots,u_q)\bigr).
\]
The diagonal push-forward $\mathcal{F}^{k,k}_{\Delta,\sum,\gamma_W}$ applied to $\mathbf{C}$ therefore gives
\[
\mathcal{F}^{k,k}_{\Delta,\sum,\gamma_W}(\mathbf{C})(x)
=
\beta_W\bigl(\mathbf{H}_k(x),\bigotimes_W(m_1(x),\ldots,m_q(x))\bigr)
=
\mathbf{H}_k'(x).
\]
Thus, the only multi-input nodes are neighborhood interaction nodes and a classical merge node, while every other computational node computes an ordinary cochain push-forward.
Applying the construction to each coordinate and placing the resulting coordinate diagrams in parallel gives a realization of one higher-order message-passing layer.
Vertically composing the layer diagrams then gives a realization of a \ac{homp} network.
\end{proof}

\begin{proof}[Proof of \cref{thm:homp-pushforward}]
Let $\operatorname{MP}^{k,\mathbf{l}}_{\mathfrak{N},W}$ be source-only.
Then, for each $i=1,\ldots,q$, \cref{def:source-only-homp} provides a map
\[
\widetilde{\alpha}_{i,W}\colon \mathbb{R}^{d_{l_i}}\to \mathbb{R}^{d_{\mathrm{msg}}}
\]
such that
\[
\alpha_{i,W}(u,v)=\widetilde{\alpha}_{i,W}(v).
\]
Define the cochain operator
\[
\mathcal{A}^{l_i,k}_{\mathcal{N}_i,\oplus,\widetilde{\alpha}_{i,W}}\colon
\mathcal{C}^{l_i}(\CCX,\mathbb{R}^{d_{l_i}})
\to
\mathcal{C}^{k}(\CCX,\mathbb{R}^{d_{\mathrm{msg}}})
\]
by
\[
\mathcal{A}^{l_i,k}_{\mathcal{N}_i,\oplus,\widetilde{\alpha}_{i,W}}(\mathbf{H}_{l_i})(x)
=
\bigoplus_{y\in\mathcal{N}_{i,\CCX}(x)}
\widetilde{\alpha}_{i,W}\bigl(\mathbf{H}_{l_i}(y)\bigr).
\]
Since $\mathcal N_i$ is isomorphism-equivariant and $\bigoplus$ is permutation-invariant, these maps form an isomorphism-equivariant cochain operator.
This operator depends only on the source cochain and can therefore label an edge in an ordinary tensor diagram.
Replace each neighborhood interaction node in the construction from the proof of \cref{thm:homp-structured-gtd} by the corresponding cochain operator $\mathcal{A}^{l_i,k}_{\mathcal{N}_i,\oplus,\widetilde{\alpha}_{i,W}}$.
The remaining cochain operators in that construction are diagonal cochain push-forwards, and its only nodes with more than one incoming edge are classical merge nodes.
The resulting diagram is therefore an ordinary tensor diagram representing $\operatorname{MP}^{k,\mathbf{l}}_{\mathfrak{N},W}$.

Suppose now that $\bigoplus$ acts feature-wise in the sense of \cref{def:push_forward}.
Then
\[
\mathcal{A}^{l_i,k}_{\mathcal{N}_i,\oplus,\widetilde{\alpha}_{i,W}}
=
\mathcal{F}^{l_i,k}_{\mathcal{N}_i,\oplus,\widetilde{\alpha}_{i,W}}
\]
for every $i$, so the classwise neighborhood-aggregation operators are also cochain push-forwards.
Thus all cochain operators in the tensor diagram may be chosen to be cochain push-forwards.
Applying the construction to each coordinate and placing the resulting coordinate diagrams in parallel gives a realization of one source-only higher-order message-passing layer.
Vertically composing the layer diagrams then gives a realization of a source-only \ac{homp} network.
\end{proof}

\begin{remark}
The source-only assumption in \cref{thm:homp-pushforward} is essential for the ordinary tensor-diagram realization constructed above.
If $\alpha_{i,W}$ depends on both the target feature $\mathbf{H}_k(x)$ and the source feature $\mathbf{H}_{l_i}(y)$, then the classwise message $m_i(x)$ is no longer the output of a cochain operator acting only on the source cochain.
This is precisely why \cref{thm:homp-structured-gtd} needs neighborhood interaction nodes in the general case.
In the source-only setting, these interaction nodes can be replaced by ordinary cochain operators, and when the intra-neighborhood aggregation acts feature-wise, those operators are cochain push-forwards.
\end{remark}

\Cref{thm:homp-structured-gtd,thm:homp-pushforward} place higher-order message passing within the tensor-diagram framework.
For instance, the framework has already been used in~\cite{mathilde2023} to express existing \ac{tdl} architectures for simplicial complexes, cell complexes, and hypergraphs as tensor diagrams.

\section{Comparing merge nodes and higher-order message passing}
\label{merge and message passing}

Higher-order message passing is commonly organized layer by layer.
On a $d$-dimensional \ac{cc}, the model maintains a cochain $\mathbf{H}_k^{(\ell)}$ at every rank $k=0,\ldots,d$, and every layer updates each of these cochains using higher-order message-passing operators.
We focus on this common setup in the comparison below, while noting that message passing can also be organized with a selected set of active ranks or a more flexible update schedule.

For a target cell $x$ of rank $k$, \cref{homp-definition} computes $\mathbf{H}_k^{(\ell+1)}(x)$ from the current target feature $\mathbf{H}_k^{(\ell)}(x)$ and the features of its neighbors.
An update at rank $k$ therefore takes the current $k$-cochain, together with the relevant source cochains, as input.
A merge node, by contrast, can construct a cochain at its output rank solely from the cochains supplied by its incoming edges; it does not require a pre-existing cochain at that output rank.
This distinction is less visible in standard graph neural networks, where the vertex cochain is typically present both before and after every layer, but it becomes relevant for higher-order architectures that create representations at new ranks during the computation.

\begin{figure}
\begin{center}
\includegraphics[width=0.4\linewidth]{\rootdir/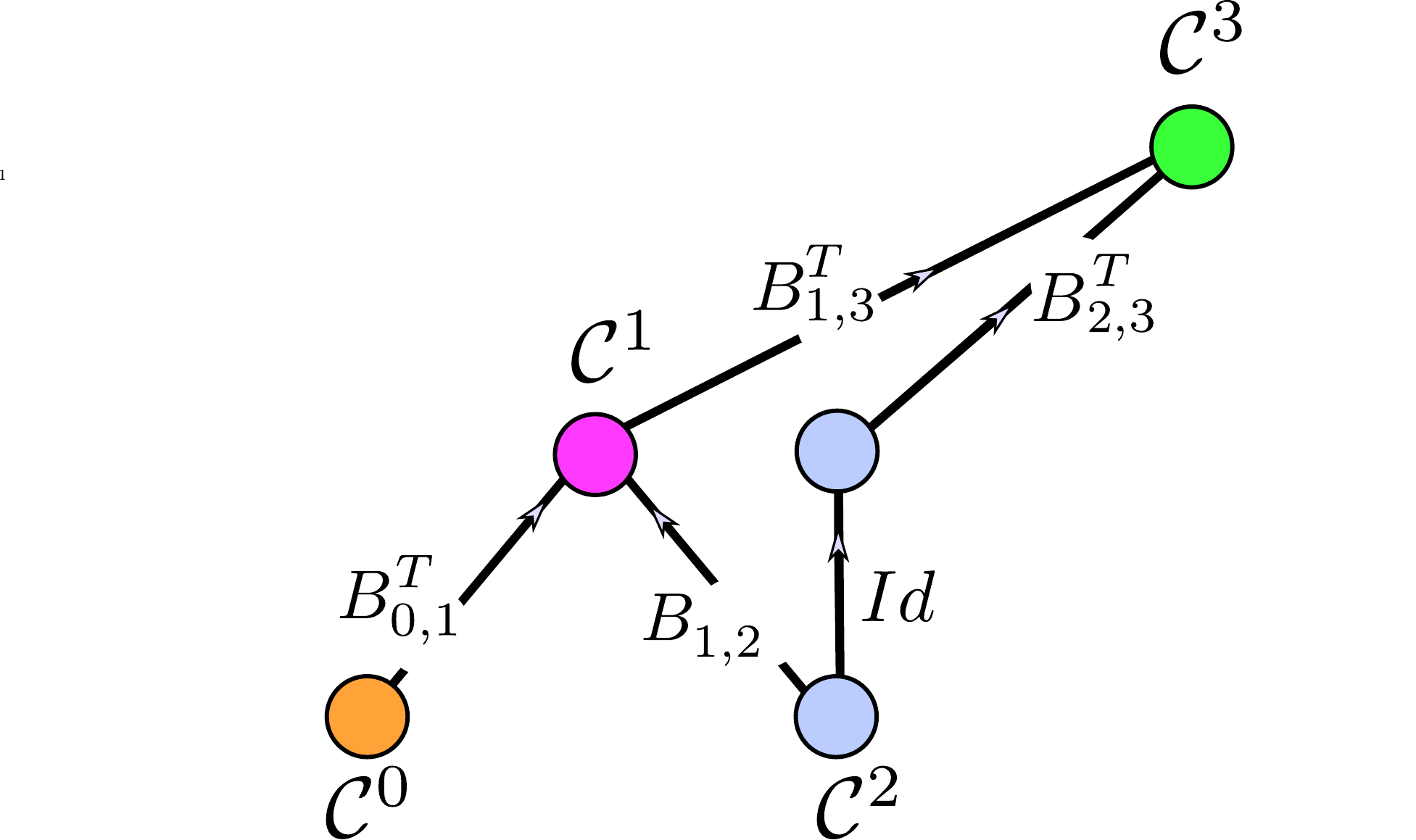}
\end{center}
\caption{\emph{A tensor diagram that creates intermediate cochains only when they are needed.}
The input is the tuple of cochains $(\mathbf{H}_0,\mathbf{H}_2)$.
The first merge node computes the $1$-cochain $\mathbf{H}_1=\mathcal{M}_{B_{0,1}^T,B_{1,2}}(\mathbf{H}_0,\mathbf{H}_2)$, and the second merge node computes the $3$-cochain $\mathbf{H}_3=\mathcal{M}_{B_{1,3}^T,B_{2,3}^{T}}(\mathbf{H}_1,\mathbf{H}_2)$.
In the layer-by-layer message-passing setup considered here, reproducing this computation requires initial states at ranks $1$ and $3$ and a mechanism controlling which ranks change in each layer.}
\label{merge_example}
\end{figure}

\Cref{merge_example} illustrates this difference.
The displayed network takes $(\mathbf{H}_0,\mathbf{H}_2)\in\mathcal{C}^0\times\mathcal{C}^2$ as input, constructs a $1$-cochain $\mathbf{H}_1$ in its first layer, and then constructs a $3$-cochain $\mathbf{H}_3$ in its second layer.
No $1$-cochain or $3$-cochain is part of the input.

In the common layer-by-layer setup described above, this computation requires placeholder cochains at ranks $1$ and $3$, together with a mechanism that activates only the required updates.
Tensor diagrams represent the necessary cochains and computational dependencies directly and avoid this additional bookkeeping.

\section{Attention-based higher-order message passing and CCANNs}
\label{homp-attention}

Here, we demonstrate the connection between higher-order message passing (\cref{homp-definition}) and attention-based \acp{ccnn} (\cref{sec:hoans}).
We first introduce an attention-based version of \cref{homp-definition}.

\begin{definition}[Attention-based higher-order message passing]
\label{attention_homp}
An \textbf{attention-based higher-order message-passing operator} is a \ac{homp} operator in which \cref{eqn:homp0} is replaced by
\begin{equation}
    \label{ahomp1}
m_i(x)=
\sum_{y\in \mathcal{N}_{i,\CCX}(x)}
\att_{i,\CCX,W}(\mathbf{H}_k,\mathbf{H}_{l_i})_{x,y}\,
\alpha_{i,W}\bigl(\mathbf{H}_k(x),\mathbf{H}_{l_i}(y)\bigr),
\end{equation}
where $\att_{i,\CCX,W}$ is a higher-order cross-attention mechanism induced by $\mathcal{N}_i$ in the sense of \cref{def:attention_mechanism}.
If $\mathcal N_i$ is equipped with a shift operator $S_i$, each summand may also be multiplied by $S_{i,\CCX;x,y}$.
The inter-neighborhood aggregation $\bigotimes_W$ may be trainable, as already permitted in Definition~\ref{homp-definition}; for example, one may set
\begin{equation}
    \label{ahomp2}
\bigotimes_W(m_1(x),\ldots,m_q(x))
=
\bigotimes\bigl(b^1_Wm_1(x),\ldots,b^q_Wm_q(x)\bigr).
\end{equation}
Here, $b^1_W,\ldots,b^q_W\in\mathbb{R}$ are learnable coefficients.
\Cref{eqn:homp2} remains unchanged.
\end{definition}

The attention matrices $\att_{i,\CCX,W}$ provide cell-dependent weights within each neighborhood class.
By contrast, the coefficients $b_W^i$ are global class-level weights; they are not attention scores because they do not depend on the target cell or on the input cochains.
The \acs*{cc}-attention blocks of \cref{sec:hoans} are single-class special cases of this construction, with source features transformed by $W_V$ and, when present, weighted by the associated shift operator.
Several such blocks may be combined at a merge node, with learnable class-level coefficients if required.

\begin{example}[A toy attention \acs*{homp} architecture for detecting stressed edges]
Consider a toy model of a triangulated surface representing a thin material.
Each vertex $v$ carries a local displacement-anomaly score $\mathbf{H}_0(v)\in\R$, each edge $e$ carries a geometric or material feature $\mathbf{H}_1(e)\in\R$, and each triangle $t$ carries a strain magnitude $\mathbf{H}_2(t)\in\R$.
The task is to predict whether each edge is under abnormal stress.
The edge feature provides a baseline, while endpoint anomalies and triangle strains provide two complementary kinds of local evidence.

Take $\mathfrak{N}=(\mathcal{N}_0,\mathcal{N}_2)$, where $\mathcal{N}_{0,\CCX}(e)$ consists of the two endpoints of an edge $e$ and $\mathcal{N}_{2,\CCX}(e)$ consists of its incident triangles.
We choose message functions that simply copy the source feature.
Let
\[
a^{\mathrm{v}}_{e,v}
=
\att_{1,\CCX,W}(\mathbf{H}_1,\mathbf{H}_0)_{e,v},
\qquad
a^{\mathrm{t}}_{e,t}
=
\att_{2,\CCX,W}(\mathbf{H}_1,\mathbf{H}_2)_{e,t}
\]
denote the attention weights, normalized separately over the endpoints and incident triangles of $e$.
The two classwise messages are
\[
m_0(e)
=
\sum_{v\in\mathcal{N}_{0,\CCX}(e)}a^{\mathrm{v}}_{e,v}\mathbf{H}_0(v),
\qquad
m_2(e)
=
\sum_{t\in\mathcal{N}_{2,\CCX}(e)}a^{\mathrm{t}}_{e,t}\mathbf{H}_2(t).
\]
We combine them using the learnable inter-neighborhood aggregation
\[
m(e)=b^1_Wm_0(e)+b^2_Wm_2(e)
\]
and update the edge by
\[
\mathbf{H}'_1(e)
=
\sigma\bigl(u_W\mathbf{H}_1(e)+m(e)\bigr),
\]
where $u_W\in\R$ is learnable and $\sigma$ is the sigmoid function.
The attention weights can emphasize the most informative endpoint or triangle, while $b_W^1$ and $b_W^2$ control the relative contributions of vertex- and triangle-level evidence.
\end{example}

\chapter{Pooling operations with CCs}
\label{pooling-hoans}

Large input graphs or higher-order domains can make direct computation infeasible, as in graphs built from sensor data in modern particle physics experiments \cite{bachlechner2022partition}.
A common strategy is to coarsen the input domain and perform subsequent computations on the smaller domain.
In machine learning, this operation is called pooling; graph pooling and image pooling are standard examples.
Pooling reduces the size of intermediate representations and can make a model less sensitive to local distortions.
In architectures whose later parameterized layers depend on the representation size, pooling can also reduce the number of parameters.

We show how pooling operations can be realized as cochain push-forwards on \acfp{cc} within the topological deep learning framework.

From the \ac{cc} viewpoint, pooling aggregates information from lower-rank cells onto designated higher-rank cells representing coarser resolution.
The main modeling choice is how these coarse cells are selected or constructed; in many applications, they must be added to the input domain.
Such aggregation can make a representation less sensitive to small local distortions.

In particular, this chapter uses the cochain push-forward of \cref{pushing_exact_definition} to define pooling and unpooling operations on \acp{cc} and \acfp{ccnn}.
It also shows how \acs*{cc}-based pooling unifies graph and image pooling and relates topology-aware pooling on \acp{cc} to Mapper on graphs.

Throughout this chapter, when we adjoin coarse cells, we assume that their underlying vertex sets are pairwise distinct and do not coincide with existing cells, unless an existing cell is intentionally reused.
If distinct cells with the same underlying vertex set are required, the construction must instead use a tagged-cell extension of Definition~\ref{def:cc}.

We first treat graph partition pooling, graph cover pooling, and image pooling, and then define pooling and unpooling on \acp{cc}.
\section{Graph partition pooling as pooling on CCs}
\label{sec:partition_pool}
Let $\mathcal G=(V,E)$ be a graph.
A standard graph-coarsening construction begins with a partition of the vertex set $V$.
Each cluster becomes a supernode in $V'$, and two supernodes are connected in $E'$ whenever the original graph has an edge between their clusters.
This construction is classical in graph coarsening and multilevel clustering and underlies many graph-pooling architectures \cite{dhillon2007weighted,ying2018hierarchical}.
It is variously described as cluster-based pooling, assignment-based pooling, or graph coarsening.
To express this construction on a \ac{cc}, augment $\mathcal{G}$ by one $2$-cell for each cluster in the partition of $V$.
We assume that the cluster cells satisfy this convention.
The resulting $(0,2)$-incidence structure defines a cochain push-forward.
More precisely, let $B_{0,2}$ denote the incidence matrix between the vertices of $\mathcal{G}$ and the added $2$-cells, or equivalently let $\mathcal{N}_{0,2}$ assign to each added $2$-cell the set of vertices contained in the corresponding cluster.
Given a $0$-cochain $\mathbf{H}_0\in \mathcal{C}^0(\CCX,\mathbb{R}^d)$, the push-forward
\begin{equation}
    \label{eq:partition_pooling}
\mathcal{F}^{0,2}_{B_{0,2}^T,\oplus,\Id}\colon \mathcal{C}^0(\CCX,\mathbb{R}^d)\to \mathcal{C}^2(\CCX,\mathbb{R}^d)
\end{equation}
produces a $2$-cochain $\mathbf{H}_2$ by aggregating the features of all vertices inside each cluster-cell; in the special case $\oplus=\sum$, this is simply $\mathbf{H}_2=B_{0,2}^T\mathbf{H}_0$.
In this way, the pooled node features of the coarsened graph are represented as features on the added $2$-cells.
Moreover, the original graph induces the following weighted interaction matrix on the added $2$-cells:
\begin{equation}
    \label{eq:partition_pooling_adjacency}
\widetilde{A}_{2}:=B_{0,2}^T A_{0,1} B_{0,2},
\end{equation}
where $A_{0,1}$ is the adjacency matrix of the original graph on the vertices.
For two distinct cluster cells $x_i^2$ and $x_j^2$, the entry $(\widetilde A_2)_{ij}$ counts the edges of $\mathcal G$ running between their clusters.
For a simple undirected graph, $(\widetilde A_2)_{ii}$ is twice the number of edges internal to cluster $i$.
Thus, the off-diagonal part of $\widetilde A_2$ is the weighted adjacency matrix of the loop-free coarsened graph.
Equivalently, the corresponding neighborhood function on the pooled cells is recovered by declaring
\[
\mathcal{N}_{\widetilde{A}_2}(x_i^2):=\{x_j^2\in \CCX^2 \mid j\neq i \text{ and } (\widetilde{A}_2)_{ji}\neq 0\}.
\]
Thus, from the \ac{cc} point of view, the coarsened graph structure is encoded by an inherited weighted interaction matrix on the added $2$-cells, obtained by composing incidence down to $0$-cells, the original graph adjacency, and incidence back up to $2$-cells.
This point of view also makes iterative coarsening straightforward.
If we group the $2$-cells into larger meta-clusters, each meta-cluster is represented by a new $3$-cell whose underlying vertex set is the union of the constituent $2$-cells.
The next pooling step is again a push-forward along the corresponding incidence structure,
\[
\mathcal{F}^{2,3}_{B_{2,3}^T,\oplus,\Id}\colon \mathcal{C}^2(\CCX,\mathbb{R}^d)\to \mathcal{C}^3(\CCX,\mathbb{R}^d).
\]
The inherited interaction matrix on the next coarsened graph is $\widetilde A_3:=B_{2,3}^T\widetilde A_2B_{2,3}$.
Proceeding recursively, one may add $4$-cells, $5$-cells, and so on, to represent increasingly coarse levels of the graph, obtaining a hierarchy of pooled cochains and induced neighborhood functions.
In this sense, a single \ac{cc} can encode several successive graph coarsenings at once, with the ranks $2,3,4,\dots$ representing the different levels of resolution and the matrices $B_{2,3},B_{3,4},\dots$ realizing the transitions between them.
A graph-only implementation would typically store the coarsened graphs separately or together with an auxiliary hierarchy.
The \ac{cc} representation stores the coarsening levels and their transition maps in one graded combinatorial object.
\section{Graph cover pooling as pooling on CCs}
\label{sec:cover_pool}
\label{graph.pooling}
Another common way to define a pooling operation on a graph $\mathcal{G}=(V,E)$ is to first cover the vertex set $V$ by overlapping clusters, and then to coarsen the graph according to this cover.
This is a relaxation of the previous partition-based setting: a partition is a cover whose elements are pairwise disjoint.
From the graph-pooling viewpoint, vertices may now belong to more than one cluster, giving an overlapping binary assignment rather than a fractional soft assignment.
From the viewpoint of topological data analysis, this is the setting underlying Mapper-type constructions \cite{singh2007topological,hajij2018mog}.

Concretely, let $\mathcal{U}=\{U_1,\dots,U_m\}$ be a finite cover of $V$ by possibly overlapping subsets.
We again augment $\mathcal{G}$ to a \ac{cc} $\CCX$ by adding one $2$-cell $x_i^2$ for each cover element $U_i$.
Let $B_{0,2}$ denote the corresponding vertex-to-cover incidence matrix, so that now a vertex may be incident to several added $2$-cells.
The same pooling map and inherited interaction matrix from Section~\ref{sec:partition_pool} apply.
In particular, given a $0$-cochain $\mathbf{H}_0\in \mathcal{C}^0(\CCX,\mathbb{R}^d)$, we again obtain pooled features via $\mathcal{F}^{0,2}_{B_{0,2}^T,\oplus,\Id}$ (\cref{eq:partition_pooling}), and the inherited interaction matrix $\widetilde{A}_2$ on the added $2$-cells is again given by \cref{eq:partition_pooling_adjacency}.
The same recursive construction as before yields a hierarchy of coarseness: choosing a cover of the added $2$-cells and encoding it by $3$-cells gives a push-forward $\mathcal{F}^{2,3}_{B_{2,3}^T,\oplus,\Id}$ and an inherited interaction matrix $\widetilde{A}_{3}:=B_{2,3}^T\widetilde{A}_{2}B_{2,3}$, and similarly for ranks $4,5,\dots$.
At each step, the lower-rank cells contained in a new cell must be exactly the cells assigned to its group.
The main difference from the partition case is that higher-rank cells may overlap at each level, so overlap provides additional structural information.

Thus, there is now a second canonical way to define the edges of the coarsened graph.
Namely, we may connect two pooled cells whenever the corresponding cover elements have non-empty intersection.
This is the adjacency in the $1$-skeleton of the nerve used in Mapper \cite{singh2007topological} and in Mapper on graphs \cite{hajij2018mog}.
Writing the added $2$-cells as $x_1^2,\dots,x_m^2$, we define the overlap adjacency by
\[
[\widehat{A}_{2}]_{ij}:=
\begin{cases}
1,& i\neq j \text{ and } x_i^2\cap x_j^2\neq \emptyset,\\
0,& \text{otherwise,}
\end{cases}
\]
or, in weighted form,
\[
[\widehat{A}_{2}^{\text{w}}]_{ij}:=
\begin{cases}
|x_i^2\cap x_j^2|,& i\neq j,\\
0,& i=j.
\end{cases}
\]
Equivalently, $\widehat{A}_{2}$ is the binary matrix associated with the off-diagonal part of $B_{0,2}^T B_{0,2}$, and it is the $2$-coadjacency matrix $coA_{2,2}$ of the added $2$-cells induced by shared vertices.
The corresponding overlap neighborhood function is
\[
\mathcal{N}_{\widehat{A}_2}(x_i^2):=\{x_j^2\in \CCX^2 \mid (\widehat{A}_{2})_{ji}\neq 0\}.
\]
Thus, in the cover setting one naturally obtains two pooled graph structures on the same set of $2$-cells: the inherited interaction matrix $\widetilde{A}_{2}$ coming from edges of the original graph, and the overlap adjacency $\widehat{A}_{2}$ coming from intersections of cover elements.
In the partition case, the second structure is trivial because the added $2$-cells are pairwise disjoint.

The added $2$-cells can be constructed using Mapper on graphs~\cite{hajij2018mog}, a standard construction in topological data analysis.
Section~\ref{mapper} describes this construction.

\section{Image pooling as CC-pooling}
\label{image.pooling}

\begin{figure}
\begin{center}
\includegraphics[width=\linewidth]{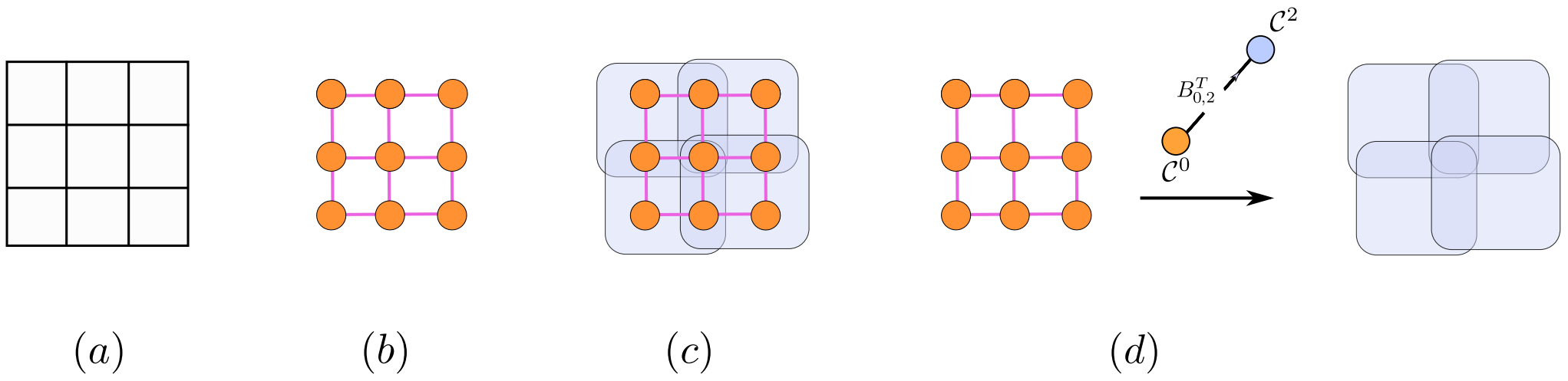}
\end{center}
\caption{\emph{Realizing image pooling in terms of \acs*{cc}-pooling.}
(a) An image of size $3\times 3$.
(b) The lattice graph that corresponds to the image given in (a).
(c) Augmenting the lattice graph with $2$-cells.
The cells shown in (c) correspond to an image-pooling window size of $2\times 2$ and stride $1$.
(d) Performing the image-pooling computation is equivalent to performing a \acs*{cc}-pooling operation based on $B_{0,2}^T$, which pushes forward the image signal, the $0$-cochain supported on $\CCX^0$, to a signal supported on $\CCX^2$.}
\label{image_pooling}
\end{figure}

Represent an image by its lattice graph and its pixel values by a $0$-cochain; see Figure~\ref{image_pooling}(a)--(b).
Add one $2$-cell for each pooling window, as shown in Figure~\ref{image_pooling}(c).
In this example, the windows have size $2\times 2$ and stride $1$.
Pooling is then the push-forward from the vertices to the added $2$-cells induced by $B_{0,2}^T$, as shown in Figure~\ref{image_pooling}(d).

\begin{lemma}
A window-based image pooling operator with a permutation-invariant feature-wise aggregation $\bigoplus$ can be realized as a \acs*{cc}-pooling operation on an augmented lattice-graph \ac{cc}.
The added $2$-cells represent the pooling windows, and the pooling step is $\mathcal F_{B_{0,2}^T,\oplus,\Id}^{0,2}$.
\end{lemma}
\begin{proof}
Given an image, consider its lattice graph and add one $2$-cell for each pooling window.
The incidence matrix $B_{0,2}$ records which pixels belong to which windows.
Applying $\mathcal F_{B_{0,2}^T,\oplus,\Id}^{0,2}$ aggregates the pixel values in each window using $\bigoplus$, which is exactly the prescribed window-based pooling operation.
\end{proof}
\section{CC pooling and unpooling}
\label{subsec:cc_pool}
The preceding graph and image examples motivate a general definition of pooling and unpooling on \acp{cc}.

In applications, one first selects or constructs higher-rank cells representing coarser levels of resolution on the underlying domain.
A useful heuristic in applications is that these higher-rank cells should be fewer in number than the lower-rank cells they summarize.
We treat this as a modeling guideline rather than as part of the basic definition of pooling.
We call a \ac{cc} a \emph{pooling \ac{cc} for input rank $r$} when it contains designated cells of ranks greater than $r$ that represent coarser regions relative to the rank-$r$ cells.
Intermediate ranks that are not designated as pooling levels need not have this interpretation.

We define \acs*{cc}-based pooling and unpooling operations as special cases of the cochain push-forward of Definition~\ref{pushing_exact_definition}: pooling pushes information from lower-rank cells to higher-rank cells, whereas unpooling pushes information from higher-rank cells to lower-rank cells.
Definition~\ref{pooling_exact_definition} realizes our idea of \acs*{cc}-(un)pooling.

\begin{definition}[\acs*{cc}-(un)pooling operation]
\label{pooling_exact_definition}
\label{unpooling_exact_definition}
Let $\CCX$ be a \ac{cc} and consider the cochain push-forward operator in the sense of Definition~\ref{pushing_exact_definition}
\[
\mathcal{F}^{i,j}_{S,\oplus,\alpha_W}\colon
\mathcal{C}^{i}(\CCX,\mathbb{R}^{d_{\mathrm{in}}})
\to
\mathcal{C}^{j}(\CCX,\mathbb{R}^{d_{\mathrm{out}}}).
\]
If $j>i$, then we call $\mathcal{F}^{i,j}_{S,\oplus,\alpha_W}$ a \textbf{\acs*{cc}-pooling operation}, and if $j<i$, a \textbf{\acs*{cc}-unpooling operation}.
We usually speak of such operations only when $\mathcal{F}^{i,j}_{S,\oplus,\alpha_W}$ is applied to a pooling \ac{cc} for input rank $i$ in the pooling case and input rank $j$ in the unpooling case.
\end{definition}

\begin{definition}[\acs*{cc}-pooling framework of output rank $k$]
\label{def:cc_pooling_framework}
Fix an input rank $i<k$, feature dimensions $d_{\mathrm{in}},d_{\mathrm{out}}\in\mathbb Z_{>0}$, and a class $\mathfrak C$ of \acp{cc}.
A \textbf{\acs*{cc}-pooling framework of output rank $k$} assigns to every $\CCX\in\mathfrak C$
\begin{enumerate}
\item a pooling \ac{cc} $\widehat{\CCX}$, together with a rank-preserving \acs*{cc}-embedding $\iota_{\CCX}\colon\CCX\hookrightarrow\widehat{\CCX}$, and
\item a \acs*{cc}-pooling operation on $\widehat{\CCX}$,
\[
\widehat{\mathcal P}_{\CCX}^{i,k}\colon
\mathcal C^i(\widehat{\CCX},\mathbb R^{d_{\mathrm{in}}})
\longrightarrow
\mathcal C^k(\widehat{\CCX},\mathbb R^{d_{\mathrm{out}}}).
\]
\end{enumerate}
For $\mathbf H\in\mathcal C^i(\CCX,\mathbb R^{d_{\mathrm{in}}})$, let $\widetilde{\mathbf H}$ be its extension by zero to the $i$-cells of $\widehat{\CCX}$.
We define $\mathcal P_{\CCX}^{i,k}(\mathbf H):=\widehat{\mathcal P}_{\CCX}^{i,k}(\widetilde{\mathbf H})$.
The rank $k$ is the rank supporting the pooled representation.
\end{definition}

When a pooling framework is used to define a \ac{ccnn} family, we assume that it is isomorphism-equivariant.
For every \acs*{cc}-isomorphism $f\colon\CCX_1\to\CCX_2$, there must be a \acs*{cc}-isomorphism $\widehat f\colon\widehat{\CCX}_1\to\widehat{\CCX}_2$ satisfying $\widehat f\circ\iota_{\CCX_1}=\iota_{\CCX_2}\circ f$ and
\[
\mathcal P_{\CCX_1}^{i,k}(f^*\mathbf H)
=
\widehat f^*\mathcal P_{\CCX_2}^{i,k}(\mathbf H)
\]
for every $\mathbf H\in\mathcal C^i(\CCX_2,\mathbb R^{d_{\mathrm{in}}})$.

We formulate the framework viewpoint only for pooling, since the main modeling question is how to construct the higher-rank cells that support the pooled representation.
Once such a pooling \ac{cc} $\widehat{\CCX}$ has been fixed, unpooling is treated as a \acs*{cc}-unpooling operation that redistributes information from these coarse cells back to lower-rank cells of the same pooling \ac{cc}.

In the three examples below, $i=0$ and $k=2$, and $\widehat{\mathcal P}_{\CCX}^{0,2}=\mathcal F_{B_{0,2}^T,\oplus,\Id}^{0,2}$.
The map $\mathcal P_{\CCX}^{0,2}$ denotes its restriction to zero-extended input cochains.
Each example below is understood on a class of \acp{cc} equipped with the indicated partition, cover, or pooling-window family.
This auxiliary structure is either part of the input or is selected by an isomorphism-equivariant rule.
Thus the only real modeling choice is how the added $2$-cells of $\widehat{\CCX}$ are constructed.

\begin{example}[Partition pooling]
As in Section~\ref{sec:partition_pool}, let $\CCX$ be the graph-based \ac{cc} associated with a graph $\mathcal{G}=(V,E)$, and fix a partition of $V$ into clusters.
Let $\widehat{\CCX}$ be obtained from $\CCX$ by adjoining one $2$-cell for each cluster.
Then each added $2$-cell represents one supernode of the pooled graph, so partition pooling is a \acs*{cc}-pooling framework of output rank $2$.
\end{example}

\begin{example}[Cover pooling]
As in Section~\ref{sec:cover_pool}, let $\CCX$ again be the graph-based \ac{cc} associated with $\mathcal{G}=(V,E)$, but now let $\mathcal U=\{U_1,\dots,U_m\}$ be a cover of $V$ by possibly overlapping sets.
Let $\widehat{\CCX}$ be obtained from $\CCX$ by adjoining one $2$-cell for each cover element.
Then we again obtain a \acs*{cc}-pooling framework of output rank $2$.
The only essential difference from the partition case is that a vertex may now belong to several added $2$-cells.
\end{example}

\begin{example}[Image pooling]
As in Section~\ref{image.pooling}, let $\CCX$ be the lattice-graph \ac{cc} associated with an image.
Choose a family of pooling windows, and let $\widehat{\CCX}$ be obtained from $\CCX$ by adjoining one $2$-cell for each window.
Then each added $2$-cell is exactly one pooling window, so ordinary image pooling is just a \acs*{cc}-pooling framework of output rank $2$.
\end{example}

Thus, the partition, cover, and image constructions all fit the same template: the pooled representation always lives on new rank-$2$ cells, and only the rule used to choose these cells changes from one application to another.

\section{Mapper and the CC-pooling operation}
\label{mapper}

Definition~\ref{def:cc_pooling_framework} shows that, once the higher-rank cells of a pooling \ac{cc} have been chosen, pooling itself is just a push-forward operation.
The remaining modeling question is therefore how to construct such higher-rank cells in a principled way.
For graphs, one natural answer is provided by the \textit{Mapper on graphs} construction~\cite{hajij2018mog,dey2016multiscale,singh2007topological}\footnote{Graph skeletonization using Mapper~\cite{singh2007topological} was studied in~\cite{dey2016multiscale}; the discussion here follows the construction in~\cite{hajij2018mog}.}.
The same equivariance qualification applies to the lens and interval cover used by Mapper.

\begin{figure}
\begin{center}
\includegraphics[width=\linewidth]{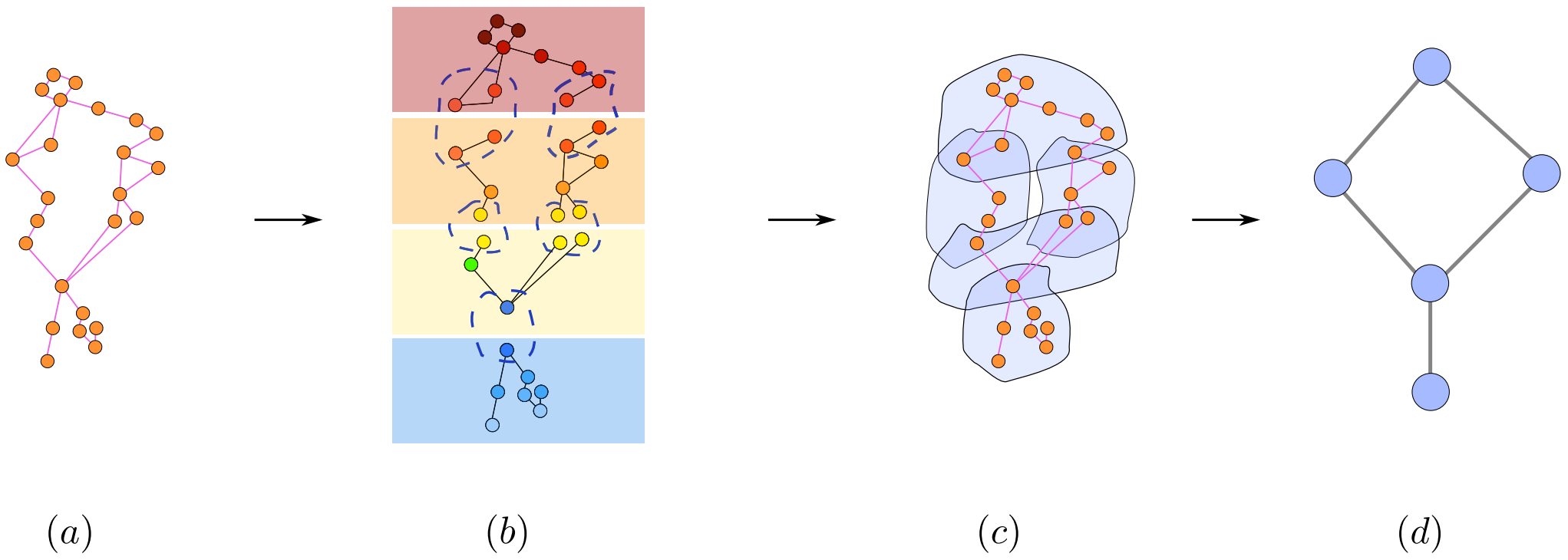}
\end{center}
\caption{\emph{Mapper on graphs as a topology-aware construction of a pooling \acs*{cc}.} (a) Input graph $\CCX$. (b) A scalar function $g$ and a cover $\mathcal U$ of its range induce a pull-back cover on $\CCX$; node colors indicate the values of $g$. (c) Connected components of the pull-back cover elements are promoted to rank-$2$ cells, yielding the augmented \acs*{cc} $\CCX_{g,\mathcal U}$. (d) The overlap graph of these added $2$-cells gives the coarsened graph. This figure is inspired by~\cite{hajij2018mog}.}
\label{mog123}
\end{figure}

Let $\CCX$ be a graph, viewed as a \ac{cc} of dimension one.
The first step is to choose a scalar function $g\colon \CCX^0\to [a,b]$ and a cover $\mathcal U$ of $[a,b]$, that is, a collection of open sets whose union contains $[a,b]$.
Intuitively, the function $g$ acts as a \emph{lens}: it assigns to each vertex a one-dimensional descriptor, and the cover $\mathcal U$ breaks this descriptor space into overlapping value ranges; see Figure~\ref{mog123}(b).
The overlap is important, since it prevents the construction from depending too rigidly on sharp thresholds.

The next step is to pull the cover back to the graph.
For each $U\in\mathcal U$, take the subgraph induced by $g^{-1}(U)$.
Each cover element therefore selects a region whose vertices have similar $g$-values.
Because cover elements may overlap, a vertex may belong to more than one pullback subgraph, allowing boundary vertices to contribute to adjacent regions.

One then takes the connected components of each pullback subgraph.
This prevents disconnected regions with similar $g$-values from being merged.
Each component is coherent with respect to both the lens and graph connectivity and is promoted to a new $2$-cell; see Figure~\ref{mog123}(c).
We assume that the vertex sets of these components satisfy the convention stated at the beginning of the chapter.
The resulting augmented \ac{cc} $\CCX_{g,\mathcal U}$ consists of the original $0$-cells and $1$-cells of $\CCX$ together with these added $2$-cells.
Intuitively, each new $2$-cell represents one coarse patch of the graph, so the added cells provide natural target cells for pooling.

Finally, Mapper forms a coarsened graph whose nodes are the added $2$-cells and whose edges connect two such nodes whenever the corresponding connected components intersect; see Figure~\ref{mog123}(d).
Intuitively, this overlap graph records how the coarse patches intersect and thereby summarizes their large-scale organization.
In the notation of Section~\ref{sec:cover_pool}, this is exactly the overlap-based pooled graph on the added $2$-cells.
Equivalently, one may view it through the overlap adjacency $\widehat A_2$ or through the corresponding $2$-coadjacency matrix $coA_{2,2}$ of $\CCX_{g,\mathcal U}$.
Once these $2$-cells have been added, node signals can be pooled onto them by $\mathcal F_{B_{0,2}^T,\oplus,\Id}^{0,2}$.
For sum aggregation, this reduces to $\mathbf H_2=B_{0,2}^T\mathbf H_0$.
In other words, the pooling step aggregates node information onto the coarse patches discovered by Mapper.
The Mapper construction therefore gives a topology-aware way to build \acs*{cc}-pooling operations.

\section{Pooling and unpooling CCNNs}
\label{sec:pooling-unpooling-ccnns}

The preceding sections define pooling and unpooling on \acp{cc}.
We now use these operations as components of \ac{ccnn} architectures.
The examples below cover global readout, hierarchical multiscale encoders, and encoder-decoder architectures; the section then gives definitions based on the evolution of the lowest supported rank.

To phrase the following examples in the language of tensor diagrams, we fix for each input \ac{cc} $\CCX$ a pooling \ac{cc} $\widehat{\CCX}$ as in Definition~\ref{def:cc_pooling_framework} and identify the cells of $\CCX$ with their image in $\widehat{\CCX}$.
Thus, in the fixed variants discussed below, every edge in the corresponding tensor diagram is either a rank-preserving cochain operator on $\widehat{\CCX}$ or a rank-changing cochain push-forward of the form $\mathcal{F}^{i,j}_{S,\oplus,\alpha_W}$.
Learnable attention-based pooling variants fit naturally into the generalized tensor-diagram formalism.

\begin{figure}
\begin{center}
\includegraphics[width=\linewidth]{\rootdir/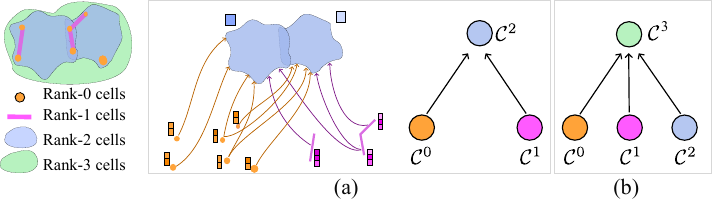}
\end{center}
\caption{\emph{Examples of pooling operations.}
In this example, a \acs*{cc} of dimension three is displayed.
A cell of rank $3$ (shown in green) has the highest rank among all cells in the \acs*{cc}.
(a) A pooling layer pools the tuple of cochains $(\mathbf{H}_0,\mathbf{H}_1)$ to a $2$-cochain $\mathbf{H}_2$.
(b) A readout operation can be realized as a pooling layer by encapsulating the entire \acs*{cc} in a single (green) cell of rank higher than all other cells in the \acs*{cc} and by pooling (reading out) all signals of lower-rank cells to the encapsulating (green) cell.}
\label{readout}
\end{figure}

\begin{example}[Global readout \acs*{ccnn}]
A first basic example is a \ac{ccnn} that first computes expressive local features on lower-rank cochains and then pools them to a single global cell, or to a very small number of coarse cells, before a final prediction head.
Concretely, one may start with an input tuple of cochains $(\mathbf{H}_{i_1},\ldots,\mathbf{H}_{i_m})$, apply a sequence of rank-preserving \ac{ccnn} blocks to obtain latent cochains $(\mathbf{Z}_{i_1},\ldots,\mathbf{Z}_{i_m})$, and then pass to a pooling \ac{cc} $\widehat{\CCX}$.
Let $S$ be the vertex set of $\CCX$.
If $S$ is not already a cell, adjoin the global cell $x_{\mathrm{glob}}^k=S$ with $k>\dim(\CCX)$.
If $S$ is already a cell of a suitable rank, it may be used as the global cell; a distinct additional cell with the same underlying vertex set requires the tagged-cell convention above.
For each input rank $i_s$ that should contribute to the prediction, one applies the \acs*{cc}-pooling operation
\[
\widehat{\mathcal P}_{\CCX}^{i_s,k}
=
\mathcal F^{i_s,k}_{B_{i_s,k}^T,\oplus,\alpha_{W_s}}
\colon
\mathcal C^{i_s}(\widehat{\CCX},\mathbb R^{d_s})
\to
\mathcal C^k(\widehat{\CCX},\mathbb R^{d'_s}).
\]
The map $\mathcal P_{\CCX}^{i_s,k}$ is its restriction to zero-extended cochains in $\mathcal C^{i_s}(\CCX,\mathbb R^{d_s})$.
Here, $B_{i_s,k}$ records which rank-$i_s$ cells are pooled to the global cell.
The resulting global $k$-cochains are then merged and passed to a final prediction map $\rho_\theta$.
Hence the corresponding tensor diagram consists of rank-preserving edges producing the latent cochains $\mathbf{Z}_{i_s}$, followed by push-forward edges labeled by the operators $\widehat{\mathcal P}_{\CCX}^{i_s,k}$ and a final merge node.
In practice, these global cochains may simply be concatenated or summed before the final prediction map $\rho_\theta$ is applied, and the entire architecture is trained end-to-end with a whole-domain loss.
This architecture is suitable for whole-domain prediction tasks and interprets readout as an extreme form of pooling; see Figure~\ref{readout} and compare also with graph-level readout layers in graph classification \cite{xu2018powerful}.

Consider, for example, predicting the aqueous solubility of a molecule.
The $0$-cells represent atoms with features such as element and charge, the $1$-cells represent bonds with their bond types, and the $2$-cells represent rings with features such as size and aromaticity.
After local \ac{ccnn} blocks process these features, separate sum-pooling maps send the atom, bond, and ring features to a single global cell.
The three resulting vectors are concatenated and passed to a small prediction network.
Sum pooling is natural when the number of atoms or motifs should influence the prediction, while mean pooling could be used for a size-normalized representation.
\end{example}

\begin{example}[Hierarchical multiscale encoder]
A second basic example is a \ac{ccnn} in which local message-passing layers alternate with pooling layers, so that the network gradually moves from fine-scale signals to coarser signals.
Suppose that $\widehat{\CCX}$ is a pooling \ac{cc} containing added $2$-cells, $3$-cells, and possibly cells of even higher rank, representing successive levels of coarseness.
A concrete implementation may then take the form
\[
\mathbf{H}_0
\xrightarrow{G_0}
\mathbf{Z}_0
\xrightarrow{\mathcal{F}^{0,2}_{B_{0,2}^T,\oplus,\alpha_{W_1}}}
\mathbf{H}_2
\xrightarrow{G_2}
\mathbf{Z}_2
\xrightarrow{\mathcal{F}^{2,3}_{B_{2,3}^T,\oplus,\alpha_{W_2}}}
\mathbf{H}_3
\xrightarrow{G_3}
\cdots ,
\]
where each $G_r\colon \mathcal{C}^r(\widehat{\CCX},\mathbb{R}^{d_r})\to \mathcal{C}^r(\widehat{\CCX},\mathbb{R}^{d'_r})$ is a rank-preserving \ac{ccnn} block acting at a fixed scale.
Between two pooling steps, the network may continue to process the pooled signals on the induced coarse structure, for example via the inherited interaction matrix $\widetilde{A}_2$ or $\widetilde{A}_3$.
The corresponding tensor diagram therefore alternates between rank-preserving edges $G_0,G_2,G_3,\ldots$ and rank-changing push-forward edges $\mathcal{F}^{0,2}_{B_{0,2}^T,\oplus,\alpha_{W_1}}$, $\mathcal{F}^{2,3}_{B_{2,3}^T,\oplus,\alpha_{W_2}}$, and so on.
If the hierarchy is fixed in advance, then the matrices $B_{0,2},B_{2,3},\ldots$ determine the successive pooling steps.
A learnable variant may again keep the target coarse cells fixed, but replace, for instance, the pooling step from rank $0$ to rank $2$ by a \acs*{cc}-cross-attention block on $\widehat{\CCX}$ induced by $B_{0,2}^T$.
If $\mathbf{Q}_2\in\mathcal{C}^2(\widehat{\CCX},\mathbb{R}^{d_Q})$ is a query cochain on the target $2$-cells, then one may define
\[
\mathbf{H}_2
=
\mathcal{F}^{\mathrm{att}}_{B_{0,2}^T,\beta,W}(\mathbf{Q}_2,\mathbf{Z}_0)
=
\beta\left(\left[B_{0,2}^T\odot \att_{\widehat{\CCX},W}(\mathbf{Q}_2,\mathbf{Z}_0)\right]\mathbf{Z}_0W_V\right),
\]
so that each coarse $2$-cell learns how strongly it should aggregate information from the incident $0$-cells.
This fits most naturally into the framework of generalized tensor diagrams and attention-based \acp{ccnn}.
Alternatively, with a fixed set of target $2$-cells, one may learn a nonnegative assignment matrix $Q_{\widehat{\CCX},W}(\mathbf Z_0)\in\mathbb R^{|\widehat{\CCX}^0|\times|\widehat{\CCX}^2|}$.
This is a weighted assignment operator and is not generally the incidence matrix of the underlying \ac{cc}.
The pooled features and induced interaction matrix are $\mathbf H_2=Q_{\widehat{\CCX},W}(\mathbf Z_0)^T\mathbf Z_0$ and $\widetilde A_2=Q_{\widehat{\CCX},W}(\mathbf Z_0)^TA_{0,1}Q_{\widehat{\CCX},W}(\mathbf Z_0)$, respectively.
To respect the fixed incidence neighborhood, the support of $Q_{\widehat{\CCX},W}(\mathbf Z_0)$ must be contained in the support of $B_{0,2}$; otherwise, $Q_{\widehat{\CCX},W}$ defines a more general learned pooling relation.
For a \ac{ccnn} family, the rule producing $Q_{\widehat{\CCX},W}$ must also be isomorphism-equivariant.
This construction is in the spirit of differentiable graph pooling \cite{ying2018hierarchical}.
After the last pooling step, a task-specific head may act directly on the coarsest cochain or on an additional global readout layer.
Each block $G_r$ may itself be realized by one or several rank-preserving \ac{ccnn} layers with nonlinearities, and the whole encoder is then trained end-to-end from the final task loss.
The network therefore builds a multiscale representation and reduces the domain gradually rather than in one step.

Consider, for example, classifying a collision event recorded by a large particle detector.
The $0$-cells represent individual sensors carrying measurements such as deposited energy and arrival time, while edges connect physically neighboring sensors.
The detector geometry provides a fixed hierarchy: added $2$-cells group sensors into detector modules, and added $3$-cells group modules into larger detector regions.
Local \ac{ccnn} blocks first identify patterns within each scale, while sum pooling preserves the total measured energy as information moves from sensors to modules and then to regions.
A final readout can classify the event as signal or background.
\end{example}

\begin{example}[Encoder-decoder \acs*{ccnn}]
A third basic example is an encoder-decoder architecture.
Here, an encoder successively pools signals to coarser cells of a pooling \ac{cc} $\widehat{\CCX}$, a bottleneck processes the coarse representation, and a decoder subsequently unpools the information back to finer ranks.
A typical implementation may be written schematically as
\[
\mathbf{H}_0
\xrightarrow{G_0}
\mathbf{Z}_0
\xrightarrow{\mathcal{P}^{0,2}}
\mathbf{H}_2
\xrightarrow{G_2}
\mathbf{Z}_2
\xrightarrow{\mathcal{P}^{2,3}}
\mathbf{H}_3
\xrightarrow{G_3}
\mathbf{Z}_3
\xrightarrow{\mathcal{U}^{3,2}}
\widetilde{\mathbf{H}}_2
\xrightarrow{G'_2}
\widetilde{\mathbf{Z}}_2
\xrightarrow{\mathcal{U}^{2,0}}
\widetilde{\mathbf{H}}_0
\xrightarrow{G'_0}
\widehat{\mathbf{H}}_0,
\]
where the CC-pooling layers are $\mathcal{P}^{0,2}$ and $\mathcal{P}^{2,3}$, and the CC-unpooling layers are
\[
\mathcal{P}^{0,2}
=
\mathcal{F}^{0,2}_{B_{0,2}^T,\oplus,\alpha_{W_1}},
\qquad
\mathcal{P}^{2,3}
=
\mathcal{F}^{2,3}_{B_{2,3}^T,\oplus,\alpha_{W_2}},
\]
\[
\mathcal{U}^{3,2}
=
\mathcal{F}^{3,2}_{B_{2,3},\oplus,\alpha_{V_1}},
\qquad
\mathcal{U}^{2,0}
=
\mathcal{F}^{2,0}_{B_{0,2},\oplus,\alpha_{V_2}}.
\]
Thus, the tensor diagram again alternates between rank-preserving edges $G_0,G_2,G_3,G'_2,G'_0$ on $\widehat{\CCX}$ and rank-changing push-forward edges given by the pooling and unpooling maps.
In practice, one will often merge decoder cochains with encoder cochains of the same rank by skip connections before the next local processing block.
The reconstructed fine-scale cochains $\widehat{\mathbf{H}}_0$ are then compared with target fine-scale labels or signals using a suitable reconstruction or segmentation loss.
This architecture supports reconstruction, segmentation, and other dense prediction tasks.
\acs*{cc}-unpooling redistributes coarse information to fine cells and is not required to invert pooling.
The construction parallels U-Net-style architectures \cite{ronneberger2015u} and their graph-based analogs such as graph U-Nets \cite{gao2019graph}.

Consider, for example, semantic segmentation of an image.
Pixels with their color values form the $0$-cochain, disjoint $2\times2$ windows with stride two form the added $2$-cells, and groups of four neighboring windows form the added $3$-cells.
The encoder uses mean pooling to move through these scales while increasing the number of feature channels.
In the decoder, the reverse incidence maps broadcast coarse features back to the corresponding windows and pixels.
Skip connections restore fine details lost during averaging, and a final rank-$0$ prediction map assigns a class to every pixel.
\end{example}

The pooling operator of Definition~\ref{pooling_exact_definition} only describes a single rank-changing edge.
For a full \ac{ccnn}, the relevant question is how the supported ranks evolve across a chosen decomposition into height-one tensor diagrams.
The next two definitions summarize this viewpoint in a compressed form.

\begin{definition}[Pooling, rank-preserving, and unpooling layers]
\label{def:pooling_layer_type}
\label{height_1_pooling}
Let $\mathbb{T}$ be a tensor diagram of height one representing a \ac{ccnn} layer.
Let $\mathbf{k}_{\mathrm{in}}=(i_1,\ldots,i_m)$ and $\mathbf{k}_{\mathrm{out}}=(j_1,\ldots,j_n)$ be the rank tuples of its source and target nodes, respectively.
Set $i_{\min}:=\min(i_1,\ldots,i_m)$ and $j_{\min}:=\min(j_1,\ldots,j_n)$.
Thus, $i_{\min}$ and $j_{\min}$ are the lowest input and output ranks of the layer.
Then, $\mathbb{T}$ is
\begin{enumerate}
\item a \textbf{pooling layer} if $i_{\min}<j_{\min}$ and $\mathbb{T}$ has an edge labeled by a \acs*{cc}-pooling operation of the form
\[
\mathcal{F}^{i_{\min},k}_{S,\oplus,\alpha_W}\colon
\mathcal{C}^{i_{\min}}(-,\mathbb{R}^{d_{\mathrm{in}}}) \to \mathcal{C}^{k}(-,\mathbb{R}^{d_{\mathrm{out}}})
\]
for some feature dimensions $d_{\mathrm{in}},d_{\mathrm{out}}$ and some $k\geq j_{\min}$,
\item a \textbf{rank-preserving layer} if $i_{\min}=j_{\min}$, and
\item an \textbf{unpooling layer} if $i_{\min}>j_{\min}$ and $\mathbb{T}$ has an edge labeled by a \acs*{cc}-unpooling operation of the form
\[
\mathcal{F}^{k,j_{\min}}_{S,\oplus,\alpha_W}\colon
\mathcal{C}^{k}(-,\mathbb{R}^{d_{\mathrm{in}}}) \to \mathcal{C}^{j_{\min}}(-,\mathbb{R}^{d_{\mathrm{out}}})
\]
for some feature dimensions $d_{\mathrm{in}},d_{\mathrm{out}}$ and some $k\geq i_{\min}$.
\end{enumerate}
\end{definition}
Definition~\ref{def:pooling_layer_type} describes a single layer, while the following definition describes full \acp{ccnn} relative to a chosen decomposition into tensor diagrams of height one.
Intuitively, these notions only keep track of how the lowest supported rank evolves from one layer to the next.
In particular, a pooling or unpooling \ac{ccnn} need not change this rank at every layer, since rank-preserving layers are allowed.
A pooling \ac{ccnn} can only preserve or raise the lowest supported rank, and raises it in at least one layer.
Similarly, an unpooling \ac{ccnn} can only preserve or lower this rank, and lowers it in at least one layer.
Figure~\ref{fig:tensor}(d) gives an example of a pooling \ac{ccnn} of height two.
In particular, a readout layer is an extreme example of a pooling layer; see Figure~\ref{readout}.

\begin{definition}[Pooling and unpooling \acsp*{ccnn}]
\label{def:pooling_unpooling_ccnn_compressed}
\label{general_pooling_hoan}
\label{general_unpooling_hoan}
Let $\mathbb{T}$ be a tensor diagram representation of a \ac{ccnn}, and fix a decomposition $\mathbb{T}=\mathbb{T}_{N}\circ\cdots\circ\mathbb{T}_{1}$ into tensor diagrams of height one.
We call the corresponding \ac{ccnn}
\begin{enumerate}
\item a \textbf{pooling \ac{ccnn}} if every $\mathbb{T}_{\ell}$ is either a pooling layer or a rank-preserving layer, and at least one $\mathbb{T}_{\ell}$ is a pooling layer,
\item an \textbf{unpooling \ac{ccnn}} if every $\mathbb{T}_{\ell}$ is either an unpooling layer or a rank-preserving layer, and at least one $\mathbb{T}_{\ell}$ is an unpooling layer.
\end{enumerate}
\end{definition}

This classification is relative to the chosen decomposition into height-one tensor diagrams and tracks only the lowest supported rank.
It does not distinguish architectures with the same lowest-rank evolution but different higher-rank signal flow.
TopoModelX (\url{https://github.com/pyt-team/TopoModelX}) provides implementations of higher-order message-passing architectures and several pooling operations on topological domains.

\parttitleart{part hasse}
\part{Representations and Constructions}
\label{part:representations-and-constructions}

\chapter{Graph views on combinatorial complexes and CCNNs}
\label{sec:hasse_ccnn}

In the previous chapters, we introduced \acfp{ccnn} as operators on cochain spaces and represented their architectures using tensor diagrams; see \cref{CCNNs,subsec:building_ccnns,relation,pooling-hoans}.
Once a tensor diagram whose structural edges are cochain push-forwards is evaluated on a fixed combinatorial complex $\mathcal{X}$, each push-forward determines which concrete source cells may contribute to which target cells.
Hence, such a \ac{ccnn} gives rise to directed graphs of cell-wise structural dependencies.
The aim of this chapter is to make this passage from abstract \ac{ccnn} syntax to concrete graph-based computation precise.

Several graph structures appear in this passage.
An incidence graph records containment between cells of different ranks, whereas the Hasse graph records only immediate containment.
Both are determined by the combinatorial complex.
A \ac{ccnn}, however, uses a model-dependent dependency graph determined by its selected neighborhood functions, neighborhood matrices, and shift operators.

This distinction is especially important from the point of view of topological deep learning.
In certain graded subclasses, such as simplicial complexes and finite regular cell complexes representable as combinatorial complexes, the Hasse graph already captures the familiar adjacent-rank incidence backbone, which explains why Hasse-type graph views are often so useful.
But many \ac{ccnn} computations involve same-rank adjacency, pooling and unpooling couplings, or other architecture-specific neighborhood structures that are not cover relations.
These arise from further neighborhood functions on the cells and from the neighborhood matrices and shift operators associated with them.
To represent these graphically, one passes from the canonical Hasse graph to augmented Hasse graphs and, more generally, to dependency graphs induced by the chosen neighborhood data.

We do not treat a combinatorial complex as a graph in disguise.
A \ac{cc} retains its rank and containment structure, while the graph views introduced here are derived from selected neighborhood structures and serve analysis and implementation.
These views connect \acp{ccnn} with graph-based computation without replacing the underlying \ac{cc}.

We begin with the incidence graph and the Hasse graph, then study the graded case, in which Hasse edges coincide with adjacent-rank incidences.
We then introduce dependency graphs and expanded computation graphs for specific \ac{ccnn} computations.
Finally, we use these graph views to interpret pooling, unpooling, and the contrast between uniform higher-order message passing and selective tensor-diagram architectures.

\section{Incidence and Hasse graphs of a combinatorial complex}
\label{sec:cc_containment_poset}

Let $(S,\mathcal{X},\rk)$ be a combinatorial complex.
Since each cell $x\in\mathcal{X}$ is a nonempty subset of $S$, the inclusion relation restricts to a partial order on $\mathcal{X}$.
Hence, the pair $(\mathcal{X},\subseteq)$ is a finite poset.
This containment poset depends only on the set of cells $\mathcal{X}$ and the inclusion relation among them.
It does \emph{not} require the rank function to grade the poset, and it exists for every combinatorial complex.

Both graph representations below have the cells of $\mathcal{X}$ as vertices.
They differ in which containment relations are retained.

\begin{definition}[Incidence graph of a combinatorial complex]
\label{def:incidence_graph_cc}
Let $(S,\mathcal{X},\rk)$ be a combinatorial complex.
The \textbf{incidence graph} associated with $\mathcal{X}$ is the directed graph
\[
\mathcal{I}_{\mathcal{X}}
=
\bigl(V(\mathcal{I}_{\mathcal{X}}),E(\mathcal{I}_{\mathcal{X}})\bigr)
\]
with
\[
\begin{aligned}
V(\mathcal{I}_{\mathcal{X}})&=\mathcal{X},\\
E(\mathcal{I}_{\mathcal{X}})
&=\{(x,y)\in\mathcal{X}\times\mathcal{X}
\mid x\subsetneq y,\ \rk(x)<\rk(y)\}.
\end{aligned}
\]
\end{definition}

Thus, incidence edges run from a lower-rank cell to a higher-rank cell containing it.
In the notation of the incidence matrices introduced in Chapter~\ref{sec:CC}, the edges from $\mathcal{X}^r$ to $\mathcal{X}^k$, $r<k$, are precisely the nonzero entries of $B_{r,k}$.
The incidence graph therefore combines the supports of all incidence matrices, not only those between consecutive ranks.

The Hasse graph makes a different selection: it retains only containments with no intermediate cell.

\begin{definition}[Hasse graph of a combinatorial complex]
\label{def:hasse_cc}
Let $(S,\mathcal{X},\rk)$ be a combinatorial complex.
The \textbf{Hasse graph} associated with $\mathcal{X}$ is the directed graph
\[
\mathcal{H}_{\mathcal{X}}
=
\bigl(V(\mathcal{H}_{\mathcal{X}}),E(\mathcal{H}_{\mathcal{X}})\bigr)
\]
defined by
\[
V(\mathcal{H}_{\mathcal{X}})=\mathcal{X},
\qquad
E(\mathcal{H}_{\mathcal{X}})
=
\{(x,y)\in\mathcal{X}\times\mathcal{X}\mid x\prec y\}
\]
where $x\prec y$ means that $x\subsetneq y$ and there is no $z\in\mathcal{X}$ such that $x\subsetneq z \subsetneq y$.
\end{definition}

\begin{figure}
\begin{center}
\includegraphics[width=\linewidth]{\rootdir/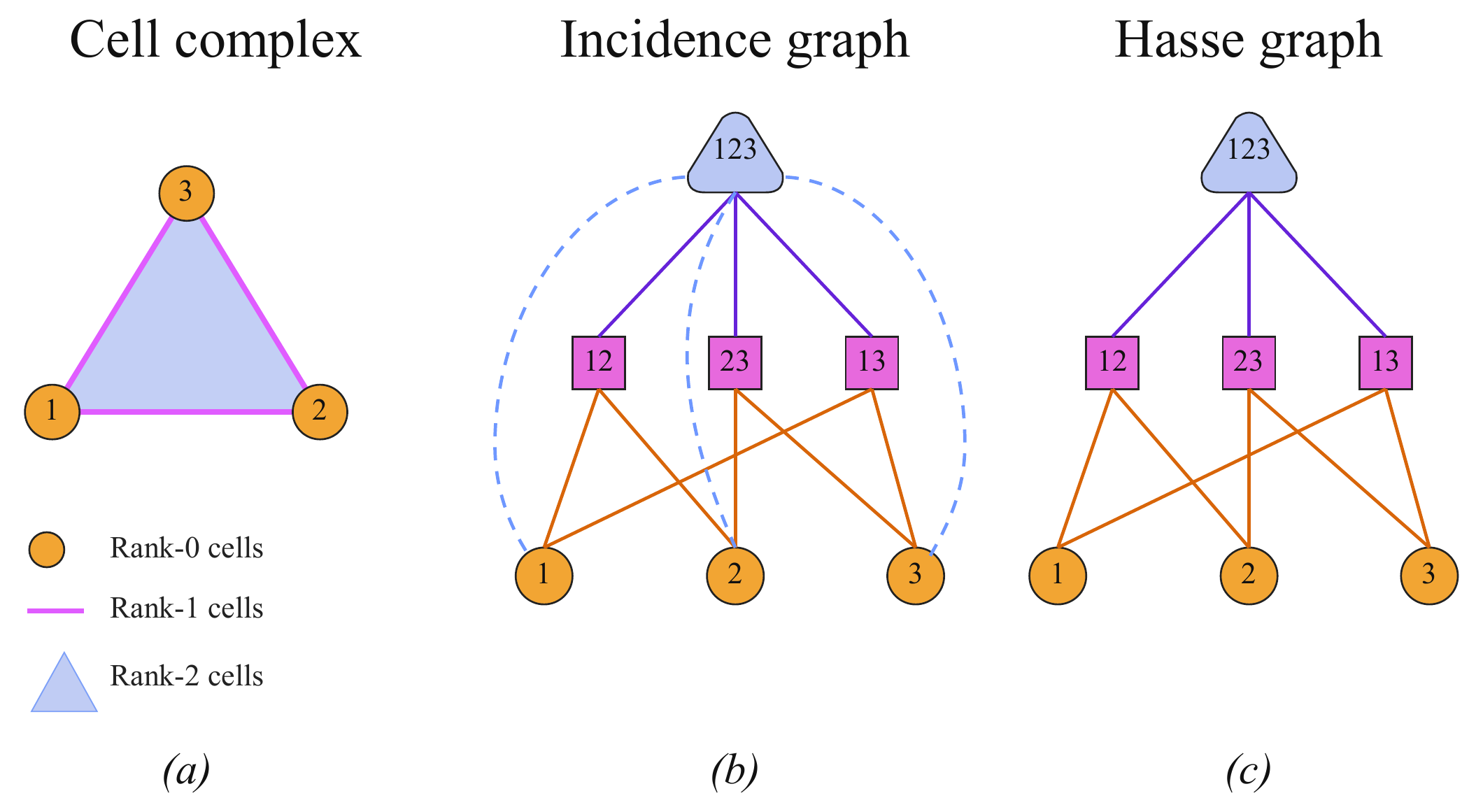}
\end{center}
\caption{\emph{Incidence and Hasse graph representations of a two-dimensional cell complex, with edges read upward from lower-rank to higher-rank cells.}
(a) The complex has three vertices, three edges, and one filled triangular face.
(b) Its incidence graph contains the relations encoded by $B_{0,1}$, $B_{1,2}$, and $B_{0,2}$; dashed edges indicate the direct vertex--face incidences.
(c) Its Hasse graph retains only cover relations, here given by the adjacent-rank incidences $B_{0,1}$ and $B_{1,2}$.
The vertex--face containments in (b) are not cover relations because an edge lies between each vertex and the face.}
\label{fig:incidence-hasse-graphs}
\end{figure}

Thus, the vertices of the Hasse graph $\mathcal{H}_{\mathcal{X}}$ are again the cells of the combinatorial complex, but its directed edges encode only the cover relations of the containment poset.
Unlike incidence, a cover relation need not change rank in a general \ac{cc}.
Consequently, the Hasse graph need not be a subgraph of the incidence graph.
Figure~\ref{fig:incidence-hasse-graphs} compares the two constructions on a two-dimensional cell complex.

\begin{remark}[What the Hasse graph forgets]
The Hasse graph is the canonical graph associated with the containment poset of a combinatorial complex, but it does not retain all information encoded in the combinatorial complex itself.
Passing from a \ac{cc} $(S,\mathcal{X},\rk)$ to its Hasse graph retains the cover relations, and hence the containment order, but it does not by itself encode the chosen rank function.
Moreover, from the point of view of \acp{ccnn}, the computational structure is not determined by containment alone: it is specified by chosen neighborhood functions on the cells, together with their associated neighborhood matrices and shift operators.
Thus the same containment poset and Hasse graph may support different computational structures.
\end{remark}

\begin{lemma}
\label{prop:transitive_closure_hasse}
Let $(S,\mathcal{X},\rk)$ be a combinatorial complex, and let $\mathcal{H}_{\mathcal{X}}$ be its Hasse graph.
Then, for $x,y\in\mathcal{X}$,
\[
x\subseteq y
\quad\Longleftrightarrow\quad
\text{there exists a directed path from $x$ to $y$ in $\mathcal{H}_{\mathcal{X}}$, possibly empty.}
\]
Equivalently, the inclusion order on $\mathcal{X}$ is the reflexive transitive closure of the directed edge relation of $\mathcal{H}_{\mathcal{X}}$.
\end{lemma}

\begin{proof}
By definition, the edges of $\mathcal{H}_{\mathcal{X}}$ are the cover relations in the finite poset $(\mathcal{X},\subseteq)$.
Hence every directed path in $\mathcal{H}_{\mathcal{X}}$ is a chain of containments, so it implies $x\subseteq y$.
Conversely, if $x\subsetneq y$, then, since the interval between $x$ and $y$ is finite, it contains a saturated chain
\[
x=x_0 \prec x_1 \prec \cdots \prec x_m=y,
\]
which gives a directed path from $x$ to $y$ in $\mathcal{H}_{\mathcal{X}}$.
The case $x=y$ is trivial.
\end{proof}

Lemma~\ref{prop:transitive_closure_hasse} shows that the Hasse graph fully captures the containment structure of a combinatorial complex: no inclusion information is lost when one passes from the poset to its cover graph.
The next section considers the important special case in which the chosen rank function is already determined by that containment structure, so that the Hasse graph determines the \ac{cc} up to isomorphism.

\section{The graded case: Hasse graphs as incidence backbones}
\label{sec:graded_special_case}

In general, the Hasse graph only tells us which cells sit immediately inside which other cells.
For an arbitrary combinatorial complex, that does not yet capture all the structure that matters for computation.
But there is an important special case in which the Hasse graph becomes much more informative: simplicial complexes, finite regular cell complexes representable as combinatorial complexes, and more generally all \acp{cc} in which the rank goes up by exactly one along every immediate containment.
These are among the most important higher-order domains in topological applications.

In this case, the Hasse graph is layered by rank, and every edge joins consecutive layers.
It is therefore a subgraph of the incidence graph, consisting precisely of the immediate incidence edges between neighboring ranks.
The proposition and corollary below make this precise: they show that, in this setting, the Hasse graph captures the usual incidence backbone and even determines the domain up to isomorphism.
This helps explain why Hasse-graph viewpoints are especially useful for simplicial and finite regular cell complexes.
At the same time, even on these domains one may wish to work with richer computational graphs, so later in this chapter we pass to more general dependency graphs and augmented Hasse graphs.

\begin{proposition}[Graded Hasse graphs and immediate incidence]
\label{prop:graded_hasse_incidence}
Let $(S,\mathcal{X},\rk)$ be a combinatorial complex such that the containment poset $(\mathcal{X},\subseteq)$ is graded by $\rk$.
Then, for $x,y\in\mathcal{X}$,
\[
x\prec y
\quad\Longleftrightarrow\quad
x\subsetneq y \text{ and } \rk(y)=\rk(x)+1.
\]
Consequently, for every $k$, the Hasse edges from $\mathcal X^k$ to $\mathcal X^{k+1}$ correspond to the nonzero entries of $B_{k,k+1}$.
Under the target-row/source-column convention, these directed Hasse edges are the dependencies represented by $B_{k,k+1}^{T}$, namely immediate down-incidence from $k$-cells to $(k+1)$-cells.
Reversing the Hasse edges gives the dependencies represented by $B_{k,k+1}$, namely immediate up-incidence.
\end{proposition}

\begin{proof}
If $x\prec y$, gradedness gives $\rk(y)=\rk(x)+1$.
Conversely, suppose $x\subsetneq y$ and $\rk(y)=\rk(x)+1$.
If there were $z\in\mathcal{X}$ with $x\subsetneq z\subsetneq y$, then, since the poset is finite, there would exist chains
\[
x = x_0 \prec x_1 \prec \cdots \prec x_m = z
\qquad\text{and}\qquad
z = y_0 \prec y_1 \prec \cdots \prec y_n = y
\]
with $m,n\geq 1$.
Since the poset is graded by $\rk$, each cover relation increases rank by one, so
\[
\rk(z)=\rk(x)+m
\qquad\text{and}\qquad
\rk(y)=\rk(z)+n.
\]
Hence $\rk(y)\geq \rk(x)+2$, contradicting $\rk(y)=\rk(x)+1$.
Hence $x\prec y$.
The statement about $B_{k,k+1}$ is then immediate from the definition of immediate incidence.
\end{proof}

\begin{corollary}
\label{cor:graded_hasse_determines_cc}
Let $(S,\mathcal X,\rk)$ be a combinatorial complex whose containment poset $(\mathcal X,\subseteq)$ is graded by $\rk$.
This includes the \acp{cc} arising from simplicial complexes and from finite regular cell complexes representable as combinatorial complexes.
The Hasse graph $\mathcal H_{\mathcal X}$ determines $(S,\mathcal X,\rk)$ up to \acs*{cc}-isomorphism.
\end{corollary}

\begin{proof}
For simplicial complexes, the standard rank $\rk(x)=|x|-1$ satisfies the stated hypotheses.
For finite regular cell complexes, the face poset is graded by cell dimension, and by Lemma~\ref{prop:transitive_closure_hasse} the Hasse graph determines this face poset; since a finite regular cell complex is determined by its face poset~\cite{hansen2019toward}, the claim follows in that case.

Now let $(S,\mathcal{X},\rk)$ be a combinatorial complex satisfying the stated hypotheses.
By Lemma~\ref{prop:transitive_closure_hasse}, the Hasse graph determines the containment poset $(\mathcal{X},\subseteq)$.
Its minimal elements are exactly the singleton cells, so the underlying vertex set is recovered up to relabeling, and each cell is recovered as the set of singleton cells below it.
Since the poset is graded by $\rk$ and singleton cells have rank $0$, the rank of each cell is recovered as the common length of any directed path from a minimal element below it to that cell.
Hence the Hasse graph determines $(S,\mathcal{X},\rk)$ up to \acs*{cc}-isomorphism.
\end{proof}

\begin{figure}
\begin{center}
\includegraphics[width=\linewidth]{\rootdir/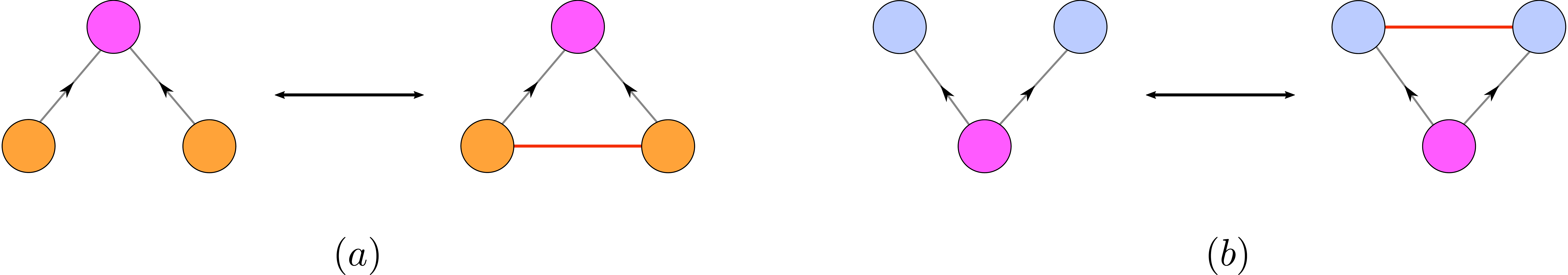}
\end{center}
\caption{\emph{Same-rank neighborhoods derived from adjacent-rank incidence in the graded case.}
Left: two rank-$k$ cells are $1$-adjacent when they share a rank-$(k+1)$ cell.
Right: two rank-$(k+1)$ cells are $1$-coadjacent when they share a rank-$k$ cell.
The horizontal edge is a derived neighborhood dependency and not part of the Hasse graph.}
\label{fig:adj-coadj-incidence}
\end{figure}

\begin{remark}[Why this case is especially useful]
This graded situation is one reason why simplicial complexes and finite regular cell complexes play such a prominent role in topological deep learning.
It is the higher-order analog of the familiar fact that many graph computations are built from node--edge incidence: once the Hasse graph lines up with rank, the standard incidence maps, and the same-rank adjacencies and coadjacencies derived from them, are already visible in this single graph.
Accordingly, a large part of the simplicial and cell-complex literature describes computations either directly along these consecutive-rank incidences or along same-rank neighborhoods derived from them; see, for example, \cite{barbarossa2020topological,ebli2020simplicial,bunch2020simplicial,roddenberry2021principled,bodnar2021mpsn,hajijcell,schaub2021signal}.
This explains the usefulness of Hasse-graph representations in the graded setting.
\end{remark}
The same graded incidence backbone explains why $1$-adjacency and $1$-coadjacency can be visualized as two-step patterns through the Hasse graph; see Figure~\ref{fig:adj-coadj-incidence}.

However, a graded face poset is not part of the definition of a combinatorial complex, and many important examples of \acp{cc} do not satisfy this property.
In a general \ac{cc}, the rank function is only required to be order-preserving.
Thus, there may be cover relations $x\prec y$ for which $\rk(y)-\rk(x)\neq 1$, including equal-rank cover relations.
In such cases, the Hasse graph is still defined by containment relations, but it no longer coincides with a purely consecutive-rank incidence picture, and in particular does not cleanly decompose into adjacent rank layers.
Put differently, defining the Hasse graph by the rule ``rank goes up by one'' would miss genuine cover relations.
For the general theory, rank-sensitive computational structure must therefore be handled separately through chosen neighborhood functions, neighborhood matrices, and shift operators.
This is why, in the following sections, we distinguish the canonical Hasse graph from the model-dependent dependency graphs induced by the chosen neighborhood data.

\section{Neighborhood structure and computational dependency graphs}
\label{sec:cc_dependency_graphs}

The computations of a \ac{ccnn} are governed not merely by containment, but by the chosen neighborhood structure on the cells of the combinatorial complex.
Once a neighborhood structure is fixed, it induces a graph of computational dependencies.

\subsection{Dependency graphs}
\label{sec:dependency_graphs}

Let $\mathcal{X}$ be the set of cells of a combinatorial complex, and let $\mathcal{N}=\{N_1,\dots,N_m\}$ be a family of neighborhood functions on $\mathcal{X}$, where each $N_i\colon\mathcal{X}\to\mathcal{P}(\mathcal{X})$.
These neighborhood functions specify, for each target cell $t$, which source cells are allowed to send information to $t$ under the chosen model.
Throughout this section, dependency edges are oriented from source cells to target cells.

\begin{definition}[Computational dependency graph]
\label{def:dependency_graph}
Let $(S,\mathcal{X},\rk)$ be a combinatorial complex, and let $\mathcal{N}=\{N_1,\dots,N_m\}$ be a family of neighborhood functions on $\mathcal{X}$.
The \textbf{computational dependency graph} induced by $\mathcal{N}$ is the directed graph
\[
\mathcal{G}_{\mathcal{N}}
=
(\mathcal{X},E_{\mathcal{N}})
\]
with edge set
\[
E_{\mathcal{N}}
=
\bigcup_{i=1}^m
\{(s,t)\in\mathcal{X}\times\mathcal{X}\mid s\in N_i(t)\}.
\]
\end{definition}

\begin{remark}[Matrix supports and dependency edges]
When a neighborhood function is implemented by a neighborhood matrix or shift operator, the dependency graph is the directed sparsity pattern of that operator.
For a push-forward $\mathcal{C}^k(\mathcal{X})\to\mathcal{C}^l(\mathcal{X})$, the graph has source vertices in $\mathcal{X}^k$ and target vertices in $\mathcal{X}^l$.
An edge $s\to t$ is present exactly when the operator allows the feature at the source cell $s$ to enter the update of the target cell $t$.
Thus dependency edges are not extra structure added after the fact; they are the source-target support of the operator that is being evaluated.

A simple dependency graph only tells us that a source cell can send information to a target cell.
Sometimes it is also important to remember why they are connected, for example by incidence, adjacency, or another neighborhood relation.
This information can be retained by labeling the dependency edges, as in the interaction quivers of Chapter~\ref{chap:sheaf-learning}, while the expanded computation graph additionally tracks where each interaction occurs in the tensor diagram.
\end{remark}

This graph depends on the choice of neighborhood structure and is therefore not canonical in general.
Different \ac{ccnn} architectures built on the same combinatorial complex may induce different dependency graphs.

\subsection{Augmented Hasse graphs}
\label{sec:dependency_vs_hasse}

The Hasse graph $\mathcal{H}_{\mathcal{X}}$ encodes cover relations coming from immediate containment.
By contrast, the dependency graph $\mathcal{G}_{\mathcal{N}}$ represents the dependencies induced by the neighborhoods used by the model and is therefore the relevant graph-theoretic viewpoint for computations.
In some applications, the neighborhood structure is chosen so that every computational dependency is induced either by a cover relation or by a small number of additional edges derived from containment.
In that case, the dependency graph may be realized as a subgraph of an augmented Hasse graph.

\begin{definition}[Augmented Hasse graph]
\label{def:augmented_hasse_cc}
Let $(S,\mathcal{X},\rk)$ be a combinatorial complex with Hasse graph $\mathcal{H}_{\mathcal{X}}=(\mathcal{X},E_{\mathrm{cov}})$, and let $\mathcal{N}=\{N_1,\dots,N_m\}$ be a family of neighborhood functions on $\mathcal{X}$.
The \textbf{augmented Hasse graph} associated with $\mathcal{N}$ is the directed graph
\[
\widetilde{\mathcal{H}}_{\mathcal{X},\mathcal{N}}
=
(\mathcal{X},E_{\mathrm{cov}}\cup E_{\mathcal{N}}),
\]
where $E_{\mathcal{N}}$ is the edge set from Definition~\ref{def:dependency_graph}.
\end{definition}

\begin{figure}[t]
\begin{center}
\includegraphics[width=\linewidth]{\rootdir/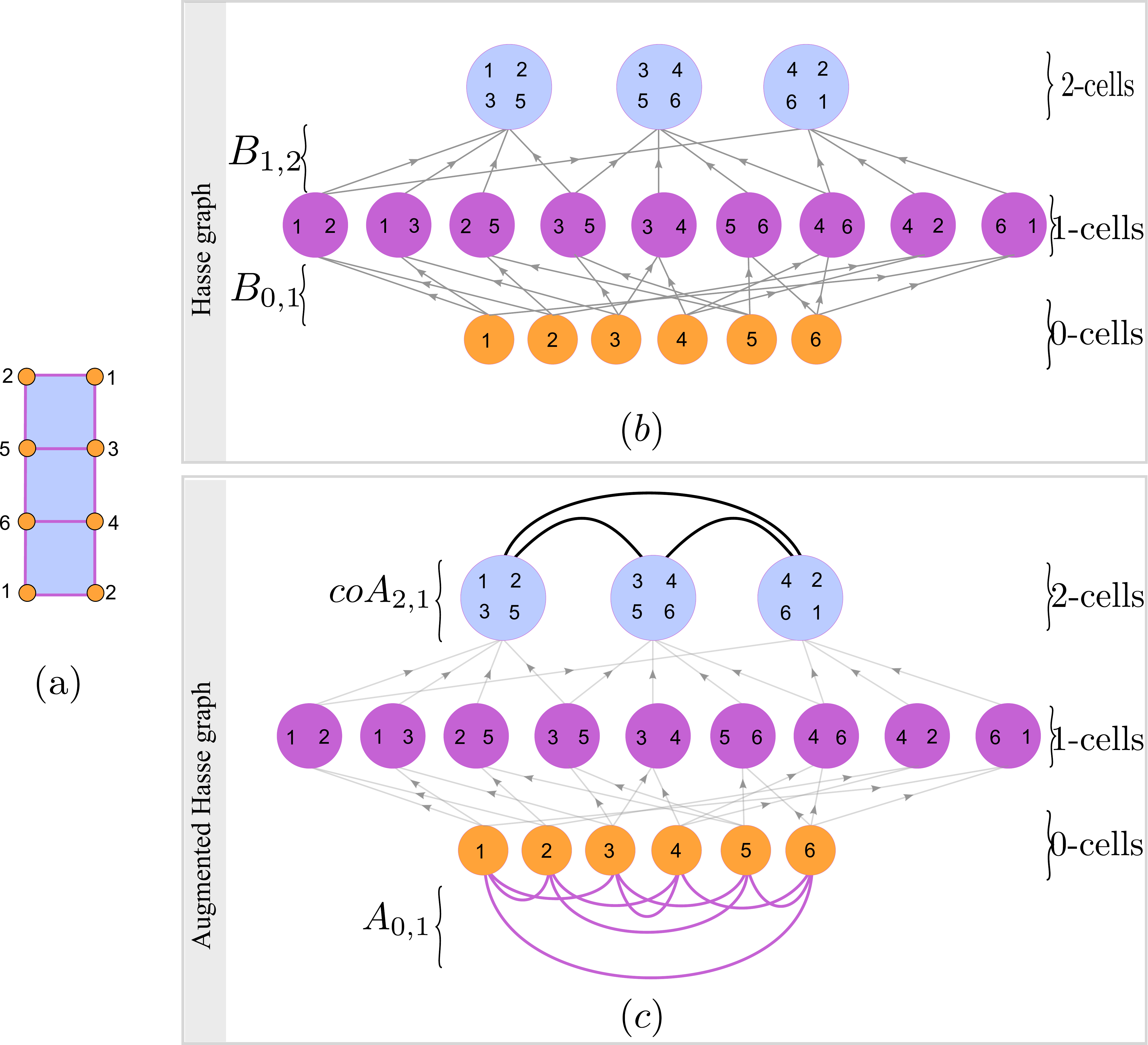}
\end{center}
\caption{\emph{Canonical and augmented graph views of a combinatorial complex.}
(a) A two-dimensional combinatorial complex, illustrated by a small example based on a M\"obius strip, with cells of ranks $0$, $1$, and $2$.
(b) The Hasse graph of the complex: vertices are cells and directed edges are cover relations $x\prec y$ in the containment poset.
In this graded example, these cover relations coincide with adjacent-rank incidences, equivalently with the supports of $B_{0,1}$ and $B_{1,2}$.
(c) An augmented Hasse graph obtained after choosing additional same-rank neighborhood operators, here the $0$-cell adjacency operator $A_{0,1}$ and the $2$-cell coadjacency operator $coA_{2,1}$.
These additional edges are not part of the canonical Hasse graph; they represent model-dependent computational dependencies.}
\label{fig:hasse-diagram}
\end{figure}

Figure~\ref{fig:hasse-diagram} illustrates this construction on a graded combinatorial complex.
By construction, the computational dependency graph $\mathcal{G}_{\mathcal{N}}$ is a subgraph of the augmented Hasse graph $\widetilde{\mathcal{H}}_{\mathcal{X},\mathcal{N}}$.
The latter simply combines the canonical cover edges with the model-dependent neighborhood edges.

\begin{remark}
The augmentation is application-dependent because a combinatorial complex does not prescribe a unique computational graph.
Once a neighborhood structure is selected, the augmented Hasse graph combines the corresponding cell-level dependencies with the canonical cover edges.
\end{remark}

\begin{example}[Graph views for representation learning]
\label{ex:graph_views_representation_learning}
A graph-representation method may be applied to the Hasse graph, an augmented Hasse graph, or a rank-restricted subgraph, with the resulting node embeddings interpreted as embeddings of the corresponding cells.
The graph remains a derived object constructed from the cells, ranks, and relations of the combinatorial complex.
TopoEmbedX provides higher-order representation-learning methods on topological domains using selected neighborhood relations.
\end{example}

\subsection{CCNN computations as message passing on dependency graphs}
\label{sec:ccnn_as_mp_on_dependency_graphs}

A cochain push-forward can be evaluated as message passing on its dependency graph.
Each source cell sends a transformed feature along the corresponding dependency edge, and each target cell aggregates the incoming messages.

\begin{theorem}[Push-forwards can be evaluated by message passing on dependency graphs]
\label{prop:operator_dependency_graph}
Let $(S,\mathcal{X},\rk)$ be a combinatorial complex, let $d_{\mathrm{in}},d_{\mathrm{out}}\in\mathbb Z_{>0}$, and let
\[
\mathcal F^{k,l}_{S,\oplus,\alpha_W}\colon
\mathcal C^k(\mathcal X,\mathbb R^{d_{\mathrm{in}}})
\longrightarrow
\mathcal C^l(\mathcal X,\mathbb R^{d_{\mathrm{out}}})
\]
be a cochain push-forward with shift operator $S$ and associated neighborhood function $\mathcal N_{\mathcal X}$ on $\mathcal X$.
Let $\mathcal G_{\mathcal F}$ be the computational dependency graph induced by $\mathcal N_{\mathcal X}$ in the sense of Definition~\ref{def:dependency_graph}.
Equivalently, its active edges are the source-target dependencies from rank-$k$ cells to rank-$l$ cells used by the push-forward.
Then the computation of $\mathcal F^{k,l}_{S,\oplus,\alpha_W}$ may be realized as message passing on the graph $\mathcal G_{\mathcal F}$.
\end{theorem}

\begin{proof}
Let $\mathbf H\in\mathcal C^k(\mathcal X,\mathbb R^{d_{\mathrm{in}}})$, and let $\mathbf K\in\mathcal C^l(\mathcal X,\mathbb R^{d_{\mathrm{out}}})$ be the cochain obtained by the following message-passing rule.
For each edge $s\to t$ in $\mathcal G_{\mathcal F}$, define the message
\[
m_{s\to t}
=
S_{\mathcal X;t,s}\alpha_W(\mathbf H(s)).
\]
Each target cell $t\in\mathcal X^l$ aggregates its incoming messages by the aggregation function $\oplus$:
\[
\mathbf K(t)
=
\bigoplus_{s:s\to t\text{ in }\mathcal G_{\mathcal F}}m_{s\to t}.
\]
The incoming neighbors of $t$ in $\mathcal G_{\mathcal F}$ are exactly the cells $s\in\mathcal N_{\mathcal X}(t)$, hence
\[
\mathbf K(t)
=
\bigoplus_{s\in\mathcal N_{\mathcal X}(t)}
S_{\mathcal X;t,s}\alpha_W(\mathbf H(s))
=
\mathcal F^{k,l}_{S,\oplus,\alpha_W}(\mathbf H)(t).
\]
Thus, applying the push-forward is equivalent to sending messages along the edges of $\mathcal G_{\mathcal F}$ and aggregating them at the target cells.
\end{proof}
Many \acp{ccnn} in this book combine multiple push-forwards through a tensor diagram, leading to the following corollary.

\begin{corollary}[Push-forward \acs*{ccnn} computations can be evaluated as message passing on induced dependency graphs]
\label{thm:ccnn_reduce_dependency_graph}
Let $\CCN_{\mathbb{T}}$ be a \ac{ccnn} represented by a tensor diagram $\mathbb{T}$ whose edges are labeled by cochain push-forwards.
Fix a combinatorial complex $(S,\mathcal{X},\rk)$, and evaluate $\CCN_{\mathbb{T}}$ on $\mathcal{X}$.
By keeping the cochains attached to distinct nodes of $\mathbb{T}$ as distinct signals, we can realize this computation as a sequence of message-passing steps on the dependency graphs of the corresponding push-forward operators.
\end{corollary}
\begin{proof}
Apply Theorem~\ref{prop:operator_dependency_graph} to each tensor-diagram edge in topological order; merge nodes combine their incoming cochains cell-wise and introduce no additional cell-to-cell dependencies.
\end{proof}
\begin{remark}
Equivalently, we can think of this as message passing on the augmented Hasse graph associated with the neighborhood structure used by $\mathbb{T}$, where in every message-passing step only a subset of edges is used.
This union graph represents only the possible cell-to-cell communication; the tensor diagram still supplies the order of operations and keeps distinct cochains separate, even when they have the same rank.
\end{remark}

\subsection{Expanded computation graphs}
\label{sec:expanded_computation_graphs}

A tensor diagram represents cochain-level stages, whereas a dependency graph specifies cell-level communication for one push-forward.
The expanded computation graph combines these descriptions by pairing each tensor-diagram node with every cell of the matching rank.
This distinction is needed when different tensor-diagram nodes carry different cochains on the same rank.

\begin{definition}[Expanded computation graph]
\label{def:expanded_computation_graph}
Let $\CCN_{\mathbb{T}}$ be a \ac{ccnn} represented by a tensor diagram $\mathbb{T}$ whose edges are labeled by cochain push-forwards.
Fix a combinatorial complex $(S,\mathcal{X},\rk)$.
For a node $v\in V(\mathbb{T})$, let $k_v$ denote its rank label.
The \textbf{expanded computation graph} of $\mathbb{T}$ on $\mathcal{X}$ is an edge-labeled directed graph $\operatorname{Comp}_{\mathcal{X}}(\mathbb{T})$ whose expanded edges retain the identity of their parent tensor-diagram edges.
Its vertices are pairs $(v,x)$, where $v$ is a tensor-diagram node and $x\in\mathcal{X}^{k_v}$ is a cell of the matching rank.
Its edges are obtained from the push-forward edges of $\mathbb{T}$: if $e:u\to v$ is labeled by a push-forward with associated neighborhood function $\mathcal{N}_{e,\mathcal{X}}$, then for every target cell $t\in\mathcal{X}^{k_v}$ and every source cell $s\in\mathcal{N}_{e,\mathcal{X}}(t)$ we add an edge
\[
(e,s,t):(u,s)\to(v,t).
\]
If the tensor diagram permits parallel edges, $\operatorname{Comp}_{\mathcal X}(\mathbb T)$ is understood as a directed multigraph.
\end{definition}

Thus, the expanded computation graph is obtained by replacing each tensor-diagram node $v$ by one copy of the rank-$k_v$ cells, and each tensor-diagram edge $e$ by the dependency relation of the push-forward labeling $e$.
The edge label $e$ is part of the data because two different tensor-diagram edges may induce the same cell-level relation while carrying different signals or parameters.
In the example below, we use rank-marked cell names $x_i^k$, where the superscript records the rank of the cell and the subscript distinguishes cells of the same rank.

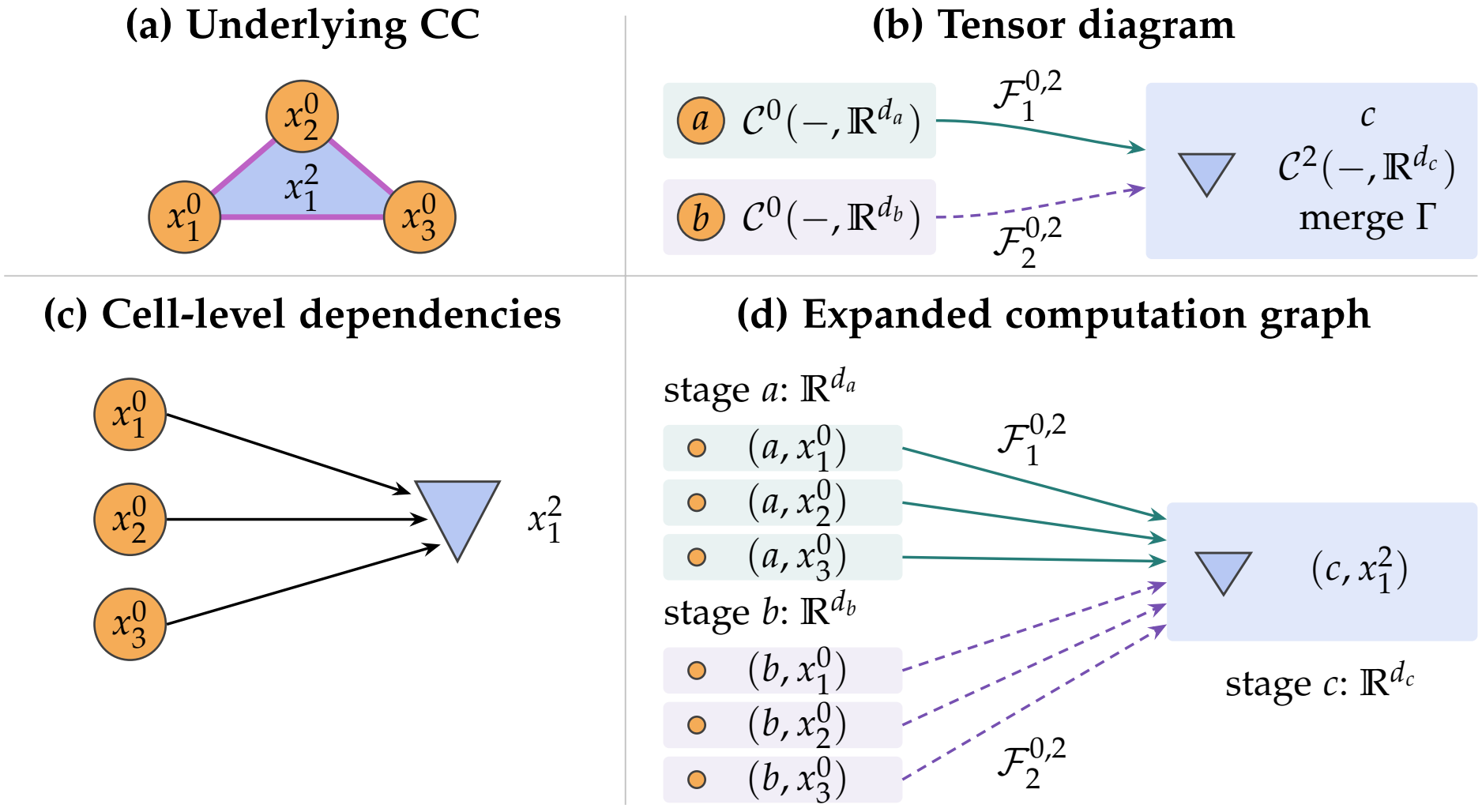
\begin{figure}
\centering
\adjustbox{max width=\maxfigurewidth}{\begingroup
\definecolor{ecgRankZero}{HTML}{F5AC57}
\definecolor{ecgRankOne}{HTML}{BD62C5}
\definecolor{ecgRankTwo}{HTML}{B7C8F3}
\definecolor{ecgStageA}{HTML}{267D78}
\definecolor{ecgStageB}{HTML}{7650B1}

\begin{tikzpicture}[
  x=1pt, y=1pt,
  every node/.style={inner sep=0pt, font=\footnotesize},
  heading/.style={font=\small\bfseries},
  divider/.style={draw=black!24, line width=0.35pt},
  arrow/.style={-{Stealth[length=4.4pt,width=3.4pt]}, line width=0.65pt},
  stage a/.style={arrow, draw=ecgStageA},
  stage b/.style={arrow, draw=ecgStageB, dash pattern=on 2.4pt off 1.7pt},
  vertex/.style={circle, draw=black!75, fill=ecgRankZero,
    line width=0.5pt, minimum size=17pt},
  face/.style={draw=black!75, fill=ecgRankTwo, line width=0.55pt},
  strip/.style={rounded corners=1.4pt}
]
\draw[divider] (0,114) -- (351,114) (148,-12) -- (148,176);
\node[heading] at (71,173) {(a) Underlying CC};
\node[heading] at (250,173) {(b) Tensor diagram};
\node[heading] at (71,104) {(c) Cell-level dependencies};
\node[heading] at (250,104) {(d) Expanded computation graph};

\coordinate (p) at (43,128);
\coordinate (q) at (71,152);
\coordinate (r) at (99,128);
\filldraw[fill=ecgRankTwo, draw=ecgRankOne, line width=1.35pt, line join=round]
  (p) -- (q) -- (r) -- cycle;
\node[vertex] at (p) {$x_1^0$};
\node[vertex] at (q) {$x_2^0$};
\node[vertex] at (r) {$x_3^0$};
\node at (71,135) {$x_1^2$};

\fill[strip, ecgStageA!10] (157,142) rectangle (222,160);
\fill[strip, ecgStageB!10] (157,119) rectangle (222,137);
\fill[strip, ecgRankTwo!42] (272,118) rectangle (351,160);
\node[vertex, minimum size=11pt] at (166,151) {$a$};
\node[vertex, minimum size=11pt] at (166,128) {$b$};
\node at (197.5,151) {$\mathcal C^0(-,\mathbb R^{d_a})$};
\node at (197.5,128) {$\mathcal C^0(-,\mathbb R^{d_b})$};
\path[face] (280,143) -- (293,143) -- (286.5,133) -- cycle;
\node at (325,152) {$c$};
\node at (325,140) {$\mathcal C^2(-,\mathbb R^{d_c})$};
\node at (325,127) {merge $\Gamma$};

\draw[stage a] (222,151) .. controls (239,151) and (252,147) .. (272,144);
\draw[stage b] (222,128) .. controls (239,128) and (252,132) .. (272,135);
\node at (244,157) {$\mathcal F^{0,2}_1$};
\node at (244,122) {$\mathcal F^{0,2}_2$};

\node[vertex] (dep1) at (30,81) {$x_1^0$};
\node[vertex] (dep2) at (30,56) {$x_2^0$};
\node[vertex] (dep3) at (30,31) {$x_3^0$};
\path[face] (98,65) -- (118,65) -- (108,46) -- cycle;
\node at (129,56) {$x_1^2$};

\draw[arrow] (dep1.east) -- (97,62);
\draw[arrow] (dep2.east) -- (101,56);
\draw[arrow] (dep3.east) -- (104,50);

\node[anchor=west] at (157,87) {stage $a$: $\mathbb R^{d_a}$};
\node[anchor=west] at (157,34) {stage $b$: $\mathbb R^{d_b}$};
\foreach \cell/\row/\upper/\lower in {1/73/56/41,2/60/51/36,3/47/46/31} {
  \pgfmathsetmacro{\lowerrow}{\row-53}
  \fill[strip, ecgStageA!10] (157,\row-5.5) rectangle (214,\row+5.5);
  \fill[strip, ecgStageB!10] (157,\lowerrow-5.5) rectangle (214,\lowerrow+5.5);
  \node[vertex, minimum size=4pt] at (165,\row) {};
  \node[vertex, minimum size=4pt] at (165,\lowerrow) {};
  \node at (189,\row) {$(a,x_\cell^0)$};
  \node at (189,\lowerrow) {$(b,x_\cell^0)$};
  \draw[stage a] (214,\row) -- (277,\upper);
  \draw[stage b] (214,\lowerrow) -- (277,\lower);
}
\fill[strip, ecgRankTwo!42] (277,27) rectangle (351,60);
\path[face] (284,48) -- (297,48) -- (290.5,38) -- cycle;
\node at (323,44) {$(c,x_1^2)$};
\node at (314,17) {stage $c$: $\mathbb R^{d_c}$};

\node at (245,75) {$\mathcal F^{0,2}_1$};
\node at (245,-2) {$\mathcal F^{0,2}_2$};

\end{tikzpicture}\endgroup}
\caption{\emph{Expanded computation graph for two same-rank input cochains pushed to a common merge node.}
The cell-level dependency graph forgets which input cochain produced a message, whereas the expanded computation graph records both the tensor-diagram node and the cell.
(a) The underlying \acs*{cc} has three $0$-cells $x_1^0,x_2^0,x_3^0$ and one $2$-cell $x_1^2$.
(b) The tensor diagram pushes two rank-$0$ cochains, with feature dimensions $d_a$ and $d_b$, to a rank-$2$ merge node with feature dimension $d_c$.
(c) Both push-forwards induce the same cell-level dependencies $x_1^0,x_2^0,x_3^0\to x_1^2$.
(d) The expanded graph keeps separate vertices \((a,x_i^0)\) and \((b,x_i^0)\), so messages from the two input cochains remain distinct.
}
\label{fig:expanded-computation-graph}
\end{figure}

Figure~\ref{fig:expanded-computation-graph} illustrates this distinction with a minimal example.

\begin{theorem}[Expanded computation graphs realize tensor diagrams on a given \acs*{cc}]
\label{thm:expanded_computation_graph_realization}
Let $\CCN_{\mathbb{T}}$ be a \ac{ccnn} represented by a tensor diagram $\mathbb{T}$ whose edges are labeled by cochain push-forwards.
For every fixed combinatorial complex $(S,\mathcal{X},\rk)$, the computation of $\CCN_{\mathbb{T}}$ on $\mathcal{X}$ can be carried out on the expanded computation graph $\operatorname{Comp}_{\mathcal{X}}(\mathbb{T})$.
\end{theorem}

\begin{proof}
Evaluate the tensor diagram in a topological order.
Each push-forward edge $e:u\to v$ is realized on the corresponding $e$-labeled edges of $\operatorname{Comp}_{\mathcal{X}}(\mathbb{T})$ by Theorem~\ref{prop:operator_dependency_graph}.
At merge nodes, the incoming cochains are combined cell-wise, as in Definition~\ref{exact_definition_merge_node}, so no additional cell-to-cell dependencies are needed.
Thus the expanded computation graph contains exactly the dependencies required to evaluate every tensor-diagram edge and merge node.
\end{proof}

The expanded computation graph has two natural projections.
The map $(v,x)\mapsto v$ identifies the tensor-diagram stage associated with each expanded vertex and maps each expanded edge to its parent tensor-diagram edge.
It recovers the entire tensor diagram when every represented rank set is nonempty and every tensor-diagram edge has at least one cell-level dependency.
The second projection, $(v,x)\mapsto x$, forgets the stage of the computation and keeps only the underlying cell.
Parallel or differently labeled expanded edges are identified when the tensor-diagram coordinate is forgotten.
Under this projection, the expanded computation graph collapses to the union of the dependency graphs of the push-forwards; after adding the cover edges of the Hasse graph, this cell-level shadow sits inside the corresponding augmented Hasse graph.
Thus, the augmented Hasse graph is a cell-level shadow of the expanded computation graph, whereas the expanded computation graph records the actual computational bookkeeping.
In particular, a directed path from an input vertex $(v,x)$ to an output vertex $(w,y)$ indicates a possible route by which the feature at cell $x$ can influence the feature at cell $y$ in the evaluated tensor diagram.
Consequently, two tensor diagrams may have the same cell-level dependency graph while having different expanded computation graphs and may therefore have different computational behavior.

\begin{example}[Two same-rank cochains merged after push-forward]
\label{ex:expanded_computation_graph_two_inputs}
Consider the \ac{cc} and tensor diagram in Figure~\ref{fig:expanded-computation-graph}.
The two source nodes $a$ and $b$ carry different $0$-cochains supported on the same cells $x_1^0,x_2^0,x_3^0$, and both push-forwards use the neighborhood $\mathcal{N}_{\mathcal{X}}(x_1^2)=\{x_1^0,x_2^0,x_3^0\}$.
The expanded computation graph therefore contains the vertices $(a,x_i^0)$ and $(b,x_i^0)$ for $i=1,2,3$, together with $(c,x_1^2)$, and the edges
\[
(a,x_i^0)\longrightarrow(c,x_1^2),
\qquad
(b,x_i^0)\longrightarrow(c,x_1^2),
\qquad i=1,2,3.
\]
Projection to the cell coordinate collapses each pair of arrows to the same dependency $x_i^0\to x_1^2$, whereas the expanded graph remembers which input cochain produced each message.
\end{example}

\begin{remark}[Fiber-product viewpoint]
The vertex set of the expanded computation graph is the fiber product $V(\mathbb{T})\times_{\mathbb{Z}_{\geq 0}}\mathcal{X}$ of the rank map $v\mapsto k_v$ on tensor-diagram nodes with the rank map $\rk\colon\mathcal{X}\to\mathbb{Z}_{\geq 0}$ on cells.
Its edge set is the disjoint union, over the tensor-diagram edges, of their cell-level dependency relations.
\end{remark}

\subsection{What cell-level graphs forget}
\label{sec:graph_views_not_reductions}

The preceding graph views should not be interpreted as replacements for the underlying \ac{cc} or \ac{ccnn}.
A dependency graph specifies which cell pairs may communicate, and an augmented Hasse graph adds those dependencies to the canonical cover graph.
Neither specifies the full \ac{ccnn} architecture unless the tensor-diagram stages, operator labels, ranks, feature dimensions, and order of operations are retained.

The example above shows what is missing:
After projection to the cell coordinate, the two push-forwards \(e_1\) and \(e_2\) induce the same dependencies \(x_i^0\to x_1^2\).
A cell-level graph that retains only these arrows cannot distinguish whether a message came from the \(a\)-cochain or the \(b\)-cochain, whether the two maps use different weights, or how their outputs are combined at the merge node.
To make such a graph description equivalent to the \ac{ccnn} computation, one must carry along stage labels, operator labels, ranks, feature dimensions, and the tensor-diagram order.
Once these data are restored, the representation is essentially the expanded computation graph rather than a plain graph on the cells.

An unlabeled cell-level dependency graph may admit automorphisms that do not preserve rank, containment, neighborhood type, or operator labels and therefore need not arise from \acs*{cc}-isomorphisms.
These data must be retained when graph relabelings are intended to represent \acs*{cc}-isomorphisms.
In the graded Hasse setting of Corollary~\ref{cor:graded_hasse_determines_cc}, rank and containment can instead be recovered from the directed Hasse graph itself.

\section{Architectural interpretations of augmented Hasse views}
\label{sec:hasse_cc_pooling}
In the following subsections, we give two interpretations of the augmented Hasse graph view of a \ac{ccnn} computation.
\subsection{Pooling and unpooling}

The augmented Hasse view separates canonical cover edges from additional computational dependencies.
When a pooling or unpooling dependency is a cover relation, the update can be performed along a Hasse edge.
Otherwise, the required dependency appears as an added edge in the augmented Hasse graph.

\begin{figure}
\begin{center}
\includegraphics[width=0.3\linewidth]{\rootdir/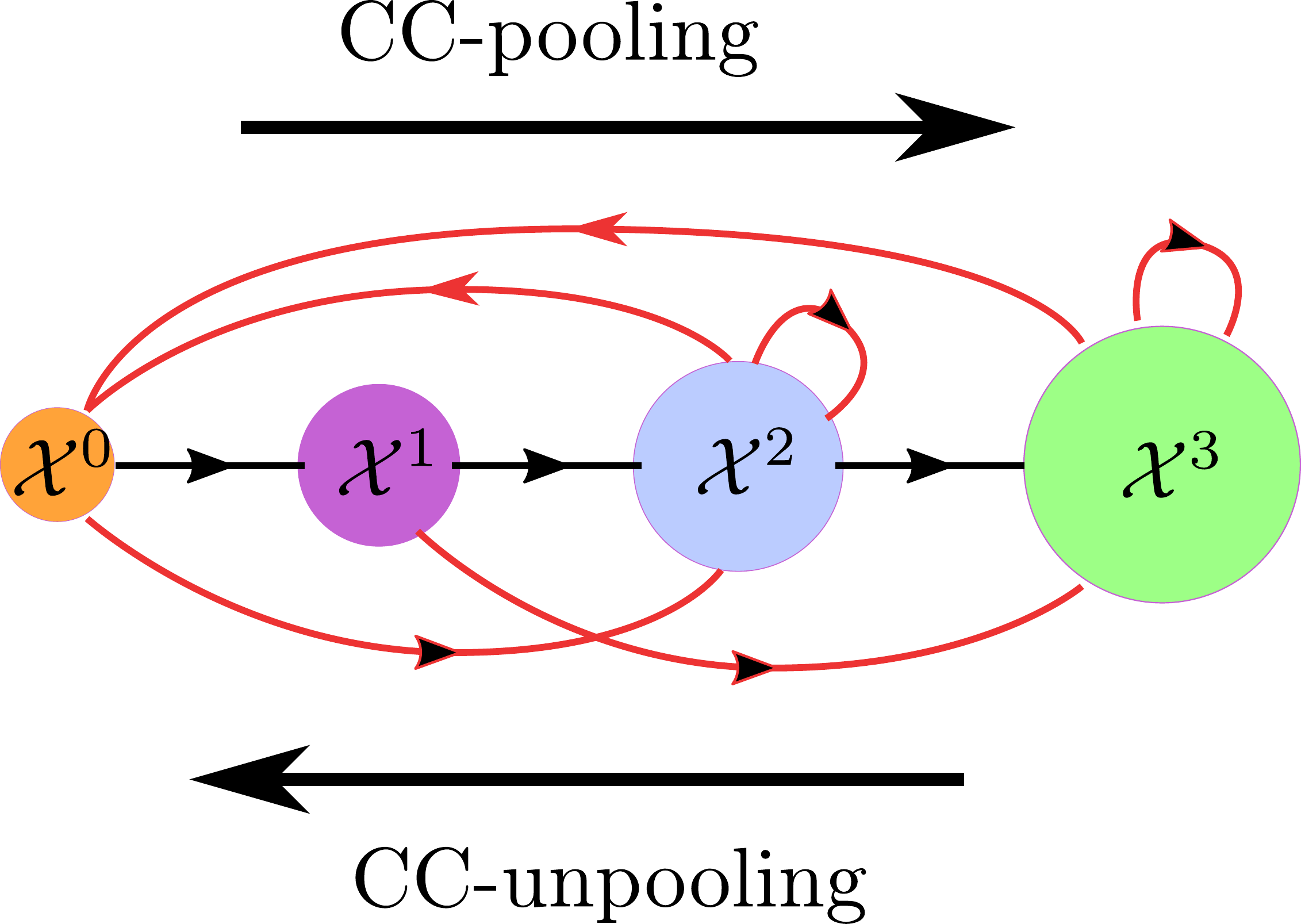}
\end{center}
\caption{\emph{Rank-compressed schematic of \acs*{cc} pooling and unpooling operations viewed on the augmented Hasse graph of a \acs*{cc}.}
Each displayed vertex represents a group of cells in the underlying \acs*{cc}, organized by rank; black edges represent cover
relations (edges of the Hasse graph), while red edges represent additional dependencies induced by the
neighborhood operators used for pooling and unpooling. \acs*{cc}-pooling corresponds to pushing a signal upward in
rank (from lower-rank to higher-rank vertices) along the edges specified by the pooling operator, whereas
\acs*{cc}-unpooling pushes information downward in rank (from higher-rank to lower-rank vertices) along the edges
specified by the unpooling operator.}
\label{fig:hasse-diagram-pooling}
\end{figure}

Recall that \acs*{cc}-pooling (Definition~\ref{pooling_exact_definition}) maps a cochain (signal) supported on a collection of lower-rank cells to a cochain supported on higher-rank cells by aggregating information along the dependencies specified by the pooling operator.
Similarly, \acs*{cc}-unpooling (Definition~\ref{unpooling_exact_definition}) propagates information in the opposite direction, from higher-rank cells to lower-rank ones, according to the dependencies specified by the unpooling operator.
When the relevant dependencies coincide with cover relations, these updates can be viewed as message passing along edges of the Hasse graph.
More generally, pooling and unpooling may rely on adjacency or other neighborhood relations that are not cover relations; in that case, the required interactions are realized on the \emph{augmented} Hasse graph by including the edges induced by the corresponding neighborhood operators.
Figure~\ref{fig:hasse-diagram-pooling} illustrates this viewpoint with an example.

\subsection{Uniform message passing versus tensor-diagram architectures}
\label{sec:hasse_merge_nodes}

Chapter~\ref{homp-merge} compared layer-wise higher-order message passing with \acp{ccnn} assembled from elementary tensor operations.
Selected push-forwards and merge nodes can represent rank-specific computational patterns that do not require a uniform update at every represented rank.

\begin{figure}
\begin{center}
\includegraphics[width=\linewidth]{\rootdir/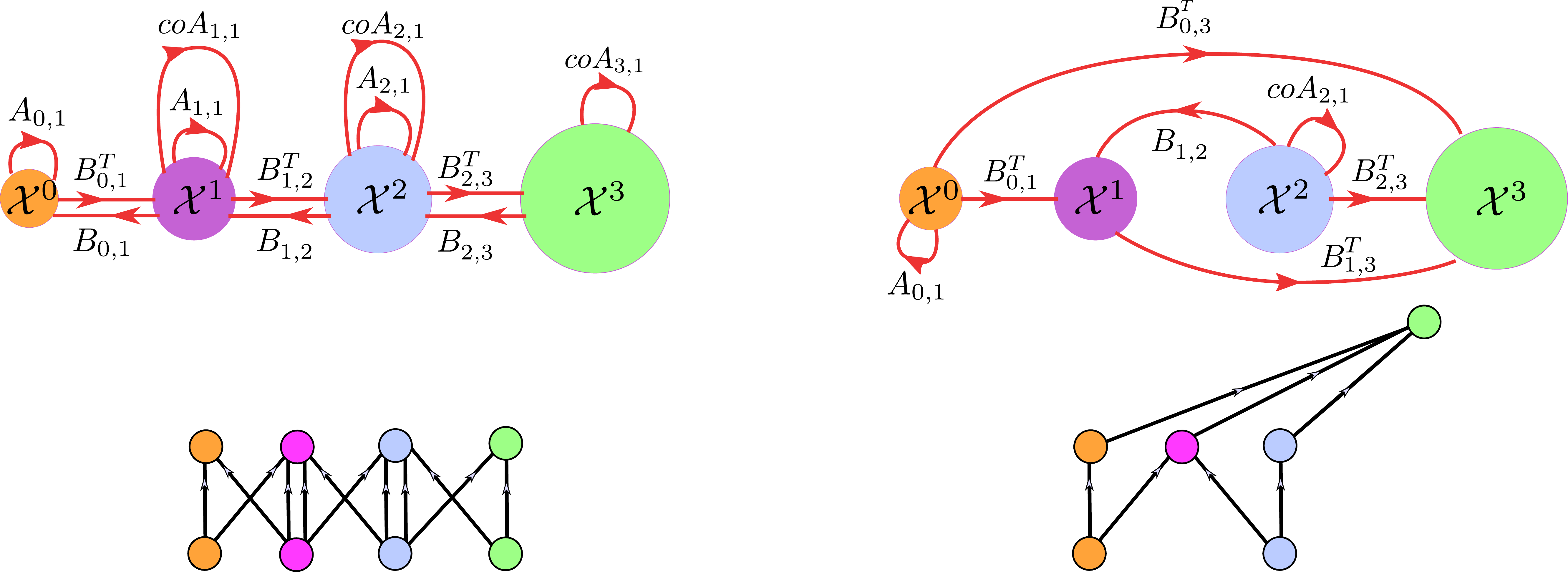}
\end{center}
\caption{\emph{Rank-compressed augmented Hasse views (top) and simplified tensor diagrams (bottom) for two \acsp*{ccnn}.}
In the upper schematics, each colored node represents all cells of one rank, not a single cell.
Left: the illustrated uniform higher-order message-passing architecture updates every represented rank using a fixed family of neighborhood operators.
Right: a tensor diagram built from selected push-forwards and merge nodes yields a sparser, architecture-specific dependency pattern.}
\label{fig:hasse-diagram-examples}
\end{figure}

The same distinction can be highlighted through augmented Hasse graphs.
Figure~\ref{fig:hasse-diagram-examples} gives rank-compressed schematics of the augmented Hasse graph views induced by the two kinds of tensor diagrams.

In the illustrated uniform scheme on the left, the input tuple contains cochains on all ranks, and each iteration updates all of these ranks using a fixed family of neighborhood functions.
These are properties of the depicted architecture rather than requirements of higher-order message passing in general.
Its rank-compressed augmented Hasse view therefore has a relatively uniform edge pattern across ranks.

In contrast, the right-hand schematic of Figure~\ref{fig:hasse-diagram-examples} shows a tensor diagram built from push-forwards and merge nodes as introduced in \cref{CCNNs}.
Such tensor diagrams do not require uniform rank-wise message-passing rules; edges are introduced only where dictated by the specific sequence of operators in the diagram.
Accordingly, the resulting augmented Hasse graph view can be sparser and more architecture-specific, exhibiting a more flexible dependency structure than the uniform message-passing case.

\section{Summary and outlook}

This chapter distinguishes three graph views.
The Hasse graph encodes canonical containment, a dependency graph represents the cell-level support of a selected operator, and an expanded computation graph tracks both the tensor-diagram stage and the cell carrying each feature.
These graphs support analysis and implementation, while the combinatorial complex retains the rank, containment, and neighborhood structure from which they are derived.

\chapter{Sheaf learning}
\label{chap:sheaf-learning}

The \acf{homp} framework developed in the preceding chapters describes computation in terms of cells, their neighborhoods, and the operations through which information is exchanged.
The domain
determines which cells may interact, while message functions and
aggregation operators determine how their features are processed.
This formulation accommodates interactions across different ranks
and feature dimensions. It nevertheless relies on a common
identification of the feature spaces associated with cells of the
same rank, and typically applies shared message rules to interactions
belonging to the same neighborhood class.

There are many settings in which these assumptions obscure important
structure. Consider two instruments measuring the same velocity field
in different coordinate systems. Their measurements describe the same
physical quantity, but the numerical components of a velocity vector
depend on the local frame in which they are expressed. Comparing or
aggregating these vectors directly can therefore produce misleading
results. The measurements must first be related by an appropriate
coordinate transformation. Similar issues arise when neighboring
geometric cells carry quantities in different tangent spaces, when
sensors observe different components of a common physical state,
or when local features encode different aspects of a larger system.

The underlying issue is not simply that feature dimensions may differ.
Even when two local spaces have the same dimension, their coordinates
need not have the same meaning. To exchange information between them,
we must specify how a feature in one space is represented in another.
This additional structure changes the role of the relations between
cells. A relation no longer merely identifies two objects that may
communicate; it may also carry a map that determines how information
is translated between their local spaces.

Such maps also make it possible to study consistency. If two cells
describe related aspects of the same system, we may ask whether their
local states agree once the appropriate transformations have been
applied. This question is distinct from the problem of sending a
message. It concerns the relationship between local information
and the existence of a compatible state across the entire domain.
When observations are inconsistent, the same mathematical structure
can be used to measure their disagreement and to seek corrected
states that remain close to the original data.

This chapter develops these ideas through quiver representations and
cellular sheaves. Quiver representations assign vector spaces to
cells and linear maps to directed interactions, allowing information
to be transported from a source space into a target space. They also
give rise to Laplacian operators whose energies measure disagreement
between local states after transport. Cellular sheaves provide a
related but different construction: features associated with incident
cells are mapped into common comparison spaces, where their
compatibility can be assessed. This leads naturally to global
sections, sheaf Laplacians, and methods for reconciling inconsistent
local data.

Both constructions extend the higher-order message-passing framework
without changing its underlying description of computational
relationships. Neighborhood functions continue to determine which
cells interact; the additional maps specify how information is
interpreted across those interactions. The resulting framework
connects neural computation with the mathematical study of local
information, transport, and consistency.

\section{Quiver-representation learning as directional transport}

In the preceding chapters, we described neural computations through
neighborhood relations between cells. A neighborhood specifies which
cells may exchange information, while a message function determines
how their features are combined. For example, two edges may
communicate because they share a vertex, or two faces may interact
because they share an edge. These relations provide the pathways
through which information moves, but they do not necessarily specify
how information should be interpreted when it arrives at another cell.

To see why this distinction matters, consider two neighboring cells
whose features describe vectors in different local coordinate systems.
A vector represented by $(1,0)^\top$ in one system need not have the
same coordinates in the other. Suppose the change of coordinates
between them is given by
\[
T=
\begin{pmatrix}
0 & -1\\
1 & 0
\end{pmatrix}.
\]
Before the first cell's feature can be compared with a feature in
the second cell, it must be transformed:
\[
\begin{pmatrix}
1\\0
\end{pmatrix}
\overset{T}{\longmapsto}
\begin{pmatrix}
0\\1
\end{pmatrix}.
\]
The two vectors represent the same information expressed in
different coordinate systems. Using the original coordinates
without accounting for this transformation would generally
produce an incorrect comparison.

Similar situations arise when neighboring objects carry different
types of measurements, when their feature spaces have different
dimensions, or when the relation between them requires a projection
rather than a change of coordinates. In each case, the model needs
more than a rule specifying which objects communicate. It also
needs a map describing how information from one object is
represented in the feature space of another.

\begin{figure}
\centering
\includegraphics[width=0.25\linewidth]{\rootdir/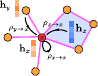}
\caption{\emph{Motivation for feature transport on higher-order domains.}
The target cell $x$ receives information from a lower-rank cell $y$
and a higher-rank cell $z$, with respective features
$\mathbf{h}_y$ and $\mathbf{h}_z$.
The maps $\rho_{y\to x}$ and $\rho_{z\to x}$ translate these
features into the feature space of $x$, where they can be processed
and aggregated. The map $\rho_{x\to x}$ represents a possible
self-interaction. The transport maps may differ across interactions
and need not preserve feature dimension.}
\label{fig:quiver-transport-motivation}
\end{figure}

Figure~\ref{fig:quiver-transport-motivation} illustrates this idea
on a higher-order domain. A cell may receive information from
cells of different ranks, and each interaction may require its
own transformation of the source features.

We can describe these interactions using a simple mathematical
object called a \emph{quiver}. Intuitively, a quiver is a directed graph in which arrows are treated as individual objects. Its vertices represent the objects involved in a computation, and an arrow $y\to x$ indicates a directed interaction from $y$ to $x$.
Unlike a simple directed graph, a quiver may have several
distinct arrows between the same pair of vertices.

\begin{figure}
\centering
\includegraphics[width=\linewidth]{\rootdir/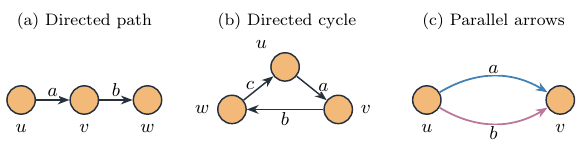}
\caption{\emph{Three elementary quivers:} (a) a directed path, (b) a directed cycle, and
(c) two distinct arrows $a,b\colon u\to v$. Arrow labels identify interactions,
not transport maps. The drawn vertices belong to the quiver and need not be
rank-zero cells of a combinatorial complex.}
\label{fig:quiver-intro-three}
\end{figure}

Figure~\ref{fig:quiver-intro-three} illustrates this freedom. This distinction is useful for higher-order learning. Suppose two edges of a complex share both a vertex and a face. They may exchange information through their common vertex
or through their common face. These are different neighborhood
relations, even though they connect the same two cells.
A quiver can represent them by two arrows with the same source
and target, preserving the identity of each interaction.

The quiver itself records only the directed interactions.
To describe how features are transferred along them, we
introduce a \emph{representation} of the quiver. A representation
assigns a vector space to each vertex and a linear map to
each arrow. If an arrow $a$ connects $y$ to $x$, the
corresponding map has the form
\[
\rho_a:\mathcal F(y)\longrightarrow\mathcal F(x).
\]
Here $\mathcal F(y)$ and $\mathcal F(x)$ are the local
feature spaces associated with the two vertices.
A feature $\mathbf{h}_y\in\mathcal F(y)$ can be transported
along the arrow to produce
\[
\rho_a(\mathbf{h}_y)\in\mathcal F(x).
\]
The transported feature now belongs to the target space
and can be used in the update of the feature at $x$.

\begin{figure}
\centering
\includegraphics[width=\linewidth]{\rootdir/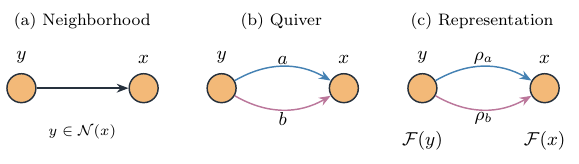}
\caption{\emph{From a neighborhood to a quiver representation.} (a) A neighborhood permits
information to pass from $y$ to $x$. (b) A quiver can retain separate
interaction arrows $a,b\colon y\to x$. (c) A representation $(\mathcal F,\rho)$
assigns stalks $\mathcal F(y)$ and $\mathcal F(x)$ to the two quiver vertices,
and possibly distinct transports $\rho_a,\rho_b\colon\mathcal F(y)\to\mathcal F(x)$.
The arrows describe directed interactions; their labels specify the maps.}
\label{fig:quiver-intro-stages}
\end{figure}

Different arrows may carry different maps, even when they
connect the same pair of cells. Moreover, these maps need
not be invertible: they may describe rotations, projections,
or other linear transformations between spaces of possibly
different dimensions. In this way, a quiver representation
specifies both the possible directions of information
exchange and the transformations associated with those
directions.

This provides a natural extension of higher-order message
passing. Rather than sending a source feature directly
to a neighboring cell, we first apply the map associated
with the chosen interaction. The resulting feature is then
processed by the message function and combined with other
incoming information. Ordinary message passing is recovered
when all local feature spaces are identified with a common
space and the transport maps are identities.

We now formalize these constructions. Throughout this chapter, quivers and graphs are finite, and all stalks are finite-dimensional vector spaces over $\mathbb R$. We write arrows directly as $a\colon y\to x$
rather than introducing separate source and target maps; this
keeps the notation close to the intuition of a directed
interaction. When matrices or shared neural maps are used,
coordinates on the relevant spaces are fixed.

\subsection{Quivers and their representations}

\begin{definition}[Quiver and quiver representation]
\label{def:quiver-representation}
A \emph{quiver} $Q=(Q_0,Q_1)$ is a directed multigraph, where $Q_0$ is the
set of vertices and $Q_1$ is the set of arrows. Each arrow has a specified
source and target, and multiple arrows between the same vertices are allowed.
We write $a\colon y\to x$ for an arrow $a$ directed from $y$ to $x$.

A \emph{representation} $(\mathcal F,\rho)$ of $Q$ assigns
\begin{enumerate}
\item a vector space $\mathcal F(x)$ to every vertex $x\in Q_0$;
\item a linear map
\[
    \rho_a\colon \mathcal F(y)\to \mathcal F(x)
\]
      to every arrow $a\colon y\to x$.
\end{enumerate}
The spaces $\mathcal F(x)$ are the local feature spaces, or stalks, and the maps
$\rho_a$ are transport maps. Thus $(\mathcal F,\rho)$ denotes the complete quiver
representation: $\mathcal F$ assigns spaces to vertices, and $\rho$ assigns maps to arrows.
\end{definition}

\begin{figure}
\centering
\includegraphics[width=0.3\linewidth]{\rootdir/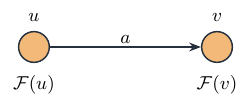}
\caption{\emph{A minimal transport on one arrow $a\colon u\to v$.} Let
$\mathcal F(u)=\mathbb R^2$, $\mathcal F(v)=\mathbb R$, and
$\rho_a=\begin{bmatrix}1&0\end{bmatrix}$.
For $\mathbf{h}_u=(2,3)^\top$, the transported feature is
$\rho_a(\mathbf{h}_u)=2\in\mathcal F(v)$. This specifies the transported value,
not an update of the target feature $\mathbf{h}_v$.}
\label{fig:quiver-intro-numeric}
\end{figure}

For a concrete example, Figure~\ref{fig:quiver-intro-numeric} gives two
vertices with different feature dimensions and an explicit linear transport.

A directed graph is a quiver with at most one arrow between any ordered pair of vertices.
The quiver language is slightly more useful here because different neighborhood classes may
produce parallel interactions between the same two cells. Those interactions should remain
distinct: they may carry different transport maps and feed different message functions.

If $a\colon y\to x$, we often write
$\rho_a\colon \mathcal F(y)\to\mathcal F(x)$.
Thus a feature $\mathbf{h}_y\in \mathcal F(y)$ is not sent to $x$ as a raw vector; it is first
translated into the target stalk:
$\rho_a(\mathbf{h}_y)\in \mathcal F(x)$.
This replaces the assumption of one global latent space by a system of local latent spaces
connected by directed transports.

\begin{definition}[Quiver-representation message passing]
\label{def:quiver-message-passing}
Let $Q$ be a quiver with representation $(\mathcal F,\rho)$.
Fix coordinate identifications of all vertex stalks with $\mathbb R^d$, or, for varying stalk dimensions, choose stalk-wise message and update functions.
For each layer $\ell$, let
$\mathbf{h}_x^{(\ell)}\in \mathcal F(x)$ denote the feature at vertex $x$. A
\emph{quiver-representation message-passing layer} has the form
\[
    m_x^{(\ell)}
    =
    \bigoplus_{a\colon y\to x}
    \alpha_W\!\left(
        \mathbf{h}_x^{(\ell)},
        \rho_a(\mathbf{h}_{y}^{(\ell)})
    \right),
\]
\[
    \mathbf{h}_x^{(\ell+1)}
    =
    \beta_W\!\left(\mathbf{h}_x^{(\ell)},m_x^{(\ell)}\right).
\]
For a parameter $W\in\mathcal W$ and a message dimension $d_{\mathrm{msg}}\in\mathbb Z_{>0}$, the common-stalk case uses learnable maps $\alpha_W\colon\mathbb R^d\times\mathbb R^d\to\mathbb R^{d_{\mathrm{msg}}}$ and $\beta_W\colon\mathbb R^d\times\mathbb R^{d_{\mathrm{msg}}}\to\mathbb R^d$.
The permutation-invariant aggregation $\bigoplus$ takes a finite multiset of messages to $\mathbb R^{d_{\mathrm{msg}}}$ and is defined on the empty multiset.
An empty sum is the zero vector; mean or max aggregation requires an explicit empty-input convention.
\end{definition}

This is ordinary graph message passing with one additional operation: each source feature is transported into the target stalk before the shared message function is applied.
The subsequent aggregation and update steps are unchanged.

\begin{proposition}[Ordinary message passing as the trivial-representation case]
Assume that all vertex stalks are equal to $\mathbb R^d$ and that
$\rho_a=I_d$
for every arrow $a\in Q_1$. Then quiver-representation message passing reduces to ordinary
message passing on the underlying directed multigraph, with one message per arrow.
If there are no parallel arrows, this is message passing on a directed graph.
\end{proposition}

\subsection{Interaction quivers on combinatorial complexes}

Let $(S,\CCX,\rk)$ be a combinatorial complex. A tuple of neighborhood classes
$\mathfrak N=(\mathcal N_1,\dots,\mathcal N_m)$
determines directed interactions: if $y\in\mathcal N_{i,\CCX}(x)$, then information flows
from the source cell $y$ to the target cell $x$ through the $i$-th interaction type.

\begin{definition}[Interaction quiver induced by neighborhood classes]
\label{def:interaction-quiver}
Fix a combinatorial complex $\CCX$ and a tuple of neighborhood classes
$\mathfrak N=(\mathcal N_1,\dots,\mathcal N_m)$. The \emph{interaction quiver}
$Q_{\mathfrak N,\CCX}$ has vertex set
$Q_{\mathfrak N,\CCX,0}=\CCX$
and arrows
\[
    a=(i,y,x)\colon y\to x
    \qquad
    \text{for each }y\in\mathcal N_{i,\CCX}(x).
\]
\end{definition}

If we discard the neighborhood label $i$ and merge parallel arrows, we recover the computational dependency graph of Definition~\ref{def:dependency_graph}. We retain these distinctions in the interaction quiver because the same pair of cells may interact through different neighborhood relations, each with its own transport map.

The vertices of the interaction quiver should not be confused with those of the underlying combinatorial complex. By Definition~\ref{def:interaction-quiver}, the vertex set of the interaction quiver is $\CCX$ itself. Thus, a quiver vertex may represent a cell of any rank, not necessarily a rank-zero cell.

The definition also includes every cell of $\CCX$, even those with no incoming or outgoing arrows. Accordingly, the cochains introduced below assign features to all cells. In visualizations, we may omit isolated vertices to emphasize the interactions, but these vertices remain part of the quiver and its representation.

For a rank $r$, we write
\[
    C^r(\CCX;\mathcal F)
    :=
    \bigoplus_{x\in \CCX^r}\mathcal F(x)
\]
for the stalk-valued $r$-cochain space. An element
$\mathbf H_r\in C^r(\CCX;\mathcal F)$ assigns a vector
$\mathbf H_r(x)\in \mathcal F(x)$
to every $r$-cell $x\in\CCX^r$.

Keeping track of one transport map for every interaction quickly becomes cumbersome, so we collect them in a single block matrix that translates all source features at once.

\begin{definition}[Transported neighborhood matrix]
\label{def:transported-neighborhood-matrix}
Let $\mathcal N_{\CCX}$ be a neighborhood function with targets
$X=\{x_1,\dots,x_n\}$ and sources $Y=\{y_1,\dots,y_p\}$, and let $(\mathcal F,\rho)$ be a
representation of the associated interaction quiver. The \emph{transported neighborhood
matrix}, following the target-row/source-column convention of Definition~\ref{neighborhood_matrix}, is $\mathbf G_{\mathcal N}^{\rho}=(G_{ji})_{1\leq j\leq n,\,1\leq i\leq p}$, whose $(j,i)$-block is
\[
    G_{ji}
    =
    \begin{cases}
    \rho_{y_i\to x_j}\in \operatorname{Hom}(\mathcal F(y_i),\mathcal F(x_j)),
    & y_i\in \mathcal N_{\CCX}(x_j),\\
    0,
    & \text{otherwise}.
    \end{cases}
\]
\end{definition}

For multiple neighborhood classes, we keep a separate transported neighborhood matrix for each class.
If several arrows within one class connect the same source-target pair, their maps may be summed into one block when computing the sum of transported features.
For messages that are processed separately before nonlinear aggregation, the arrows must remain separate.

\subsection{Quiver-representation higher-order message passing}

Once the representation has assigned a transport map to every interaction, we can use these maps in \ac{homp} by translating each source feature before computing its message.

\begin{figure}
\centering
\includegraphics[width=\linewidth]{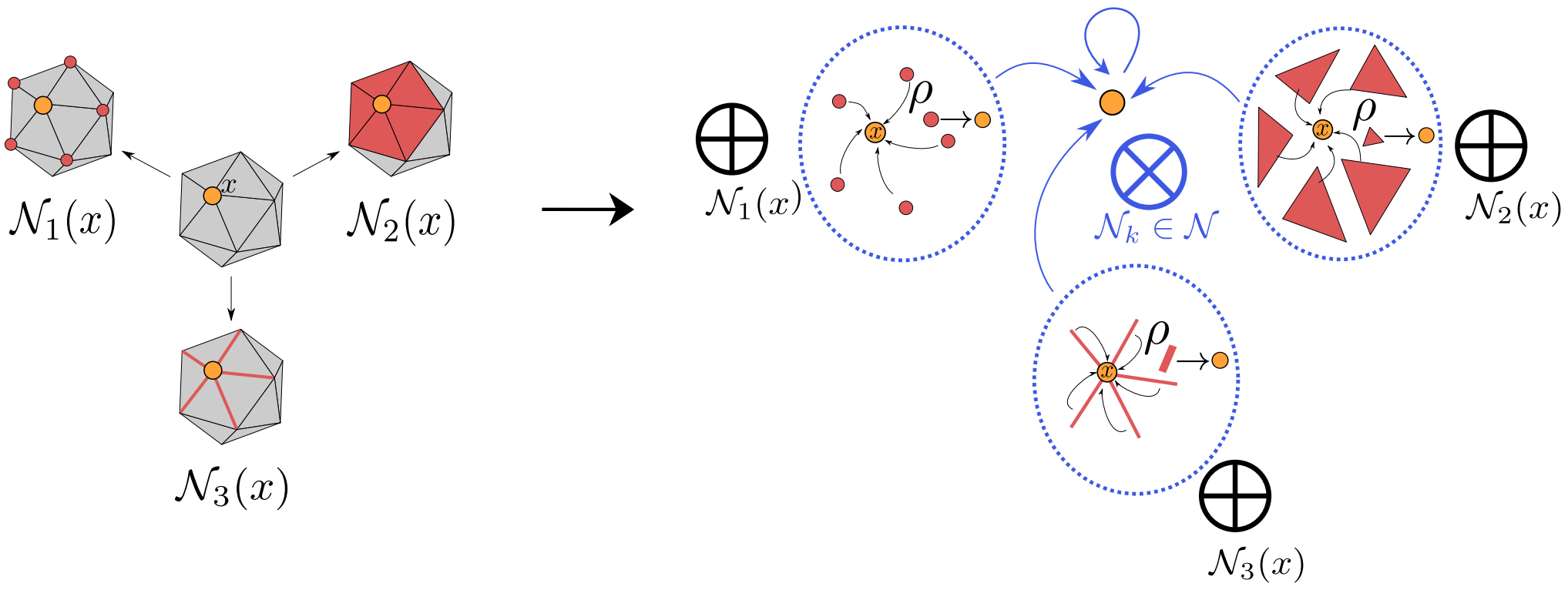}
\caption{\emph{Illustration of quiver-representation higher-order message passing.} A tuple of
neighborhood functions determines source-to-target arrows in an interaction quiver. Each
arrow carries a transport map, and the source feature is transported into the target stalk
before the corresponding message is computed. Messages are first aggregated within each
neighborhood class and then combined across neighborhood classes.}
\label{fig:higher-order-message-passing}
\end{figure}

\begin{definition}[Quiver-representation higher-order message passing]
\label{def:quiver-homp}
Fix a target rank $k$, source ranks $\mathbf l=(l_1,\dots,l_m)$, and a tuple of
neighborhood classes
$\mathfrak N=(\mathcal N_1,\dots,\mathcal N_m)$,
where $\mathcal N_i$ has target rank $k$ and source rank $l_i$. Let $(\mathcal F,\rho)$ be a
representation of the interaction quiver $Q_{\mathfrak N,\CCX}$.
For each rank $r$ used by the layer, fix identifications $\mathcal F(x)\cong\mathbb R^{d_r}$ for all $x\in\CCX^r$.
Use the message dimensions and aggregation conventions of Definition~\ref{homp-definition}.
Because transport maps source features into the target stalk, each $\alpha_{i,W}$ has type $\mathbb R^{d_k}\times\mathbb R^{d_k}\to\mathbb R^{d_{\mathrm{msg}}}$; the update map takes values in $\mathbb R^{d_k}$.

For stalk-valued input cochains
\[
    \mathbf H_k\in C^k(\CCX;\mathcal F),
    \qquad
    \mathbf H_{l_i}\in C^{l_i}(\CCX;\mathcal F),
\]
a \emph{quiver-representation higher-order message-passing layer on $(\CCX,\mathcal F,\rho)$} is defined by
\[
    m_i(x)
    =
    \bigoplus_{y\in \mathcal N_{i,\CCX}(x)}
    \alpha_{i,W}\!\left(
        \mathbf H_k(x),
        \rho_{(i,y,x)}(\mathbf H_{l_i}(y))
    \right),
\]
\[
    m(x)
    =
    \bigotimes_W\!\left(m_1(x),\dots,m_m(x)\right),
\]
\[
    \mathbf H_k'(x)
    =
    \beta_W\!\left(\mathbf H_k(x),m(x)\right).
\]
More generally, if a quiver has several class-$i$ arrows from $y$ to $x$ (for instance, through different shared cells), $m_i(x)$ aggregates one message per incoming arrow, each with its own transport.
\end{definition}
See Figure \ref{fig:higher-order-message-passing} for an illustration of Definition~\ref{def:quiver-homp}. Observe that Definition \ref{def:quiver-homp} is the same message-aggregation-update pattern as Definition~\ref{homp-definition}.
Each source feature is now translated into the target stalk before its message is computed.
With a shared feature space and one identity transport per neighbor in each class, the layer reduces to ordinary \ac{homp}.
When $x\in\mathcal N_{i,\CCX}(x)$, one may also include a self-transport
$\rho_{(i,x,x)}$; otherwise the self-feature is handled by the update function $\beta_W$.
The transport maps are not part of the bare \ac{cc} and not part of the neighborhood function
alone. They are part of the chosen representation of the interaction quiver.

\begin{figure}
  \centering
  \includegraphics[width=\linewidth]{\rootdir/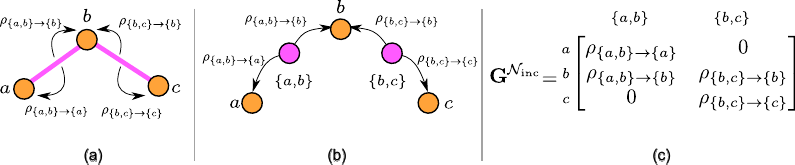}
  \caption{
    \emph{An incidence interaction quiver and its transported neighborhood matrix.}
    \emph{(a)} A combinatorial complex with vertices $\{a\},\{b\},\{c\}$ and edges
    $\{a,b\},\{b,c\}$, together with the source-to-target arrows induced by the incidence
    neighborhood.
    \emph{(b)} The interaction quiver shown in isolation.
    \emph{(c)} The transported neighborhood matrix, with rows indexed by $0$-cells and
    columns by $1$-cells. The block in row $y$ and column $z$ is $\rho_{z \to y}$ whenever the edge $z$ sends a message to the vertex $y$, and is zero otherwise.
  }
  \label{fig:interaction-quiver-inc}
\end{figure}

\begin{example}[An incidence interaction quiver]
\label{ex:incidence-interaction-quiver}
Let $\CCX$ have vertices $\{a\},\{b\},\{c\}$ and edges $\{a,b\},\{b,c\}$. Consider the
incidence neighborhood
\[
    \mathcal N_{\mathrm{inc}}(x)
    =
    \{z\in\CCX^1\mid x\subset z\}
    \qquad
    \text{for }x\in\CCX^0.
\]
The induced interaction quiver has arrows
\[
    \{a,b\}\to\{a\},\qquad
    \{a,b\}\to\{b\},\qquad
    \{b,c\}\to\{b\},\qquad
    \{b,c\}\to\{c\}.
\]
A representation of this quiver assigns stalks to the five cells and a transport map to each
of these arrows. If all stalks are $\mathbb R^2$, the transported neighborhood matrix from
edge features to vertex features has the block form
\[
  \mathbf{G}^{\rho}_{\mathcal{N}_{\mathrm{inc}}}
  =
  \begin{bmatrix}
    \rho_{\{a,b\}\to\{a\}} & \mathbf{0}_{2\times2} \\
    \rho_{\{a,b\}\to\{b\}} & \rho_{\{b,c\}\to\{b\}} \\
    \mathbf{0}_{2\times2} & \rho_{\{b,c\}\to\{c\}}
  \end{bmatrix},
\]
with rows indexed by vertices and columns indexed by edges. This matrix specifies not only
which edge features enter which vertex updates but also how each edge feature is translated
before it is used. See Figure \ref{fig:interaction-quiver-inc}.
In applications, this is the natural pattern for passing information from higher-rank
relations to their incident lower-rank parts. For instance, in a molecular graph, vertices
may represent atoms and edges may represent bonds; the incidence transported neighborhood
matrix then describes how bond features are translated into atom feature spaces before they
are aggregated in an atom update.
\end{example}

\begin{example}[Edge interactions through faces]
\label{ex:edge-interactions-through-faces}
Let $\CCX$ contain a triangular face $f=\{a,b,c\}$ with edges
$e_{ab},e_{bc},e_{ca}$. Define an edge-to-edge neighborhood by
\[
    \mathcal N_{\triangle,\CCX}(e)
    =
    \{e'\in\CCX^1\mid e'\neq e,\; e'\subset f,\; e\subset f\}.
\]
Thus each edge receives messages from the other edges in the same face. The corresponding
interaction quiver has arrows
\[
    e_{bc}\to e_{ab},
    \qquad
    e_{ca}\to e_{ab},
\]
and similarly for the other target edges. A representation assigns a stalk $\mathcal F(e)$
to each edge and a transport map
\[
    \rho_{e'\to e}\colon \mathcal F(e')\to \mathcal F(e)
\]
to each such arrow.

The resulting message update on an edge $e$ uses transported edge features
\[
    \rho_{e'\to e}(\mathbf H_1(e'))
    \qquad
    \text{for }e'\in\mathcal N_{\triangle,\CCX}(e).
\]
This same-rank interaction is determined by membership in a common $2$-cell rather than by sharing a vertex alone.
If two edges share more than one face, including the face in the arrow label keeps the corresponding face-mediated interactions separate.
\end{example}

\subsection{Constructing transport maps}
\label{sec:constructing-transport-maps}

The interaction quiver determines which cells communicate, but it does not
specify the maps carried by its arrows. For an arrow $a\colon y\to x$, the
representation must supply a linear map from the source stalk to the target
stalk. In chosen coordinates this map is a matrix:
\begin{equation}
\label{eq:quiver-transport-matrix}
  \rho_a\colon \mathcal F(y)\longrightarrow\mathcal F(x),
  \qquad
  \rho_a(\mathbf h_y)=R_a\mathbf h_y,
  \qquad
  R_a\in\mathbb R^{d_x\times d_y},
\end{equation}
where $\mathcal F(y)\cong\mathbb R^{d_y}$ and
$\mathcal F(x)\cong\mathbb R^{d_x}$. We write $\rho_a$ for the map and $R_a$
for its matrix in these coordinates. The dimensions of the stalks determine
the shape of $R_a$, but not its entries. In particular, $R_a$ need not be
square or invertible.

\begin{figure}
  \centering
  \adjustbox{max width=\maxfigurewidth}{\begingroup
\definecolor{transportVertex}{HTML}{F3B978}
\definecolor{transportInk}{HTML}{26313D}
\definecolor{transportInteraction}{HTML}{A45184}
\begin{tikzpicture}[
  x=0.98pt, y=1pt,
  every node/.style={text=transportInk, inner sep=0pt, align=center},
  vertex/.style={circle, draw=transportInk, fill=transportVertex,
    line width=0.6pt, minimum size=8pt},
  other vertex/.style={vertex, fill=transportVertex!60},
  connector/.style={draw=transportInk, line width=0.6pt},
  arrow/.style={connector, -{Stealth[length=4.5pt, width=3.6pt]}},
  divider/.style={draw=transportInk!30, line width=0.4pt},
  heading/.style={font=\small, anchor=west},
  detail/.style={font=\footnotesize, text=transportInk!85}
]
\path[use as bounding box] (0,0) rectangle (438,142);

\node[vertex] (source) at (27,119) {};
\node[vertex] (target) at (44,85) {};
\node[other vertex] (left) at (12,99) {};
\node[other vertex] (lower) at (18,79) {};
\node[other vertex] (upper) at (58,115) {};
\node[anchor=south east] at (25,122) {$y$};
\node[anchor=north west] at (50,84) {$x$};
\draw[black!45, line width=0.55pt]
  (source) -- (left) -- (lower) -- (target) -- (upper) -- (source) -- (lower);
\draw[transportInteraction, line width=0.8pt] (target) circle [radius=5.2pt];
\draw[arrow, draw=transportInteraction, line width=0.95pt, shorten >=1.3pt]
  (source) -- node[above right, inner sep=1.5pt, text=transportInteraction] {$a$} (target);
\node at (34.5,62) {$a\colon y\to x$};

\draw[divider] (72,47) -- (72,138)
  (85,113) -- (324,113) (85,83) -- (324,83);
\node[heading] at (86,132) {(a) Fixed};
\node[detail, anchor=west] at (100,121) {From geometry or measurements};
\node[heading] at (86,102) {(b) Learned, feature-independent};
\node[detail, anchor=west] at (100,91) {Per arrow or shared by class};
\node[heading] at (86,70) {(c) Feature-conditioned};
\node[detail, anchor=west] at (100,58) {Uses both endpoint features};

\begin{scope}[shift={(251,123)}]
  \draw[arrow] (0,0) -- (0,12);
  \draw[arrow] (0,0) -- (12,0);
  \fill[transportInk] (0,0) circle [radius=0.85pt];
  \draw[arrow] (23,5) -- (43,5);
  \draw[arrow] (55,0) -- (62,11);
  \draw[arrow] (55,0) -- (66,-4);
  \fill[transportInk] (55,0) circle [radius=0.85pt];
\end{scope}
\foreach \row/\colors in {0/{80,46,24},1/{28,80,46},2/{46,28,80}} {
  \foreach \shade [count=\column from 0] in \colors {
    \fill[transportInk!\shade] (251+5*\column,103-5*\row) rectangle +(4pt,4pt);
  }
}
\node (weights) at (298,98) {$W_a$ or $W_i$};

\node[inner xsep=4pt] (target features) at (236,70) {$\mathbf h_x$};
\node[inner xsep=5pt] (conditioned) at (297,63) {$g_{i,\theta}$};
\node[font=\scriptsize] at (297,50) {then reshape};
\draw[arrow] (target features.east) -- (259,70) |- ([yshift=3pt]conditioned.west);
\draw[arrow] (236,16) |- ([yshift=-3pt]conditioned.west);

\node[detail] at (127,30) {Source feature};
\node[detail] (apply) at (357,30) {Apply map};
\node[inner xsep=5pt] (input) at (127,16) {$\mathbf h_y\in\mathcal F(y)$};
\node[inner xsep=5pt, text=transportInteraction] (matrix) at (357,16) {$R_a$};
\node[inner xsep=5pt] (output) at (415,16) {$R_a\mathbf h_y$};
\node[detail] at (415,4) {in $\mathcal F(x)$};
\draw[arrow] (input.east) -- (matrix.west);
\fill[transportInk] (236,16) circle [radius=1.25pt];
\draw[arrow] (matrix.east) -- (output.west);

\draw[arrow] (357,128) -- ([yshift=3pt]apply.north);
\draw[connector] (325,128) -- (357,128)
  ([xshift=5pt]weights.east) -- (357,98)
  (conditioned.east) -- (357,63);
\foreach \row in {128,98,63} {
  \filldraw[draw=transportInk, fill=white, line width=0.55pt] (357,\row) circle [radius=1pt];
}
\end{tikzpicture}\endgroup}
  \caption{
  \emph{Three ways to construct transport on an interaction arrow $a\colon y\to x$.}
  In every panel, a source feature $\mathbf h_y\in\mathcal F(y)$ is mapped to $R_a\mathbf h_y\in\mathcal F(x)$.
  (a) \emph{Fixed:} the matrix follows from a known geometric or measurement relation and is fixed before training.
  (b) \emph{Learned:} the matrix is a trainable parameter, assigned to an arrow or shared across a neighborhood class; once learned, it is reused for different inputs.
  (c) \emph{Feature-conditioned:} a neural map produces the matrix from the current features at $x$ and $y$.
  The resulting transport map can therefore change with the input and with the neural layer, even though the interaction arrow remains unchanged.
  }
  \label{fig:quiver-transport-constructions}
\end{figure}
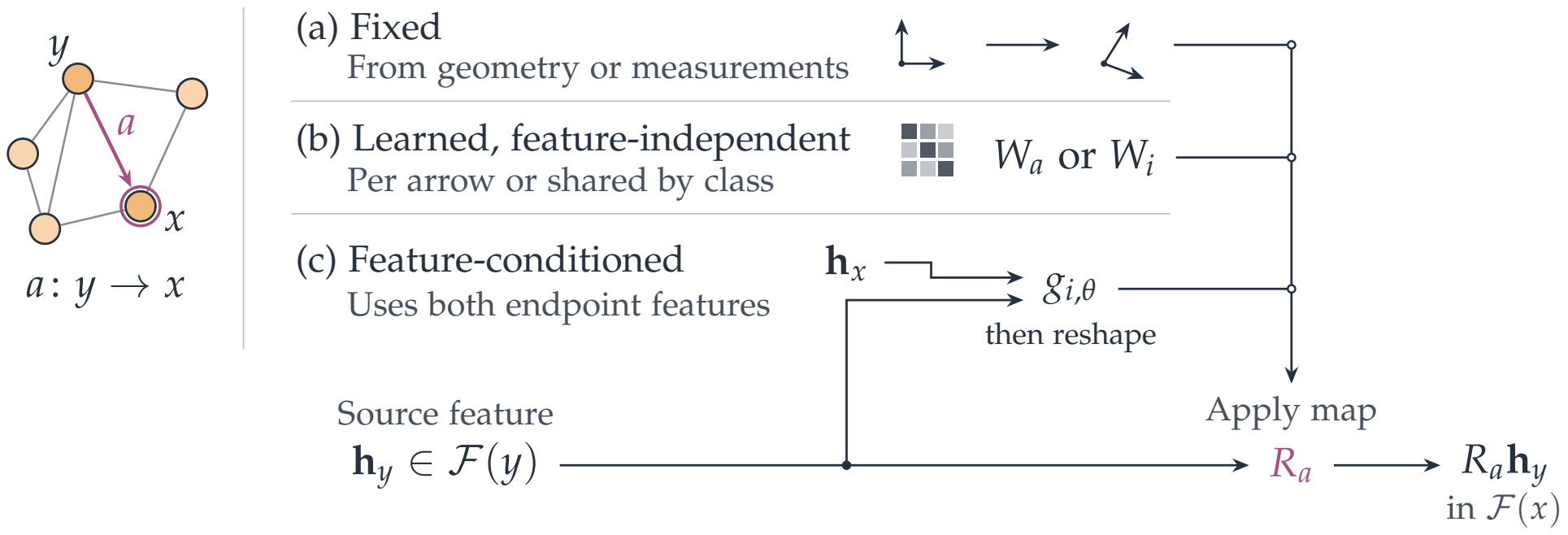

How, then, is $R_a$ obtained? There are three basic possibilities. It may be
specified from known relations between the local spaces, learned as a model
parameter, or generated from the features currently associated with the
source and target cells. Figure~\ref{fig:quiver-transport-constructions}
shows the distinction. All three constructions use the same arrow
$a\colon y\to x$ and the same transport operation; only the source of the
matrix changes.

\subsubsection{Fixed transport maps}
When the relationship between the two stalks is known, it can be encoded
directly in $R_a$. For example, if the features at $y$ and $x$ describe a
vector in different orthonormal coordinate frames, $R_a$ can be the
corresponding rotation matrix. If a target uses only some of the quantities
measured at the source, $R_a$ can be a projection. Signed maps may encode
orientation conventions. When both stalks use the same coordinates and no
transformation is needed, one may take $R_a=I$.

The fixed map belongs to the \emph{arrow}, not just to its source.
For instance, in Example~\ref{ex:incidence-interaction-quiver}, the two
incidence arrows $a_1\colon e_{ab}\to v_a$ and
$a_2\colon e_{ab}\to v_b$ can carry different matrices. If their stalks
are identified with $\mathbb R^2$, one could choose
\[
  R_{a_1}=\begin{pmatrix}1&0\\0&\tfrac12\end{pmatrix},
  \qquad R_{a_2}=I_2.
\]
The same source feature $(2,4)^\top$ would then arrive as $(2,2)^\top$ at
$v_a$ and $(2,4)^\top$ at $v_b$. These particular matrices are only
illustrative; in an application, a fixed map would be justified by
known relationships between the local quantities.

\subsubsection{Learned transport maps}
If the transformation is not known, its matrix can be optimized along with
the other network parameters. The most direct choice is a separate
trainable matrix for each arrow:
\[
  R_a=W_a,\qquad W_a\in\mathbb R^{d_x\times d_y}.
\]
This gives each interaction its own transformation, but a model with many
arrows may then require many parameters. It also ties those parameters to
the particular quiver on which the model was trained.

An alternative is to share one matrix across a neighborhood class. Recall
that an interaction arrow has the form $a=(i,y,x)$, where
$y\in\mathcal N_{i,\CCX}(x)$. If $y$ has rank $l_i$ and $x$ has rank $k$,
choose, at neural layer $\ell$,
\begin{equation}
\label{eq:quiver-shared-transport}
  R_a^{(\ell)}=W_i^{(\ell)},
  \qquad
  W_i^{(\ell)}\in\mathbb R^{d_k\times d_{l_i}},
  \qquad a=(i,y,x).
\end{equation}
Every arrow of class $i$ now uses the same matrix, while different classes
may use different matrices. In either version---a separate $W_a$ or a
shared $W_i^{(\ell)}$---the entries are learned during training, but the
resulting matrix does not depend on the current input features.

\subsubsection{Feature-conditioned transport maps}
A fixed matrix may be too restrictive when the relation between two cells
changes with their states. We can instead use the current source and target
features to construct it. At layer $\ell$, let
$\mathbf h_y^{(\ell)}\in\mathbb R^{d_{l_i}}$ and
$\mathbf h_x^{(\ell)}\in\mathbb R^{d_k}$. A shared neural function
$g_{i,\theta}^{(\ell)}$ can produce the entries of the matrix:
\begin{equation}
\label{eq:quiver-feature-conditioned-transport}
\begin{aligned}
  R_a^{(\ell)}
  &=\operatorname{unvec}_{d_k\times d_{l_i}}\!\left(
       g_{i,\theta}^{(\ell)}
       ([\mathbf h_x^{(\ell)};\mathbf h_y^{(\ell)}])\right),\\
  \rho_a^{(\ell)}(\mathbf z)&=R_a^{(\ell)}\mathbf z.
\end{aligned}
\end{equation}
Here $g_{i,\theta}^{(\ell)}$ outputs $d_kd_{l_i}$ numbers,
$\operatorname{unvec}$ reshapes them into a matrix, and a semicolon between vectors inside brackets denotes concatenation. The parameters $\theta$ are shared
across arrows of class $i$, but the resulting matrices may differ from
one arrow to another because the endpoint features differ. They may also
change between inputs or successive layers.

Full matrices are not the only possibility. When both stalks have
dimension $d$, a feature-conditioned diagonal map generates only $d$
coefficients and rescales feature coordinates. A low-rank parameterization
\[
  R_a=R_{0,i}+U_aV_a^\top,
  \qquad
  U_a\in\mathbb R^{d_x\times r},\quad
  V_a\in\mathbb R^{d_y\times r},
\]
allows limited coordinate mixing using fewer arrow-dependent quantities
when $r$ is small. The factors may themselves be learned or generated from
current features. Such choices control the cost of constructing transports;
they do not change the role of the arrow map.

\subsection{Quiver attention and transformers}
\label{sec:quiver-transformers}

Definition~\ref{def:quiver-homp} extends higher-order message passing by
transporting source features along the arrows of an interaction quiver
before they are aggregated at a target cell. The transport maps can be
fixed or learned, as discussed in
Section~\ref{sec:constructing-transport-maps}. We now introduce a related higher-order attention rule, following the copresheaf transformer of~\cite{hajij2025copresheaf}. The rule computes keys and values from the original source features and transports the values. Thus, it uses source information that Definition~\ref{def:quiver-homp}, with the same transport maps, may discard.

\subsubsection{Quiver cross-attention}
Fix a target rank $k$ and a neighborhood class $\mathcal N_i$ with source rank $l_i$. As in Definition~\ref{def:interaction-quiver}, a source $y\in\mathcal N_{i,\CCX}(x)$ gives an arrow $a=(i,y,x)\colon y\to x$. Let $(\mathcal F,\rho)$ be a representation of the interaction quiver, with rankwise coordinates $\mathcal F(x)\cong\mathbb R^{d_r}$ for $x\in\CCX^r$. We write $\mathbf H_k(x)\in\mathcal F(x)$ and $\mathbf H_{l_i}(y)\in\mathcal F(y)$ for the target and source features.

\begin{definition}[Quiver cross-attention]
\label{def:quiver-cross-attention}
Choose an attention dimension $p_i>0$ and learnable matrices
\[
 W_{Q,i}\in\mathbb R^{p_i\times d_k},\qquad
 W_{K,i}\in\mathbb R^{p_i\times d_{l_i}},\qquad
 W_{V,i}\in\mathbb R^{d_{l_i}\times d_{l_i}}.
\]
For $x\in\CCX^k$ and $y\in\mathcal N_{i,\CCX}(x)$, define the query, key, and value vectors
\begin{equation}
\label{eq:quiver-qkv}
 \mathbf q_{i,x}=W_{Q,i}\mathbf H_k(x),\qquad
 \mathbf k_{i,y}=W_{K,i}\mathbf H_{l_i}(y),\qquad
 \mathbf v_{i,y}=W_{V,i}\mathbf H_{l_i}(y).
\end{equation}
If $\mathcal N_{i,\CCX}(x)$ is nonempty, let
\begin{equation}
\label{eq:quiver-attention-weights}
 a_{i,x,y}=
 \frac{\exp\!\left(\langle\mathbf q_{i,x},\mathbf k_{i,y}\rangle/\sqrt{p_i}\right)}
 {\displaystyle\sum_{z\in\mathcal N_{i,\CCX}(x)}
  \exp\!\left(\langle\mathbf q_{i,x},\mathbf k_{i,z}\rangle/\sqrt{p_i}\right)}.
\end{equation}
The \emph{quiver cross-attention message} is
\begin{equation}
\label{eq:quiver-attention-message}
 \mathbf m_i(x)
 =\sum_{y\in\mathcal N_{i,\CCX}(x)}
 a_{i,x,y}\,\rho_{(i,y,x)}(\mathbf v_{i,y})
 \in\mathcal F(x).
\end{equation}
For an empty neighborhood, set $\mathbf m_i(x)=\mathbf 0\in\mathcal F(x)$.
\end{definition}

\begin{figure}
\centering
\includegraphics[width=\linewidth]{\rootdir/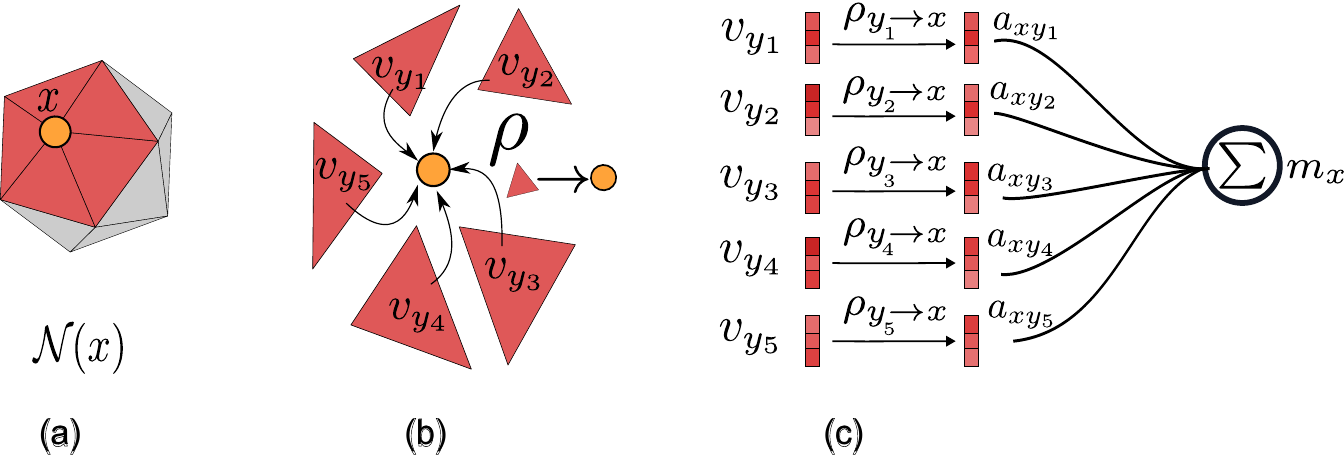}
\caption{\emph{Quiver cross-attention on a combinatorial complex.}
(a) A target cell $x$ receives information from the source cells
$y_1,\ldots,y_5$ in its chosen neighborhood.
(b) Each source--target interaction gives a directed arrow $y_j\to x$
with transport $\rho_{y_j\to x}\colon\mathcal F(y_j)\to\mathcal F(x)$.
(c) Attention assigns a coefficient $a_{xy_j}$ to each arrow, and the
transported value features are summed in the target stalk to produce
$\mathbf m_x$. The shorter labels $a_{xy_j}$ and $\rho_{y_j\to x}$
suppress the neighborhood-class index $i$ used in
Definition~\ref{def:quiver-cross-attention}.}
\label{fig:quiver-cross-attention}
\end{figure}

The query and key vectors belong to the same space $\mathbb R^{p_i}$, so their inner product is defined even when the source and target stalks have different dimensions. The value $\mathbf v_{i,y}$, however, remains in the source stalk until $\rho_{(i,y,x)}\colon\mathcal F(y)\to\mathcal F(x)$ maps it into the target stalk. Two arrows may therefore have the same attention coefficient but transport their values differently. The transport may be fixed or constructed from the current features, as in Section~\ref{sec:constructing-transport-maps}; the attention weights are computed by the same softmax in either case.

Figure~\ref{fig:quiver-cross-attention} illustrates this computation when a vertex $x$ receives information from five rank-two cells $y_1,\ldots,y_5$. Panel (a) selects these cells through the chosen neighborhood, panel (b) represents their interactions as directed arrows, and panel (c) shows the transported and weighted values entering the sum. For this single neighborhood class, equation~\eqref{eq:quiver-attention-message} reads
\[
 \mathbf m_i(x)=\sum_{j=1}^5
 a_{i,x,y_j}\,\rho_{(i,y_j,x)}\!\left(W_{V,i}\mathbf H_2(y_j)\right).
\]
The notation $a_{xy_j}$ and $\rho_{y_j\to x}$ in the figure abbreviates $a_{i,x,y_j}$ and $\rho_{(i,y_j,x)}$ when the neighborhood class is understood.

\subsubsection{From one neighborhood to higher-order attention}
The same construction applies to each class in $\mathfrak N=(\mathcal N_1,\ldots,\mathcal N_m)$. Its messages are combined using the aggregation and update functions of Definition~\ref{def:quiver-homp}:
\begin{equation}
\label{eq:quiver-attention-update}
 \mathbf m(x)=\bigotimes_W\!\left(\mathbf m_1(x),\ldots,\mathbf m_m(x)\right),\qquad
 \mathbf H_k'(x)=\beta_W\!\left(\mathbf H_k(x),\mathbf m(x)\right).
\end{equation}
Attention is normalized separately within each neighborhood class. This preserves the distinction between, for example, incidence and adjacency interactions even when they connect the same cells. If an application uses several arrows within a class for the same ordered pair of cells, the softmax and sum are taken over those arrows individually rather than over distinct source cells.

Quiver attention extends the dot-product attention of Section~\ref{sec:hoans} by translating values along each arrow.
With identity transports, each class reduces to that attention, and to global attention when the neighborhood contains all source cells.
Within a class, using one cochain gives \emph{quiver self-attention}, while using two gives \emph{cross-attention}, even at the same rank.

\subsubsection{Multi-head quiver attention}
As in the regular attention layer, we may apply several quiver attention mechanisms in parallel.
For heads $r=1,\ldots,h$, choose separate query, key, and value matrices and, if desired, separate arrow transports $\rho_a^{(r)}\colon\mathcal F(y)\to\mathcal F(x)$. Let $\mathbf m_i^{(r)}(x)\in\mathcal F(x)$ be the classwise message of head $r$ and combine the head outputs by
\begin{equation}
\label{eq:quiver-multihead}
 \mathbf m_i^{\mathrm{MH}}(x)
 =W_{O,i}\,[\mathbf m_i^{(1)}(x);\ldots;\mathbf m_i^{(h)}(x)],
 \qquad W_{O,i}\in\mathbb R^{d_k\times h d_k}.
\end{equation}
Smaller head-specific value spaces are also possible, provided the transports have compatible source and target dimensions. For a fixed collection of heads, each output lies in the target stalk and can be combined with the other neighborhood classes.

\subsubsection{A quiver transformer block}
Let $\mathbf H=(\mathbf H_r)_r$ collect the input cochains at the ranks used by the block. Using an inter-neighborhood aggregation with output in $\mathcal F(x)$, set
\[
 \operatorname{MHA}_{k,W}(\mathbf H)(x)
 =\bigotimes_W\!\left(\mathbf m_1^{\mathrm{MH}}(x),\ldots,\mathbf m_m^{\mathrm{MH}}(x)\right)
 \in\mathcal F(x).
\]
A quiver transformer updates each target cell by
\begin{align}
\label{eq:quiver-transformer-block}
 \mathbf U_k(x)
 &=\operatorname{LN}_{k,1}\!\left(
   \mathbf H_k(x)+\operatorname{MHA}_{k,W}(\mathbf H)(x)\right),\\
 \mathbf H_k'(x)
 &=\operatorname{LN}_{k,2}\!\left(
   \mathbf U_k(x)+\operatorname{FFN}_{k,W}(\mathbf U_k(x))\right).
\end{align}
Here $\operatorname{LN}_{k,1}$ and $\operatorname{LN}_{k,2}$ are normalizations in the chosen stalk coordinates, while $\operatorname{FFN}_{k,W}\colon\allowbreak\mathbb R^{d_k}\to\mathbb R^{d_k}$ is applied cellwise with parameters shared at rank $k$.
The residual sums are defined because the attention outputs are transported into $\mathcal F(x)$.
Blocks for different target ranks may be applied simultaneously to update several cochains.

The transport maps in this construction may be fixed, learned, or feature-conditioned as in Section~\ref{sec:constructing-transport-maps}.
With identity transports, its attention step reduces to the cellular attention of the Cellular Transformer~\cite{ballester2024cellular,barsbey2025molecularcellular}.
The neighborhood classes determine which arrows participate in attention, while the maps determine how their values contribute. In particular, sparse neighborhoods restrict the number of source--target interactions, although applying a full transport matrix to every value can remain expensive. Diagonal or low-rank transports offer less costly alternatives without changing the attention rule \cite{ren2026mathematical,hajij2025copresheaf,liu2026topolia}.

\subsection{Quiver Laplacians and transport disagreement}
\label{sec:quiver-laplacian}

A representation provides more than a way to transport messages. It also determines whether a collection of local states agrees with those transports. If an arrow $a:y\to x$ carries the map $\rho_a$, then the feature received at $x$ is $\rho_a(\mathbf{h}_y)$, which can be compared with the feature $\mathbf{h}_x$ already at the target. The discrepancy $\mathbf{h}_x-\rho_a(\mathbf{h}_y)$ is defined in $\mathcal F(x)$ even when the two stalks have different dimensions. Measuring these discrepancies across all arrows leads to the \emph{quiver Laplacian}~\cite{sumray2024quiver,hajij2025copresheaf}.

Let $Q=(Q_0,Q_1)$ be a finite quiver with representation $(\mathcal F,\rho)$, as in Definition~\ref{def:quiver-representation}. Suppose that every stalk $\mathcal F(x)$ is a finite-dimensional real inner-product space and every arrow $a:y\to x$ carries a linear map
\[
 \rho_a:\mathcal F(y)\longrightarrow \mathcal F(x).
\]
Write
\[
 \mathcal H_V:=\bigoplus_{x\in Q_0}\mathcal F(x),
 \qquad
 \mathcal H_A:=\bigoplus_{a:y\to x}\mathcal F(x).
\]
The arrow space uses the \emph{target} stalk for each arrow because the difference between a received state and a transported message is evaluated there. For $h=(\mathbf{h}_x)_{x\in Q_0}\in\mathcal H_V$, define
\begin{equation}\label{eq:quiver-transport-discrepancy}
 B_\rho:\mathcal H_V\longrightarrow\mathcal H_A,
 \qquad (B_\rho h)_a=\mathbf{h}_{x}-\rho_a(\mathbf{h}_{y}).
\end{equation}
For positive arrow weights $w_a$, let $W$ act on the component indexed by an arrow $a\colon y\to x$ as $w_a I_{\mathcal F(x)}$. The \emph{transport energy} and \emph{quiver Laplacian} are
\begin{equation}\label{eq:quiver-energy-laplacian}
 E_\rho(h):=\|B_\rho h\|_W^2
   =\sum_{a:y\to x}w_a\|\mathbf{h}_{x}-\rho_a(\mathbf{h}_{y})\|^2,
 \qquad
 L_\rho:=B_\rho^\top W B_\rho.
\end{equation}
The transport maps $\rho_a$ and weights $w_a$ do not depend on $h$. All adjoints here are with respect to the chosen stalk inner products; in orthonormal coordinates they are ordinary matrix transposes. The operator $L_\rho$ acts on the full direct sum of vertex stalks, even though individual transports may change feature dimension.

\begin{proposition}[Energy, positivity, and compatible assignments]\label{prop:quiver-compatible-kernel}
If $w_a>0$ for every arrow, then $L_\rho$ is symmetric positive semidefinite, and
\begin{equation}\label{eq:quiver-compatible-kernel}
 \ker L_\rho=\ker B_\rho
 =\bigl\{h\in\mathcal H_V:
 \mathbf{h}_{x}=\rho_a(\mathbf{h}_{y})\ \text{for every arrow }a\colon y\to x\bigr\}.
\end{equation}
The kernel is the space of compatible vertex assignments of the quiver representation: every local state agrees with every incoming transported state.
\end{proposition}
\begin{proof}
The identity $\langle h,L_\rho h\rangle=\langle B_\rho h,WB_\rho h\rangle=E_\rho(h)\ge0$ establishes positive semidefiniteness. Since the weights are positive, this energy vanishes exactly when every arrow discrepancy vanishes. The compatibility equations in~\eqref{eq:quiver-compatible-kernel} are therefore equivalent to $L_\rho h=0$.
\end{proof}

To see how the operator acts locally, group all discrepancies incident to a fixed vertex $x$. An incoming arrow $a:y\to x$ contributes $w_a(\mathbf{h}_x-\rho_a(\mathbf{h}_y))$. An outgoing arrow $a:x\to z$ also affects $x$, but through the adjoint of its transport: it contributes $w_a\rho_a^\top(\rho_a(\mathbf{h}_x)-\mathbf{h}_z)$. Hence
\begin{equation}\label{eq:quiver-nodewise-laplacian}
 \boxed{\displaystyle
 (L_\rho h)_x
 =\sum_{a:y\to x}w_a\bigl(\mathbf{h}_x-\rho_a(\mathbf{h}_{y})\bigr)
 +\sum_{a:x\to z}w_a\rho_a^\top
                 \bigl(\rho_a(\mathbf{h}_x)-\mathbf{h}_{z}\bigr).}
\end{equation}
Both sums are required for general directed transports. In particular, replacing them by a single unqualified sum of incoming messages would omit the contributions of outgoing arrow constraints and need not give the gradient of~\eqref{eq:quiver-energy-laplacian}.

\begin{example}[A single transported edge]
Consider one arrow $a:u\to v$ with stalks $\mathcal F(u)=\mathcal F(v)=\mathbb R$, transport $\rho_a=2$, and weight $w_a=1$. In the vertex order $(u,v)$, the discrepancy and Laplacian matrices are
\begin{equation}\label{eq:quiver-two-node-laplacian}
 B_\rho=\begin{bmatrix}-2&1\end{bmatrix},
 \qquad
 L_\rho=B_\rho^\top B_\rho
 =\begin{bmatrix}4&-2\\-2&1\end{bmatrix}.
\end{equation}
The energy is $(\mathbf{h}_v-2\mathbf{h}_u)^2$, and the compatible assignments are
\[
 \ker L_\rho=\{(c,2c):c\in\mathbb R\}.
\]
The two vertex values need not coincide: they agree \emph{after transport}. This example illustrates why ordinary graph smoothness, which compares raw vertex values, is not the appropriate measure for arbitrary representations.
\end{example}

\paragraph{Consistency optimization and diffusion}
The unconstrained consistency objective is
\[
 \min_{h\in\mathcal H_V}\frac12E_\rho(h),
 \qquad \nabla\bigl(\tfrac12E_\rho(h)\bigr)=L_\rho h.
\]
It gives the residual iteration
\begin{equation}\label{eq:quiver-transport-diffusion}
 h^{(t+1)}=h^{(t)}-\eta L_\rho h^{(t)},
\end{equation}
which converges to the orthogonal projection onto $\ker L_\rho$ for $0<\eta<2/\lambda_{\max}(L_\rho)$ when $L_\rho\ne0$. The action~\eqref{eq:quiver-nodewise-laplacian} makes each iteration a local computation involving incoming messages and adjoint-weighted outgoing constraints. The operator is symmetric even when the underlying quiver is directed; its symmetry comes from differentiating a quadratic energy, not from requiring arrows in both directions.

For an observed assignment $y\in\mathcal H_V$ and $\lambda > 0$, the regularized objective
\begin{equation}\label{eq:quiver-regularized-objective}
 \min_{h\in\mathcal H_V}\left\{
 \frac12\|h-y\|^2+\frac\lambda2E_\rho(h)\right\}
\end{equation}
has the unique minimizer $(I+\lambda L_\rho)^{-1}y$. It can be computed by solving a sparse linear system or by iterative gradient methods, as we shall see again for cellular sheaves.

\subsection{Worked example: reconciling vector fields in two local frames}
\label{sec:quiver-worked-example}

\begin{example}[Vector-field reconciliation with a quiver Laplacian]
\label{ex:quiver-vector-reconciliation}
Suppose two sensors observe the same planar flow field. Sensor $u$ reports each velocity vector in its own local coordinates, while sensor $v$ reports the same physical vectors in a frame whose axes are rotated clockwise by $35^\circ$ relative to those of $u$. The measurements are taken on the same spatial grid, so at every sampled location the two sensors observe the same physical quantity, but they express it in different local coordinate systems and with small measurement noise. The point of the example is to show that the quiver Laplacian compares the two measurements \emph{after transport}, rather than by subtracting raw coordinates that live in different frames.

Let $Q$ be the quiver with two vertices and one arrow,
\[
 u \xrightarrow{\ a\ } v.
\]
If the field is sampled at $N$ spatial locations, then each local state contains two components per sample, so
\[
 \mathcal F(u)=\mathbb R^{2N},\qquad \mathcal F(v)=\mathbb R^{2N}.
\]
Write the measured fields as $y_u\in\mathcal F(u)$ and $y_v\in\mathcal F(v)$. The arrow transport
\[
 \rho_a\colon \mathcal F(u)\to\mathcal F(v)
\]
rotates each local velocity vector from the coordinates of sensor $u$ into the coordinates of sensor $v$:
\[
 \rho_a(z)=R_\theta z,
 \qquad
 \theta=35^\circ.
\]
Here $R_\theta=I_N\otimes R_\theta^{(2)}$, where $R_\theta^{(2)}$ is the usual $2\times2$ rotation matrix and the two components at each sampled location are stored consecutively.

\begin{figure}
 \centering
 \includegraphics[width=\linewidth]{\rootdir/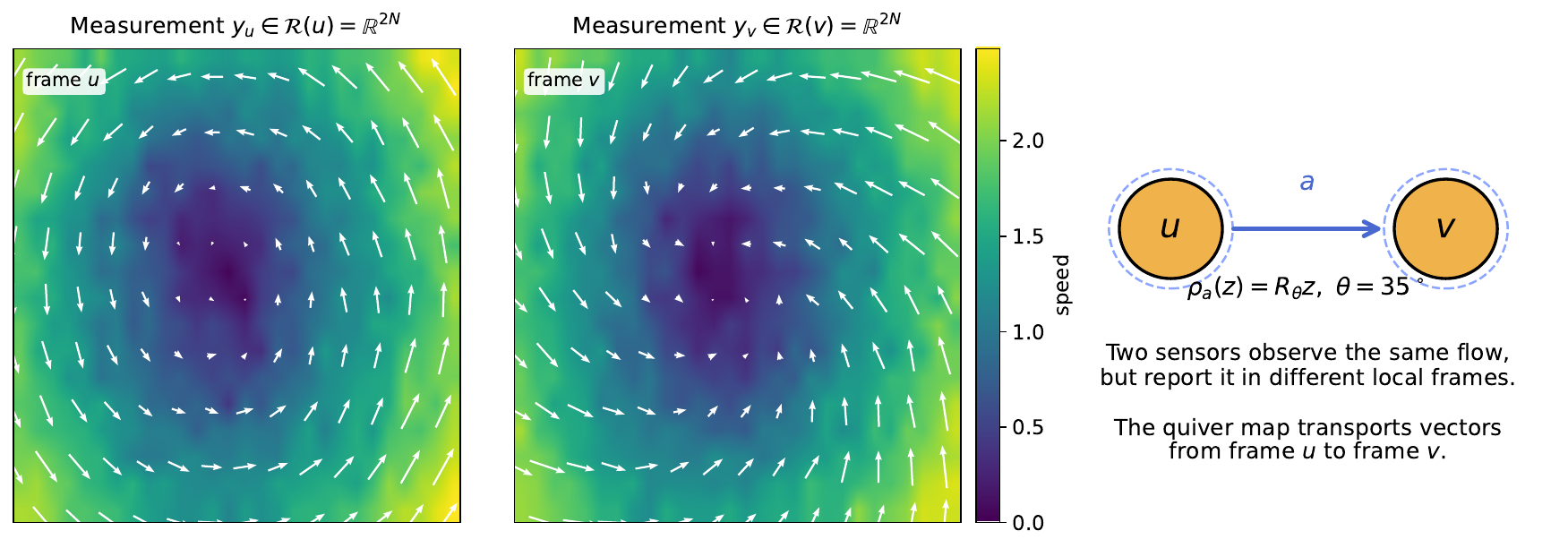}
 \caption{\emph{Two measurements of one vector field, reported in two local frames.} The left and middle panels show the measured flow fields in frames $u$ and $v$. The right panel shows the one-arrow quiver $u\xrightarrow{a}v$ together with the transport map $\rho_a$, which rotates vectors from frame $u$ into frame $v$.}
 \label{fig:quiver-vector-setup}
\end{figure}

The most direct consistency check is to transport the field from $u$ into the coordinates of $v$ and then subtract:
\[
 d_{\mathrm{raw}}:=y_v-\rho_a(y_u)=(B_\rho y)_a.
\]
This discrepancy is meaningful because both terms now lie in the same stalk $\mathcal F(v)$. Figure~\ref{fig:quiver-vector-naive-difference} visualizes the transported field $\rho_a(y_u)$, the measured field $y_v$, and the pointwise norm of their difference.

\begin{figure}
 \centering
 \includegraphics[width=\linewidth]{\rootdir/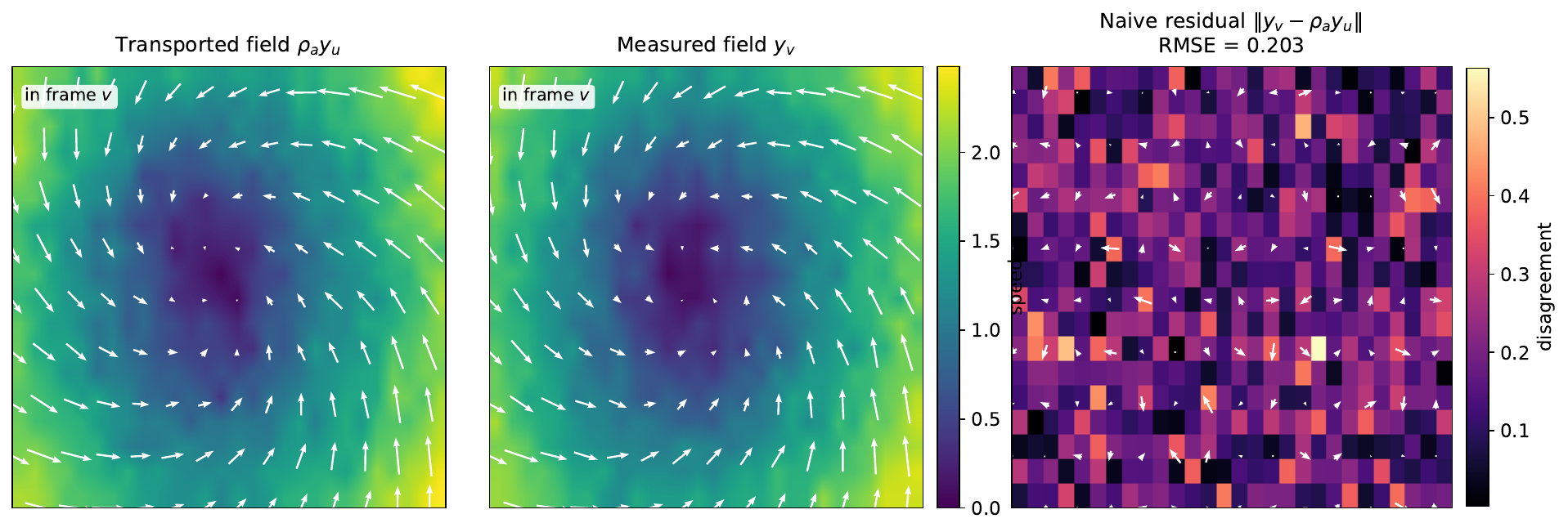}
 \caption{\emph{Direct comparison after transport.} The left panel shows the transported field $\rho_a(y_u)$, the middle panel shows the measured field $y_v$, and the right panel shows the pointwise transport discrepancy $\|y_v-\rho_a(y_u)\|$. The displayed \acsfont{RMSE} is the root-mean-square value of this discrepancy over the whole sampled grid.}
 \label{fig:quiver-vector-naive-difference}
\end{figure}

For a candidate corrected state $h=(\mathbf{h}_u,\mathbf{h}_v)\in\mathcal H_V$, the discrepancy along the only arrow is
\[
 (B_\rho h)_a=\mathbf{h}_v-\rho_a(\mathbf{h}_u),
\]
so the transport energy becomes
\[
 E_\rho(h)=\|(B_\rho h)_a\|^2=\|\mathbf{h}_v-\rho_a(\mathbf{h}_u)\|^2.
\]
In this one-arrow case, the quiver Laplacian is
\[
 L_\rho=B_\rho^\top B_\rho=
 \begin{bmatrix}
  \rho_a^\top\rho_a & -\rho_a^\top\\[1mm]
  -\rho_a & I
 \end{bmatrix}.
\]
Because $\rho_a$ is a rotation, $\rho_a^\top\rho_a=I$, but the displayed block form is the one that generalizes to arbitrary transports.

To remain close to the observations while reducing transport disagreement, we solve the regularized objective of~\eqref{eq:quiver-regularized-objective} with $y=(y_u,y_v)$:
\[
 \min_{h=(\mathbf{h}_u,\mathbf{h}_v)}
 \left\{
 \frac12\|h-y\|^2+
 \frac\lambda2\|\mathbf{h}_v-\rho_a(\mathbf{h}_u)\|^2
 \right\}.
\]
Starting from $h^{(0)}=y$, we apply gradient descent to this objective. If
\[
 d^{(t)}:=\mathbf{h}_v^{(t)}-\rho_a(\mathbf{h}_u^{(t)}),
\]
then the regularized gradient step has the form
\begin{align*}
 \mathbf{h}_u^{(t+1)}
 &=\mathbf{h}_u^{(t)}-\eta\bigl[(\mathbf{h}_u^{(t)}-y_u)-\lambda\rho_a^\top(d^{(t)})\bigr],\\
 \mathbf{h}_v^{(t+1)}
 &=\mathbf{h}_v^{(t)}-\eta\bigl[(\mathbf{h}_v^{(t)}-y_v)+\lambda d^{(t)}\bigr].
\end{align*}
Thus the source state is corrected through the adjoint transport $\rho_a^\top$, while the target state is corrected directly in its own stalk.
The optimization does not smooth the field spatially and does not impose a physical partial differential equation.
It only reduces disagreement between the two transported local states.

In the synthetic illustration, the field is sampled on a $28\times 18$ grid, the regularization weight is $\lambda=3.5$, and the step size is $\eta=0.10$.
The transported \acsfont{RMSE} decreases from $0.203$ initially to $0.025$ after 12 iterations.

\begin{figure}
 \centering
 \includegraphics[width=\linewidth]{\rootdir/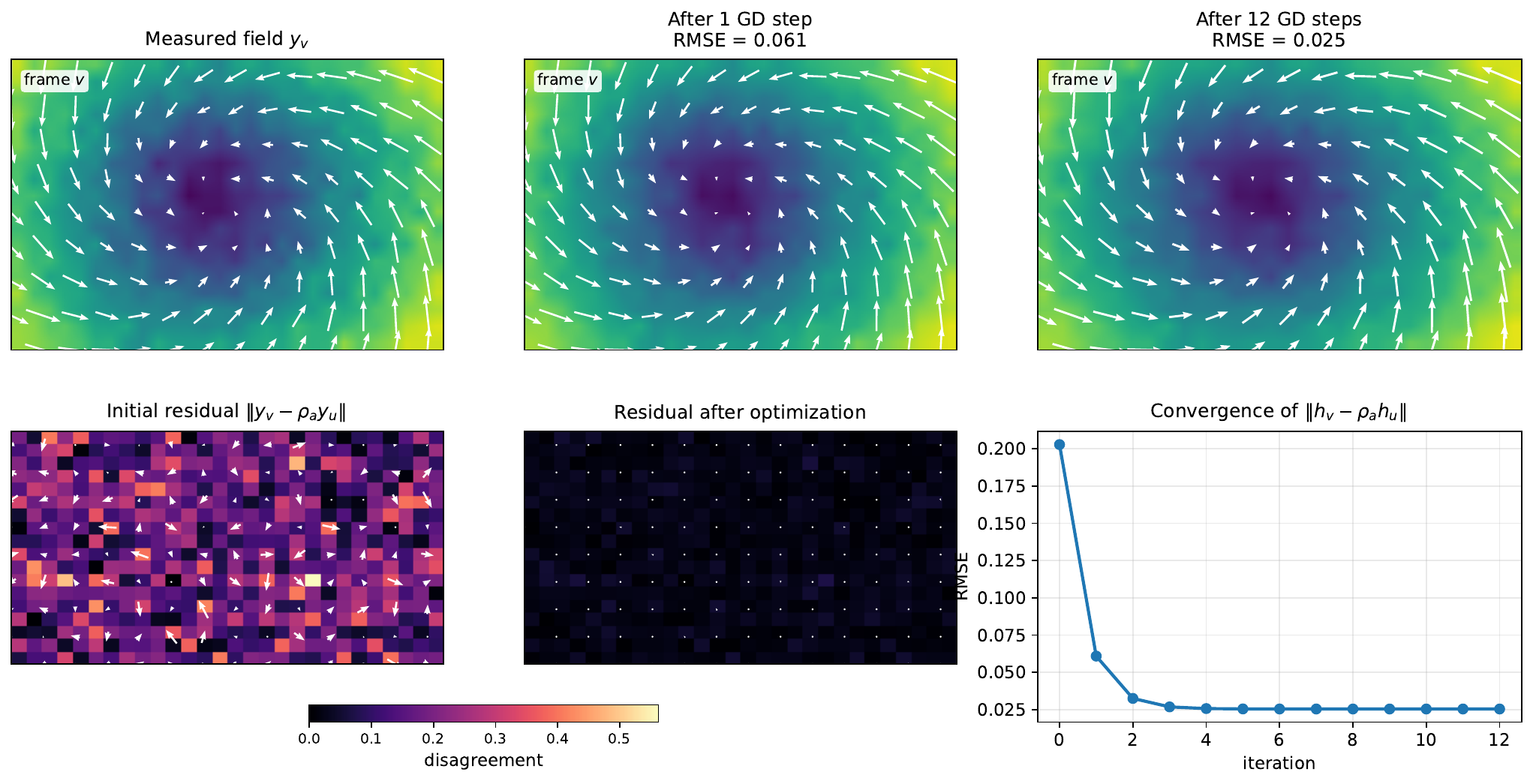}
 \caption{\emph{Quiver-Laplacian regularization by gradient descent.} The top row shows the measured field $y_v$, the field after one gradient-descent step, and the field after 12 steps. The bottom row shows the initial transport residual, the residual after optimization, and the convergence curve. In this example the transport root mean square error drops from $0.203$ to $0.025$, with the one-step value equal to $0.061$.}
 \label{fig:quiver-vector-gradient-descent}
\end{figure}

This example is structurally parallel to the thermal sheaf example of Section~\ref{sec:thermal-sheaf-example}. In both cases a local linear comparison operator measures incompatibility, its squared norm defines an energy, and its adjoint composition yields a positive-semidefinite Laplacian. The difference is where the comparison takes place: for the quiver Laplacian, the mismatch is measured in the target stalk after directed transport, whereas for the sheaf Laplacian the mismatch is measured in a common edge stalk.
\end{example}

In the remainder of the chapter, cellular sheaves will give a different kind of local comparison: rather than transporting a source directly to the target, both incident features will be mapped into an edge stalk. That distinction becomes important when defining the sheaf Laplacian. We return to the precise relationship between the two operators in Section~\ref{sec:quiver-sheaf-laplacians}.

\section{Cellular sheaves as consistency-constrained transport}

The preceding section considered how information can be transported between cells through directed linear maps. There is, however, another way in which the relationships between cells can enter a mathematical model. In many settings, the data associated with different parts of a domain are not independent: they represent local descriptions of an underlying system, and these descriptions must satisfy certain relationships if they are to form a consistent whole. This is a central problem in sheaf theory, which studies how locally defined data are related and under what conditions they can be assembled into a global description.

Cellular sheaves express these relationships by associating vector spaces not only with the objects of a domain, but also with the relations between them. Consider a graph whose vertices carry local data. Each edge is assigned a separate vector space, together with linear maps from the spaces of its incident vertices. These maps specify how the information at each endpoint is expressed in the space associated with their common edge. The two local states are compatible when their images in that space coincide. Compatibility therefore depends on the relations encoded by the maps, rather than on direct equality of the original features. This construction provides the basis for studying global sections, which satisfy all local compatibility conditions, and sheaf Laplacians, which measure and reduce deviations from those conditions.
\subsection{Cellular sheaves on graphs}

\begin{definition}[Cellular sheaf on a graph]
\label{def:graph-sheaf}
Let $G=(V,E)$ be a simple undirected graph. A \emph{cellular sheaf} $\mathcal F$ on $G$
consists of
\begin{enumerate}
\item a vector space $\mathcal F(x)$ for each vertex $x\in V$;
\item a vector space $\mathcal F(e)$ for each edge $e\in E$;
\item a linear map
\[
    \mathcal F_{x\triangleleft e}\colon \mathcal F(x)\to \mathcal F(e)
\]
for each incidence $x\triangleleft e$.
\end{enumerate}
The vector spaces $\mathcal F(c)$ are called the \emph{stalks} of the sheaf.
\end{definition}

We follow the standard covariant convention for cellular sheaves, in which a face inclusion $x\triangleleft e$ induces a restriction map from the vertex stalk to the edge stalk.
Because a graph has no chains of two strict cell inclusions, these incidence maps require no further composition condition.

If $e=\{x,y\}$, then the maps
\[
    \mathcal F_{x\triangleleft e}\colon \mathcal F(x)\to \mathcal F(e),
    \qquad
    \mathcal F_{y\triangleleft e}\colon \mathcal F(y)\to \mathcal F(e)
\]
send the features at $x$ and $y$ into the common edge stalk $\mathcal F(e)$.
Thus the edge stalk is a local comparison space. Two features
$\mathbf{h}_x\in\mathcal F(x)$ and $\mathbf{h}_y\in\mathcal F(y)$ agree along $e$ when
\[
    \mathcal F_{x\triangleleft e}(\mathbf{h}_x)
    =
    \mathcal F_{y\triangleleft e}(\mathbf{h}_y).
\]
This local agreement principle is the basic geometric idea behind sheaf learning.

\paragraph{Global sections}
The restriction maps make it possible to compare two local states, but agreement along one edge does not guarantee that those states extend to a compatible assignment on the whole graph. Consider a vector $h=(\mathbf{h}_x)_{x\in V}$ that assigns one feature $\mathbf{h}_x\in\mathcal F(x)$ to each vertex. A \emph{global section} is such an assignment for which every edge comparison agrees simultaneously.

\begin{definition}[Global section of a cellular sheaf on a graph]
\label{def:graph-global-section}
Let $\mathcal F$ be a cellular sheaf on $G=(V,E)$ and let
\[
    C^0(G;\mathcal F):=\bigoplus_{x\in V}\mathcal F(x).
\]
An assignment $h=(\mathbf{h}_x)_{x\in V}\in C^0(G;\mathcal F)$ is a \emph{global section} if
\begin{equation}\label{eq:graph-global-section}
    \mathcal F_{x\triangleleft e}(\mathbf{h}_x)
    =\mathcal F_{y\triangleleft e}(\mathbf{h}_y)
    \qquad\text{for every }e=\{x,y\}\in E.
\end{equation}
The vector space of global sections is denoted by $\Gamma(G;\mathcal F)$.
\end{definition}

The equality in~\eqref{eq:graph-global-section} takes place in the \emph{edge} stalk. In particular, a global section need not assign equal vectors to adjacent vertices: the vectors may have different dimensions, or the restriction maps may translate their coordinates before they are compared. If one also records a value in each edge stalk, its value is forced to be the common restriction of the incident vertex values. Thus it suffices to specify the vertex assignment.

Global sections form a linear space that contains the zero assignment; the important question is which \emph{nonzero} compatible assignments are possible. The signed-triangle example below illustrates how locally permissible nonzero values can fail to extend around a cycle. Section~\ref{sec:sheaf-diffusion-laplacian} will encode all these agreement equations using a single linear operator and relate them to a quadratic energy.

Equip each stalk with an inner product and choose orthonormal coordinates, so that adjoints are represented by transposed matrices.
Unless stated otherwise, stalks written as $\mathbb R^d$ carry the Euclidean inner product.
We write
\[
    \mathcal F_{x\triangleleft e}^{\top}\colon
    \mathcal F(e)\to \mathcal F(x)
\]
for the adjoint of the restriction map. Then the composition
\[
    \rho^e_{y\to x}
    :=
    \mathcal F_{x\triangleleft e}^{\top}
    \mathcal F_{y\triangleleft e}
    :
    \mathcal F(y)\to \mathcal F(x)
\]
transports information from $y$ to $x$ through the edge stalk $\mathcal F(e)$.
The feature at $y$ is first mapped into the comparison space $\mathcal F(e)$ and then mapped into the target stalk $\mathcal F(x)$ by the adjoint of the restriction map at $x$.

\begin{figure}
  \centering
   \includegraphics[width=\linewidth]{\rootdir/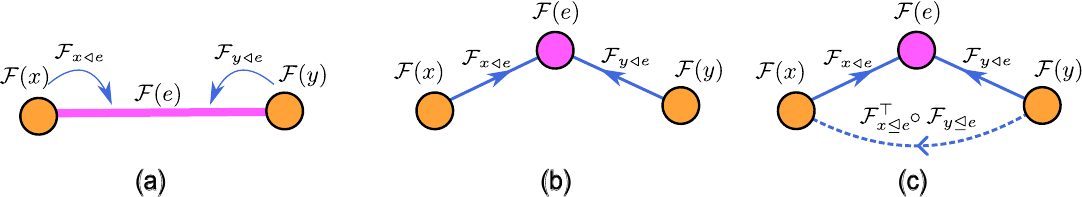}
  \caption{
  \emph{Sheaf-induced message passing on an edge \(e=\{x,y\}\).}
  \emph{(a)} Local spaces \(\mathcal F(x),\mathcal F(y),\mathcal F(e)\) with
  vertex-to-edge restriction maps \(\mathcal F_{x\triangleleft e}\) and
  \(\mathcal F_{y\triangleleft e}\) along the incidences \(x\triangleleft e\) and
  \(y\triangleleft e\).
  \emph{(b)} Incidence-poset view: arrows encode the sheaf's linear maps attached
  to \(x\triangleleft e\) and \(y\triangleleft e\).
  \emph{(c)} Edge-mediated message passing: inner products on the vertex and edge stalks
  define the adjoints \(\mathcal F_{x\triangleleft e}^{\top}\).
  The transport from \(y\) to \(x\) is the composition
  \(\mathcal F_{x\triangleleft e}^{\top}\circ \mathcal F_{y\triangleleft e}\),
  i.e., a direct vertex-to-vertex morphism \(\rho_{y\to x}\colon\mathcal F(y)\to\mathcal F(x)\),
  compatible with the bidirected interaction quiver \(G'\). Thus sheaf neural-network
  message passing can be read as quiver-representation message passing whose arrow maps are
  assembled from sheaf structure maps.
  }
  \label{fig:sheaf-mp}
\end{figure}

\begin{proposition}[Graph sheaves induce quiver representations]
\label{prop:sheaf-induces-quiver-representation}
Let $G=(V,E)$ be an undirected graph with a cellular sheaf $\mathcal F$ whose stalks have inner products. Form the
bidirected interaction quiver
\[
    G'=(V,E'),
    \qquad
    E'=\{(x,y),(y,x)\mid \{x,y\}\in E\}.
\]
For each directed edge $y\to x$ corresponding to the undirected edge $e=\{x,y\}$, define
\[
    \rho^e_{y\to x}
    :=
    \mathcal F_{x\triangleleft e}^{\top}
    \mathcal F_{y\triangleleft e}.
\]
Then these maps define a quiver representation of $G'$.
In particular, any layer whose messages have the form $\alpha_W(\mathbf h_x,\rho^e_{y\to x}(\mathbf h_y))$, with the message, aggregation, and update functions specified in Definition~\ref{def:quiver-message-passing}, performs quiver-representation message passing on $G'$.
\end{proposition}
\begin{proof}
For every arrow $y \to x$, the composition $\mathcal F_{x \triangleleft e}^{\top} \mathcal F_{y \triangleleft e}$ is a linear map from $\mathcal F(y)$ to $\mathcal F(x)$. Together with the vertex stalks, these maps satisfy Definition~\ref{def:quiver-representation}.
Substituting them as the arrow maps in Definition~\ref{def:quiver-message-passing} gives exactly the specified form, with the same aggregation and update functions.
\end{proof}
Figure~\ref{fig:sheaf-mp} illustrates the construction.

The converse is not automatic: both directions must arise from the same pair of restriction maps.
In particular, sheaf-induced transports satisfy $\rho^e_{x\to y}=(\rho^e_{y\to x})^\top$, a condition that arbitrary directed transports may violate.
Sheaf-induced transports therefore form a constrained class of quiver representations, while the sheaf also retains its comparison stalks and restriction maps.

\subsection{Sheaf message passing on graphs}

In the graph case, view $G$ as its graph-based combinatorial complex $\CCX$, take target
rank $k=0$, source ranks $\mathbf l=(0)$, and neighborhood tuple
$\mathfrak N=(\mathcal N_{a,1})$. To keep the shared-parameter notation of
Definition~\ref{homp-definition}, assume in the displayed rule that all vertex stalks have
the same dimension. More general sheaves with cell-dependent stalk dimensions require
either stalk-dependent message functions or additional embeddings into common feature
spaces.

If $\mathbf H_0$ denotes the vertex feature cochain, then a sheaf-induced message-passing
rule has the form
\[
    m_1(x)
    =
    \bigoplus_{y\in \mathcal N_{a,1,\CCX}(x)}
    \alpha_{1,W}\!\left(
        \mathbf H_0(x),
        \rho^{e(x,y)}_{y\to x}(\mathbf H_0(y))
    \right),
\]
\[
    m(x)=\bigotimes_W(m_1(x)),
\]
\[
    \mathbf H_0'(x)=\beta_W\!\left(\mathbf H_0(x),m(x)\right),
\]
where $e(x,y)=\{x,y\}$.

This has the same outer form as ordinary message passing: choose neighbors, compute
messages, aggregate, and update. The difference is that the source feature is first
transported through the sheaf structure. Thus sheaf message passing induces
quiver-representation message passing whose transport maps factor through common
comparison stalks.

\begin{proposition}[Ordinary graph message passing as the trivial-sheaf case]
Suppose $\mathcal F(x)=\mathbb R^d$ for every vertex $x$,
$\mathcal F(e)=\mathbb R^d$ for every edge $e$, and
\[
    \mathcal F_{x\triangleleft e}=I_d
    \qquad
    \text{for all }x\triangleleft e.
\]
Then
\[
    \rho^e_{y\to x}
    =
    \mathcal F_{x\triangleleft e}^{\top}
    \mathcal F_{y\triangleleft e}
    =
    I_d,
\]
and the sheaf message-passing rule reduces to ordinary graph message passing.
\end{proposition}

\subsection{Examples}

\begin{example}[A two-node signed sheaf]
Let $G$ consist of two vertices $x,y$ joined by one edge $e=\{x,y\}$. Take all stalks to
be one-dimensional:
$\mathcal F(x)=\mathcal F(y)=\mathcal F(e)=\mathbb R$.
Choose restriction maps
\[
    \mathcal F_{x\triangleleft e}=1,
    \qquad
    \mathcal F_{y\triangleleft e}=-1.
\]
Then $\mathbf{h}_x,\mathbf{h}_y\in\mathbb R$ agree along $e$ when
\[
    \mathcal F_{x\triangleleft e}(\mathbf{h}_x)
    =
    \mathcal F_{y\triangleleft e}(\mathbf{h}_y),
\]
that is, when $\mathbf{h}_x=-\mathbf{h}_y$. Hence local consistency does not mean equality in the raw
vertex coordinates; it means equality after mapping into the common edge stalk.

The induced transports are
\[
    \rho^e_{y\to x}
    =
    \mathcal F_{x\triangleleft e}^{\top}
    \mathcal F_{y\triangleleft e}
    =
    -1,
    \qquad
    \rho^e_{x\to y}
    =
    \mathcal F_{y\triangleleft e}^{\top}
    \mathcal F_{x\triangleleft e}
    =
    -1.
\]
A message sent across the edge is therefore sign-flipped before it is interpreted at the
receiving vertex. This is a simple sheaf model of heterophily.
\end{example}

\begin{example}[A triangle with a sign flip on every edge]
\label{ex:signed-triangle}
Let $G$ be a triangle with vertices $x_1,x_2,x_3$ and edges
$e_{12},e_{23},e_{31}$. Again take every stalk to be $\mathbb R$, but put a sign flip on
every edge. Along each edge, agreement means that the two endpoint values are opposite.
Each edge separately permits nonzero consistent values, but no nonzero assignment satisfies all three edge conditions: if $h_1=a$, then the
first two edges force $h_2=-a$ and $h_3=a$, while the last edge asks for $h_3=-a$.
Thus $a=0$, and the only globally consistent assignment is the zero assignment.

This shows that sheaves encode more than local coordinate changes. They can encode global
consistency constraints that become visible only around cycles.
\end{example}

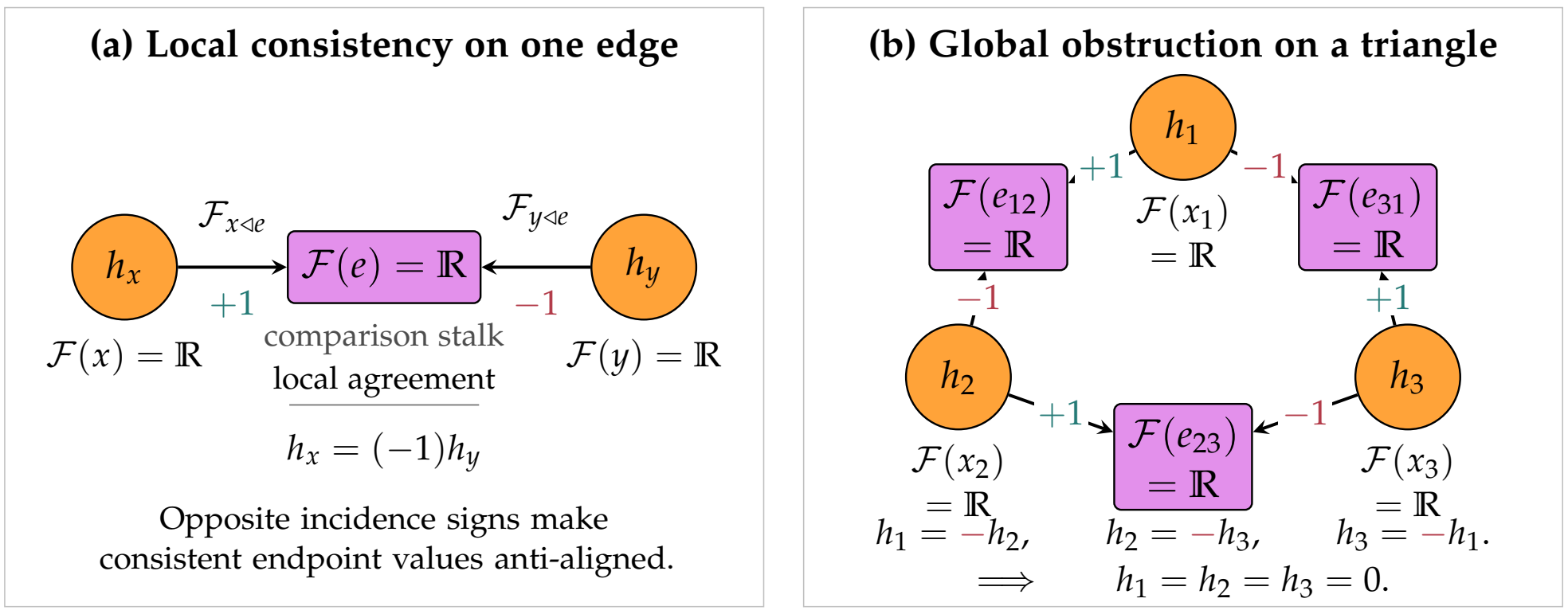
\begin{figure}
\centering
\resizebox{\maxfigurewidth}{!}{\begingroup
\definecolor{signedVertex}{HTML}{FFA339}
\definecolor{signedEdge}{HTML}{D96BE5}
\definecolor{signedPositive}{HTML}{247A76}
\definecolor{signedNegative}{HTML}{B23A48}
\begin{tikzpicture}[
  x=1cm,
  y=1cm,
  panel/.style={draw=black!25, line width=0.35pt, fill=white},
  title/.style={font=\normalsize\bfseries},
  vertexstalk/.style={circle, draw=black, fill=signedVertex, minimum size=1.05cm, line width=0.55pt, inner sep=1pt},
  edgestalk/.style={rounded corners=2pt, draw=black, fill=signedEdge!75, minimum width=1.35cm, minimum height=0.72cm, line width=0.55pt},
  restriction/.style={->, >=stealth, line width=0.9pt, draw=black},
  pluslabel/.style={font=\small\bfseries, text=signedPositive, fill=white, inner sep=1pt},
  minuslabel/.style={font=\small\bfseries, text=signedNegative, fill=white, inner sep=1pt},
  equation/.style={font=\small, align=center},
  explanation/.style={font=\footnotesize, align=center}
]
\path[use as bounding box] (0,0) rectangle (15.6,6.0);
\draw[panel] (0,0) rectangle (7.6,6.0);
\draw[panel] (8.0,0) rectangle (15.6,6.0);

\node[title] at (3.8,5.6) {(a) Local consistency on one edge};
\node[vertexstalk] (ax) at (1.2,3.4) {$h_x$};
\node[edgestalk] (ae) at (3.8,3.4) {$\mathcal F(e)=\mathbb R$};
\node[vertexstalk] (ay) at (6.4,3.4) {$h_y$};
\node[font=\small, anchor=north] at (1.2,2.82) {$\mathcal F(x)=\mathbb R$};
\node[font=\footnotesize, text=black!70, anchor=north] at (3.8,2.98) {comparison stalk};
\node[font=\small, anchor=north] at (6.4,2.82) {$\mathcal F(y)=\mathbb R$};
\draw[restriction] (ax.east) --
  node[midway, above=6pt, font=\small] {$\mathcal F_{x\triangleleft e}$}
  node[midway, below=5pt, pluslabel] {$+1$}
  (ae.west);
\draw[restriction] (ay.west) --
  node[midway, above=6pt, font=\small] {$\mathcal F_{y\triangleleft e}$}
  node[midway, below=5pt, minuslabel] {$-1$}
  (ae.east);
\draw[black!55, line width=0.4pt] (2.85,2.02) -- (4.75,2.02);
\node[font=\footnotesize, fill=white, inner sep=1pt, anchor=south] at (3.8,2.05) {local agreement};
\node[equation] at (3.8,1.55) {$h_x=(-1)h_y$};
\node[explanation, text width=6.7cm] at (3.8,0.65)
  {Opposite incidence signs make\\consistent endpoint values anti-aligned.};

\node[title] at (11.8,5.6) {(b) Global obstruction on a triangle};
\node[vertexstalk] (bxone) at (11.8,4.80) {$h_1$};
\node[vertexstalk] (bxtwo) at (9.55,2.30) {$h_2$};
\node[vertexstalk] (bxthree) at (14.05,2.30) {$h_3$};
\node[font=\small, align=center, anchor=north] at (11.8,4.26) {$\mathcal F(x_1)$\\$=\mathbb R$};
\node[font=\small, align=center, anchor=north] at (9.55,1.76) {$\mathcal F(x_2)$\\$=\mathbb R$};
\node[font=\small, align=center, anchor=north] at (14.05,1.76) {$\mathcal F(x_3)$\\$=\mathbb R$};
\node[edgestalk, align=center] (betwelve) at (9.95,3.90) {$\mathcal F(e_{12})$\\$=\mathbb R$};
\node[edgestalk, align=center] (betwentythree) at (11.8,1.50) {$\mathcal F(e_{23})$\\$=\mathbb R$};
\node[edgestalk, align=center] (bethirtyone) at (13.65,3.90) {$\mathcal F(e_{31})$\\$=\mathbb R$};
\draw[restriction] (bxone) -- node[midway, pluslabel] {$+1$} (betwelve);
\draw[restriction] (bxtwo) -- node[midway, minuslabel] {$-1$} (betwelve);
\draw[restriction] (bxtwo) -- node[midway, pluslabel] {$+1$} (betwentythree);
\draw[restriction] (bxthree) -- node[midway, minuslabel] {$-1$} (betwentythree);
\draw[restriction] (bxthree) -- node[midway, pluslabel] {$+1$} (bethirtyone);
\draw[restriction] (bxone) -- node[midway, minuslabel] {$-1$} (bethirtyone);
\node[equation] at (11.8,0.72)
  {$h_1=\textcolor{signedNegative}{-}h_2,\qquad h_2=\textcolor{signedNegative}{-}h_3,\qquad h_3=\textcolor{signedNegative}{-}h_1.$};
\node[equation] at (11.8,0.25) {$\Longrightarrow\qquad h_1=h_2=h_3=0.$};
\end{tikzpicture}
\endgroup}
\caption{
\emph{Local and global effects of signed restriction maps.}
\emph{(a)} On a single edge, the restriction maps \(1\) and \(-1\) make two endpoint values locally consistent precisely when \(\mathbf{h}_x=-\mathbf{h}_y\).
\emph{(b)} On a triangle with a sign reversal across every edge, the three local agreement conditions are jointly inconsistent for any nonzero assignment.
Thus every edge separately admits nonzero consistent values, while the complete sheaf has only the zero global section.
}
\label{fig:signed-sheaf-examples}
\end{figure}

\begin{example}[A dimension-changing restriction map]
Let $e=\{x,y\}$ be an edge with
\[
    \mathcal F(x)=\mathbb R^2,
    \qquad
    \mathcal F(y)=\mathbb R,
    \qquad
    \mathcal F(e)=\mathbb R.
\]
Write $\mathbf{h}_x=(a,b)$ and $\mathbf{h}_y=c$. Choose
\[
    \mathcal F_{x\triangleleft e}(a,b)=a,
    \qquad
    \mathcal F_{y\triangleleft e}(c)=c.
\]
Then agreement along $e$ means $a=c$. The edge compares only the part of the feature at
$x$ that is relevant for this relation. The coordinate $b$ may matter elsewhere, but it is
invisible to this edge. Thus sheaves naturally allow different cells to carry features of
different dimensions.
\end{example}

\section{Global sections, sheaf Laplacians, and diffusion}
\label{sec:sheaf-diffusion-laplacian}

The restriction maps of a cellular sheaf tell us what it means for local information to agree. The global-section condition asks for agreement along every edge, but measurements or learned features need not satisfy this condition exactly. To study such assignments, we first measure their disagreement and then use the resulting operator to reconcile incompatible data. The sheaf Laplacian connects these two tasks. It measures consistency in the \emph{edge stalks}, rather than directly comparing the raw features in the vertex stalks.

\subsection{Coboundary, energy, and the sheaf Laplacian}
\label{sec:sheaf-coboundary-energy}

Let $G=(V,E)$ carry a cellular sheaf $\mathcal F$ as in Definition~\ref{def:graph-sheaf}. Recall the space $C^0(G;\mathcal F)$ of vertex-stalk assignments and define
\[
  C^1(G;\mathcal F):=\bigoplus_{e\in E}\mathcal F(e).
\]
An element of $C^1(G;\mathcal F)$ has one component in each edge stalk. Choose an orientation $e=(x,y)$ for each undirected edge. This is a bookkeeping choice for signs, not a physical or neural direction of information flow. The \emph{sheaf coboundary} is the linear map
\begin{equation}\label{eq:sheaf-coboundary}
 \delta:C^0(G;\mathcal F)\longrightarrow C^1(G;\mathcal F),\qquad
 (\delta h)_e=\mathcal F_{x\triangleleft e}(\mathbf{h}_x)-\mathcal F_{y\triangleleft e}(\mathbf{h}_y).
\end{equation}
Each component of $\delta h$ measures how much the two incident vertex assignments disagree \emph{after} mapping into the common comparison space $\mathcal F(e)$. This subtraction is meaningful even if the two vertex stalks have different dimensions.

Equip every stalk with an inner product and the direct sums with the resulting product inner products. As elsewhere in the chapter, choose orthonormal coordinates so that adjoints are represented by transposes. The \emph{degree-zero sheaf Laplacian} and its \emph{disagreement energy} are
\begin{equation}\label{eq:sheaf-energy-laplacian}
\begin{aligned}
 \Delta_{\mathcal F}&:=\delta^\top\delta,\\
 E_{\mathcal F}(h)&:=\|\delta h\|^2 =\langle h,\Delta_{\mathcal F}h\rangle\\
 &=\sum_{e=(x,y)\in E}\!\left\|\mathcal F_{x\triangleleft e}(\mathbf{h}_x)-\mathcal F_{y\triangleleft e}(\mathbf{h}_y)\right\|^2.
\end{aligned}
\end{equation}
The energy adds the squared discrepancy from each edge. It is nonnegative and vanishes precisely when every local comparison agrees. Changing the chosen orientation reverses the sign of one component of $\delta h$, but does not change either $E_{\mathcal F}$ or $\Delta_{\mathcal F}$. The Laplacian is therefore determined by the sheaf and its stalk inner products, not by the arbitrary edge orientations.

The Laplacian also has a useful block form. For $e=\{x,y\}$, its contributions to the blocks indexed by $x$ and $y$ are
\begin{equation}\label{eq:sheaf-laplacian-blocks}
\begin{aligned}
 (\Delta_{\mathcal F})_{x,x}
 &=\sum_{e\ni x}\mathcal F_{x\triangleleft e}^{\top}\mathcal F_{x\triangleleft e},\\
 (\Delta_{\mathcal F})_{x,y}
 &=-\mathcal F_{x\triangleleft e}^{\top}\mathcal F_{y\triangleleft e}
 \quad\text{if } e=\{x,y\}\in E,
\end{aligned}
\end{equation}
with zero off-diagonal blocks for nonadjacent vertices. In the second line there is just one edge because $G$ is simple. The diagonal terms measure the contribution of each local state to its incident comparisons, while the off-diagonal terms couple the two incident states through their common edge stalk.

\subsection{Global sections and harmonic assignments}
\label{sec:sheaf-global-kernel}

The coboundary packages the global-section condition of Definition~\ref{def:graph-global-section} into one equation. A global section is exactly a vertex assignment whose disagreement vanishes on every edge.

\begin{proposition}[Global sections, sheaf energy, and the sheaf Laplacian]
\label{prop:sheaf-global-laplacian}
For $h\in C^0(G;\mathcal F)$, the following are equivalent:
\[
 h\in\Gamma(G;\mathcal F)
 \quad\Longleftrightarrow\quad \delta h=0
 \quad\Longleftrightarrow\quad E_{\mathcal F}(h)=0
 \quad\Longleftrightarrow\quad \Delta_{\mathcal F}h=0.
\]
Consequently,
\begin{equation}\label{eq:sheaf-global-kernel}
 \Gamma(G;\mathcal F)=\ker\delta=\ker\Delta_{\mathcal F}.
\end{equation}
\end{proposition}
\begin{proof}
By definition, global agreement means that every component of $\delta h$ vanishes. Since $E_{\mathcal F}(h)=\|\delta h\|^2$, this is equivalent to zero energy. If $\delta h=0$, then $\Delta_{\mathcal F}h=\delta^\top\delta h=0$; conversely, $\Delta_{\mathcal F}h=0$ implies $0=\langle h,\Delta_{\mathcal F}h\rangle=\|\delta h\|^2$.
\end{proof}

The Laplacian is symmetric and positive semidefinite. Its zero eigenspace is exactly the space of global sections, so the multiplicity of its zero eigenvalue is $\dim\Gamma(G;\mathcal F)$. This also gives the familiar degree-zero sheaf cohomology interpretation, $H^0(G;\mathcal F)=\Gamma(G;\mathcal F)$: there is no preceding coboundary in degree zero. For the constant sheaf with stalk $\mathbb R^d$ and identity restriction maps, the global sections are the constant assignments on each connected component, and $\Delta_{\mathcal F}$ is the ordinary graph Laplacian tensored with $I_d$. For more general restriction maps, compatible values need not be equal, and even a connected graph can have no nonzero global section, as the signed-triangle Example~\ref{ex:signed-triangle} illustrates.

\subsection{Consistency optimization and diffusion}
\label{sec:sheaf-optimization}

Minimizing $E_{\mathcal F}$ alone asks for agreement without specifying which compatible assignment should be chosen. In fact,
\[
 \operatorname*{argmin}_{h\in C^0(G;\mathcal F)}
 \frac12 E_{\mathcal F}(h)=\Gamma(G;\mathcal F).
\]
In particular, the zero assignment is always a minimizer. To reconcile \emph{measured} features, we must also retain their observed values. Let $y\in C^0(G;\mathcal F)$ be the observed assignment and let $\lambda>0$. Consider
\begin{equation}\label{eq:sheaf-regularized-objective}
 h_\lambda=\operatorname*{argmin}_{h\in C^0(G;\mathcal F)}
 \left\{\frac12\|h-y\|^2+\frac\lambda2 E_{\mathcal F}(h)\right\}.
\end{equation}
The first term penalizes departure from the observations; the second penalizes disagreement in the edge stalks. Large $\lambda$ puts more weight on compatibility, but finite $\lambda$ generally leaves some disagreement rather than producing an exact global section.

This objective is strictly convex. Differentiation gives
\[
 \nabla_h\left(\frac12\|h-y\|^2+\frac\lambda2E_{\mathcal F}(h)\right)
 =(h-y)+\lambda\Delta_{\mathcal F}h,
\]
and its unique minimizer solves
\begin{equation}\label{eq:sheaf-regularized-solution}
 (I+\lambda\Delta_{\mathcal F})h_\lambda=y,
 \qquad h_\lambda=(I+\lambda\Delta_{\mathcal F})^{-1}y.
\end{equation}
The inverse expresses the solution mathematically; for large sparse systems it need not be formed explicitly. One can solve the positive-definite linear system or use gradient descent:
\begin{equation}\label{eq:sheaf-regularized-gradient-descent}
 h^{(t+1)}=h^{(t)}-\eta\left[(h^{(t)}-y)+\lambda\Delta_{\mathcal F}h^{(t)}\right].
\end{equation}
Starting from $h^{(0)}=y$, each step changes the vertex features only through the discrepancies detected in incident edge stalks, balanced against fidelity to $y$. For fixed $\lambda$, the step-size condition $0<\eta<2/(1+\lambda\lambda_{\max}(\Delta_{\mathcal F}))$ guarantees convergence to $h_\lambda$. The eigenvalues of the Laplacian also describe the effect of regularization: if $\Delta_{\mathcal F}u=\mu u$, then the component of $y$ along $u$ is scaled by $(1+\lambda\mu)^{-1}$. Global-section components ($\mu=0$) are preserved, while directions of greater disagreement are more strongly suppressed. In the limit $\lambda\to\infty$, $h_\lambda$ approaches the orthogonal projection of $y$ onto $\Gamma(G;\mathcal F)$.

Without the fidelity term, the corresponding gradient step is the \emph{sheaf diffusion} update
\begin{equation}\label{eq:sheaf-diffusion-step}
 h^{(t+1)}=h^{(t)}-\eta\Delta_{\mathcal F}h^{(t)}.
\end{equation}
For $\Delta_{\mathcal F}\ne0$ and $0<\eta<2/\lambda_{\max}(\Delta_{\mathcal F})$, it does not increase the sheaf energy and converges to the projection onto global sections. Unlike the regularized update, it does not explicitly anchor features to the observations.

\subsection{Worked example: reconciling two thermal images}
\label{sec:thermal-sheaf-example}

\begin{example}[Thermal-field reconciliation on a two-vertex overlap graph]
\label{ex:thermal-sheaf-reconciliation}
Two infrared cameras view overlapping regions of the same battery cooling plate at a fixed instant. Each camera measures temperature in degrees Celsius over its own image patch. The images have already been spatially aligned: pixels at the same location in the overlap correspond to the same point on the plate. Assume that the cameras have been calibrated, so the remaining small disagreements arise from measurement noise. The aim is to improve agreement between their measured fields without replacing them by an arbitrary constant field or modeling physical heat diffusion within the plate.

Let $P_1$ and $P_2$ denote the pixel sets visible to the cameras, and $P_{12}=P_1\cap P_2$ their common pixels. The observed temperature at $p\in P_i$ is $y_i(p)$. In a simple measurement model,
\begin{equation}\label{eq:thermal-noise-model}
 y_i(p)=T(p)+\varepsilon_i(p),\qquad p\in P_i,\quad i=1,2,
\end{equation}
where $T(p)$ is the unknown true temperature and $\varepsilon_i(p)$ is measurement error. Only the measured fields $y_i$ are used in the reconstruction. The synthetic illustration uses a smooth field with two hot regions, sampled on a $960\times320$ grid. Each camera observes $600$ consecutive columns, with $240$ columns in common; independent zero-mean Gaussian noise with standard deviation $0.34\,{}^\circ\mathrm C$ is added to each image.

\begin{figure}
 \centering
 \includegraphics[width=\linewidth]{\rootdir/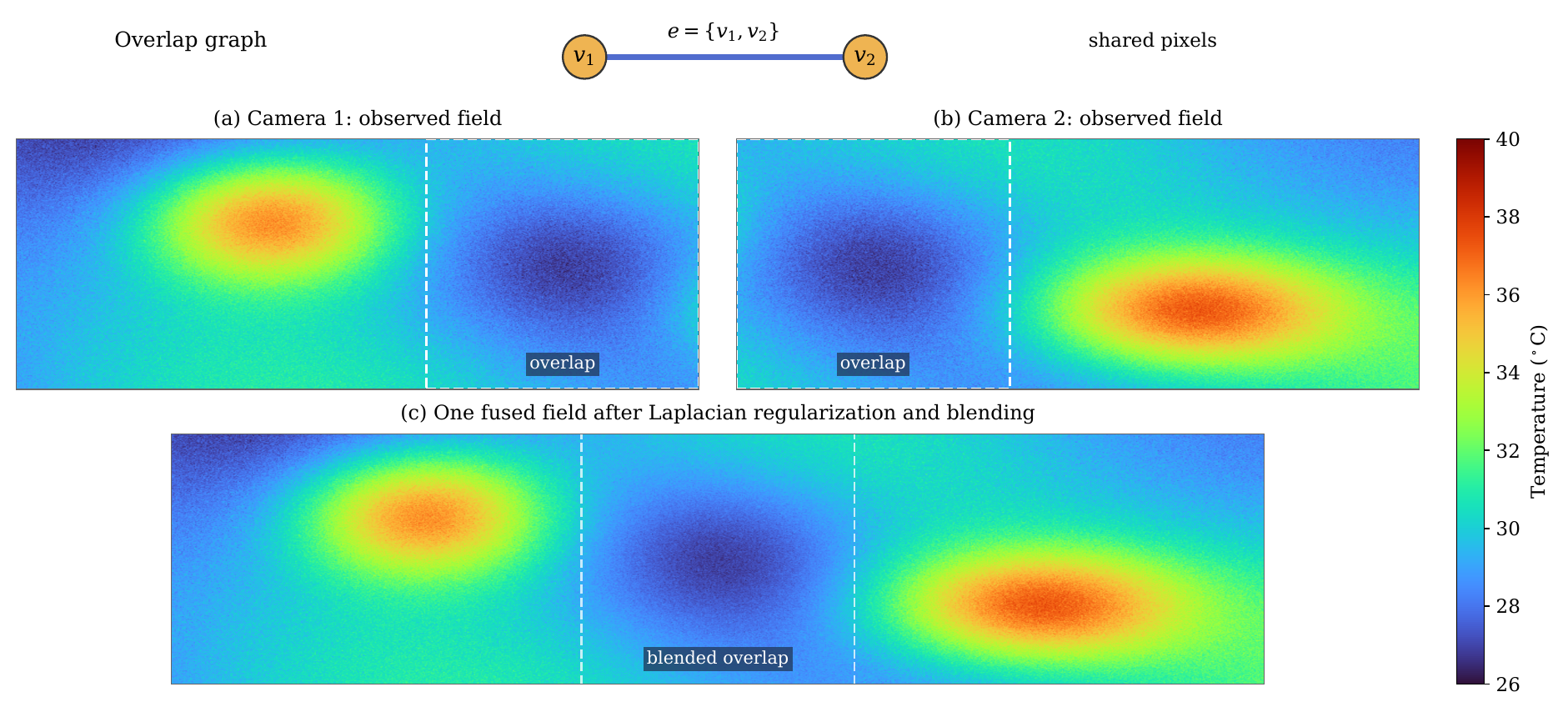}
 \caption{\emph{Two camera measurements and a fused temperature field.} The overlap graph has one vertex for each camera and a single edge for their shared pixels. Panels (a) and (b) show the original measurements, with the overlapping regions marked by dashed lines. Panel (c) shows a single field assembled from the Laplacian-regularized patches, using a linearly weighted blend in their shared region; the dashed vertical lines mark the blend interval. The three fields use the same temperature scale. The blending constructs a display image, not an exact global section. All data are synthetic.}
 \label{fig:thermal-local-fields}
\end{figure}

The sheaf lives on the \emph{overlap graph}
\[
 G=(V,E),\qquad V=\{v_1,v_2\},\quad E=\{e\},\quad e=\{v_1,v_2\}.
\]
The two vertex stalks store the full images and the edge stalk stores one vector of values on the shared pixels:
\begin{equation}\label{eq:thermal-stalk-spaces}
 \mathcal F(v_i)=\mathbb R^{n_i},\quad \mathcal F(e)=\mathbb R^m,
 \quad n_i=|P_i|,\quad m=|P_{12}|.
\end{equation}
In the illustrated data, $n_1=n_2=192{,}000$ and $m=76{,}800$. The restriction maps
\[
 R_i:=\mathcal F_{v_i\triangleleft e}:\mathcal F(v_i)\longrightarrow\mathcal F(e),\qquad i=1,2,
\]
are fixed cropping operators. Each selects the values at the shared pixels and puts them in the same predetermined order. They do not estimate the temperature and have no learned parameters. Let $h=(\mathbf{h}_{v_1},\mathbf{h}_{v_2})$ be a pair of candidate corrected fields; choosing the bookkeeping orientation $e=(v_1,v_2)$ gives
\begin{equation}\label{eq:thermal-coboundary}
 (\delta h)_e=R_1\mathbf{h}_{v_1}-R_2\mathbf{h}_{v_2},\qquad \delta=\begin{bmatrix}R_1&-R_2\end{bmatrix}.
\end{equation}

Before optimizing anything, we may simply \emph{subtract} the two observed fields on the overlap:
\[
 d_{\mathrm{raw}}:=R_1y_1-R_2y_2=(\delta y)_e.
\]
This is the \emph{naive difference image}; it cannot be formed at non-overlapping pixels because only one camera measured those locations. It exposes where and by how much the readings differ, but does not itself reconcile them.

\begin{figure}
 \centering
 \includegraphics[width=\linewidth]{\rootdir/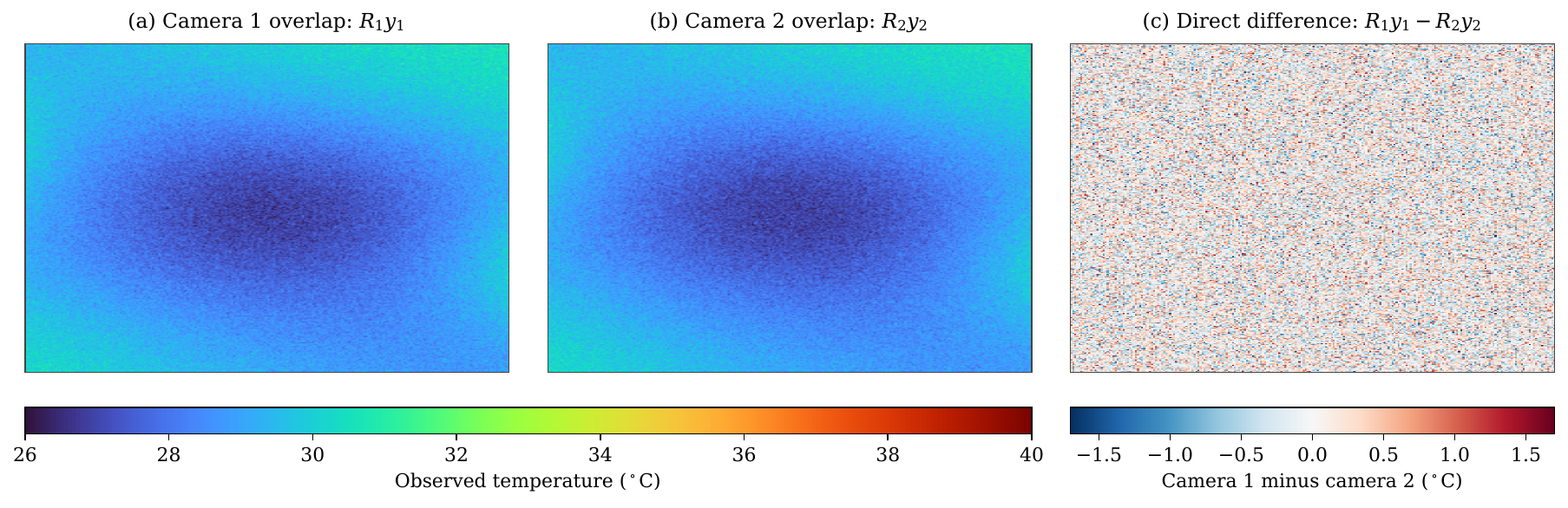}
 \caption{\emph{Direct subtraction before optimization.} The two left panels show the same shared region observed by the two cameras on a common temperature scale. The right panel displays $R_1y_1-R_2y_2$ on a zero-centered difference scale; it is exactly the observed sheaf coboundary $\delta y$.}
 \label{fig:thermal-naive-difference}
\end{figure}

The sheaf energy of any corrected pair is
\begin{equation}\label{eq:thermal-sheaf-energy}
 E_{\mathcal F}(h)=\|\delta h\|^2
 =\|R_1\mathbf{h}_{v_1}-R_2\mathbf{h}_{v_2}\|^2.
\end{equation}
Its Laplacian $\Delta_{\mathcal F}=\delta^\top\delta$ has block form
\[
 \Delta_{\mathcal F}=\begin{bmatrix}
  R_1^\top R_1&-R_1^\top R_2\\-R_2^\top R_1&R_2^\top R_2
 \end{bmatrix}.
\]
This operator measures \emph{cross-camera consistency}; it is not the physical Laplacian that governs heat conduction in the plate. Because the raw observations are noisy, they are not generally a global section. The goal here is not to force exact compatibility, but to solve the same regularized problem introduced in~\eqref{eq:sheaf-regularized-objective}, with $y=(y_1,y_2)$:
\[
 h_\lambda=\operatorname*{argmin}_h
 \left\{\frac12\|h-y\|^2+\frac\lambda2\|R_1\mathbf{h}_{v_1}-R_2\mathbf{h}_{v_2}\|^2\right\}.
\]
The data term penalizes changing either camera's readings; the energy term penalizes their disagreement where the cameras overlap.

To compute the corrected fields, initialize $h^{(0)}=y$ and apply the gradient step~\eqref{eq:sheaf-regularized-gradient-descent}. Writing $d^{(t)}=R_1\mathbf{h}_{v_1}^{(t)}-R_2\mathbf{h}_{v_2}^{(t)}$, the update acts on each patch as
\begin{align*}
 \mathbf{h}_{v_1}^{(t+1)}
 &=\mathbf{h}_{v_1}^{(t)}-\eta\bigl[(\mathbf{h}_{v_1}^{(t)}-y_1)+\lambda R_1^\top d^{(t)}\bigr],\\
 \mathbf{h}_{v_2}^{(t+1)}
 &=\mathbf{h}_{v_2}^{(t)}-\eta\bigl[(\mathbf{h}_{v_2}^{(t)}-y_2)-\lambda R_2^\top d^{(t)}\bigr].
\end{align*}
Here $R_i^\top$ returns the overlap discrepancies to their positions in the full patch, filling the remaining coordinates with zeros. Thus pixels that lie outside the overlap remain unchanged in this example. No neural training is involved: the fixed sheaf maps supply the consistency penalty, and the two camera fields are the variables being optimized.

\begin{figure}
 \centering
 \includegraphics[width=\linewidth]{\rootdir/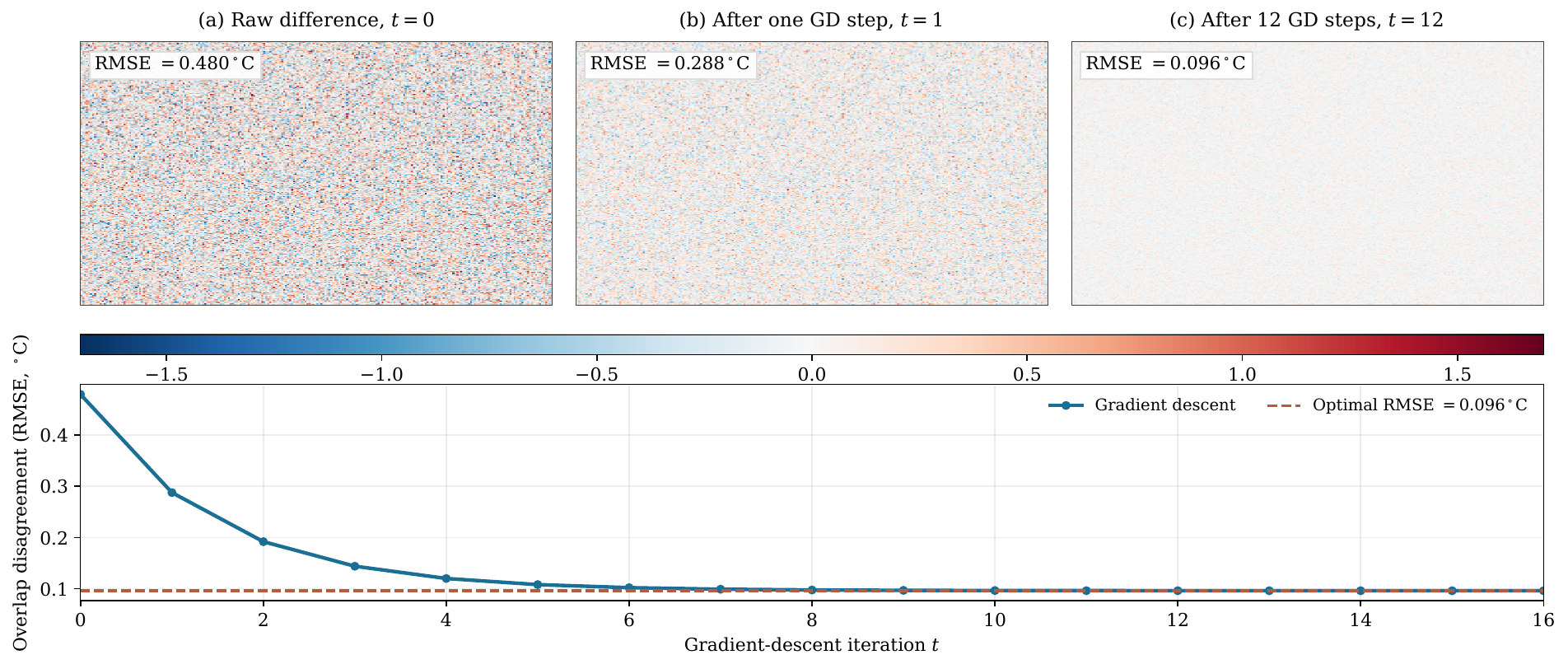}
 \caption{\emph{Reducing overlap disagreement by gradient descent.}
 Upper panels: direct subtraction of the current fields at iterations $t=0$, $t=1$, and $t=12$, displayed on the same difference scale.
 The curve below shows the overlap \acsfont{RMSE} through 16 iterations and its limiting value for the chosen objective.
 The calculation uses $\lambda=2$ and $\eta=0.1$.}
 \label{fig:thermal-gradient-descent}
\end{figure}

For the cropping maps used here, $R_iR_i^\top=I_m$, so $\delta\delta^\top=2I_m$. Consequently, solving the regularized objective at one shared pixel with measured temperatures $a$ and $b$ gives
\[
 u=\frac{(1+\lambda)a+\lambda b}{1+2\lambda},\qquad
 v=\frac{\lambda a+(1+\lambda)b}{1+2\lambda},\qquad
 u-v=\frac{a-b}{1+2\lambda}.
\]
For example, with $a=31.8\,{}^\circ\mathrm C$, $b=32.4\,{}^\circ\mathrm C$, and $\lambda=2$, the optimized readings become $32.04\,{}^\circ\mathrm C$ and $32.16\,{}^\circ\mathrm C$. The disagreement is reduced from $0.60\,{}^\circ\mathrm C$ to $0.12\,{}^\circ\mathrm C$. Across the synthetic overlap, the \acsfont{RMSE} decreases from approximately $0.480\,{}^\circ\mathrm C$ to $0.096\,{}^\circ\mathrm C$ after 12 gradient steps.

To display one temperature field on $P_1\cup P_2$, we use the corrected camera fields away from their overlap and blend their readings within $P_{12}$. Specifically, if $w(p)\in[0,1]$ decreases linearly from the left to the right boundary of the overlap, the displayed value at a shared pixel is $w(p)\mathbf{h}_{v_1}(p)+(1-w(p))\mathbf{h}_{v_2}(p)$. This produces the fused image in Figure~\ref{fig:thermal-local-fields}. The blending is a visualization convention applied after regularization, not an additional sheaf optimization or an assertion of exact compatibility.

For finite $\lambda$, the two corrected patches are generally \emph{not an exact global section}: their disagreement has decreased but need not vanish. In the limit $\lambda\to\infty$, the regularized solution approaches the closest global section. The example therefore illustrates three distinct things: the graph determines \emph{which} patches are compared, the restriction maps specify \emph{which readings} are matched, and the sheaf Laplacian provides a principled penalty for reconciling the observations. It does not reconstruct the unknown true temperature without additional assumptions, nor does it impose a physical heat equation on the plate.
\end{example}

\subsection{Laplacian diffusion as transported message passing}
\label{sec:sheaf-diffusion-message-passing}

The final connection returns us to the computational viewpoint of this chapter. Expanding $\Delta_{\mathcal F}h$ at a vertex $x$ gives
\begin{equation}\label{eq:sheaf-nodewise-laplacian}
 (\Delta_{\mathcal F}h)_x
 =\sum_{e=\{x,y\}}\mathcal F_{x\triangleleft e}^{\top}\mathcal F_{x\triangleleft e}\mathbf{h}_x
 -\sum_{e=\{x,y\}}\mathcal F_{x\triangleleft e}^{\top}\mathcal F_{y\triangleleft e}\mathbf{h}_y.
\end{equation}
Extending the neighbor-transport notation of Proposition~\ref{prop:sheaf-induces-quiver-representation} to self-transports by
\[
 \rho^e_{x\to x}:=\mathcal F_{x\triangleleft e}^\top\mathcal F_{x\triangleleft e},
 \qquad
 \rho^e_{y\to x}:=\mathcal F_{x\triangleleft e}^\top\mathcal F_{y\triangleleft e},
\]
we obtain
\[
 (\Delta_{\mathcal F}h)_x
 =\sum_{e=\{x,y\}}\rho^e_{x\to x}(\mathbf{h}_x)
 -\sum_{e=\{x,y\}}\rho^e_{y\to x}(\mathbf{h}_y).
\]
Thus, a diffusion step~\eqref{eq:sheaf-diffusion-step} can be implemented through local transported messages and a shared update function when the diagonal operator $D_x = \sum_{e\ni x}\rho^e_{x \to x}$ is also provided at each vertex, for example as a self-loop transport in a separate neighborhood class. The regularized gradient step~\eqref{eq:sheaf-regularized-gradient-descent} additionally uses the observed feature $y_x$. The off-diagonal terms transport a neighbor's feature through the edge stalk, while diagonal terms collect the target vertex's self-contributions. With neighbor and self-loop transports aggregated in separate classes, the diffusion update fits the multi-class formulation of Definition~\ref{def:quiver-homp}.

\subsection{Comparing quiver and sheaf Laplacians}
\label{sec:quiver-sheaf-laplacians}

The quiver Laplacian of Section~\ref{sec:quiver-laplacian} and the sheaf Laplacian both penalize incompatible local states, but they compare those states in different spaces.

For a cellular sheaf $\mathcal F$ on an undirected graph, the discrepancy on $e=\{x,y\}$ is
\[
 (\delta h)_e=\mathcal F_{x\triangleleft e}\mathbf{h}_x-
               \mathcal F_{y\triangleleft e}\mathbf{h}_y\in\mathcal F(e).
\]
Both terms enter the \emph{edge} stalk. For a quiver arrow $a:y\to x$, the discrepancy $(B_\rho h)_a=\mathbf{h}_x-\rho_a(\mathbf{h}_y)$ instead belongs to the \emph{target} stalk $\mathcal F(x)$. There is a precise correspondence in a special case: if $\mathcal F(e)=\mathcal F(x)$, $\mathcal F_{x\triangleleft e}=I$, and $\mathcal F_{y\triangleleft e}=\rho_a$, then $(\delta h)_e=(B_\rho h)_a$ upon orienting $e$ from $x$ to $y$, and the corresponding quadratic energies and Laplacians agree for one quiver arrow per edge with unit arrow weights.

For general sheaf restriction maps, however, the sheaf-induced message transport
\[
 \rho^e_{y\to x}=\mathcal F_{x\triangleleft e}^{\top}
                         \mathcal F_{y\triangleleft e}
\]
is not sufficient to recover the original sheaf discrepancy or energy: the separate factors are needed. For example, take a single edge with one-dimensional stalks and maps $\mathcal F_{u\triangleleft e}=2$ and $\mathcal F_{v\triangleleft e}=3$. The sheaf energy is $(2\mathbf{h}_u-3\mathbf{h}_v)^2$, whereas using the induced direct transport $\rho^e_{u\to v}=6$ as one quiver arrow produces $(\mathbf{h}_v-6\mathbf{h}_u)^2$. Their Laplacians are different. Therefore, the identification of sheaf-induced message passing with a quiver representation in Proposition~\ref{prop:sheaf-induces-quiver-representation} is an identification of \emph{communication operators}, not in general of their Laplacian energies.

The two constructions nevertheless share a useful variational principle: local comparisons define a linear discrepancy operator; its squared norm measures inconsistency; and its adjoint composition yields a positive-semidefinite Laplacian whose kernel consists of compatible assignments. This is the common basis of sheaf diffusion and quiver transport--diffusion.

\section{Higher-order sheaf learning on combinatorial complexes}
\label{sec:higher-order-sheaf-learning}

We now extend the sheaf viewpoint from graphs to combinatorial complexes. Let
$(S,\CCX,\rk)$ be a combinatorial complex. Throughout this section, we write
$x\preceq z\Longleftrightarrow x\subseteq z$
for the inclusion order on cells of $\CCX$.

Following the convention used above for graphs, a cellular sheaf on a \ac{cc} assigns stalks to
cells and maps from the stalks of contained cells into those of containing cells. We write $\mathcal F_{x\triangleleft e}$ for a graph vertex-to-edge restriction,
whereas $\mathcal F_{x\preceq z}$ denotes a restriction along an arbitrary
cell inclusion in a \ac{cc}. In both cases, the calligraphic $\mathcal F$ denotes
sheaf structure; $\rho$ is reserved for the resulting directed transport.

\begin{definition}[Cellular sheaf on a combinatorial complex]
\label{def:cc-sheaf}
Let $(S,\CCX,\rk)$ be a combinatorial complex. A \emph{cellular sheaf} $\mathcal F$
on $\CCX$ consists of
\begin{enumerate}
\item a vector space $\mathcal F(x)$ for every cell $x\in\CCX$;
\item a linear map
\[
    \mathcal F_{x\preceq z}\colon \mathcal F(x)\to \mathcal F(z)
\]
for every inclusion $x\preceq z$ of cells in $\CCX$;
\end{enumerate}
such that
$\mathcal F_{x\preceq x}=\operatorname{id}_{\mathcal F(x)}$
and, whenever $x\preceq y\preceq z$,
\[
    \mathcal F_{x\preceq z}
    =
    \mathcal F_{y\preceq z}
    \circ
    \mathcal F_{x\preceq y}.
\]
The vector spaces $\mathcal F(x)$ are called the \emph{stalks} of the sheaf.
\end{definition}

This is the direct \ac{cc} analog of the graph sheaf above: cells carry local stalks, and
inclusions determine how features are mapped into the stalks of containing cells.

For a rank $r$, we again write
\[
    C^r(\CCX;\mathcal F)
    :=
    \bigoplus_{x\in\CCX^r}\mathcal F(x)
\]
for the space of stalk-valued $r$-cochains.

\subsection{Carrier-neighborhoods}

In the graph case, two vertices exchange information through the stalk of their common
incident edge. In a combinatorial complex, two cells may interact through many possible
common cells. We call such cells \emph{carrier cells}, because they carry the comparison
through which a source feature is translated into the target stalk.

Specifying these carrier cells is additional neighborhood data. We therefore refine ordinary
neighborhood functions into carrier-neighborhood functions.

\begin{definition}[Class of carrier-neighborhood functions]
\label{def:carrier-neighborhood}
Fix a target rank $k$ and a source rank $l$. A \emph{class of carrier-neighborhood
functions} assigns to every combinatorial complex $\CCX$ a function
\[
    \mathcal N^{\mathrm{car}}_{\CCX}\colon
    \CCX^k\to \mathcal P(\CCX^l\times \CCX)
\]
such that, for every target cell $x\in\CCX^k$,
\[
    \mathcal N^{\mathrm{car}}_{\CCX}(x)
    \subseteq
    \{(y,z)\in \CCX^l\times\CCX
    \mid
    x\preceq z,\; y\preceq z\}.
\]
The underlying source neighborhood is obtained by forgetting the carrier:
\[
    \mathcal N_{\CCX}(x)
    =
    \{y\in\CCX^l
    \mid
    \exists z\in\CCX
    \text{ such that }
    (y,z)\in\mathcal N^{\mathrm{car}}_{\CCX}(x)\}.
\]
\end{definition}

Thus ordinary neighborhoods say who communicates, while carrier-neigh\-borhoods also say where the comparison takes place.
Assume that the relevant stalks are equipped with inner products, so that adjoints of the
sheaf maps are defined.

Given a carrier-labeled interaction
$(y,z)\in\mathcal N^{\mathrm{car}}_{\CCX}(x)$,
the sheaf maps into the carrier stalk $\mathcal F(z)$ induce the transport
\[
    \rho^z_{y\to x}
    :=
    \mathcal F_{x\preceq z}^{\top}
    \mathcal F_{y\preceq z}
    :
    \mathcal F(y)\to \mathcal F(x).
\]
This is the higher-order analog of the edge-mediated transport map on graphs.

Different carriers may induce different transports between the same source-target pair.
The carrier cell specifies not only that $x$ and $y$ are related but also the local comparison space through which their features interact.

\begin{remark}[Lower-carrier interactions]
The definition above models interactions through a common upper carrier $z$ with
$x\preceq z$ and $y\preceq z$. For coadjacency-type interactions, one may instead use a
common lower carrier $w$ with $w\preceq x$ and $w\preceq y$. In that case, after choosing
inner products, one obtains transports of the form
\[
    \rho^w_{y\to x}
    :=
    \mathcal F_{w\preceq x}
    \mathcal F_{w\preceq y}^{\top}
    :
    \mathcal F(y)\to \mathcal F(x).
\]
Both constructions express the same principle: a source feature is compared or translated
through a chosen carrier stalk before it is interpreted at the target.
\end{remark}

\subsection{Sheaf-induced higher-order message passing}

\begin{definition}[Sheaf-induced higher-order message passing]
\label{def:sheaf-homp}
Fix a target rank $k$, source ranks $\mathbf l=(l_1,\dots,l_m)$, and a tuple
\[
    \mathfrak N^{\mathrm{car}}
    =
    (\mathcal N^{\mathrm{car}}_1,\dots,\mathcal N^{\mathrm{car}}_m)
\]
of carrier-neighborhood classes, where $\mathcal N^{\mathrm{car}}_i$ has target rank $k$
and source rank $l_i$. Let $\mathcal F$ be a cellular sheaf on $\CCX$ with inner products on its stalks, and fix orthonormal identifications $\mathcal F(x)\cong\mathbb R^{d_r}$ for $x\in\CCX^r$ at each rank used by the layer.
Use the message and aggregation maps, including their empty-input conventions, as in Definition~\ref{def:quiver-homp}.

For stalk-valued input cochains
\[
    \mathbf H_k\in C^k(\CCX;\mathcal F),
    \qquad
    \mathbf H_{l_i}\in C^{l_i}(\CCX;\mathcal F),
\]
the \emph{sheaf-induced higher-order message-passing layer on $(\CCX,\mathcal F)$} is defined by
\[
    m_i(x)
    =
    \bigoplus_{(y,z)\in \mathcal N^{\mathrm{car}}_{i,\CCX}(x)}
    \alpha_{i,W}\!\left(
        \mathbf H_k(x),
        \rho^z_{y\to x}(\mathbf H_{l_i}(y))
    \right),
\]
\[
    m(x)
    =
    \bigotimes_W\!\left(m_1(x),\dots,m_m(x)\right),
\]
\[
    \mathbf H_k'(x)
    =
    \beta_W\!\left(\mathbf H_k(x),m(x)\right).
\]
\end{definition}

This has the message-aggregation-update form of Definition~\ref{def:quiver-homp}, but it keeps a separate arrow for each carrier-labeled interaction.
The transports are obtained from sheaf maps satisfying the composition law and factor through carrier stalks:
\[
    \mathcal F(y)
    \xrightarrow{\;\mathcal F_{y\preceq z}\;}
    \mathcal F(z)
    \xrightarrow{\;\mathcal F_{x\preceq z}^{\top}\;}
    \mathcal F(x).
\]
Therefore, sheaf-induced higher-order message passing is quiver-representation higher-order
message passing with transports constrained by local comparison spaces.

\begin{proposition}[Sheaf-induced \acs*{homp} as quiver-representation message passing]
Assume that all stalks in each rank appearing in the layer have fixed dimension.
For a fixed combinatorial complex $\CCX$ equipped with a cellular sheaf $\mathcal F$, form the carrier interaction quiver whose vertices are the cells of $\CCX$ and which has one arrow
\[
    (i,y,z,x)\colon y\to x
\]
for every carrier-labeled interaction
\[
    (y,z)\in\mathcal N^{\mathrm{car}}_{i,\CCX}(x).
\]
Assign to this arrow the transport map
\[
    \rho^z_{y\to x}
    =
    \mathcal F_{x\preceq z}^{\top}
    \mathcal F_{y\preceq z}.
\]
Then the sheaf-induced higher-order message-passing layer is quiver-representation message passing on this carrier interaction quiver, with arrows aggregated separately according to their neighborhood class $i$.
In particular, it has the same receive--aggregate--update structure as \ac{homp}, while additionally distinguishing interactions that use different carriers.
\end{proposition}

\begin{proof}
Each interaction $(y,z)$ defines one class-$i$ arrow carrying $\rho^z_{y\to x}$, so Definitions~\ref{def:quiver-homp} and~\ref{def:sheaf-homp} aggregate the same messages.
\end{proof}

\begin{example}[Hierarchical traffic forecasting with learned sheaf transports]
\label{ex:hierarchical-sheaf-traffic}
Consider a simplified city traffic network equipped with sensors that record speed, traffic volume, and road occupancy.
Given the measurements from the previous hour, the task is to predict the speed at every sensor fifteen minutes into the future.
Nearby sensors influence one another through local traffic flow, while sensors on different roads may still be coupled through a shared traffic zone.

We represent this hierarchy by a combinatorial complex $\CCX$ whose $0$-cells are sensors, whose $1$-cells are road corridors, and whose $2$-cells are traffic zones.
For simplicity, assume that corridors partition the sensors into sets of at least two sensors and that zones partition the corridors into groups of at least two corridors.
Each zone is represented by the union of its constituent corridors.
Assign stalks
\[
    \mathcal F(x)=\mathbb R^{d_0},
    \qquad
    \mathcal F(e)=\mathbb R^{d_1},
    \qquad
    \mathcal F(z)=\mathbb R^{d_2}
\]
to sensors $x$, corridors $e$, and zones $z$, respectively.
The three stalk types provide latent coordinate spaces for traffic information at the sensor, corridor, and zone scales.

Let $q_x$, $q_e$, and $q_{x,e}$ describe a sensor, a corridor, and their incidence.
For every cover relation $x\preceq e$, learn the restriction map
\[
    \mathcal F_{x\preceq e,\theta}
    =
    \Phi_{0,1,\theta}(q_x,q_e,q_{x,e})
    \in
    \mathbb R^{d_1\times d_0}.
\]
Similarly, learn $\mathcal F_{e\preceq z,\theta}\in\mathbb R^{d_2\times d_1}$ from descriptors of the inclusion $e\preceq z$.
Define every sensor-to-zone map by composition,
\[
    \mathcal F_{x\preceq z,\theta}
    =
    \mathcal F_{e\preceq z,\theta}
    \mathcal F_{x\preceq e,\theta}
    \qquad
    \text{for }x\preceq e\preceq z.
\]
Since each sensor-to-zone inclusion has a unique intermediate corridor, these maps, together with the identity maps, satisfy the sheaf composition law.

At a sensor $x$, use one carrier-neighborhood for other sensors $y$ in the same corridor $e$ and another for sensors $y$ in the same zone $z$.
Their transports are
\[
    \rho^e_{y\to x}
    =
    \mathcal F_{x\preceq e,\theta}^{\top}
    \mathcal F_{y\preceq e,\theta},
    \qquad
    \rho^z_{y\to x}
    =
    \mathcal F_{x\preceq z,\theta}^{\top}
    \mathcal F_{y\preceq z,\theta}.
\]
The corridor transport models interactions between sensors on the same corridor, whereas the zone transport can couple sensors on different corridors through their shared zone.

This construction has two complementary quiver descriptions.
The inclusion quiver $x\to e\to z$ encodes the hierarchy and carries the learned restriction maps.
The carrier interaction quiver represents the computation: it has a road arrow $(\mathrm{road},y,e,x)\colon y\to x$ carrying $\rho^e_{y\to x}$ and a zone arrow $(\mathrm{zone},y,z,x)\colon y\to x$ carrying $\rho^z_{y\to x}$.
Two sensors in the same corridor therefore have parallel road- and zone-mediated arrows, because they interact at two distinct spatial scales.
The sheaf structure turns the hierarchical representation on the inclusion quiver into a representation of this computational interaction quiver.

Let an encoder map the recent measurement history $u_x$ to an initial feature
$\mathbf{h}_x^{(0)}=E_\omega(u_x)\in\mathcal F(x)$.
A concrete sheaf-induced \ac{homp} layer is
\[
\begin{split}
    \mathbf{h}_x^{(\ell+1)}
    =
    \sigma\Bigg(
        W_{\mathrm{self}}^{(\ell)}\mathbf{h}_x^{(\ell)}
        &+
        W_{\mathrm{road}}^{(\ell)}
        \sum_{(y,e)\in\mathcal N_{\mathrm{road}}^{\mathrm{car}}(x)}
        \rho^e_{y\to x}(\mathbf{h}_y^{(\ell)})
        \\
        &+
        W_{\mathrm{zone}}^{(\ell)}
        \sum_{(y,z)\in\mathcal N_{\mathrm{zone}}^{\mathrm{car}}(x)}
        \rho^z_{y\to x}(\mathbf{h}_y^{(\ell)})
    \Bigg),
\end{split}
\]
where the three weight matrices lie in $\mathbb R^{d_0\times d_0}$ and are shared across sensors, and $\sigma$ acts entrywise.
After $T$ layers, a cell-wise readout predicts
$\widehat v_x(t+15)=R_\psi\bigl(\mathbf{h}_x^{(T)}\bigr)$,
where $t$ is the current time measured in minutes.
The encoder, restriction maps, \ac{homp} weights, and readout can be trained jointly using the squared prediction error.

If all stalk dimensions agree and all restriction maps are identities, this becomes ordinary \ac{homp} with separate corridor and zone neighborhood classes.
Learning the sheaf additionally lets the model determine how a sensor feature should be translated when it is compared at each level of the traffic hierarchy.
\end{example}

\section{Relation to generalized tensor diagrams}

The traffic example above has two message-passing branches.
One collects information through road corridors and the other through traffic zones.
Each branch translates the incoming sensor features, aggregates them, and passes its summary to the sensor update.
A generalized tensor diagram represents these branches as two interaction nodes feeding into the same update node.

With fixed stalk coordinates, these constructions give product cochain maps on the equipped complex.
To define an isomorphism-equivariant \ac{ccnn} family, the representation or sheaf must be supplied as auxiliary input that is relabeled with the complex, or selected by an isomorphism-equivariant rule.
Neighborhood classes and carrier choices must transform under the same relabeling, and corresponding transport matrices must agree in the chosen coordinates.
This relabeling condition does not by itself imply equivariance under arbitrary changes of stalk coordinates.

More generally, an ordinary neighborhood interaction node uses the source feature $\mathbf H_l(y)$ directly.
Transported message passing changes this one step:
\[
\mathbf H_l(y)
\quad\longmapsto\quad
\begin{cases}
\rho_{y\to x}(\mathbf H_l(y)),
& \text{for a quiver-representation interaction},\\[1mm]
\rho^z_{y\to x}(\mathbf H_l(y)),
& \text{for a sheaf interaction through a carrier }z.
\end{cases}
\]
The message function, aggregation, and update then proceed exactly as before.

In the generalized tensor diagram, each neighborhood class still gives a separate interaction node.
The node must now know the target $x$, because the target determines how the source feature is translated.
For a sheaf interaction, it must also retain the carrier $z$.
Dependence on the target index does not require a multi-input interaction node. With transports and messages independent of the target feature, each branch is a one-input cochain map.
If either the transports or the message functions also depend on an independently supplied target cochain, the interaction node takes both cochains as inputs. When source and target features are entries of the same cochain, however, the branch can still be represented as a one-input cochain map.

\section{Terminology: quiver representations and copresheaves}
\label{sec:quivers-copresheaves}

The term \emph{copresheaf message passing} also describes the directional-transport construction~\cite{hajij2025copresheaf}. We use \emph{quiver representation} to separate its category of interaction paths from the containment poset underlying a cellular sheaf.

In sheaf message passing, the sheaf is a cellular sheaf on the containment poset of the
complex. Its maps are attached to inclusions $x\preceq z$, and the functorial compatibility
along chains is part of the cellular sheaf structure.
Here, \enquote{cellular sheaf} means the functorial data on the containment poset.
On the upward Alexandrov topology of the cell poset, such a functor determines a sheaf; this differs from an arbitrary presheaf on its open sets~\cite{curry2014sheaves}.
The primitive maps are restrictions into comparison stalks,
\[
    \mathcal F_{x\preceq z}\colon \mathcal F(x)\to \mathcal F(z),
    \qquad
    \mathcal F_{y\preceq z}\colon \mathcal F(y)\to \mathcal F(z),
\]
attached to incidences with a carrier cell $z$. The message-passing transport from $y$ to
$x$ through $z$ is the induced composite
\[
    \rho^z_{y\to x}
    =
    \mathcal F_{x\preceq z}^{\top}\mathcal F_{y\preceq z}
    :
    \mathcal F(y)\to\mathcal F(x).
\]
Thus the message from $y$ to $x$ is not sent along one primitive arrow map. It is sent by
first mapping $y$ into the carrier stalk and then applying the adjoint of the map from $x$
to that carrier. This is fundamentally different from assigning a single transport map to a
neighborhood arrow. The sheaf also remembers the carrier stalk and the agreement equation
$\mathcal F_{x\preceq z}\mathbf{h}_x=\mathcal F_{y\preceq z}\mathbf{h}_y$.
In the graph setting discussed above, these data define global sections, sheaf energy, and the sheaf Laplacian.
A collection of direct transports generally omits this consistency structure.

By contrast, the copresheaves appearing in neighborhood-based message passing are naturally
placed on the category generated by the neighborhood-function graph. An actual copresheaf is
a covariant functor
$\mathcal G\colon\mathsf C\to\mathbf{Vect}$
from a category to vector spaces. Here the relevant generators are the chosen neighborhood
arrows
\[
    (i,y,x)\colon y\to x
    \qquad
    \text{for } y\in\mathcal N_{i,\CCX}(x).
\]
These arrows may come from adjacency, incidence, coadjacency, pooling, unpooling,
attention, or a task-specific relation. They are usually not inclusions in the containment
poset. One can make the term \emph{copresheaf} formally correct by passing to the free path
category of this interaction graph, where maps along paths are composites of arrow maps.
But this is a different category from the containment poset carrying the cellular sheaf.

For this reason, quivers represent the interaction data used by the architecture more directly.
For a tuple of neighborhood classes, the interaction quiver has
\[
    Q_{\mathfrak N,\CCX,0}=\CCX,
    \qquad
    Q_{\mathfrak N,\CCX,1}
    =
    \{(i,y,x)\mid y\in\mathcal N_{i,\CCX}(x)\}.
\]
Carrier-labeled sheaf interactions can be treated similarly, using arrows
$(i,y,z,x)\colon y\to x$. This keeps every source occurrence that contributes to a target
update, including parallel arrows from different neighborhood classes or carriers. A
representation then assigns exactly what transported message passing needs: a local feature
space at each cell and a transport map on each interaction arrow. This is why the
transported neighborhood matrix has blocks indexed by source-to-target interactions, why
quiver-representation \ac{homp} uses maps $\rho_{(i,y,x)}$, and why sheaf-induced \ac{homp} replaces
these arbitrary maps by the structured formula
$\rho^z_{y\to x}=\mathcal F_{x\preceq z}^{\top}\mathcal F_{y\preceq z}$.

Thus we use \emph{quiver representation} for arbitrary directional transport determined by
the message-passing architecture, and \emph{cellular sheaf} when those transports arise
from local comparison maps and their associated consistency structure.

\section{Perspective}

The main point of transport is simple: two cells do not need to describe their features in the same coordinates before they can communicate.
A transport map translates the source feature into a form that the target can use.
This is useful for local coordinate frames, heterogeneous sensors, directional relations, and other settings in which one shared feature space would hide meaningful differences.

\begin{center}
\begin{tabular}{>{\raggedright\arraybackslash}p{0.24\textwidth}>{\raggedright\arraybackslash}p{0.28\textwidth}>{\raggedright\arraybackslash}p{0.34\textwidth}}
\textbf{Viewpoint} & \textbf{Transport} & \textbf{What it means}\\
\hline
ordinary \acs*{homp} & no separate transport map & message functions process source and target features\\
quiver representation & \(\rho_a\) on each interaction arrow & translate the source feature for the target\\
cellular sheaf & \(\mathcal F_{x\preceq z}^{\top}\mathcal F_{y\preceq z}\) & compare features through a shared local space
\end{tabular}
\end{center}

A cellular sheaf produces directional transports from its restriction maps:
\[
    \rho^z_{y\to x}
    =
    \mathcal F_{x\preceq z}^{\top}
    \mathcal F_{y\preceq z}.
\]
Thus every sheaf-induced message-passing layer can be read as quiver-representation message
passing on the corresponding interaction quiver.
Conversely, a quiver representation has this sheaf interpretation when its transports arise from restriction maps of a cellular sheaf with chosen inner products.
Separate factorizations of individual arrow maps are not sufficient: the restriction maps must be used consistently and satisfy the sheaf composition law.

What is learned depends on the model.
Ordinary \ac{homp} has no separate transport maps to learn.
A quiver-representation layer may learn the maps $\rho_a$ directly, possibly sharing them by rank, neighborhood type, or cell descriptor.
A sheaf layer may instead learn the restriction maps
$\mathcal F_{x\preceq z}\colon\mathcal F(x)\to\mathcal F(z)$,
from which the transports are constructed.
In \cref{ex:hierarchical-sheaf-traffic}, the sensor--corridor and corridor--zone restriction maps are learned, while the sensor-to-zone maps follow by composition.
A diffusion layer uses the resulting sheaf Laplacian for smoothing, filtering, or residual updates.
Thus, \enquote{sheaf learning} may mean learning the message functions, the restriction maps, the transport maps subject to the sheaf constraints, or a combination of them.

These choices can also be mixed within one network.
For example, one neighborhood class may use sheaf-induced transport while another uses directly learned quiver maps.
Transport maps may depend on ranks, cell attributes, attention scores, or pooling relations.
Making them explicit also lets us ask whether the learned translations respect relabelings or geometric symmetries.

\section{Further reading}

Cellular sheaves and cosheaves provide a computable sheaf-theoretic language for data over
cell complexes; see Curry~\cite{curry2014sheaves} for a broad treatment, and Hansen and
Ghrist~\cite{hansen2019toward} for the spectral theory of cellular sheaf Laplacians.
Sheaf neural networks were introduced by Hansen and Gebhart~\cite{hansen2020sheaf} as
Laplacian-based graph neural architectures for non-constant, asymmetric, and
varying-dimensional relations. Neural sheaf diffusion, developed by Bodnar et
al.~\cite{bodnar2022neural}, connects learned cellular sheaves to heterophily and
oversmoothing, and explains how ordinary graph diffusion corresponds
to a trivial sheaf. Connection-Laplacian sheaf neural networks constrain transport maps
using geometric or orthogonal structure~\cite{barbero2022sheaf}. For higher-order domains,
sheaf hypergraph networks extend this line to hypergraphs~\cite{duta2023sheaf}.

For the quiver-representation viewpoint in learning, Armenta and Jodoin
~\cite{armenta2020representation} describe neural networks through quiver representations,
while Seigal, Harrington, and Nanda~\cite{seigal2021principal} study sections and principal
components of quiver representations. From the directional-transport side, copresheaf
topological neural networks~\cite{hajij2025copresheaf} develop a broader copresheaf
framework for neural architectures on structured data. Recent variants study heterogeneous graphs
~\cite{braithwaite2024heterogeneous}, joint diffusion processes
~\cite{hernandez2024joint}, polynomial sheaf filters~\cite{borgi2025polynomial}, and
directed or cooperative sheaf diffusion~\cite{ribeiro2025cooperative}.

\providecommand{\Pset}{\mathcal{P}}
\providecommand{\rk}{\mathrm{rk}}
\providecommand{\Zgeq}{\mathbb{Z}_{\ge 0}}
\providecommand{\Reals}{\mathbb{R}}
\providecommand{\Nbhd}{\mathcal{N}}
\providecommand{\car}{\operatorname{car}}
\providecommand{\Cl}{\operatorname{Cl}}
\providecommand{\VR}{\operatorname{VR}}
\providecommand{\dist}{\operatorname{dist}}
\providecommand{\psiX}{\psi_{\mathcal{X}}}
\providecommand{\psiF}{\psi_{F}}
\parttitleart{part molecule}
\part{Practice and Applications}
\label{part:practice-and-applications}
\chapter{Lifting maps}
\label{ch:lifting}

Relational data is commonly represented in a few familiar forms: as a point
cloud, as a graph, or, less frequently, as a simplicial complex, a cell complex,
or a combinatorial complex whose higher-order structure is too sparse for the
task at hand.
The architectures of the previous chapters, however, are defined on \acfp{cc}.
Before a \acf{ccnn} can be applied, one must decide how to construct the domain on which it will operate.
We call this construction a \emph{lifting}.

Lifting was introduced informally in Section~\ref{sec:cc_homomorphisms} as a motivation for \acs*{cc}-homomorphisms: an augmenting lifting can convert a graph into a higher-order \ac{cc} by adjoining cells and transferring the input data.
The construction has two uses.
First, it lets us reuse the models of Chapters~\ref{CCNNs} and~\ref{homp-merge} on common domains: a graph is lifted to a \ac{cc}, a \ac{ccnn} is applied, and predictions are read from the cells of interest.
Second, the adjoined cells encode an \emph{inductive bias}.
Augmenting a graph with the cells bounded by its cycles, or with cells
representing the neighborhoods of its vertices, introduces multi-vertex relations
beyond the graph's individual edges and may shorten communication paths between distant vertices when the added cells are used by the model.
Whether such a bias helps is an empirical question that depends on the task and
the dataset; we make no claim that lifting improves performance in general.

A lifting has two coupled components, and keeping them apart avoids a recurring
ambiguity. The \emph{structural lifting} decides which cells the lifted domain
contains. The \emph{feature lifting} decides which data those cells carry.
Adjoining a cell is not the same as deciding what feature vector lives on it. In
the pipeline of this book,
\[
  \text{data}
  \xrightarrow{\;\text{lifting}\;}
  \text{featured \acs*{cc}}
  \xrightarrow{\;\text{neighborhoods}\;}
  \text{\acs*{ccnn} layers}
  \xrightarrow{\;\text{training}\;}
  \text{output},
\]
the lifting specifies which higher-order relations are available, and the neighborhood functions of Section~\ref{sec:neighborhood_structure} determine how information flows over them.
Fixed liftings can be computed before training; learnable liftings may be updated jointly with the model.

This chapter develops liftings in the notation of the book. Section~\ref{sec:lift-def}
gives the definition and separates structure from features.
Section~\ref{sec:lift-struct} treats structural liftings, including augmenting
and coarsening liftings and the distinction between fixed and learnable
constructions. Section~\ref{sec:lift-features} treats the transport of data,
introducing the carrier map that selects the source cells used to construct features on newly created cells.
Section~\ref{sec:lift-graph} gives a catalog of liftings from graphs,
Section~\ref{sec:lift-pc} of liftings from point clouds, and
Section~\ref{sec:lift-complex} of liftings that start from a complex.
Section~\ref{sec:lift-equiv} treats equivariance, and
Section~\ref{sec:lift-pool} relates liftings to neighborhood choice and to
pooling.
The treatment builds on the accounts of structural and feature liftings in~\cite{telyatnikov2024topobench,bernardez2024challenge}.

\section{Featured complexes and the two components of a lifting}
\label{sec:lift-def}

Recall from Section~\ref{sec:data} that data on a \ac{cc} $\mathcal{X}=(S,\mathcal{X},\rk)$ of
dimension $d$ is organized into cochain spaces $\mathcal{C}^k(\mathcal{X},\Reals^{d_k})$,
whose elements $\mathbf{H}_k:\mathcal{X}^k\to\Reals^{d_k}$ assign a feature vector
to each $k$-cell.

\begin{definition}[Featured \acs*{cc}]
\label{def:featured}
A \emph{featured combinatorial complex} is a pair $(\mathcal{X},F)$, where
$\mathcal{X}=(S,\mathcal{X},\rk)$ is a \ac{cc} of dimension $d$ and
$F=(\mathbf{H}_0,\dots,\mathbf{H}_d)$ is a tuple of cochains $\mathbf{H}_k\in \mathcal{C}^k(\mathcal{X},\Reals^{d_k})$, with $d_k\in\Zgeq$ for each $k=0,\ldots,d$.
\end{definition}

Here we extend the positive-dimension convention of Section~\ref{sec:data} by allowing $d_k=0$, with $\Reals^0=\{0\}$, to represent ranks with no input features.
In many datasets, only the vertex cochain $\mathbf{H}_0$ is given. In a molecular
graph, for instance, atoms carry feature vectors and bonds may carry edge
attributes, while ring- or functional-group-level features are not given
explicitly. A lifting must then both construct the missing higher-rank cells and
supply their features, if needed by the \ac{ccnn}.

\begin{definition}[Lifting of featured \acsp*{cc}]
\label{def:lifting}
Let $\mathfrak{D}_{\mathrm{in}}$ and $\mathfrak{D}_{\mathrm{out}}$ be classes of
featured \acp{cc}. A \emph{lifting}
$\Lambda:\mathfrak{D}_{\mathrm{in}}\to\mathfrak{D}_{\mathrm{out}}$ assigns to a
featured \ac{cc} $(\mathcal{X},F)$ a featured \ac{cc}
$\Lambda(\mathcal{X},F)=(\widetilde{\mathcal{X}},\widetilde{F})$. It decomposes
into a \emph{structural lifting} $\Lambda_{\mathcal{X}}$ and a \emph{feature
lifting} $\Lambda_F$,
\[
  \Lambda_{\mathcal{X}}:(\mathcal{X},F)\longmapsto\widetilde{\mathcal{X}},
  \qquad
  \Lambda_F:(\mathcal{X},F,\widetilde{\mathcal{X}})\longmapsto\widetilde{F},
\]
producing, respectively, the cells of the lifted domain and the cochains on them.
\end{definition}

We express liftings in \ac{cc} notation, using the representations of graphs, hypergraphs, and simplicial complexes discussed in Chapter~\ref{sec:CC}.
For cell complexes, a vertex-set encoding may require separate boundary data and cannot distinguish cells with the same vertex support.
When useful, we identify a finite simple graph $\mathcal{G}=(S,E)$ on a nonempty vertex set with the
graph-based \ac{cc} whose $0$-cells are the singletons $\{s\}$ and whose $1$-cells are
the edges.

\begin{remark}[A lifting is not a layer]
\label{rem:not-layer}
A lifting constructs the featured domain $(\widetilde{\mathcal{X}},\widetilde{F})$, whereas a \ac{ccnn} layer processes cochains on a chosen domain.
One must still select neighborhood functions on $\widetilde{\mathcal{X}}$ (Section~\ref{sec:neighborhood_structure}) before assembling the push-forwards, message-passing layers, and tensor diagrams of Chapters~\ref{CCNNs} and~\ref{homp-merge}.
This distinction also applies when lifting parameters are learned jointly with the network. We return to this point in
Section~\ref{sec:lift-pool}.
\end{remark}

\section{Structural liftings}
\label{sec:lift-struct}

Let $\mathcal{X}=(S,\mathcal{X},\rk)$ be the source. A structural lifting builds a
target \ac{cc} $\widetilde{\mathcal{X}}=(\widetilde S,\widetilde{\mathcal{X}},\widetilde{\rk})$.
When a correspondence between source and target cells is needed, the construction may also specify a \acs*{cc}-homomorphism $f:\mathcal{X}\to\widetilde{\mathcal{X}}$ in the sense of Section~\ref{sec:cc_homomorphisms}.
Such a map preserves containment and does not increase rank, but it is additional data rather than part of Definition~\ref{def:lifting}. Often
$\widetilde S=S$, so the lifting keeps the entities and changes only the
higher-order relations; some liftings instead enlarge the entity set, for example
by introducing cluster or patch entities (Section~\ref{sec:lift-pool}).

\subsection{Augmenting liftings}

The most common case retains the source intact and adjoins new cells.

\begin{definition}[Augmenting lifting]
\label{def:augmenting}
A structural lifting is \emph{augmenting} if $S\subseteq\widetilde S$,
$\mathcal{X}\subseteq\widetilde{\mathcal{X}}$, and $\widetilde{\rk}(x)=\rk(x)$ for
every $x\in\mathcal{X}$; equivalently, the inclusion
$\mathcal{X}\hookrightarrow\widetilde{\mathcal{X}}$ is a \acs*{cc}-embedding
(Section~\ref{sec:cc_homomorphisms}), so the source is a sub-\acs*{cc} of the target.
\end{definition}

A simple and frequently used augmenting lifting adjoins cells all of one new,
maximal rank. The following statement makes precise when this yields a valid \ac{cc};
the hypothesis on proper containments cannot be omitted.

\begin{proposition}[Highest-rank augmentation]
\label{prop:hra}
Let $\mathcal{X}=(S,\mathcal{X},\rk)$ be a \ac{cc} of dimension $d$ in which every
singleton $\{s\}$ is a cell. Let $\mathcal{A}\subseteq\Pset(S)\setminus\{\emptyset\}$
satisfy
\[
  \mathcal{A}\cap\mathcal{X}=\emptyset
  \qquad\text{and}\qquad
  a\not\subsetneq x \;\;\text{for all } a\in\mathcal{A},\, x\in\mathcal{X};
\]
that is, the new cells are not already present and none is a proper subset of an
existing cell. Define
$\widetilde{\mathcal{X}}=\mathcal{X}\cup\mathcal{A}$ and
\[
  \widetilde{\rk}(x)=
  \begin{cases}
    \rk(x), & x\in\mathcal{X},\\
    d+1,    & x\in\mathcal{A}.
  \end{cases}
\]
Then $\widetilde{\mathcal{X}}=(S,\widetilde{\mathcal{X}},\widetilde{\rk})$ is a \ac{cc}.
\end{proposition}

\begin{proof}
The singleton cells retain rank $0$, and every new cell is a nonsingleton of positive rank because $\mathcal A\cap\mathcal X=\emptyset$.
Thus the rank-zero cells are exactly the singletons, and it remains to verify that $\widetilde{\rk}$ is order-preserving.
Let $x\subseteq y$ with $x,y\in\widetilde{\mathcal{X}}$. If $x,y\in\mathcal{X}$,
then $\widetilde{\rk}(x)=\rk(x)\le\rk(y)=\widetilde{\rk}(y)$ because $\mathcal{X}$
is a \ac{cc}. If $y\in\mathcal{A}$, then $\widetilde{\rk}(y)=d+1$ is the maximal value
of $\widetilde{\rk}$, so $\widetilde{\rk}(x)\le\widetilde{\rk}(y)$. The only
remaining case is $x\in\mathcal{A}$ and $y\in\mathcal{X}$. Then $x\subseteq y$
with $x\notin\mathcal{X}$ and $y\in\mathcal{X}$, hence $x\ne y$ and $x\subsetneq
y$, so $x$ is a proper subset of an element of $\mathcal{X}$, contradicting the
hypothesis. This case is therefore vacuous, and $\widetilde{\rk}$ is
order-preserving.
\end{proof}

\begin{remark}[The hypothesis is necessary]
\label{rem:hra-necessary}
The condition $a\not\subsetneq x$ does more than exclude repeated cells, and
``the new cells are genuinely new'' (i.e.\ $\mathcal{A}\cap\mathcal{X}=\emptyset$)
does not imply it. Take $S=\{s_1,s_2,s_3\}$ with cells
$\{s_1\},\{s_2\},\{s_3\}$ of rank $0$ and $\{s_1,s_2,s_3\}$ of rank $2$, so
$d=2$. The set $\mathcal{A}=\{\{s_1,s_2\}\}$ is disjoint from $\mathcal{X}$, yet
$\{s_1,s_2\}\subsetneq\{s_1,s_2,s_3\}$ while $\widetilde{\rk}(\{s_1,s_2\})=3>2=
\widetilde{\rk}(\{s_1,s_2,s_3\})$, so order-preservation fails. For a graph augmented by cells with at least three vertices, the hypothesis holds automatically because source cells have at most two vertices.
It can fail for general rank-one \acp{cc}, whose rank-one cells may contain more than two vertices.
\end{remark}

\subsection{Coarsening liftings}

Not every structural lifting is augmenting. A lifting may instead identify or
collapse cells, mapping several source cells to a single coarser cell. Such a
lifting is described by a \acs*{cc}-homomorphism $f:\mathcal{X}\to\widetilde{\mathcal{X}}$
that is not injective: by Section~\ref{sec:cc_homomorphisms}, it satisfies $x\subseteq y\Rightarrow
f(x)\subseteq f(y)$ and $\rk(x)\ge\widetilde{\rk}(f(x))$. Augmenting liftings
enrich the domain by adjoining cells; coarsening liftings simplify it by
identifying cells, and they are closely related to the pooling operations of
Chapter~\ref{pooling-hoans}, as discussed in Section~\ref{sec:lift-pool}.

\subsection{What the lifting uses}

It is useful to classify structural liftings by the information they use and by
whether they carry parameters, following~\cite{telyatnikov2024topobench}.

\begin{definition}[Connectivity- and feature-based liftings]
\label{def:lift-kind}
A structural lifting is \emph{connectivity-based} if $\widetilde{\mathcal{X}}$
depends only on the source \ac{cc} $\mathcal{X}$, not on the cochains $F$, in which case we write
$\Lambda_{\mathcal{X}}(\mathcal{X})$, and \emph{feature-based} if it also depends
on the cochains $F$, either to guide or to determine the cells it creates.
\end{definition}

\begin{definition}[Fixed and learnable liftings]
\label{def:lift-learnable}
A lifting is \emph{fixed} if the rule producing
$(\widetilde{\mathcal{X}},\widetilde{F})$ carries no trainable parameters, and
\emph{learnable} if it depends on parameters~$\theta$, written
$\Lambda_\theta(\mathcal{X},F)=(\widetilde{\mathcal{X}}_\theta,\widetilde{F}_\theta)$.
\end{definition}

A learnable structural lifting typically begins with a candidate set
$\mathcal{A}(\mathcal{X})$ of admissible higher-order cells, scores each candidate
$a$ by a network $s_\theta(a;\mathcal{X},F)\in\Reals$, and retains those above a
threshold,
\[
  \widetilde{\mathcal{X}}_\theta
  = \mathcal{X}\cup\{\,a\in\mathcal{A}(\mathcal{X}) : s_\theta(a;\mathcal{X},F)>\tau\,\},
\]
or uses soft weights $\pi_\theta(a)\in[0,1]$ on a fixed candidate domain as a differentiable relaxation during training.
Training through discrete threshold selection requires a relaxation or another suitable estimator. Learnable liftings let the model discover task-relevant
relations~\cite{battiloro2024dcm,telyatnikov2023egg,kazi2022dgm};
they add parameters and raise the questions of which candidates are admissible,
whether selection is hard or soft, and whether the output still satisfies the
axioms of the target domain. Most liftings in the catalog below are fixed and
connectivity-based; feature-based and learnable examples are collected in
Section~\ref{sec:lift-complex}.

\section{Transporting data: carriers and feature liftings}
\label{sec:lift-features}

A structural lifting may create cells that have no counterpart in the source: a
triangle adjoined by a clique lifting, a $2$-cell filling a cycle, a hyperedge
formed from a neighborhood. The features of such cells cannot be obtained by
a feature-consistency rule along a source-to-target cell map alone, since such a rule constrains only cells in the map's image.
We therefore specify, for every target cell, which source cells contribute to its data.

\begin{definition}[Carrier map]
\label{def:carrier}
Let $\Lambda_{\mathcal{X}}(\mathcal{X},F)=\widetilde{\mathcal{X}}$. A \emph{carrier
map} for the lifting is a map
$\car_\Lambda:\widetilde{\mathcal{X}}\to\Pset(\mathcal{X})$ assigning to each
target cell $\widetilde x$ a set $\car_\Lambda(\widetilde x)\subseteq\mathcal{X}$
of source cells used to construct its features. We write
$\car_\Lambda^{k}(\widetilde x)=\car_\Lambda(\widetilde x)\cap\mathcal{X}^k$ for
the rank-$k$ part.
\end{definition}

The carrier of a clique simplex $\{u,v,w\}$ may be its three vertices, its three
edges, or both; the carrier of a cycle cell may be the vertices and edges along
the cycle; the carrier in a coface lifting may be the original cell together with its containing cells. Once carriers are fixed, the feature lifting is an aggregation over
them.

\begin{definition}[Carrier-based feature lifting]
\label{def:carrier-feature}
For a target cell $\widetilde x\in\widetilde{\mathcal{X}}^r$,
\[
  \widetilde{\mathbf{H}}_r(\widetilde x)
  = \Gamma_r\!\Bigl(\,\{\!\{\,\alpha_{r,k}\bigl(\mathbf{H}_k(x)\bigr)
      : x\in\car_\Lambda^{k}(\widetilde x),\; k\in I_r \,\}\!\}\,\Bigr),
\]
where $I_r\subseteq\{0,\ldots,d\}$ is the set of contributing source ranks and $\{\!\{\cdot\}\!\}$ denotes a multiset, with one entry for each contributing source cell.
Each $\alpha_{r,k}:\Reals^{d_k}\to\Reals^{\widetilde d_r}$ maps to the target feature dimension, and $\Gamma_r$ maps finite multisets in $\Reals^{\widetilde d_r}$ to $\Reals^{\widetilde d_r}$ in a permutation-invariant way.
Examples include sum, mean, max, and attention-weighted aggregation.
The value on an empty multiset must be specified: an empty sum is zero, while mean, max, and normalized attention require a separate convention.
\end{definition}

A common instance is a projected sum. Represent $\mathbf{H}_k$ as a matrix
with one row per source $k$-cell, and define the carrier matrix
$P_\Lambda^{r,k}\in\{0,1\}^{|\widetilde{\mathcal{X}}^r|\times|\mathcal{X}^k|}$ by
$(P_\Lambda^{r,k})_{\widetilde x,x}=1$ if and only if $x\in\car_\Lambda^{k}(\widetilde x)$,
with target cells indexing rows and source cells indexing columns, matching the
target-row/source-column convention used for neighborhood matrices and
push-forwards in Sections~\ref{sec:neighborhood_structure} and~\ref{sec:push_forward}.
With fixed or learnable projections
$W_{r,k}\in\Reals^{d_k\times\widetilde d_r}$,
$\widetilde{\mathbf H}_r=\sum_{k\in I_r}P_\Lambda^{r,k}\mathbf H_kW_{r,k}$,
which generalizes the projected-sum feature lifting used in~\cite{telyatnikov2024topobench}.
Normalizing each nonzero row of $P_\Lambda^{r,k}$ gives a sum of rank-wise projected means; zero rows remain zero.
A mean over all contributing source ranks instead divides the projected sum by the total number of contributing cells, with an explicit convention for an empty carrier.
An attention variant replaces the uniform weights inside a fixed carrier by
normalized scores $\alpha_\theta(\widetilde x,x)$ computed from a description of
$\widetilde x$ and the source feature $\mathbf{H}_{\rk(x)}(x)$.

\begin{remark}[Feature lifting as a push-forward]
\label{rem:lift-pushforward}
The carrier matrix $P_\Lambda^{r,k}$ defines a linear map from source $k$-cochains to target $r$-cochains with the same feature dimension, supported on $x\in\car_\Lambda^{k}(\widetilde x)$.
This extends the aggregation mechanism of the cochain push-forward in Section~\ref{sec:push_forward} to two possibly different domains; it is not directly a single-\acs*{cc} cochain operator as defined in Chapter~\ref{sec:CC}.
The carrier relation here should also be distinguished from the carrier-neighborhoods of Definition~\ref{def:carrier-neighborhood}, which act within one domain.
\end{remark}

\begin{remark}[Relation to the consistency condition]
\label{rem:consistency}
A consistency condition along a specified cell map $f$ takes the form $\widetilde{\mathbf H}_r(f(x))=\psi_{r,k}(\mathbf H_k(x))$, where $k=\rk(x)$, $r=\widetilde{\rk}(f(x))$, and $\psi_{r,k}:\Reals^{d_k}\to\Reals^{\widetilde d_r}$ is a prescribed feature transformation; compare~\cite{telyatnikov2024topobench}.
If several source cells have the same image, their prescribed target features must agree.
This condition constrains features on image cells but does not determine features on the remaining cells.
Definition~\ref{def:carrier-feature} supplies an aggregation rule, although compatibility with a prescribed consistency condition must still be checked.
For an inherited cell $x$ of rank $r$, taking $\car_\Lambda(x)=\{x\}$, $\alpha_{r,r}$ to be the identity, and $\Gamma_r$ to return its sole input preserves its data, provided $r\in I_r$ and $\widetilde d_r=d_r$.
\end{remark}

\section{A catalog of graph liftings}
\label{sec:lift-graph}

Let $\mathcal{G}=(S,E)$ be a finite simple graph on a nonempty vertex set, identified with the graph-based \ac{cc} whose $0$-cells are the singletons and whose $1$-cells are the edges.
Unless stated otherwise, the liftings below are augmenting and connectivity-based.
Throughout the catalog, only nonempty vertex sets are admitted as cells, existing cells retain their ranks, and repeated vertex sets define one \ac{cc} cell.
When different generating objects give the same cell, a single carrier must be specified, for example by taking the union of their proposed carriers.
All new ranks must be compatible with containment and the requirement that only singleton cells have rank zero.

\begin{example}[$k$-hop lifting; to a hypergraph or \acs*{cc}]
\label{ex:khop}
Fix an integer $k\ge 1$. For $s\in S$, let $N_k(s)$ be the set of vertices within $k$ edges of
$s$. Adjoin, for each $s$, the cell $N_k(s)$ collecting $s$ and its $k$-hop
neighborhood. With every new cell taken as a hyperedge this produces a hypergraph;
with the new cells assigned a common positive rank $r$ (commonly $r=2$), it produces a \ac{cc},
\[
  \widetilde{\mathcal{X}} = \mathcal{G}\cup\{\,N_k(s):s\in S\,\}.
\]
The natural carrier is $\car_\Lambda(N_k(s))=\{\{u\}:u\in N_k(s)\}$. The case
$k=1$ is the closed-neighborhood lifting~\cite{feng2019hgnn,telyatnikov2024topobench}.
When several neighborhood cells nest, the chosen ranks must remain
order-preserving (Proposition~\ref{prop:hra}).
\end{example}

\begin{example}[Clique-complex lifting; to a simplicial complex]
\label{ex:clique}
The clique complex $\Cl(\mathcal{G})$ is the simplicial complex whose $k$-cells
are the cliques of $\mathcal{G}$ on $k+1$ vertices: vertices remain $0$-cells,
edges remain $1$-cells, triangles become $2$-cells, and so on. The lifting is
augmenting~\cite{bodnar2021mpsn}. A typical carrier for a simplex
$\sigma$ is its vertices, or its vertices together with its edges, giving the
feature liftings
\[
\begin{aligned}
  \widetilde{\mathbf{H}}_k(\sigma)
  &= \rho_k\!\Bigl(\sum_{\{v\}\subseteq\sigma}\alpha_{k,0}(\mathbf{H}_0(\{v\}))\Bigr)\\
  &\quad\text{or}\\
  &= \rho_k\!\Bigl(\sum_{\{v\}\subseteq\sigma}\alpha_{k,0}(\mathbf{H}_0(\{v\}))
      + \sum_{e\in E,\,e\subseteq\sigma}\alpha_{k,1}(\mathbf{H}_1(e))\Bigr).
\end{aligned}
\]
The transformations $\alpha_{k,0}$ and $\alpha_{k,1}$ map into $\Reals^{\widetilde d_k}$, and $\rho_k$ is a map on that common feature space.
Because it closes every clique, this lifting can adjoin many cells on dense graphs; this is the memory cost of the closure constraint discussed in Chapter~\ref{prelim}.
\end{example}

\begin{example}[Neighbor-complex lifting; to a simplicial complex]
\label{ex:neighbor}
For each vertex $s$, adjoin the set consisting of $s$ and all its neighbors as a
simplex together with its faces, so a vertex of degree $d$ generates a
$d$-simplex~\cite{telyatnikov2024topobench}. The construction differs from the
clique complex whenever a neighborhood fails to be a clique.
\end{example}

\begin{example}[Cycle- and loop-based lifting; to a cell complex or \acs*{cc}]
\label{ex:cycle}
Select a finite collection of simple cycles of $\mathcal{G}$, for instance a cycle basis consisting of simple cycles or all induced chordless cycles up to a fixed length.
Attaching a disk along each selected cycle gives a regular cell complex while retaining the original graph~\cite{bodnar2021cwn}.
For a \ac{cc} encoding, adjoin a $2$-cell $c_C$ on the vertex set of each selected cycle $C$, subject to the catalog convention above.
Boundary data must be kept separately: a chord has both endpoints in $c_C$ but is not a boundary edge of the attached disk.
Unlike the clique-complex lifting of Example~\ref{ex:clique}, this construction permits $2$-cells bounded by more than three edges.
A natural carrier consists of the vertices and boundary edges of the cycle,
\[
  \widetilde{\mathbf{H}}_2(c_C)
  = \rho_2\!\Bigl(\sum_{\{v\}\subseteq c_C}\alpha_{2,0}(\mathbf{H}_0(\{v\}))
      + \sum_{e\in C}\alpha_{2,1}(\mathbf{H}_1(e))\Bigr).
\]
As in Example~\ref{ex:clique}, the transformations map to a common feature space before addition.
\end{example}

\begin{example}[Path- and subgraph-based lifting; to a \acs*{cc}]
\label{ex:subgraph}
More generally, any chosen family $\mathcal{S}$ of subgraphs of $\mathcal{G}$ may
generate cells: paths of bounded length, trees, motifs, ego-networks, or
domain-specific substructures. Each $S'\in\mathcal{S}$ is adjoined as a cell on
$V(S')$ of a rank chosen by the modeler, with a carrier consisting of its vertices and edges. This is a flexible route for injecting domain knowledge, such as meaningful routes in a transportation network or substructures in a molecule.
\end{example}

\begin{remark}[Order is lost in a \acs*{cc} cell]
\label{rem:order}
A \ac{cc} cell is a subset of $S$, so the paths $(v_0,v_1,v_2)$ and $(v_2,v_1,v_0)$
yield the same cell $\{v_0,v_1,v_2\}$. If order or multiplicity matters, it must be retained as additional data; an ordinary set-based \ac{cc} cell alone cannot distinguish them.
\end{remark}

\begin{figure}
\centering
\begin{adjustbox}{max width=\maxfigurewidth}
\begin{tikzpicture}[
    vertex/.style={circle,draw,fill=orange!70,inner sep=1.6pt,minimum size=5pt},
    panel label/.style={anchor=north,inner sep=0pt},
    scale=1.25]
  \begin{scope}[xshift=0cm]
    \node[vertex] (a1) at (0,1) {}; \node[vertex] (a2) at (1,1) {};
    \node[vertex] (a3) at (1,0) {}; \node[vertex] (a4) at (0,0) {};
    \draw (a1)--(a2)--(a3)--(a4)--(a1); \draw (a1)--(a3);
    \node[panel label] at (0.5,-0.22) {(a) source graph $\mathcal{G}$};
  \end{scope}
  \begin{scope}[xshift=3.5cm]
    \node[vertex] (b1) at (0,1) {}; \node[vertex] (b2) at (1,1) {};
    \node[vertex] (b3) at (1,0) {}; \node[vertex] (b4) at (0,0) {};
    \fill[blue!30,opacity=0.7] (b1.center)--(b2.center)--(b3.center)--cycle;
    \fill[blue!30,opacity=0.7] (b1.center)--(b3.center)--(b4.center)--cycle;
    \draw (b1)--(b2)--(b3)--(b4)--(b1); \draw (b1)--(b3);
    \node[panel label] at (0.5,-0.22) {(b) clique-complex lift};
  \end{scope}
  \begin{scope}[xshift=7cm]
    \node[vertex] (c1) at (0,1) {}; \node[vertex] (c2) at (1,1) {};
    \node[vertex] (c3) at (1,0) {}; \node[vertex] (c4) at (0,0) {};
    \fill[blue!30,opacity=0.7] (c1.center)--(c2.center)--(c3.center)--(c4.center)--cycle;
    \draw (c1)--(c2)--(c3)--(c4)--(c1); \draw[dashed] (c1)--(c3);
    \node[panel label] at (0.5,-0.22) {(c) cycle-based lift};
  \end{scope}
\end{tikzpicture}
\end{adjustbox}
\caption{\emph{Two liftings of the same source graph (a), a $4$-cycle with the chord
$\{s_1,s_3\}$.} The clique-complex lifting (b) closes the two triangles
$\{s_1,s_2,s_3\}$ and $\{s_1,s_3,s_4\}$ as $2$-cells. The cycle-based lifting (c),
applied to the outer $4$-cycle, adjoins a single quadrilateral $2$-cell whose
boundary has four edges; such a cell is admissible in a cell complex but not in a
simplicial complex. The original chord is retained and shown dashed in (c); it is not part of the new cell's boundary.}
\label{fig:lift-compare}
\end{figure}

\begin{example}[A worked lifting]
\label{ex:worked}
Let $\mathcal{G}$ have $S=\{s_1,s_2,s_3,s_4\}$ and edge set
\[
  E=\bigl\{\{s_1,s_2\},\{s_2,s_3\},\{s_3,s_4\},\{s_1,s_4\},\{s_1,s_3\}\bigr\},
\]
the $4$-cycle
$s_1s_2s_3s_4$ with the chord $\{s_1,s_3\}$ (Figure~\ref{fig:lift-compare}(a)). The
clique-complex lifting (Example~\ref{ex:clique}) finds the two $3$-cliques
$\{s_1,s_2,s_3\}$ and $\{s_1,s_3,s_4\}$ and adjoins them as $2$-cells,
\[
  \widetilde{\mathcal{X}}
  = \mathcal{G}\cup\bigl\{\{s_1,s_2,s_3\},\{s_1,s_3,s_4\}\bigr\}
  \;\;(\text{Figure~\ref{fig:lift-compare}(b)}).
\]
The cycle-based lifting (Example~\ref{ex:cycle}) applied to the outer cycle
adjoins the single $2$-cell $\{s_1,s_2,s_3,s_4\}$
(Figure~\ref{fig:lift-compare}(c)). Both inclusions are \acs*{cc}-embeddings; the two
liftings produce different domains from the same graph, and the choice between
them is a modeling decision, not a property of the data.
\end{example}

\section{Liftings from point clouds}
\label{sec:lift-pc}

Many datasets begin as a point cloud $P=\{p_1,\dots,p_n\}\subseteq\Reals^m$, which
has geometry but no combinatorial relations. A lifting turns it into a complex,
typically by choosing a scale or a neighborhood rule. In each case below, point
features $\mathbf{H}_0(\{p_i\})$, when available, are transported by aggregation over
the points of each new cell, exactly as in Definition~\ref{def:carrier-feature}.

\begin{example}[Vietoris--Rips lifting]
\label{ex:vr}
Fix $\epsilon>0$. The Vietoris--Rips complex $\VR_\epsilon(P)$ has as $k$-cells the
subsets $\sigma=\{p_{i_0},\dots,p_{i_k}\}$ with $\|p_{i_a}-p_{i_b}\|\le\epsilon$
for all $a,b$~\cite{edelsbrunner2010computational}.
This is a metric-based construction; after forming the graph of pairs at distance at most $\epsilon$, the remaining step is its clique-complex lifting.
The scale controls density: small $\epsilon$ gives a sparse complex, while large $\epsilon$ may produce many high-dimensional simplices.
\end{example}

\begin{example}[Alpha-complex lifting]
\label{ex:alpha}
For a Euclidean point cloud in general position, the alpha complex is a scale-dependent subcomplex of the Delaunay triangulation.
It has the homotopy type of the union of balls at the corresponding scale and can be much smaller than a Vietoris--Rips complex in low ambient dimension~\cite{edelsbrunner2010computational}.
This does not imply that the two complexes have the same topology at a given scale.
\end{example}

\begin{example}[$k$-nearest-neighbor and Voronoi liftings]
\label{ex:knn}
Fix an integer $1\leq k<n$ and a rule for resolving distance ties.
For each point $p_i$, let $N_k[p_i]$ contain $p_i$ and its $k$ nearest neighbors, and adjoin $c_i=N_k[p_i]$ as a hyperedge or a \ac{cc} cell with an admissible rank;
Voronoi adjacency gives an analogous rule. Such liftings are appropriate when the
points are samples from an underlying space and local patches should be treated as
higher-order relations.
\end{example}

\section{Liftings from complexes}
\label{sec:lift-complex}

A lifting may start from a domain that is already higher-order.

\begin{example}[Coface lifting]
\label{ex:coface}
Let $\mathcal{X}$ be a \ac{cc} of dimension $d$. For a cell $x\in\mathcal{X}^k$, write
$N_{\uparrow}(x)=\{y\in\mathcal{X}:x\subsetneq y\}$ for the set of all its strict supercells, not only its immediate cofaces.
Form the candidate cell
$c_x=\bigcup_{y\in N_{\uparrow}(x)\cup\{x\}}y$
and adjoin it at rank $d+1$ only if it is not already present and satisfies Proposition~\ref{prop:hra}.
For a new cell generated by a single $x$, use the carrier $\{x\}\cup N_{\uparrow}(x)$ and the feature lifting
\[
  \widetilde{\mathbf{H}}_{d+1}(c_x)
  = \rho_{d+1}\!\Bigl(\mathbf{H}_k(x)\,W_{k,d+1}
      + \sum_{y\in N_{\uparrow}(x)}\mathbf{H}_{\rk(y)}(y)\,W_{\rk(y),d+1}\Bigr).
\]
Here cochain values are written as row vectors, $W_{j,d+1}\in\Reals^{d_j\times\widetilde d_{d+1}}$, and $\rho_{d+1}$ maps the target feature space to itself.
If several source cells produce the same new $c_x$, take the union of their carriers and apply Definition~\ref{def:carrier-feature} once to that cell.
This construction is useful when the higher-order context around a cell should itself be represented as a cell.
\end{example}

\begin{example}[Ranking a hypergraph as a \acs*{cc}]
\label{ex:hg2cc}
A hypergraph $\mathcal{H}=(S,\mathcal{E})$ permits set-type relations but has no distinguished rank hierarchy. It becomes a \ac{cc} once the singletons are added and a rank function
$\rk:\{\{s\}:s\in S\}\cup\mathcal{E}\to\Zgeq$ is chosen subject to
order-preservation, $\rk(\{s\})=0$, and positive rank for every nonsingleton cell.
Assigning rank $1$ to every nonsingleton hyperedge yields a \ac{cc} of dimension at most $1$, whose rank-one cells may contain more than two vertices; the choice
$\rk(e)=|e|-1$ mirrors the simplicial rank convention while imposing no downward
closure. Both are order-preserving. This adds hierarchy to set-type relations
without forcing simplicial closure, one of the motivations for \acp{cc} in Chapter~\ref{sec:CC}.
\end{example}

\begin{example}[Feature-based and learnable liftings]
\label{ex:feature-based}
Features may also decide which cells exist (Definition~\ref{def:lift-kind}). A
kernel lifting uses the candidate $\{u\in S:\kappa_\theta(\mathbf H_0(\{v\}),\mathbf H_0(\{u\}))\ge\tau\}$ for each vertex $v$, grouping vertices by feature similarity.
Empty candidates are discarded, repeated sets are merged, and new cells receive admissible ranks as above.
A latent lifting first computes representations $Z(v)=\phi_\theta(\mathbf{H}_0,\mathcal{G})(v)$ and forms cells from
proximity in latent space, so the lifting is learnable through $\theta$. These are
appropriate when task-relevant structure is not visible from the input topology
alone. They should not be confused with feature \emph{lifting}: a feature-based
structural lifting uses features to choose the cells, whereas a feature lifting
assigns data to cells whose structure has already been fixed.
\end{example}

\section{Equivariance of liftings}
\label{sec:lift-equiv}

The book treats equivariance under relabeling as a requirement for higher-order
architectures (Definition~\ref{def:ccnn}). Liftings should respect the
same principle: relabeling the input and then lifting should agree with lifting
and then relabeling the output. Let $\sigma:\mathcal{X}\to\mathcal{Y}$ be a
rank-preserving \acs*{cc}-isomorphism and let $\sigma_*F$ denote the relabeled cochains on $\mathcal{Y}$, defined by $(\sigma_*\mathbf H_k)(\sigma(x))=\mathbf H_k(x)$.
Equivalently, $\sigma_*=(\sigma^{-1})^*$ in the pullback notation of Definition~\ref{def:induced_cochain_map}.

\begin{definition}[Equivariant lifting]
\label{def:equiv-lift}
A structural lifting $\Lambda_{\mathcal{X}}$ is \emph{isomor\-phism-equivariant} if for every rank-preserving \acs*{cc}-isomorphism $\sigma:\mathcal{X}\to\mathcal{Y}$ there is an induced rank-preserving \acs*{cc}-isomorphism
\[
  \widetilde\sigma:\Lambda_{\mathcal{X}}(\mathcal{X},F)\longrightarrow
                   \Lambda_{\mathcal{X}}(\mathcal{Y},\sigma_*F)
\]
with induced maps preserving identities and composition.
For augmenting liftings, $\widetilde\sigma$ agrees with $\sigma$ on inherited cells.
More generally, when cell maps $f_{\mathcal X}$ and $f_{\mathcal Y}$ are specified, require $\widetilde\sigma\circ f_{\mathcal X}=f_{\mathcal Y}\circ\sigma$.
A feature lifting is \emph{isomorphism-equivariant} if the output features satisfy $\widetilde{F}_{\sigma_*F}=\widetilde\sigma_*\widetilde{F}_{F}$.
\end{definition}

\begin{proposition}[Equivariance of carrier-based feature lifting]
\label{prop:equiv-feature}
Suppose the structural lifting is isomorphism-equivariant.
Write $\car_{\Lambda,\mathcal X}$ and $\car_{\Lambda,\mathcal Y}$ for its carrier maps on the input $(\mathcal X,F)$ and the relabeled input $(\mathcal Y,\sigma_*F)$, and assume
\[
  \car_{\Lambda,\mathcal Y}\bigl(\widetilde\sigma(\widetilde x)\bigr)
  = \{\sigma(x):x\in\car_{\Lambda,\mathcal X}(\widetilde x)\}
  \qquad\text{for all }\widetilde x\in\widetilde{\mathcal X}.
\]
If each $\Gamma_r$ is permutation-invariant and the maps $\Gamma_r$, transformations $\alpha_{r,k}$, and rank sets $I_r$ are shared across inputs with matching feature dimensions, then the
carrier-based feature lifting of Definition~\ref{def:carrier-feature} is
isomorphism-equivariant.
\end{proposition}

\begin{proof}
Fix $\widetilde x\in\widetilde{\mathcal{X}}^r$. By carrier compatibility, the
source cells contributing to $\widetilde\sigma(\widetilde x)$ in
$\Lambda_{\mathcal{X}}(\mathcal{Y},\sigma_*F)$ are exactly the images under
$\sigma$ of those contributing to $\widetilde x$.
For each source cell $x$ of rank $k$, we have $\alpha_{r,k}((\sigma_*\mathbf H_k)(\sigma(x)))=\alpha_{r,k}(\mathbf H_k(x))$.
Thus the contributing multisets agree, including multiplicities and the empty case.
Applying the same permutation-invariant $\Gamma_r$ gives the required equality of output features, so feature lifting commutes with relabeling.
\end{proof}

Constructions using all cliques, all $k$-hop neighborhoods, or all admissible coface candidates are preserved by isomorphisms.
Cycle selection must also respect relabeling: all induced cycles up to a fixed length do so, but an arbitrary choice of cycle basis need not.
Feature-based and learnable liftings require invariant scoring and equivariant selection rules.
Point-cloud liftings treat the metric or geometry as part of the input; nearest-neighbor and triangulation tie-breaking must also be compatible with relabeling.

\section{Liftings, neighborhoods, and pooling}
\label{sec:lift-pool}

A lifting supplies cells, ranks, and containment relations; it does not by itself
fix the computation. As noted in Remark~\ref{rem:not-layer}, one must still choose
neighborhood functions on $\widetilde{\mathcal{X}}$ (Section~\ref{sec:neighborhood_structure}), and different
choices yield different architectures from the same lifted domain. For a
cycle-based \ac{cc}, for instance, one may use vertex--edge and edge--cycle incidence,
coadjacency between edges sharing a vertex, coadjacency between cycles sharing an
edge, or carrier-induced neighborhoods from a cycle cell back to its boundary.

\begin{remark}[The lifted domain is not the computation graph]
\label{rem:not-comp-graph}
A lifting should be judged not only by the cells it adds but by the neighborhoods
it makes available. Adjoining cycle cells is useful because it permits information
to flow between edges and cycles, not merely because the domain grows. In
practice, a lifting is worth keeping when it is task-relevant, keeps the domain
computationally tractable (clique and Vietoris--Rips complexes can grow quickly,
so candidate-based or rank-restricted variants are often needed), respects
relabeling (Section~\ref{sec:lift-equiv}), and yields a valid target domain
(for example, Proposition~\ref{prop:hra} for highest-rank \ac{cc} augmentations, downward closure for simplicial targets,
boundary compatibility for cell-complex targets).
\end{remark}

Liftings and pooling use related ingredients, including carriers, aggregations, and cochain push-forwards, but play different roles.
A lifting constructs the domain supporting the data; pooling aggregates features onto designated coarse cells during computation.
For example, an augmenting lifting may adjoin one higher-rank cell for each cluster in a partition or cover, provided the resulting cells and ranks define a valid \ac{cc}.
The entity-to-cluster incidence then represents membership and supports the graph and image pooling operations of Chapter~\ref{pooling-hoans}.
Transferring features from lower-rank entity cells to higher-rank cluster cells is pooling; the reverse transfer is unpooling.
Lifting supplies the coarse cells and may initialize their features, and it is not the reverse of a pooling map.

\begin{table}[t]
\centering
\small
\setlength{\tabcolsep}{4pt}
\begin{tabularx}{\linewidth}{@{}YlL{0.29\linewidth}Y@{}}
\toprule
Lifting & Source & Target & Information used \\
\midrule
$k$-hop                 & graph        & hypergraph / \acs*{cc}          & connectivity \\
Clique complex          & graph        & simplicial complex       & connectivity \\
Neighbor complex        & graph        & simplicial complex / \acs*{cc}  & connectivity \\
Cycle / loop            & graph        & cell complex / \acs*{cc}        & connectivity \\
Path / subgraph         & graph        & \acs*{cc}                       & connectivity \\
Vietoris--Rips          & point cloud  & simplicial complex       & metric \\
Alpha complex           & point cloud  & simplicial complex       & metric / geometric \\
$k$-\acsfont{NN} / Voronoi        & point cloud  & hypergraph / \acs*{cc}          & metric \\
Coface                  & \acsfont{SC} / \acs*{cc}      & \acs*{cc}                       & connectivity \\
Hypergraph ranking      & hypergraph   & \acs*{cc}                       & connectivity \\
Kernel                  & graph        & hypergraph / \acs*{cc}          & feature \\
Latent                  & graph        & hypergraph / \acs*{cc}          & feature (learnable) \\
\bottomrule
\end{tabularx}
\caption{Representative liftings between common domains. The same source can be
lifted to different targets depending on the intended inductive bias; the last
column indicates whether the structural lifting uses the cell structure, the geometry,
or the features. Here \acsfont{SC} denotes a simplicial complex.}
\label{tab:lift-taxonomy}
\end{table}

A lifting is the bridge that lets the higher-order machinery of this book act on
data given as a graph or a point cloud: lift the data to a \ac{cc}, choose
neighborhoods, build cochain operators, and learn. Seen this way, the catalog
above organizes the inductive
biases available when moving from pairwise to higher-order representations. Which
bias is appropriate remains an empirical matter, and the framework is deliberately
agnostic about it.

\chapter{How to design a CCNN in practice}
\label{chap:practice}

The previous chapters developed the language of topological deep learning: combinatorial complexes, cochains, neighborhood functions, tensor diagrams, push-forwards, message passing, attention, and pooling.
This chapter gives a step-by-step guide to using these ideas, starting from real data and a concrete question and ending with an evaluated model.

We work through a spatial genomics example based on the public CosMx spatial molecular imaging dataset of formalin-fixed, paraffin-embedded tissue from patients with non-small-cell lung cancer~\cite{brukerCosMxNSCLCFFPEDataset,he2022highplexSpatialMolecularImaging}.
Each data point is a local patch of cells with \acsfont{RNA} expression and spatial coordinates.
Given one such patch, our task is to predict three residual quantities that describe the tumor--immune interface around a candidate immune-like center cell.
We chose this example because the prediction depends not only on individual cells, but also on nearby pairs and on groups of cells arranged around the center.
Based on these data, we design a \acf{ccnn} with cell and region cochains computed by trainable maps, spatial edge cells, and shift operators that tell the network which cells and regions may exchange information.

\begin{figure}
\centering
\includegraphics[width=\linewidth]{\rootdir/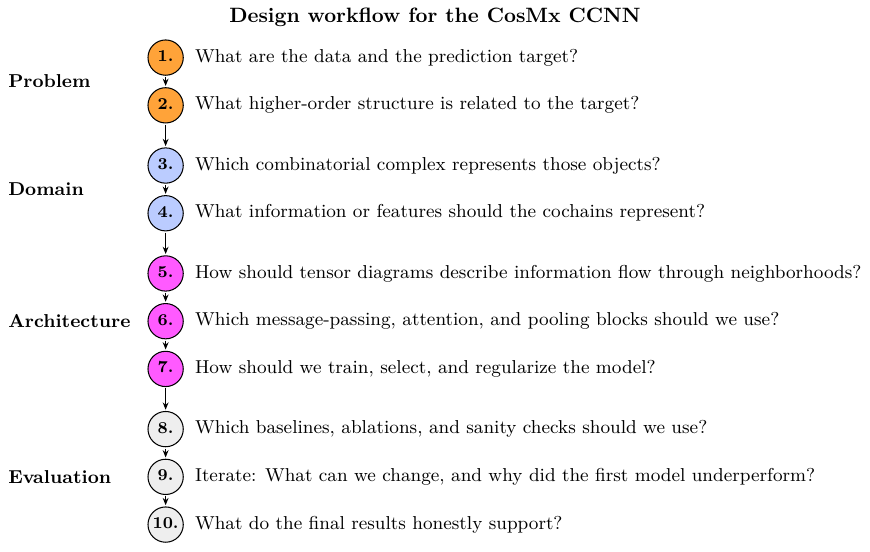}
\caption{\emph{Roadmap for the design workflow used in this chapter.}
The figure places the experiment in four phases: choosing the modeling question, constructing the domain, specifying the architecture, and evaluating what the results support.}
\label{fig:practice_design_workflow_roadmap}
\end{figure}

We evaluate this design and two simpler neural baselines over five split rotations of a within-sample spatial-block protocol.
These runs test generalization to held-out contiguous regions within the eight known samples.
Our aim is to make the design process concrete and to compare the resulting \ac{ccnn} honestly with simpler models.
The questions that guide the chapter are summarized in \cref{fig:practice_design_workflow_roadmap}.

\section{From data to a modeling question}
\label{sec:practice_data_task}

For every segmented cell, the dataset provides its position in the tissue, its \acsfont{RNA} counts, and several morphology-marker summaries.
We turn the full cell table into local patches centered on immune-like candidate cells, selected using CD45 and CD3 marker summaries.
Each patch is represented by an array with 128 cell positions: the center cell comes first, followed by nearby cells.
The network sees \acsfont{RNA} expression, positions relative to the center, and graph or complex features computed from these arrays.
The morphology marker summaries are used only to choose center cells and construct the targets; the network does not receive them as input.

The supervised question is how tumor-positive cells are arranged around an immune-like center cell.
Tumor-positive cells are defined by rules based on PanCK marker summaries during preprocessing.
A single tumor percentage cannot distinguish local contact, radial organization, or directional concentration.
For target construction, a nearest-neighbor graph is built on the patch coordinates.
We construct three descriptors:
\begin{itemize}
    \item interface contact: the distance-weighted fraction of local graph edges joining tumor-positive and immune-positive cells,
    \item radial gradient: the tumor fraction near the center minus the tumor fraction farther from the center,
    \item sector asymmetry: the difference between the largest and smallest tumor fractions across four angular sectors.
\end{itemize}

Each descriptor can be high or low simply because a patch contains more tumor or immune cells.
To focus the task on spatial arrangement, within each rotation we regress each descriptor on three simple abundance measures: the tumor fraction among the nearest 100 cells, the tumor fraction in the full patch, and the immune fraction in the full patch.
The ridge residualizer and the statistics used to standardize its residuals are fitted only on the training blocks and then kept fixed for validation and test data.
The three standardized residuals form the prediction target: interface contact and sector asymmetry are equally weighted primary coordinates, while radial gradient is an auxiliary coordinate with weight \(0.25\).
The residualized target therefore asks the model to predict the remaining variation after adjustment by the fitted ridge model.
This adjustment does not guarantee that the residuals are independent of the abundance measures.

\begin{table}[!ht]
\centering
\small
\begin{tabular}{ll}
\toprule
Quantity & Value \\
\midrule
Samples & 8 \\
Tissue \acsfont{IDs} & 5 \\
Patches & 16,384 \\
Patches per sample & 2,048 \\
Cell positions per patch & 128 \\
\acsfont{RNA} genes per cell & 960 \\
Training patches after overlap removal & 8,644--9,248 \\
Validation patches after overlap removal & 2,992--3,280 \\
Test patches after overlap removal & 3,272--3,280 \\
Residual target dimension & 3 \\
\bottomrule
\end{tabular}
\caption{Basic scale of the 16,384-patch CosMx interface-topology experiment used in this chapter.}
\label{tab:practice_dataset_scale}
\end{table}

Within each sample, we divide the patch centers into five contiguous spatial blocks.
We then rotate their roles: one block is used for testing, the next for validation, and the other three for training, so that each block serves once as the test block.
A single cell can occur in neighboring patches, so separating their centers is not enough to prevent overlap between the splits.
We therefore keep the test patches and remove lower-priority validation or training patches that share a cell identifier with a protected split.
Every reported split rotation passes the final audit with zero shared cell identifiers across splits.
This protocol evaluates patches with disjoint cell identifiers across spatial splits within each of the eight known samples; it does not establish independence between nearby regions or generalization to new samples.

These choices tell us what the model needs to see.
The target refers to a center cell, local spatial edges, radial neighborhoods, and angular sectors, with abundance adjustment applied during target construction.
The model therefore needs representations for individual cells, pairwise spatial relations, and multi-cell regions.

\section{Building the domain}
\label{sec:practice_complex_construction}

The three target coordinates describe different aspects of a patch.
They require the network to examine individual cells, compare nearby cells, and summarize groups arranged at different distances from the center and in different directions around it.
A cell graph can represent individual cells and their pairwise relationships, but it leaves the relevant groups implicit.
We therefore represent each patch as a combinatorial complex in which cells, local contacts, and regions are separate objects.
In the notation of \cref{def:cc}, this gives a triple \((S,\CCX,\rk)\), where \(S\) is the set of segmented biological cells, \(\CCX\) is a collection of nonempty subsets of \(S\), and \(\rk\) assigns their ranks. The singleton subsets are the rank-zero cells of the \ac{cc}.
The three ranks and their roles are summarized in \cref{tab:practice_ranks}; we then describe how each rank is constructed.

\begin{table}[!ht]
\centering
\small
\begin{tabularx}{\linewidth}{@{}clY@{}}
\toprule
Rank & Object & Design role \\
\midrule
0 & Cells & Store \acsfont{RNA} state and spatial position \\
1 & Spatial edges & Represent local contacts and geometry \\
2 & Regions & Represent tissue groups, radial neighborhoods, and sectors \\
\bottomrule
\end{tabularx}
\caption{Interpretation of the ranks in the spatial genomics \acs*{cc}.}
\label{tab:practice_ranks}
\end{table}

\subsection{Rank-zero cells}
\label{subsec:practice_rank_zero}

The individual biological cells are the starting point because they carry the primary measurements.
Each valid biological cell in a patch corresponds to a singleton cell of rank zero.
Their initial features combine \acsfont{RNA} expression with normalized local coordinates.
Each initial representation thus includes both the molecular profile and the position in the patch.
Because the prediction concerns the neighborhood of a particular immune-like cell, we keep that center cell as a distinguished readout location.

\subsection{Rank-one spatial edges}
\label{subsec:practice_rank_one}

Cell features alone do not say which cells are close enough to interact.
We add a small local neighborhood around each cell so that the network can look for contact-related patterns without comparing every cell with every other cell in the patch.
For each cell, we choose four nearby cells from which it can receive information.
The corresponding unordered pairs become rank-one cells representing spatial proximity.
The same nearest-neighbor relation defines a rank-zero shift operator that tells the network which cells may exchange information.
The rank-one cells describe undirected spatial proximity, while the shift operator controls the direction of information flow.
When comparing a permitted pair, the network also sees its distance, relative direction, and expression similarity.
The network can therefore compare nearby cells directly and learn signals related to tumor--immune contact.
The undirected rank-one cells also supply the local graph used to find connected components when rank-two cover regions are built.

\subsection{Rank-two regions}
\label{subsec:practice_rank_two_regions}

The other two target coordinates involve comparisons between groups.
A gradient compares groups at different distances, and an asymmetry compares groups in different directions.
Rank-two regions make such groups explicit and allow the network to form and update a representation for each of them.

We use two complementary kinds of region.
First, cover regions capture tissue compartments suggested by the data without assuming a single segmentation in advance.
We obtain them by thresholding scalar fields on the cells and grouping connected cells.
These fields describe expression variation, spatial position, local density, total expression, and broad \acsfont{RNA} programs.
They also include predeclared tumor-like, immune-like, mixed-interface, and tumor--immune contrast scores derived from the \acsfont{RNA}-expression input.
Each resulting region carries a fixed descriptor of how it was constructed.
The morphology markers used to select centers and construct targets remain outside the predictive inputs.

Second, center-aware regions provide the particular comparisons suggested by the prediction task.
These rank-two regions contain the nearest \(25\), \(50\), and \(100\) non-center cells, together with angular sector regions obtained by splitting the nearest \(100\) non-center cells by direction.
The radial-gradient coordinate compares cells close to the center with cells farther away.
The sector-asymmetry coordinate compares how tumor mass is distributed across directions.
The corresponding rank-two cells give the network direct access to these nested and directional groups without prescribing what it should learn from them.

\subsection{Region-to-region interactions}
\label{subsec:practice_region_neighborhoods}

The cover regions give several, often overlapping, views of the same tissue patch.
To combine these views, a second shift operator tells the network which rank-two regions may exchange information.
An ordinary cover region can receive information from itself and from regions that overlap it or are connected to it through cell-level interactions.
Regions introduced only for the center-aware readout keep their self-interactions but do not exchange information with other regions.
This keeps their spatial supports fixed and excludes them from cross-region propagation; their embeddings can still depend on their member cells.
Each permitted interaction comes with simple descriptors of overlap, cell-level contact, and relative region size.
The shift describes information flow between rank-two cells; it does not add further cells to the complex.

\subsection{Cochains and information flow}
\label{sec:practice_cochains_neighborhoods}

The complex specifies the objects in a patch, but we must still decide which of them carry changing representations inside the network.
We update cells because they hold the molecular evidence and regions because they collect the broader context needed by the target.
The cell embeddings form a \(0\)-cochain and the region embeddings form a \(2\)-cochain:
\[
    \mathbf{H}_0\in \mathcal{C}^0(\CCX,\mathbb{R}^{d_0}),\qquad
    \mathbf{H}_2\in \mathcal{C}^2(\CCX,\mathbb{R}^{d_2}).
\]

We do not maintain a separate evolving rank-one cochain: the spatial edges supply local relationships for the construction without requiring their own learned hidden states.

We then specify who may send information to whom.
The network uses three kinds of relationship:
\begin{itemize}
    \item nearby cells can exchange information through the rank-zero shift,
    \item cells and their containing regions can exchange information along incidence relations,
    \item related regions can exchange information through the rank-two shift.
\end{itemize}

These relationships determine the model's computations.
The cell shift updates the cell cochain, incidence supports cell-to-region pooling and region-to-cell feedback, and the region shift updates the region cochain.
This is where the push-forwards from earlier chapters enter: they move information between cells and regions.
Together, these routes keep region-level context available alongside cell-level summaries.

\section{From domain to architecture}
\subsection{The tensor diagram}
\label{sec:practice_tensor_diagram}

\Cref{subsec:building_ccnns,def:tensor_diagram,rem:simplified_tensor_diagram} introduced tensor diagrams as a way to describe the flow of cochains.
In the present experiment, the simplified tensor diagram has the following structural flow:
\[
\mathcal{C}^0
\xrightarrow{\mathrm{encode}}
\mathcal{C}^0
\longrightarrow
\mathcal{C}^0
\longrightarrow
\mathcal{C}^2
\longrightarrow
\mathcal{C}^2
\longrightarrow
\mathcal{C}^0
\longrightarrow
\mathbb{R}^3.
\]
The stages are:
\begin{enumerate}
    \item encode cell \acsfont{RNA} and coordinates into latent cell embeddings,
    \item update cell embeddings along the rank-zero shift,
    \item pool cell embeddings to rank-two region embeddings,
    \item update region embeddings along the rank-two shift,
    \item send region context back to cells,
    \item combine center, cell, ordinary-region, and center-aware region summaries to predict a three-dimensional target vector.
\end{enumerate}

\begin{figure}
\centering
\includegraphics[width=\linewidth]{\rootdir/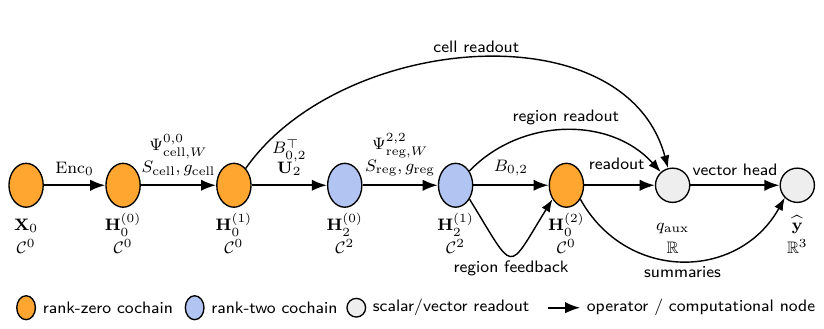}
\caption{\emph{Generalized tensor-diagram view of the cell-region \acs*{ccnn} architecture and residual vector readout, drawn in the same node-and-arrow style as the tensor diagrams in \cref{fig:TD,fig:tensor}.}
Orange nodes denote rank-zero cochains, blue nodes denote rank-two cochains, and gray nodes denote scalar or vector readouts. Edge labels summarize the transformations and auxiliary inputs at the target nodes.
The cell and region shifts specify the message-passing routes; the incidence labels indicate the support of cross-rank attention, not unweighted matrix multiplication.
This schematic omits some auxiliary inputs and readout branches. The scalar \(q_{\mathrm{aux}}\) contributes to the final readout but is not a bottleneck for the full readout vector.}
\label{fig:practice_generalised_tensor_diagram}
\end{figure}

The tensor diagram separates two choices: where information is allowed to move, and which trainable operation processes it.
The first choice determines which ranks communicate; the second determines the neural map used for each communication step.
The same separation appears throughout \cref{CCNNs,homp-definition,pooling-hoans}.
\Cref{fig:practice_generalised_tensor_diagram} shows this flow together with the readout branches used by the model.

\subsection{Neural blocks and readouts}
\label{sec:practice_neural_blocks}

The architecture uses one cell-update layer and one region-update layer.
Both use attention blocks masked by their respective shifts.
When updating a cell or region, the model looks only at its permitted neighbors, decides how much weight to give each one, and combines the resulting information.
At rank zero, sources and targets are cells.
At rank two, sources and targets are regions, and the region shift decides which pairs communicate.

Cell-to-region pooling uses attention over the incidence relation between cells and regions.
Region-to-cell feedback uses attention in the reverse direction.
These two operations let the network mix local cell state with higher-order tissue context.
The final readout brings together several views of the patch.
It uses the center cell, attention summaries over all cells and over ordinary regions, the largest center-neighborhood region, an attention summary over all special center-neighborhood regions, and one learned scalar summary of the patch.

A zero-initialized linear vector-regression head predicts the three standardized residual coordinates: the two primary coordinates and the auxiliary radial-gradient coordinate.

\subsection{Formal relation to the CCNN definitions}
\label{sec:practice_formal_ccnn_relation}

For each patch \(p\), preprocessing produces a \ac{cc} \(\CCX_p=(S_p,\mathcal{X}_p,\rk_p)\), together with feature cochains, chosen shifts, and pairwise descriptors.
The entities in \(S_p\) are the valid segmented cells.
Their singleton cells have rank zero, the spatial edges have rank one, and the retained regions have rank two.
For this set-based \ac{cc} interpretation, region supports must be distinct, nonempty, and different from existing singleton or edge cells. Repeated supports must be identified, with any construction roles retained as descriptors; retaining separate copies instead requires a tagged-cell extension, as discussed in Chapter~\ref{pooling-hoans}.
Fixed input features identify the distinguished center and the roles of the regions.
Relabeling the cells relabels the complex, these features, the shifts, and the pairwise descriptors together.

Adding the rank-two regions is a structural lifting in the sense of \cref{def:lifting}.
Assigning features to these regions by aggregating information from their member cells is a feature lifting, matching the carrier-based viewpoint of \cref{def:carrier,def:carrier-feature}.

The fixed cochain inputs are
\[
    \mathbf{X}_0\in\mathcal{C}^0(\CCX_p,\mathbb{R}^{d_x}),\qquad
    \mathbf{U}_2\in\mathcal{C}^2(\CCX_p,\mathbb{R}^{d_u}).
\]
They contain cell \acsfont{RNA} and coordinates and fixed region descriptors, respectively.
The hidden states are cell and region cochains produced by the trainable neural blocks.
Two binary shifts, \(S_{\mathrm{cell}}\) and \(S_{\mathrm{reg}}\), specify the permitted same-rank communication routes.
For each permitted pair, \(g_{\mathrm{cell}}\) or \(g_{\mathrm{reg}}\) supplies the corresponding geometry, expression, overlap, contact, and size information.

Together with incidence, these shifts give the four information-flow routes
\[
    \mathcal{C}^0
    \xrightarrow{S_{\mathrm{cell}}}
    \mathcal{C}^0
    \xrightarrow{\mathrm{pool}}
    \mathcal{C}^2
    \xrightarrow{S_{\mathrm{reg}}}
    \mathcal{C}^2
    \xrightarrow{\mathrm{feedback}}
    \mathcal{C}^0.
\]
Incidence supplies the two cross-rank routes: \(B_{0,2}^{\top}\) supports cell-to-region pooling, and \(B_{0,2}\) supports region-to-cell unpooling. The neural operations are cross-attention blocks of the form introduced in \cref{def:hoan_cross}.
The \ac{ccnn} interpretation assumes that the center, region roles, neighborhood masks, and pairwise descriptors are carried along under cell relabeling, and that aggregation is permutation-invariant. With shared neural maps, the resulting family is isomorphism-equivariant on these equipped patch complexes; this does not assert invariance under geometric rotations.

Finally, the center-cell, all-cell, ordinary-region, largest-center-neighborhood, and center-aware summaries are combined in a patch-level readout, consistent with the readout interpretation of pooling in Chapter~\ref{pooling-hoans}.
Their combined feature vector is passed to the task-specific map \(\rho_\theta\colon\mathbb{R}^{d_{\mathrm{readout}}}\to\mathbb{R}^3\).

\section{Training and evaluation}
\subsection{Training and baselines}
\label{sec:practice_training}

We train the model from scratch using a weighted mean-squared-error loss on the three residual target coordinates.
In every epoch, we shuffle the patches reproducibly and accumulate gradients over eight patches before each parameter update.
Training runs for at most \(30\) epochs and stops after six epochs without improvement in the validation criterion defined below.
The learning rate is \(7\cdot 10^{-4}\), and the weight decay is \(2\cdot10^{-4}\).

We choose the checkpoint using only the validation data, maximizing mean \(R^2\) over interface contact and sector asymmetry.
The auxiliary radial-gradient coordinate contributes to training but not to checkpoint selection.
Only after selecting the checkpoint do we evaluate the test blocks.

\paragraph{Baselines}
We compare the \ac{ccnn} with two simpler neural models trained on the same residual target and evaluated on the same spatial-block rotations.
The spatial graph-attention baseline uses local edges and graph attention.
The set-pooling baseline uses permutation-invariant summaries of expression and coordinates.
Both baselines use the same target vector, loss weights, training budget, effective batch size, and checkpoint-selection rule as the \ac{ccnn}.

\subsection{Results}
\label{sec:practice_results}

\begin{table}[!htbp]
\centering
\small
\begin{tabular}{lccc}
\toprule
Family & Runs & Primary test \(R^2\) & Primary test \acsfont{MAE} \\
\midrule
Cell-region \acs*{ccnn} & 5 & \(0.3895 \pm 0.1834\) & \(0.5920 \pm 0.0827\) \\
Spatial graph attention & 5 & \(0.2553 \pm 0.0846\) & \(0.6801 \pm 0.0713\) \\
Set-pooling baseline & 5 & \(0.2767 \pm 0.0871\) & \(0.6711 \pm 0.0649\) \\
\bottomrule
\end{tabular}
\caption{Five-rotation spatial-block comparison on the two primary residual interface-topology coordinates.
\acsfont{MAE} denotes mean absolute error.
Each row uses model seed \(42\) and reports the mean and population standard deviation across rotations.}
\label{tab:practice_main_result_summary}
\end{table}

Across the five split rotations, the \ac{ccnn} reaches a primary test \(R^2\) of \(0.3895\pm0.1834\) and a primary test mean absolute error (\acsfont{MAE}) of \(0.5920\pm0.0827\), measured on the standardized residual targets.
The reported spreads are population standard deviations across splits at the fixed model seed \(42\), not confidence intervals or estimates of variability across random seeds.
The \ac{ccnn} has the highest mean primary test \(R^2\) and the lowest mean primary test \acsfont{MAE} among the three models in this protocol.
These comparisons favor the complete cell-region architecture on the evaluated within-sample task, but they do not by themselves isolate the contribution of higher-order structure; that would require targeted ablations.
The example illustrates principles for designing and evaluating a \ac{tdl} model without establishing superiority on other datasets or tasks.

\chapter[Showcases of TDL in the literature]{Showcases of TDL in the literature}
\label{chap:applications}
The preceding chapter followed one topological deep learning application from data to evaluation.
We now turn to methods from the literature across several application areas and describe their main design choices using the language developed in this book.

This point of view also separates several meanings of the phrase ``using topology.''
Topology can provide the native support of a signal, as for a flow on mesh edges, or be introduced through a lifting, as when molecular rings become cells.
It can determine differential or diffusion operators and define a multiscale hierarchy.
Additional structure maps can transport data between local feature spaces.
In other cases, topology constrains training or generation without appearing in the deployed forward pass.
These uses are related, but they play different roles.

We focus on methods that directly use a higher-order domain, a topological operator, or a mechanism for transporting information across the domain.
Persistent-homology descriptors on their own fall under topological data analysis, but we include hybrid methods that combine them with learning on complexes.
Using more ranks alone is not enough: the added cells should represent a relation, geometry, or hierarchy that matters for the problem.

The classification below is organized by application area, but a second classification will recur inside every section.
Some domains are \emph{native}, such as a triangular surface mesh or a temporal hypergraph of observed group events, while others are \emph{lifted} from a graph, point cloud, image, or time series.
Some signals are rank-specific, such as oriented trajectories, while others are copied or aggregated upward from vertices.
Finally, some operators are fixed by the domain, whereas attention, sheaf maps, interaction order, or even the cells themselves may be learned.

Table~\ref{tab:applications-reading-card} summarizes a selection of methods and compares them across several aspects.

\begin{center}
\begin{minipage}{\linewidth}
\captionsetup{type=table}
\footnotesize
\setlength{\tabcolsep}{3pt}
\renewcommand{\arraystretch}{1.18}
\begin{tabularx}{\linewidth}{@{}L{0.21\linewidth}YYL{0.19\linewidth}@{}}
\toprule
Method & Domain and feature support & Information flow & Prediction \\
\midrule
SCoNe~\cite{roddenberry2021principled} & Oriented path data on edges of a fixed simplicial domain & Signed lower-Hodge, upper-Hodge, and self routes & Next-vertex prediction \\
\acsfont{TNO} (preprint)~\cite{bastian2026tno} & Physical fields at their natural degrees on fixed or hierarchical cell complexes & Discrete-exterior-calculus routes and coarse communication & Physical-field prediction \\
HOPNet~\cite{wei2025hopnet} & Vertex, face, collision, and object features on a dynamic physical combinatorial complex & Cross-rank incidence paths through contacts and objects & Rigid-body dynamics \\
\acsfont{CW} Networks~\cite{bodnar2021cwn} & Atom, bond, and ring features on a fixed cycle lifting & Boundary and coface-mediated adjacency & Molecular prediction \\
\acsfont{ETNN}~\cite{battiloro2025etnn} & Atom, bond, ring, and motif features on a chemistry-aware combinatorial complex & Geometry-conditioned rank-pair messages & Properties and dynamics \\
CAT-Walk~\cite{behrouz2023catwalk} & Event features on the hyperedges of a native temporal hypergraph & Time-decreasing walks over coadjacent events & Future-event prediction \\
Knowledge Sheaves~\cite{gebhart2023knowledge} & Stalk-valued entity features on a typed graph schema & Relation-specific restriction maps and consistency & Completion and query reasoning \\
Neural spike decoder~\cite{mitchell2024topological} & Activity cochains on several ranks of a co-activation complex & Lower- and upper-Hodge filters followed by recurrence & Position or direction decoding \\
Directed semi-simplicial learning~\cite{lecha2026directed} & Features on ordered semi-simplices of a directed flag construction & Face-map boundary, coboundary, and same-rank routes & Stimulus decoding \\
Manifold \acsfont{TDL}~\cite{liu2026manifold} & Image-derived vector fields and Hodge components on a discrete manifold & Deterministic Hodge decomposition followed by a convolutional network & Biomedical image classification \\
MeshCNN~\cite{hanocka2019meshcnn} & Geometric edge features on a native triangular mesh & Face-mediated adjacency and edge-collapse coarsening & Shape classification or segmentation \\
TopoU-Net (preprint)~\cite{gaurav2026topounet} & Rankwise cochains on a native or lifted domain along a chosen rank path & Incidence-based rank transport and skip merges & Encoder--decoder tasks \\
\bottomrule
\end{tabularx}
\caption{This table summarizes a selection of methods by showing where their features live, how information moves, and what each method predicts.}
\label{tab:applications-reading-card}
\end{minipage}
\end{center}

\section{Flows, physical fields, and dynamical systems}
\label{sec:applications_physics}

Physical systems give a simple reason to place features on cells of different ranks because different quantities naturally belong to different parts of the domain: a scalar potential may live on vertices, a flux or circulation on edges, a surface quantity on faces, contact information on collision cells, and an object state on a whole object.
Keeping these locations separate lets the model distinguish lower, upper, and cross-rank interactions instead of treating every dependency in the same way.

\subsection{Trajectories as oriented rank-one signals}

The SCoNe architecture of Roddenberry, Glaze, and Segarra uses a partially observed trajectory to predict the next vertex and represents the observed path by features on its traversed edges~\cite{roddenberry2021principled}.
A partial path is converted from a sequence of visited vertices to an oriented $1$-chain by summing the signed edges traversed by the path.
Reversing an edge orientation changes the sign of the corresponding coordinate of the rank-one signal.

For signed boundary matrices $B_1$ and $B_2$, one SCoNe layer has the schematic form
\[
H^{\ell+1}_1
=
\phi\!\left(
B_2B_2^{\top}H^{\ell}_1W^{\ell}_{\mathrm{up}}
+H^{\ell}_1W^{\ell}_{\mathrm{self}}
+B_1^{\top}B_1H^{\ell}_1W^{\ell}_{\mathrm{down}}
\right).
\]
The products $B_1^{\top}B_1$ and $B_2B_2^{\top}$ are orientation-aware shift operators on rank-one cochains.
Away from the diagonal, $B_1^{\top}B_1$ connects edges that meet at a vertex, while $B_2B_2^{\top}$ connects edges that belong to the same triangle.
Their diagonal entries contribute self-interactions, and their signs encode the relative orientations of the edges.
Before applying the nonlinearity, each updated edge combines messages from its lower neighbors, its upper neighbors, and itself.
A final boundary projection moves the learned edge signal to the possible successor vertices, where a local softmax gives a distribution over next steps.

The computation uses a chosen orientation for each simplex, which is additional information beyond the underlying set-valued \ac{cc}.
The architecture is permutation-equivariant. When the entrywise nonlinearity is odd, its edge features are orientation-equivariant and its next-vertex probabilities are unchanged by reorienting the edges.
A genuinely nonlinear activation is also needed for triangle information to survive the final boundary projection.
With a linear activation, this contribution vanishes because $B_1B_2=0$, expressing the fact that the boundary of a boundary is zero.
Thus, a basic algebraic property of the domain directly constrains the architecture.

The paper studies synthetic paths around holes, National Oceanic and Atmospheric Administration (\acsfont{NOAA}) ocean-drifter trajectories around Madagascar, and paths through a Berlin map.
Filled local triangles allow the model to distinguish circulation around a local face from motion around a global obstacle, which a bare line graph of edges would not distinguish without additional structure.

\subsection{Learning dynamics on irregular domains}

\acsfont{SNN-PDE} learns how a time-dependent field evolves from observations at irregularly spaced locations~\cite{choi2024snnpde}.
These locations become the vertices of a simplicial domain, with a Delaunay triangulation supplying the edges and triangles in the wildfire benchmark.
The predicted state remains on the vertices, while edge and triangle inputs are constructed from vertex location features and processed by rankwise Hodge convolutions.
Incidence operators return the resulting features to the vertices, and attention combines information from the different simplex orders.
The full model has fixed-graph, adaptive-graph, and simplicial branches, which are combined before a numerical integrator advances the state.
Here, the triangulation provides additional diffusion routes for a vertex-supported field rather than independently observed physical quantities at every rank.
The experiments include synthetic convection--diffusion, heat, and Burgers systems, evolution on the Stanford Bunny surface, and \acsfont{NOAA} wildfire-smoke forecasting.

Topological Neural Operators place physical fields on cells of the appropriate degree~\cite{bastian2026tno}.
In the rigid realization, fixed discrete-exterior-calculus operators move features between neighboring ranks and within each rank, while trainable maps combine the resulting information.
A linear version includes an explicit projection onto the harmonic component.
The copresheaf realization instead learns how to translate between local feature spaces without changing which cells are incident.
A hierarchical version uses coarser complexes for long-range communication, connecting the construction to the pooling and unpooling operations in \cref{pooling-hoans}.

\subsection{Objects, contacts, and physical hierarchy}

Rigid-body dynamics provides a different reason to move beyond graphs: the interacting units form a hierarchy from mesh elements to contacts to whole objects.
HOPNet represents a scene by a dynamic combinatorial complex whose ranks correspond to mesh vertices, mesh edges, triangular faces, collision cells, and object cells~\cite{wei2025hopnet}.
Quantities such as vertex velocities and object masses are placed at the ranks where they are physically meaningful.

The model routes messages from local geometry to faces, through dynamically created collision cells, upward to coherent objects, and then back to vertices before integrating accelerations and recovering rigid poses.
In our framework, detecting a collision is a time-dependent structural lifting, and the subsequent network is a structured generalized tensor diagram on the resulting complex.
The object cells also create long-range shortcuts: distant vertices communicate through the object to which they belong, rather than through many mesh edges.
A collision is therefore modeled as an interaction between faces belonging to coherent objects, not as an arbitrary edge between two particles.

HOPNet reports stable long rollouts and transfer to unseen object geometries, supporting the idea that its higher cells capture useful physical organization.
Work on the effective order of hypergraph dynamical systems provides a useful check on this idea~\cite{neuhauser2024effective}.
The model learns a separate interaction law for each hyperedge size and distinguishes the order present in the observed domain from the order actually needed to explain the dynamics.
Experiments on synchronization, epidemic, opinion, and diffusion processes show that adding higher-order structure is a modeling hypothesis that should be tested against simpler alternatives.

\section{Molecules and biomolecules}
\label{sec:applications_molecules}

Molecules can contain higher-order structure in several ways.
Rings can be represented as cells, hyperedges can collect atoms involved in delocalized multi-center interactions, and more general cells can represent motifs such as functional groups even when they are neither cliques nor cell boundaries.
Choosing the lifting is therefore part of deciding which chemical relationships the model should see.

\subsection{Rings as cells and communication shortcuts}

\acsfont{CW} Networks represent a molecular graph as a regular cell complex with atoms as $0$-cells, bonds as $1$-cells, and induced cycles up to a chosen size as $2$-cells~\cite{bodnar2021cwn}.
The Cellular Isomorphism Network updates each rank using boundary messages and messages between cells that share a coface, followed by a readout over the ranks.
Because the shared coface remains part of the message, the model can retain which ring mediates communication between two bonds.

Representing a ring as a $2$-cell also changes how quickly information can travel through the molecule.
Bonds in the same ring can communicate through that cell in a number of layers that does not grow with the size of the ring.
The controlled RingTransfer experiment tests this mechanism directly, while the \acsfont{ZINC} and OGBG-MolHIV experiments evaluate the same construction for molecular-property prediction.

The Cellular Transformer uses topological self- and cross-attention~\cite{ballester2024cellular}.
Its rank-pair formulation allows sparse, dense, and mixed attention, together with positional encodings designed for cell complexes. These attention mechanisms use the types of rankwise and cross-rank operations described in \cref{sec:hoans}.
A subsequent study constructs augmented molecular cell complexes with loops, fused rings, and ring-level features and evaluates the model on MoleculeNet~\cite{barsbey2025molecularcellular}.
In the sparse formulation, neighborhood masks restrict communication by rank and cell relation; the paper also considers general attention over all cells.

\subsection{When chemistry calls for more flexible cells}

Molecular Hypergraph Neural Networks use size-two hyperedges for ordinary bonds and larger hyperedges for delocalized conjugated systems~\cite{chen2024molecularhypergraph}.
Messages alternate from atoms to hyperedges and back again, and the readout uses both atom and hyperedge features.
The larger hyperedges have a specific chemical meaning: each represents a delocalized electronic system shared by several atoms.
The original study reported strong optoelectronic-property prediction without three-dimensional coordinates, although a later ablation found that explicitly adding the conjugation hyperedges did not consistently explain these gains~\cite{casetti2024comment}.

E$(n)$-Equivariant Message Passing Simplicial Networks combine a geometric simplicial lifting with invariant geometric descriptors of communicating simplices~\cite{eijkelboom2023empsn}.
The paper defines boundary, coboundary, lower-adjacency, and upper-adjacency relations, but the reported \acsfont{EMPSN} architecture uses boundary, coboundary, and upper-adjacency communication.
Its invariant variant is evaluated on molecular-property prediction with \acsfont{QM9}, while optional equivariant coordinate updates are evaluated on a synthetic charged five-body dynamics task.
Scalar predictions are invariant under translations and rotations, whereas predicted coordinates transform equivariantly with the input.

E$(n)$-Equivariant Topological Neural Networks extend this construction from simplicial to combinatorial complexes~\cite{battiloro2025etnn}.
Their chemistry-aware complex contains atoms, bonds, rings, and functional groups, with the option of adding a virtual cell for the whole molecule.
Messages are organized by source and target rank and use invariant geometric descriptors, with optional equivariant coordinate updates.
The reported molecular experiments do not use the virtual cell for message passing or readout, so it remains an architectural option in those experiments.
Functional groups show why more general cells are useful: they can represent meaningful chemical units without being cliques, simplices, or cycles.
A lifting based on chemical structure can also be smaller than a generic Vietoris--Rips complex.

\subsection{Prediction, persistence, and generation}

TopNets combine two kinds of computation: simplicial message passing and differentiable persistent homology~\cite{verma2024topnets}.
The method includes continuous and E$(n)$-equivariant variants and is applied to molecular-property prediction, molecular dynamics, and antibody CDR-H3 sequence--structure co-design.
At each layer, message passing updates the simplex features, while a learned filtration and persistence vectorization produce a topological embedding for each simplex.
The model merges these features and combines persistence summaries across layers and simplex dimensions in the final readout.
TopNets can therefore be understood as a hybrid of learning on a complex and learning from persistent-homology descriptors.

HOG-Diff generates a molecule in two stages using rings represented as $2$-cells~\cite{huang2026hogdiff}.
The first stage generates a ring skeleton containing the atoms and bonds that belong to these cells, while leaving out the peripheral parts of the molecular graph.
A variance-preserving diffusion process generates this skeleton from noise, and a generalized Ornstein--Uhlenbeck bridge then completes the full molecular graph.
The higher-order structure therefore determines what the model builds first: a ring-containing core that is later refined into a complete molecule.

\section{Collective behavior, social systems, and documents}
\label{sec:applications_relational}

In relational data, higher cells are easiest to justify when they represent an observed or interpretable group.
Representing several groups only by the union of their clique edges retains pairwise co-occurrence but can lose which participants belonged to the same meeting, session, bill, discourse unit, or coordinated group.
Hypergraph and sheaf models can keep this group identity while still passing information along incidence relations.

\subsection{Learning group interactions}

GroupNet learns a multiscale hypergraph of pairwise and group interactions among moving agents~\cite{xu2022groupnet}.
The agents are vertices, and group memberships at several preset sizes are inferred from learned pairwise affinities.
The resulting hyperedges have learned interaction types, strengths, and message functions.
This interaction module is added to conditional variational and other trajectory-prediction systems and evaluated on \acsfont{NBA}, Stanford Drone, and \acsfont{ETH}--\acsfont{UCY} trajectories.
In the terminology of this book, GroupNet learns both the structural lifting and the \acf{homp} computation that uses it.
Once a group has been selected, the model processes its members jointly instead of reducing the interaction to separate pairwise messages.

Hyper-SAGNN predicts whether a proposed group of entities should form a hyperedge~\cite{zhang2020hypersagnn}.
Its applications include user--location--activity triples, user--movie--tag triples, \acsfont{FAERS} user--drug--reaction triples, and WordNet \mbox{head--relation--tail} triples.
For each candidate, multihead self-attention gives every member a context-dependent embedding based on the other members, and a permutation-invariant score compares this embedding with a static entity embedding.
The model judges the compatibility of the proposed group rather than diffusing features over the entire hypergraph.
It therefore illustrates another higher-order task: predicting the cells themselves rather than only updating features on known cells.

CAT-Walk models sequences of group events such as legislative bills, multi-recipient emails, and face-to-face meetings~\cite{behrouz2023catwalk}.
Each step in a set walk moves backward in time to an event that overlaps the current event, so shared participants connect the event cells.
Time and overlap biases guide the sampling, while a two-step anonymization replaces node and hyperedge identities with position encodings derived from the sampled walks.
A permutation-invariant SetMixer encodes each event, an order-sensitive MLP-Mixer encodes the temporal walk, and a multilayer perceptron (\acsfont{MLP}) predicts future events, including events involving unseen nodes.
By walking among events directly, the model preserves the identity of each group instead of first replacing it with pairwise edges.

\subsection{Higher-order structure in language and knowledge}

\acsfont{HEGEL} represents a long scientific document as a hypergraph whose vertices are sentences~\cite{zhang2022hegel}.
Typed hyperedges group sentences by section structure, latent topics, or keyword coreference.
Attention alternates from sentences to hyperedges and back again, and the model predicts which sentences should be included in a summary.
Section hyperedges are especially important in the experiments because they let distant sentences in the same section exchange information through a shared hyperedge.
These higher cells are not geometric, but each has a clear and inspectable meaning.

Knowledge Sheaves assign local vector spaces and relation-specific restriction maps to a typed knowledge-graph schema~\cite{gebhart2023knowledge}.
Entity embeddings form a stalk-valued $0$-cochain, and a fact is scored by transporting its head and tail into the relation stalk and measuring their disagreement.
Harmonic extension also supports conjunctive and multihop query reasoning without training a separate model for every query form.
In the language of \cref{chap:sheaf-learning}, the schema says which entity representations must be compared, and the restriction maps translate them into the relation space where the comparison is made.
This is not a conventional deep \ac{homp} stack, but it is a direct example of learning with local feature spaces and structured transport.

\section{Neural, cellular, and biomedical data}
\label{sec:applications_biomedical}

Biomedical data often come with several levels of organization, including groups of active neurons, multicellular niches, cortical surfaces, and image-derived vector fields.
The examples below build their topology in four different ways: from co-activation, marker-based geometry, anatomical structure, or the image grid.

\subsection{Decoding activity from neural ensembles}

Mitchell et al. infer a simplicial complex directly from neural spike trains and combine simplicial convolution with recurrence~\cite{mitchell2024topological}.
After binning and thresholding spike counts, the neurons active in a time bin generate a simplex together with all of its faces.
This lifting captures functional co-activation without assuming anatomical connectivity or choosing an external neuron-similarity metric.

At each rank $k$, polynomial lower and upper Hodge filters pass information among simplices that share faces or cofaces, with separate learned coefficients for the two routes.
Their outputs are summed within each rank and stacked across ranks to form one feature vector per time bin.
A recurrent network then uses a short sequence of these vectors to predict head direction or spatial position.
On real mouse head-direction and rat grid-cell recordings, the method improves over recurrent and graph comparators.
The graph comparator is tuned separately, however, so it does not isolate the effect of removing the higher ranks from the same architecture.
The main modeling choice is to preserve each synchronous neural ensemble as a group rather than split every co-activation event into pairwise relations.

Directed Semi-Simplicial Learning isolates the additional information lost when neuronal groups are represented as undirected cells~\cite{lecha2026directed}.
A directed connectome is lifted to a directed flag semi-simplicial set in which ordered tuples are distinct cells and face maps retain which element was deleted.
This carries more information than an orientation of an ordinary simplex: different admissible orders of the same vertices define different cells, and a reversed tuple need not be present.
A cell in a bare \ac{cc} is only a subset of the entity set, so it cannot retain this order.
The method therefore extends the book's incidence and message-passing ideas to ordered cells, as anticipated in \cref{rem:order}.

Separate message functions handle the directed boundary, coboundary, and same-rank relations generated by the face maps, while a routing variant learns which kinds of relation to use.
In stimulus-decoding experiments on a biologically grounded simulation of rat neocortex, the model captures neurotopological descriptors missed by both directed graph models and undirected simplicial models.
This separates two modeling decisions: whether to keep co-active neurons together as a group and whether to keep the direction of connections within that group.

\subsection{Patients and tissues as higher-order populations}

HiPoNet represents each patient sample as a high-dimensional point cloud of cells and learns several views by reweighting the markers~\cite{viswanath2025hiponet}.
Each view produces a Vietoris--Rips complex through a differentiable construction.
Expression features start on the vertices and are aggregated to higher ranks, where multiscale Hodge diffusion and scattering coefficients produce a summary for an \acsfont{MLP} readout.
Applications to \acsfont{MIBI}, \acsfont{CODEX}, and patient-derived-organoid cohorts include predicting immunotherapy response, recurrence, and outcomes, and identifying the treatment administered to an organoid.
The aim is to capture multicellular niches that may be missed by a single nearest-neighbor graph.

A drug-response model builds one simplicial complex for drugs and another for cell lines using molecular and expression similarities~\cite{shen2026topology}.
Each encoder combines local simplicial attention with global attention within each rank, and the resulting drug and cell-line representations are combined for response prediction.
The triangles represent similarity-based neighborhoods, not observed combinations of three drugs, and should therefore be understood as a modeling choice introduced by the lifting.
The pharmacogenomic experiments test the model under cross-drug distribution shift and connect its predictions to pathway-level interpretations.

The spatial-genomics architecture developed in \cref{chap:practice} makes a different choice: cells, spatial edges, and tissue regions form the combinatorial complex, while a separate rank-two shift specifies which regions may exchange information.
It retains features on individual regions and explicitly uses cross-rank attention and pooling, whereas HiPoNet produces a patient-level summary.
Together, the examples show that similar biological measurements may call for different complexes depending on whether the target concerns a whole sample, a local region, or an interface.

\subsection{Topological preprocessing for biomedical images}

Manifold Topological Deep Learning models a two- or three-dimensional biomedical image as a discrete manifold with boundary and constructs a vector field from the image~\cite{liu2026manifold}.
Under the chosen boundary conditions, a discrete Hodge decomposition splits that field into curl-free, divergence-free, and harmonic components, which are concatenated as channels for a compact convolutional network.
The method is evaluated on eleven two-dimensional and six three-dimensional MedMNIST tasks and on higher-resolution dermoscopy images.

Here, segmentation and the conversion from the image grid to a discrete manifold fix the domain before learning begins.
The vector-field construction and Hodge decomposition then turn the image into topology- and geometry-aware channels for a conventional convolutional neural network (\acsfont{CNN}).
The image-to-complex construction with its vector-field features is a fixed lifting in the sense of \cref{def:lifting}; the Hodge decomposition then transforms the resulting cochains.
The network does not carry separate cochains at every rank through all of its layers.
Instead, topology is used to prepare the input for the \acsfont{CNN}.

\section{Geometry, meshes, and representation hierarchies}
\label{sec:applications_geometry}

A triangular mesh already comes with vertices, edges, and faces that play different geometric roles.
Features can live on any of these cells, and a valid mesh contraction changes both the connectivity and the geometry of the surface.
This makes several mesh networks natural examples for the language developed in this book, even though they were originally implemented using derived graphs.

\subsection{Three mesh design philosophies}

MeshCNN places geometric features on mesh edges, with each interior edge receiving information from the four other edges in its two incident triangles~\cite{hanocka2019meshcnn}.
In the terminology of this book, these are rank-one neighbors connected through shared rank-two faces.
During pooling, the model learns which edges to collapse, updates the mesh incidence relations, and aggregates the surviving edge features.
The corresponding unpooling operation supports segmentation decoders.
If the successive mesh levels admit a common pooling-\acs*{cc} representation with compatible cell supports, ranks, and aggregation maps, their coarsening can be expressed through the rank-changing \ac{cc} pooling in \cref{pooling-hoans}.
Otherwise, the coarsening acts between successive mesh domains rather than within a fixed \ac{cc}.
The edge features are rank-one cochains in the broad sense used here, but they do not change sign when an edge orientation is reversed, unlike the trajectory features used by SCoNe.

Primal-Dual Mesh Networks keep coupled features on mesh faces and mesh edges and use attention in one channel to control aggregation in the other~\cite{milano2020primal}.
Although the implementation uses two graphs, these can be understood as rank-one and rank-two feature spaces connected by mesh incidence.
The same attention weights help determine which neighboring faces are clustered, so the pooling hierarchy is learned from the data and can be inspected.
As with MeshCNN, this clustering fits the book's pooling construction when a common pooling-\acs*{cc} representation preserves the required cell supports, ranks, and aggregation maps.
The two graph views are a computational interface, while the meaning of their vertices and edges comes from the underlying mesh, as discussed in \cref{sec:graph_views_not_reductions}.

HodgeNet keeps the oriented incidence structure fixed and learns diagonal Hodge-star matrices from local geometry~\cite{smirnov2021hodgenet}.
These matrices provide the metric-dependent weights in a discrete Laplace operator, whose low-frequency eigenspaces produce descriptors for classification and segmentation.
The fixed incidence matrix describes how the mesh cells are connected, while the learned Hodge stars provide the geometry-dependent inner products and weights.
The three mesh methods therefore learn different parts of the model: MeshCNN learns the coarsening, Primal-Dual Mesh Networks learn cross-channel attention, and HodgeNet learns the metric of a fixed complex.

\subsection{From cell embeddings to rank-path U-Nets}

Cell Complex Neural Networks introduced message passing between cells and a cell-complex encoder--decoder, including the cell2vec special case~\cite{hajijcell}.
Simplicial Complex Representation Learning later extended this idea to embeddings of individual cells and entire complexes, with early experiments on mesh data~\cite{hajij2021simplicial}.

High Skip Networks add parallel routes such as edge-to-face-to-edge and combine their outputs by addition or concatenation~\cite{hajij2022high}.
In the language of \cref{def:generalised_tensor_diagram}, these are paths through a generalized tensor diagram.
A skip route can pass through another rank, and the rank it visits determines which higher-order context it brings back.

TopoU-Net builds an encoder--decoder around a chosen path through the ranks of a topological domain~\cite{gaurav2026topounet}.
The encoder moves features upward along incidence maps, the decoder moves them downward, and skip connections combine features at matching ranks.
Here, rank plays the role usually played by spatial scale. The bottleneck-support ratio compares the number of cells at the bottleneck with the number at the input rank; values below one indicate compression, while values above one indicate expansion.
Experiments on node classification in graphs and hypergraphs, whole-graph and mesh classification, and image reconstruction show how movement through the ranks can provide the hierarchy of an encoder--decoder.
\section{Common lessons from the showcases}
\label{sec:applications_patterns}
Despite their different application areas, the methods in this chapter face the same three design decisions, which mirror the columns of Table~\ref{tab:applications-reading-card}:
\begin{enumerate}
\item \textbf{Choose the domain and place the data.}
Decide which entities and group relations matter and whether they are native, constructed, inferred, dynamic, or learned.
Then, place each observed quantity on the rank where it naturally belongs.

\item \textbf{Separate where information moves from how it is processed.}
First choose the relevant adjacency, coadjacency, or incidence neighborhoods.
Then specify how features are transported and combined, for example by fixed diffusion operators, attention, or learned sheaf maps.

\item \textbf{Work backward from the target.}
Let the prediction task determine the readout and any pooling hierarchy.
Whenever possible, evaluate the lifting separately from the neural architecture and use graph baselines with comparable features and parameter budgets.
\end{enumerate}

Higher cells are not a goal in themselves.
They are useful when the domain, feature placement, communication rules, and prediction target fit together.
The language of combinatorial complexes helps us state these decisions clearly and compare models that otherwise look quite different.

\appendix
\chapter{Notation}
\label{app:notation}

\begingroup
\small
\setlength{\tabcolsep}{5pt}
\renewcommand{\arraystretch}{1.14}
\setlength{\LTleft}{0pt}
\setlength{\LTright}{0pt}
\begin{longtable}{@{}>{\raggedright\arraybackslash}p{0.34\linewidth}
  >{\raggedright\arraybackslash}p{0.37\linewidth}
  >{\raggedright\arraybackslash}p{\dimexpr\linewidth-0.34\linewidth-0.37\linewidth-4\tabcolsep\relax}@{}}
\toprule
\textbf{Symbol} & \textbf{Meaning} & \textbf{Reference}\\
\midrule
\endfirsthead
\multicolumn{3}{@{}l}{\textit{Notation (continued)}}\\
\toprule
\textbf{Symbol} & \textbf{Meaning} & \textbf{Reference}\\
\midrule
\endhead
\midrule
\multicolumn{3}{r@{}}{\textit{Continued on the next page}}\\
\endfoot
\bottomrule
\endlastfoot

\addlinespace[0.7em]
\multicolumn{3}{@{}l}{\textbf{Basic domains and order}}\\*
\addlinespace[0.25em]

\(S\)
  & Underlying entity or vertex set
  & \hyperref[prelim]{Ch.~\ref*{prelim}}; \hyperref[sec:topology]{Sec.~\ref*{sec:topology}} \\
\(\mathcal N(x)\)
  & Topological neighborhood family
  & \hyperref[prelim]{Ch.~\ref*{prelim}}; \hyperref[NT]{Def.~\ref*{NT}} \\
\(\rk\)
  & Rank function
  & \hyperref[prelim]{Ch.~\ref*{prelim}}; \hyperref[def:rank-function]{Def.~\ref*{def:rank-function}} \\
\(x\prec y\)
  & Cover relation
  & \hyperref[prelim]{Ch.~\ref*{prelim}}; \hyperref[def:graded-poset]{Def.~\ref*{def:graded-poset}} \\

\addlinespace[0.7em]
\multicolumn{3}{@{}l}{\textbf{Higher-order domains and complexes}}\\*
\addlinespace[0.25em]

\(\mathcal X,\ (S,\mathcal X,\rk)\)
  & Combinatorial complex and its cells
  & \hyperref[sec:CC]{Ch.~\ref*{sec:CC}}; \hyperref[def:cc]{Def.~\ref*{def:cc}} \\
\(\dim(\mathcal X)\)
  & Maximum cell rank
  & \hyperref[sec:CC]{Ch.~\ref*{sec:CC}}; \hyperref[sec:CC.def]{Sec.~\ref*{sec:CC.def}} \\
\(\mathcal X^k\)
  & Cells of rank $k$
  & \hyperref[sec:CC]{Ch.~\ref*{sec:CC}}; \hyperref[sec:CC.def]{Sec.~\ref*{sec:CC.def}} \\
\(f\)
  & \acs*{cc}-homomorphism
  & \hyperref[sec:CC]{Ch.~\ref*{sec:CC}}; \hyperref[maps]{Def.~\ref*{maps}} \\
\(\iota\)
  & Sub-\acs*{cc} inclusion map
  & \hyperref[sec:CC]{Ch.~\ref*{sec:CC}}; \hyperref[sec:cc_homomorphisms]{Sec.~\ref*{sec:cc_homomorphisms}} \\

\addlinespace[0.7em]
\multicolumn{3}{@{}l}{\textbf{Neighborhoods and incidence}}\\*
\addlinespace[0.25em]

\(\mathcal N_{\mathcal X}(x)\)
  & Computational neighborhood of $x$
  & \hyperref[sec:CC]{Ch.~\ref*{sec:CC}}; \hyperref[neighborhood_structure]{Def.~\ref*{neighborhood_structure}} \\
\(\mathcal N\)
  & Class of \acs*{cc}-neighborhood functions
  & \hyperref[sec:CC]{Ch.~\ref*{sec:CC}}; \hyperref[neighborhood_structure]{Def.~\ref*{neighborhood_structure}} \\
\(N,N^{k,l}_{\mathcal N}\)
  & Neighborhood matrix
  & \hyperref[sec:CC]{Ch.~\ref*{sec:CC}}; \hyperref[neighborhood_matrix_remark]{Rem.~\ref*{neighborhood_matrix_remark}} \\
\(\mathcal N_{\searrow}(x)\)
  & Down-incidence neighborhood
  & \hyperref[sec:CC]{Ch.~\ref*{sec:CC}}; \hyperref[def:nstruct]{Def.~\ref*{def:nstruct}} \\
\(\mathcal N_{\nearrow}(x)\)
  & Up-incidence neighborhood
  & \hyperref[sec:CC]{Ch.~\ref*{sec:CC}}; \hyperref[def:nstruct]{Def.~\ref*{def:nstruct}} \\
\(B_{r,k}\)
  & Unsigned incidence matrix
  & \hyperref[sec:CC]{Ch.~\ref*{sec:CC}}; \hyperref[def:inc_mat]{Def.~\ref*{def:inc_mat}} \\
\(\mathcal N_a(x)\)
  & Neighbors through higher-rank bridges
  & \hyperref[sec:CC]{Ch.~\ref*{sec:CC}}; \hyperref[def:coa_nf]{Def.~\ref*{def:coa_nf}} \\
\(\mathcal N_{co}(x)\)
  & Neighbors through lower-rank bridges
  & \hyperref[sec:CC]{Ch.~\ref*{sec:CC}}; \hyperref[def:coa_nf]{Def.~\ref*{def:coa_nf}} \\
\(A_{r,k}\)
  & Adjacency via rank-$(r+k)$ cells
  & \hyperref[sec:CC]{Ch.~\ref*{sec:CC}}; \hyperref[def:adj]{Def.~\ref*{def:adj}} \\
\(coA_{r,k}\)
  & Coadjacency via rank-$(r-k)$ cells
  & \hyperref[sec:CC]{Ch.~\ref*{sec:CC}}; \hyperref[def:coadj]{Def.~\ref*{def:coadj}} \\

\addlinespace[0.7em]
\multicolumn{3}{@{}l}{\textbf{Cochains, maps, and symmetry}}\\*
\addlinespace[0.25em]

\(d,d_k\)
  & Feature dimension
  & \hyperref[sec:CC]{Ch.~\ref*{sec:CC}}; \hyperref[def:cochain-space]{Def.~\ref*{def:cochain-space}} \\
\(\mathcal C^k(\mathcal X,\mathbb R^d)\)
  & Rank-$k$ cochain space
  & \hyperref[sec:CC]{Ch.~\ref*{sec:CC}}; \hyperref[def:cochain-space]{Def.~\ref*{def:cochain-space}} \\
\(\mathbf H_k\)
  & Rank-$k$ feature cochain
  & \hyperref[sec:CC]{Ch.~\ref*{sec:CC}}; \hyperref[def:cochain-space]{Def.~\ref*{def:cochain-space}} \\
\(\mathbf h_x,\mathbf H_{x,:}\)
  & Cell feature vector or row
  & \hyperref[sec:CC]{Ch.~\ref*{sec:CC}}; \hyperref[sec:data]{Sec.~\ref*{sec:data}} \\
\(f^*_{k,d_k},f^*_k\)
  & Induced cochain map; pullback
  & \hyperref[sec:CC]{Ch.~\ref*{sec:CC}}; \hyperref[def:induced_cochain_map]{Def.~\ref*{def:induced_cochain_map}} \\
\(F\)
  & Map between cochain spaces
  & \hyperref[sec:CC]{Ch.~\ref*{sec:CC}}; \hyperref[def:cochain-map]{Def.~\ref*{def:cochain-map}} \\
\(\Phi,\Phi_{\mathcal X}\)
  & Cochain operator and its component
  & \hyperref[sec:CC]{Ch.~\ref*{sec:CC}}; \hyperref[def:cochain_operator]{Def.~\ref*{def:cochain_operator}} \\
\(\mathbf k,\mathbf l\)
  & Tuples of cell ranks
  & \hyperref[sec:CC]{Ch.~\ref*{sec:CC}}; \hyperref[def:product_cochain]{Def.~\ref*{def:product_cochain}}\newline \hyperref[homp-merge]{Ch.~\ref*{homp-merge}}; \hyperref[homp-definition]{Def.~\ref*{homp-definition}} \\
\(\mathbf d\)
  & Tuple of feature dimensions
  & \hyperref[sec:CC]{Ch.~\ref*{sec:CC}}; \hyperref[def:product_cochain]{Def.~\ref*{def:product_cochain}} \\
\(\mathcal C^{\mathbf k}(\mathcal X,\mathbb R^{\mathbf d})\)
  & Product cochain space
  & \hyperref[sec:CC]{Ch.~\ref*{sec:CC}}; \hyperref[def:product_cochain]{Def.~\ref*{def:product_cochain}} \\
\(\Psi,\Psi_{\mathcal X}\)
  & Product cochain operator
  & \hyperref[sec:CC]{Ch.~\ref*{sec:CC}}; \hyperref[def:product_cochain]{Def.~\ref*{def:product_cochain}} \\
\(S,S_{\mathcal X}\)
  & Shift operator and its matrix
  & \hyperref[sec:CC]{Ch.~\ref*{sec:CC}}; \hyperref[def:shift_operator]{Def.~\ref*{def:shift_operator}} \\

\addlinespace[0.7em]
\multicolumn{3}{@{}l}{\textbf{Neural architectures and attention}}\\*
\addlinespace[0.25em]

\(\mathrm{CCNN}_W\)
  & Parameterized combinatorial complex neural network
  & \hyperref[CCNNs]{Ch.~\ref*{CCNNs}}; \hyperref[def:ccnn]{Def.~\ref*{def:ccnn}} \\
\(W\)
  & Trainable parameter collection
  & \hyperref[CCNNs]{Ch.~\ref*{CCNNs}}; \hyperref[def:ccnn]{Def.~\ref*{def:ccnn}} \\
\(\mathbf G,\mathbb T\)
  & Tensor diagram
  & \hyperref[CCNNs]{Ch.~\ref*{CCNNs}}; \hyperref[def:tensor_diagram]{Def.~\ref*{def:tensor_diagram}} \\
\(\Gamma_v,\Gamma\)
  & Merge aggregation
  & \hyperref[CCNNs]{Ch.~\ref*{CCNNs}}; \hyperref[def:tensor_diagram]{Def.~\ref*{def:tensor_diagram}} \\
\(\mathcal M_v\)
  & Merge-node computation
  & \hyperref[CCNNs]{Ch.~\ref*{CCNNs}}; \hyperref[exact_definition_merge_node]{Def.~\ref*{exact_definition_merge_node}} \\
\(\mathcal F^{k,l}_{S,\oplus,\alpha_W}\)
  & Cochain push-forward
  & \hyperref[CCNNs]{Ch.~\ref*{CCNNs}}; \hyperref[def:push_forward]{Def.~\ref*{def:push_forward}} \\
\(\alpha_W\)
  & Source feature transformation
  & \hyperref[CCNNs]{Ch.~\ref*{CCNNs}}; \hyperref[def:push_forward]{Def.~\ref*{def:push_forward}} \\
\(\bigoplus\)
  & Permutation-invariant feature aggregation
  & \hyperref[CCNNs]{Ch.~\ref*{CCNNs}}; \hyperref[def:push_forward]{Def.~\ref*{def:push_forward}} \\
\(\beta\)
  & Entrywise scalar activation
  & \hyperref[CCNNs]{Ch.~\ref*{CCNNs}}; \hyperref[def:cc_conv_pushforward]{Def.~\ref*{def:cc_conv_pushforward}} \\
\(\Psi_v(W)\)
  & Computational-node product operator
  & \hyperref[CCNNs]{Ch.~\ref*{CCNNs}}; \hyperref[def:generalised_tensor_diagram]{Def.~\ref*{def:generalised_tensor_diagram}} \\
\(\att_{\mathcal X,W}\)
  & Higher-order attention matrix
  & \hyperref[CCNNs]{Ch.~\ref*{CCNNs}}; \hyperref[def:attention_mechanism]{Def.~\ref*{def:attention_mechanism}} \\
\(\mathcal F^{\mathrm{att}}_{S,\beta,W}\)
  & \acs*{cc}-cross-attention block
  & \hyperref[CCNNs]{Ch.~\ref*{CCNNs}}; \hyperref[def:hoan_cross]{Def.~\ref*{def:hoan_cross}} \\

\addlinespace[0.7em]
\multicolumn{3}{@{}l}{\textbf{Higher-order message passing}}\\*
\addlinespace[0.25em]

\(\mathfrak N\)
  & Tuple of neighborhood classes
  & \hyperref[homp-merge]{Ch.~\ref*{homp-merge}}; \hyperref[homp-definition]{Def.~\ref*{homp-definition}} \\
\(\alpha_{i,W}\)
  & Target-source message function
  & \hyperref[homp-merge]{Ch.~\ref*{homp-merge}}; \hyperref[homp-definition]{Def.~\ref*{homp-definition}} \\
\(\beta_W\)
  & Feature update function
  & \hyperref[homp-merge]{Ch.~\ref*{homp-merge}}; \hyperref[homp-definition]{Def.~\ref*{homp-definition}} \\
\(m_i(x),m(x)\)
  & Class-wise and combined messages
  & \hyperref[homp-merge]{Ch.~\ref*{homp-merge}}; \hyperref[homp-definition]{Def.~\ref*{homp-definition}} \\
\(\bigotimes_W,\bigotimes\)
  & Aggregation across neighborhood classes
  & \hyperref[homp-merge]{Ch.~\ref*{homp-merge}}; \hyperref[homp-definition]{Def.~\ref*{homp-definition}} \\
\(\operatorname{MP}^{k,\mathbf l}_{\mathfrak N,W}\)
  & Degree-$k$ message-passing operator
  & \hyperref[homp-merge]{Ch.~\ref*{homp-merge}}; \hyperref[homp-definition]{Def.~\ref*{homp-definition}} \\
\(\operatorname{MPL}^{\mathbf k}_W\)
  & Higher-order message-passing layer
  & \hyperref[homp-merge]{Ch.~\ref*{homp-merge}}; \hyperref[def:homp-layer]{Def.~\ref*{def:homp-layer}} \\

\addlinespace[0.7em]
\multicolumn{3}{@{}l}{\textbf{Pooling and Mapper}}\\*
\addlinespace[0.25em]

\(\mathcal G=(V,E)\)
  & Graph
  & \hyperref[pooling-hoans]{Ch.~\ref*{pooling-hoans}}; \hyperref[sec:partition_pool]{Sec.~\ref*{sec:partition_pool}} \\*
\(\mathcal U\)
  & Graph or lens-range cover
  & \hyperref[pooling-hoans]{Ch.~\ref*{pooling-hoans}}; \hyperref[sec:cover_pool]{Sec.~\ref*{sec:cover_pool}}\newline \hyperref[pooling-hoans]{Ch.~\ref*{pooling-hoans}}; \hyperref[mapper]{Sec.~\ref*{mapper}} \\*
\(\widehat{\mathcal X}\)
  & Pooling \acs*{cc}
  & \hyperref[pooling-hoans]{Ch.~\ref*{pooling-hoans}}; \hyperref[def:cc_pooling_framework]{Def.~\ref*{def:cc_pooling_framework}} \\*
\(\rho_\theta\)
  & Task-specific prediction map
  & \hyperref[pooling-hoans]{Ch.~\ref*{pooling-hoans}}; \hyperref[sec:pooling-unpooling-ccnns]{Sec.~\ref*{sec:pooling-unpooling-ccnns}} \\*
\(\mathcal P^{i,j},\mathcal U^{j,i}\)
  & Pooling and unpooling layers
  & \hyperref[pooling-hoans]{Ch.~\ref*{pooling-hoans}}; \hyperref[sec:pooling-unpooling-ccnns]{Sec.~\ref*{sec:pooling-unpooling-ccnns}} \\

\addlinespace[0.7em]
\multicolumn{3}{@{}l}{\textbf{Graph views of computation}}\\*
\addlinespace[0.25em]

\(\mathcal H_{\mathcal X}\)
  & Canonical directed Hasse graph
  & \hyperref[sec:hasse_ccnn]{Ch.~\ref*{sec:hasse_ccnn}}; \hyperref[def:hasse_cc]{Def.~\ref*{def:hasse_cc}} \\
\(\mathcal G_{\mathcal N}\)
  & Computational dependency graph
  & \hyperref[sec:hasse_ccnn]{Ch.~\ref*{sec:hasse_ccnn}}; \hyperref[def:dependency_graph]{Def.~\ref*{def:dependency_graph}} \\
\(\operatorname{Comp}_{\mathcal X}(\mathbb T)\)
  & Expanded computation graph
  & \hyperref[sec:hasse_ccnn]{Ch.~\ref*{sec:hasse_ccnn}}; \hyperref[def:expanded_computation_graph]{Def.~\ref*{def:expanded_computation_graph}} \\

\addlinespace[0.7em]
\multicolumn{3}{@{}l}{\textbf{Quivers, sheaves, and transport}}\\*
\addlinespace[0.25em]

\(Q=(Q_0,Q_1)\)
  & Quiver
  & \hyperref[chap:sheaf-learning]{Ch.~\ref*{chap:sheaf-learning}}; \hyperref[def:quiver-representation]{Def.~\ref*{def:quiver-representation}} \\
\((\mathcal F,\rho)\)
  & Quiver representation
  & \hyperref[chap:sheaf-learning]{Ch.~\ref*{chap:sheaf-learning}}; \hyperref[def:quiver-representation]{Def.~\ref*{def:quiver-representation}} \\
\(\mathcal F(x)\)
  & Local representation stalk
  & \hyperref[chap:sheaf-learning]{Ch.~\ref*{chap:sheaf-learning}}; \hyperref[def:quiver-representation]{Def.~\ref*{def:quiver-representation}} \\
\(\rho_a\)
  & Directed transport map
  & \hyperref[chap:sheaf-learning]{Ch.~\ref*{chap:sheaf-learning}}; \hyperref[def:quiver-representation]{Def.~\ref*{def:quiver-representation}} \\
\(Q_{\mathfrak N,\mathcal X}\)
  & Neighborhood-labeled interaction quiver
  & \hyperref[chap:sheaf-learning]{Ch.~\ref*{chap:sheaf-learning}}; \hyperref[def:interaction-quiver]{Def.~\ref*{def:interaction-quiver}} \\
\(C^r(\mathcal X;\mathcal F)\)
  & Stalk-valued cochain spaces
  & \hyperref[chap:sheaf-learning]{Ch.~\ref*{chap:sheaf-learning}}; \hyperref[sec:higher-order-sheaf-learning]{Sec.~\ref*{sec:higher-order-sheaf-learning}} \\
\(\mathbf G_{\mathcal N}^{\rho}\)
  & Transported neighborhood block matrix
  & \hyperref[chap:sheaf-learning]{Ch.~\ref*{chap:sheaf-learning}}; \hyperref[def:transported-neighborhood-matrix]{Def.~\ref*{def:transported-neighborhood-matrix}} \\
\(B_\rho\)
  & Quiver transport discrepancy operator
  & \hyperref[chap:sheaf-learning]{Ch.~\ref*{chap:sheaf-learning}}; \hyperref[eq:quiver-transport-discrepancy]{Eq.~(\ref*{eq:quiver-transport-discrepancy})} \\
\(L_\rho\)
  & Quiver Laplacian
  & \hyperref[chap:sheaf-learning]{Ch.~\ref*{chap:sheaf-learning}}; \hyperref[eq:quiver-energy-laplacian]{Eq.~(\ref*{eq:quiver-energy-laplacian})} \\
\(E_\rho(h)\)
  & Quiver transport energy
  & \hyperref[chap:sheaf-learning]{Ch.~\ref*{chap:sheaf-learning}}; \hyperref[eq:quiver-energy-laplacian]{Eq.~(\ref*{eq:quiver-energy-laplacian})} \\
\(\mathcal F(c)\)
  & Sheaf stalk at cell $c$
  & \hyperref[chap:sheaf-learning]{Ch.~\ref*{chap:sheaf-learning}}; \hyperref[def:graph-sheaf]{Def.~\ref*{def:graph-sheaf}} \\
\(\mathcal F\)
  & Cellular sheaf
  & \hyperref[chap:sheaf-learning]{Ch.~\ref*{chap:sheaf-learning}}; \hyperref[def:cc-sheaf]{Def.~\ref*{def:cc-sheaf}} \\
\(\delta\)
  & Graph sheaf coboundary
  & \hyperref[chap:sheaf-learning]{Ch.~\ref*{chap:sheaf-learning}}; \hyperref[eq:sheaf-coboundary]{Eq.~(\ref*{eq:sheaf-coboundary})} \\
\(\Delta_{\mathcal F}\)
  & Degree-zero sheaf Laplacian
  & \hyperref[chap:sheaf-learning]{Ch.~\ref*{chap:sheaf-learning}}; \hyperref[eq:sheaf-energy-laplacian]{Eq.~(\ref*{eq:sheaf-energy-laplacian})} \\
\(E_{\mathcal F}(h)\)
  & Sheaf disagreement energy
  & \hyperref[chap:sheaf-learning]{Ch.~\ref*{chap:sheaf-learning}}; \hyperref[eq:sheaf-energy-laplacian]{Eq.~(\ref*{eq:sheaf-energy-laplacian})} \\
\(\Gamma(G;\mathcal F)\)
  & Space of graph sheaf global sections
  & \hyperref[chap:sheaf-learning]{Ch.~\ref*{chap:sheaf-learning}}; \hyperref[def:graph-global-section]{Def.~\ref*{def:graph-global-section}} \\
\(x\preceq z\)
  & Cell containment relation
  & \hyperref[chap:sheaf-learning]{Ch.~\ref*{chap:sheaf-learning}}; \hyperref[sec:higher-order-sheaf-learning]{Sec.~\ref*{sec:higher-order-sheaf-learning}} \\
\(\mathcal F_{x\preceq z}\)
  & Cell-to-supercell restriction map
  & \hyperref[chap:sheaf-learning]{Ch.~\ref*{chap:sheaf-learning}}; \hyperref[def:cc-sheaf]{Def.~\ref*{def:cc-sheaf}} \\
\(\mathcal N^{\mathrm{car}}_{\mathcal X}(x)\)
  & Source-carrier pairs at target $x$
  & \hyperref[chap:sheaf-learning]{Ch.~\ref*{chap:sheaf-learning}}; \hyperref[def:carrier-neighborhood]{Def.~\ref*{def:carrier-neighborhood}} \\
\(\rho^z_{y\to x}\)
  & Sheaf transport through carrier $z$
  & \hyperref[chap:sheaf-learning]{Ch.~\ref*{chap:sheaf-learning}}; \hyperref[sec:higher-order-sheaf-learning]{Sec.~\ref*{sec:higher-order-sheaf-learning}} \\

\addlinespace[0.7em]
\multicolumn{3}{@{}l}{\textbf{Liftings and feature transfer}}\\*
\addlinespace[0.25em]

\(F\)
  & Tuple of domain cochains
  & \hyperref[ch:lifting]{Ch.~\ref*{ch:lifting}}; \hyperref[def:featured]{Def.~\ref*{def:featured}} \\
\(\Lambda\)
  & Lifting of featured \acsp*{cc}
  & \hyperref[ch:lifting]{Ch.~\ref*{ch:lifting}}; \hyperref[def:lifting]{Def.~\ref*{def:lifting}} \\
\(\Lambda_{\mathcal X}\)
  & Structural lifting
  & \hyperref[ch:lifting]{Ch.~\ref*{ch:lifting}}; \hyperref[def:lifting]{Def.~\ref*{def:lifting}} \\
\(\Lambda_F\)
  & Feature lifting
  & \hyperref[ch:lifting]{Ch.~\ref*{ch:lifting}}; \hyperref[def:lifting]{Def.~\ref*{def:lifting}} \\
\(\car_\Lambda(\widetilde x)\)
  & Source cells supplying target features
  & \hyperref[ch:lifting]{Ch.~\ref*{ch:lifting}}; \hyperref[def:carrier]{Def.~\ref*{def:carrier}} \\
\(\alpha_{r,k}\)
  & Source-to-target feature transformation
  & \hyperref[ch:lifting]{Ch.~\ref*{ch:lifting}}; \hyperref[def:carrier-feature]{Def.~\ref*{def:carrier-feature}} \\
\(\Gamma_r\)
  & Carrier-based feature aggregation
  & \hyperref[ch:lifting]{Ch.~\ref*{ch:lifting}}; \hyperref[def:carrier-feature]{Def.~\ref*{def:carrier-feature}} \\
\(P_\Lambda^{r,k}\)
  & Target-source carrier matrix
  & \hyperref[ch:lifting]{Ch.~\ref*{ch:lifting}}; \hyperref[sec:lift-features]{Sec.~\ref*{sec:lift-features}} \\
\(\sigma_*F\)
  & Relabeled feature cochains
  & \hyperref[ch:lifting]{Ch.~\ref*{ch:lifting}}; \hyperref[sec:lift-equiv]{Sec.~\ref*{sec:lift-equiv}} \\

\end{longtable}
\endgroup

\backmatter
\bibliographystyle{plain}
{
  \raggedright
  \patchcmd{\UrlBigBreaks}{\do\:}{}{}{}
  \bibliography{references}
}
\end{document}